\documentclass[10pt,a4paper]{article}
\usepackage[left=15mm,right=15mm,top=18mm,bottom=18mm]{geometry}
\usepackage{fontspec,graphicx,longtable,booktabs,array,xurl,hyperref,fancyhdr,enumitem,needspace}
\ifdefined\iflatexml\else\newif\iflatexml\latexmlfalse\fi
\iflatexml\else
\fi
\hypersetup{hidelinks,pdfauthor={Sunyul Kim; Sunwhi Kim},bookmarksopen=false}
\makeatletter
\newcommand{\hrefurl}[2]{\hyper@linkurl{#2}{#1}}
\makeatother
\begin{document}
\hypersetup{pdftitle={NORTH: a training-free Near-identical Object mask Recovery and Tracking Harness improves SAM3 precision on look-alike mice}}
\begin{center}{\sffamily\fontsize{17}{21}\selectfont\bfseries \textit{NORTH:} a training-free Near-identical Object mask Recovery and Tracking Harness improves SAM3 precision on look-alike mice\par}\vspace{4mm}
{\fontsize{9.5}{12}\selectfont \textbf{Sunyul Kim¹, Sunwhi Kim²}

¹ Department of Artificial Intelligence, Graduate School of Engineering, Yonsei University, South Korea.

² Department of Bio-Healthcare, Hwasung Medi-Science University, South Korea.

First author: Sunyul Kim (stark@yonsei.ac.kr). Corresponding author: Sunwhi Kim (skim@hsmu.ac.kr).

}\end{center}
\hypertarget{abstract}{}
\pdfbookmark[0]{Abstract}{abstract}
\section*{\raggedright Abstract}
Segment Anything Model 3 (SAM3) segments and tracks objects from a text prompt, but near-identical mice, occlusion and glass-wall reflections can produce false objects and identity errors. NORTH (Near-identical Object mask Recovery and Tracking Harness) combines frozen SAM3 with a training-free vision harness. Given the number of mice, the harness controls prompts, re-runs SAM3 when needed, filters masks and keeps identity records. It also links outputs across overlapping video chunks. We evaluated eight two-minute windows per view from one side-view recording of three mice and one top-view recording of five mice. Dense ground truth was made from NORTH proposals through AI-assisted editing and nonblinded human review using tail marks. A false object is an output mask with IoU below 0.1 with every ground-truth mouse. In the side view, versus SAM3, false objects fell from 43.3\% to 3.8\% of output masks, and frames with a false object fell from 91.1\% to 10.0\%. Detection accuracy increased from 49.1 to 75.1 and identity precision from 40.5\% to 75.5\%. A frame is fully matched when every mouse is matched one-to-one at IoU ≥ 0.5 with no extra output (defined post hoc). Fully matched frames increased from 7.7\% to 66.1\%, and from 5.5\% to 42.8\% when identities also had to agree. All six improvements occurred in every side-view window and were significant in both Holm-adjusted paired t and Wilcoxon tests. The cost was more missed mouse-frames (4.0\% to 13.0\%). Against a per-frame known-count area cap, NORTH also had a lower false-object share (3.8\% vs 10.4\%; both tests significant). Identity continuity (AssA, identity recall, switches) did not detectably change. No top-view contrast was significant. The area cap alone reproduced most of the detection gain (DetA 72.5 vs 75.1, n.s.).

\hypertarget{introduction}{}
\pdfbookmark[0]{Introduction}{introduction}
\section*{\raggedright Introduction}
Many laboratory studies need one track per animal for the whole recording, because per-animal trajectories, interaction counts and social measures all depend on it. Mice of the same strain offer few visual cues to identity, and a home cage adds occlusion and glass-wall reflections. Established approaches learn identity from appearance [1,2], train on annotated poses [3,4], add human proofreading or virtual markers [4,5], or add hardware such as RFID [6]. Promptable video foundation models offer a different starting point: Meta's Segment Anything Model 3 (SAM3) segments and tracks every instance of a text-prompted concept without task-specific training [7], and frozen foundation models have been evaluated for multi-animal tracking [8]. On our side-view home-cage recording, however, SAM3 returned a mean of 9.5 distinct output identities per 2-min window for three mice. In addition, 43\% of its output masks had an IoU below 0.1 with every ground-truth mouse. Most pixels of these masks lay in the glass-wall regions of the image, where reflections appear (Figures 1c, 2e and 3b). We therefore ask what a training-free harness around frozen SAM3 can repair in such video, and what the repair costs.

NORTH\footnote{NORTH is unrelated to the rodent Novel Object Recognition Test (NORT) or to Cohere North.} (Near-identical Object mask Recovery and Tracking Harness) denotes the complete system, comprising frozen SAM3 and a training-free vision harness that controls model inference and output records. We use ``NORTH's harness'' to refer specifically to this control layer. NORTH helps keep SAM3 from ``going south'' when tracking visually similar objects. Its inputs are the video, the text prompt, the number of mice N, the camera view and whether the cage has glass walls. It returns N identity tracks, one slot per expected mouse. A slot can be empty in some frames or can follow the wrong mouse. NORTH's rules serve three purposes. They reject masks that fail count, geometry or appearance checks. They ask SAM3 again when a slot's track is missing. They also keep the N identity records consistent across gaps and across the overlapping video chunks that NORTH processes (Figure 1d). The model weights are never changed, and no rule reads the tail marks, although the marks are visible to SAM3 in the input. This paper makes three contributions:

\begin{enumerate}[leftmargin=8mm,itemsep=3pt,parsep=0pt,label=\arabic*.]\raggedright
\item \textbf{A training-free system combining frozen SAM3 with a vision harness} that uses the known number of mice, with its rules and their recorded limits documented (Figure 1d; Methods; Supplementary Figure S1; Supplementary Table S1).

\item \textbf{An evaluation design for look-alike mice.} We build AI-edited dense ground-truth masks for every frame of the evaluated windows. One person reviewed identities, reading them from painted tail bands where readable and inferring them from context otherwise. A scoring procedure separates false objects, missed mice and identity errors (Figure 2).

\item \textbf{A paired evaluation that reports what the harness removes and what it costs.} In the side view, false objects fell from 43.3\% to 3.8\% of output masks while missed mice rose from 4.0\% to 13.0\% of mouse-frames (both in 8/8 windows), and identity continuity did not detectably change.

\end{enumerate}
This is a bounded case study of two recordings, one per view, offered as a practical account for users of SAM3: it shows what the harness does on these recordings, not how it ranks against other trackers or how it generalizes. Related systems and their design attributes are compared in the Discussion (Relation to prior work; Table 2).

\hypertarget{results}{}
\pdfbookmark[0]{Results}{results}
\section*{\raggedright Results}
\hypertarget{recordings-conditions-and-inputs}{}
\pdfbookmark[1]{Recordings, conditions and inputs}{recordings-conditions-and-inputs}
\subsection*{\raggedright Recordings, conditions and inputs}
Two recordings were analyzed, each from one camera (Figure 1a): a 17.3-min side-view recording of three mice in a glass home cage and a separate 26.6-min top-view recording of five mice in an open field. From each recording we cut eight 2-min windows (primary), eight 1-min windows (supporting) and eight 10-min windows processed with NORTH only. The authors chose the start times (Supplementary Table S2; Methods). Windows are named s01–s08 within each view and length, and frame numbers f count from the window start (Supplementary Figure S2). Some 2-min side-view windows share footage, so the eight windows are dependent samples of one recording, not independent animals or sessions. Each window was processed under three conditions, as one separate run per condition, each from a fresh start. SAM3 alone used the saved semantic prompt ``mice'' (exact request settings unrecorded). NORTH-Core is an ablation with the count, geometry and linking rules. NORTH adds reflection, recovery and repair stages and modifies several NORTH-Core stages (Figure 1d; Methods). NORTH processes long videos in overlapping chunks. Saved NORTH top-view outputs contain three chunk labels in each 1-min run, five in seven 2-min runs and four in s08. NORTH’s 1- and 2-min side-view outputs, and all SAM3 and NORTH-Core short-window outputs, contain only label 0. These labels do not recover the complete session schedule; exact chunk sizes, overlaps and per-run recovery activation were not recorded (Methods, condition-specific reproducibility manifest). The archived condition definitions give only NORTH-Core and NORTH the number of mice N, the camera view and a glass-wall flag; exact benchmark requests were not retained. A mouse-frame is one ground-truth mouse in one frame; results are given as shares of output masks, of frames or of mouse-frames.

\clearpage
\phantomsection\pdfbookmark[1]{Figure 1}{figure-1}
\iflatexml\includegraphics[width=\linewidth]{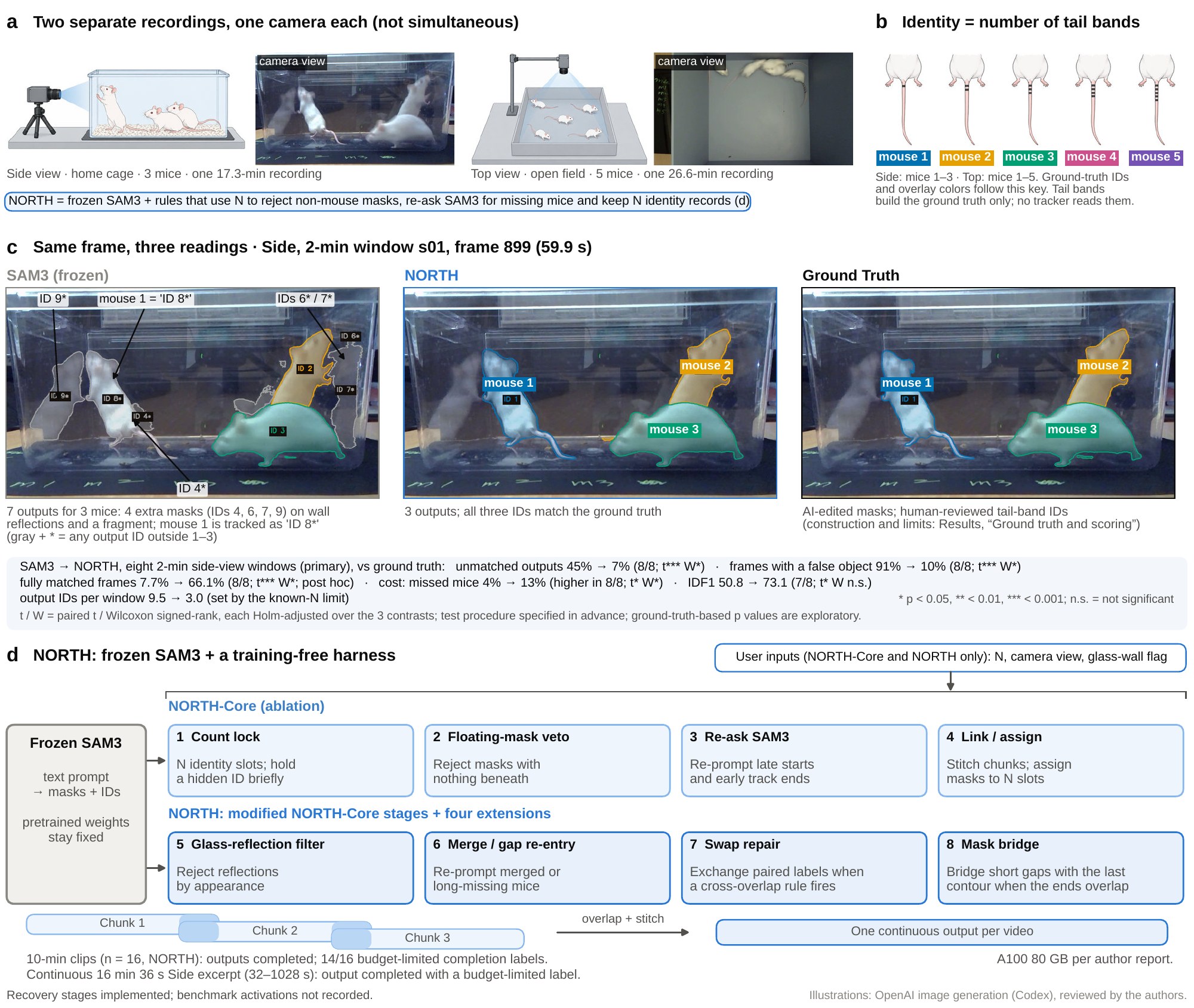}\par\else\noindent\makebox[\textwidth][c]{\includegraphics[width=180mm]{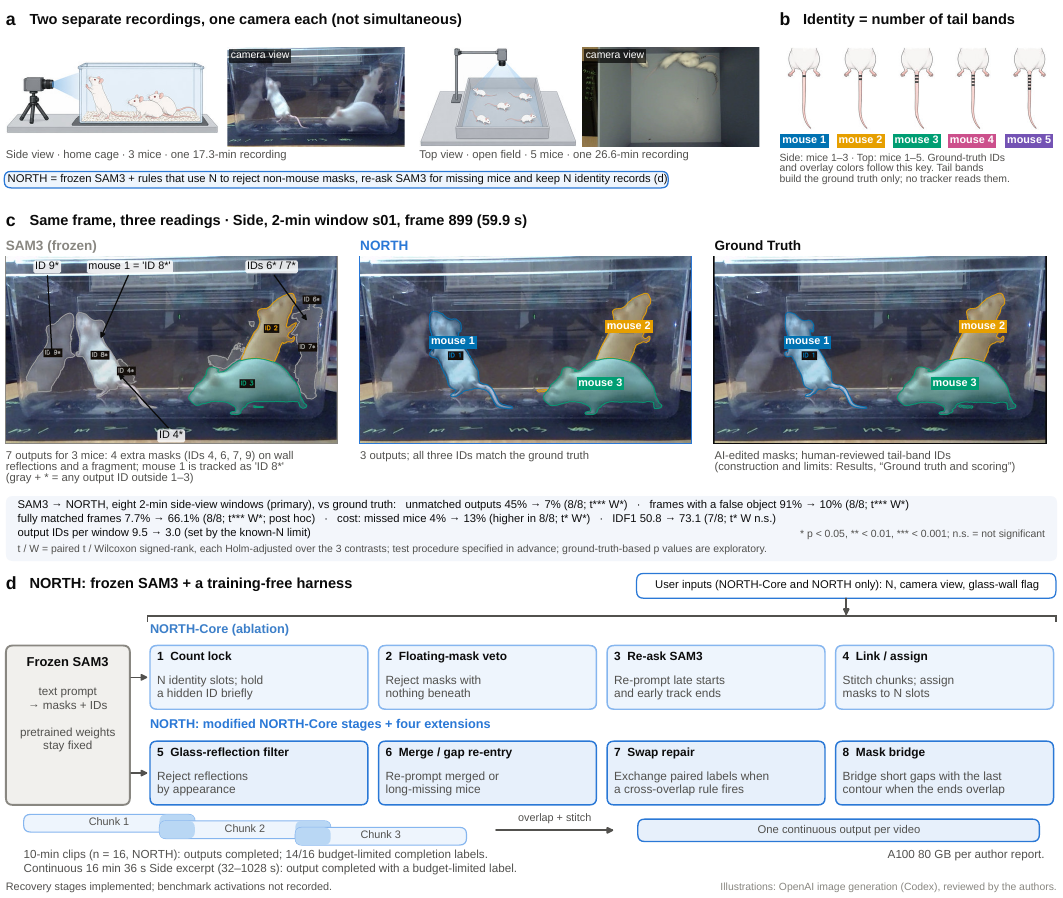}}\par\fi
\par\vspace{2mm}\noindent\begin{minipage}{\linewidth}\fontsize{8.7}{11}\selectfont
\textbf{Figure 1 | Recordings, SAM3 output problems and the training-free NORTH system.} (a) Side home-cage and Top open-field recordings are separate, not synchronized camera views; window start times are shown in Supplementary Figure S2. (b) Tail-band counts label the ground-truth mice, with consistent mouse colors. (c) Side 2-min s01 f899 presents SAM3, NORTH and ground truth on the same source frame. Gray asterisked IDs are output IDs outside 1–3, including mouse 1, which SAM3 tracks as ID 8*. The summary strip shows fully matched frames, a post hoc measure. A fully matched frame is a complete-roster frame on which every ground-truth mouse is matched one-to-one at IoU ≥ 0.5 and no additional output is present. Fully matched frames were 7.7\% with SAM3 and 66.1\% with NORTH, and were higher with NORTH in 8/8 windows (t*** W*). Output ID counts are also shown; these counts follow from the known-N limit. t / W: paired t / Wilcoxon, Holm-adjusted; ground-truth-based p values are exploratory. (d) NORTH combines frozen SAM3 with a training-free harness. NORTH-Core provides groups 1–4; NORTH modifies these groups and adds 5–8. These configurations do not isolate individual components. Only NORTH-Core and NORTH receive the user inputs (number of mice N, camera view and glass-wall flag). Prompts and records change during inference without retraining. Long videos are processed in overlapping chunks and stitched; blue intervals mark overlap. The three chunks are illustrative and yield one continuous output per video. The lines below report two separate sets of completed runs. The first is 16 ten-minute NORTH clips, and 14/16 of them carry the budget-limited completion label. The second is one continuous 16-min 36-s Side excerpt (32–1028 s), which also completed with the budget-limited label. Hardware is A100 80 GB per author report. Completion is not tracking accuracy: on the ten-minute Side windows, NORTH reached IDF1 46.6 and AssA 22.0. The boxes group functions of the current application. Benchmark recovery activations were not recorded. Illustrations in (a) and (b) and the mouse icons in Figures 2d and 3g were generated with OpenAI image generation (Codex) and reviewed by the authors; they are schematic. All video frames, video excerpts and mask overlays are measured outputs.

\end{minipage}\par\vspace{3mm}
At f899, Figure 1c compares seven SAM3 outputs with three NORTH outputs for three mice. Supplementary Video 1 shows this frame in context, including NORTH's earlier miss while mouse 3 rears.

Figure 1d summarizes how NORTH combines frozen SAM3 with inference control and output processing. NORTH-Core supplies count locking (1), floating-mask rejection (2), conditional SAM3 re-prompting at track endpoints (3), and linking and assignment to N identity slots (4). NORTH modifies these core operations and adds glass-reflection filtering (5), merge/gap re-entry (6), label-swap repair (7), and short-gap mask bridging (8). Operations 3 and 6 can request new SAM3 inference with unchanged weights; the other boxes summarize count, filtering and record-processing rules. These are functional groups rather than execution order. Supplementary Figure S1 and Supplementary Table S1 detail the stage sequence and condition membership; Supplementary system methods SM1–SM5 describe the mechanisms and execution conditions in the current implementation. The later Results section on long videos distinguishes measured outputs from implementation diagrams and run provenance.

\hypertarget{ground-truth-and-scoring}{}
\pdfbookmark[1]{Ground truth and scoring}{ground-truth-and-scoring}
\subsection*{\raggedright Ground truth and scoring}
All conditions were scored against a ground truth made for this study (Figure 2a; examples: Supplementary Figure S3). NORTH proposal masks and labels were initially edited in the tracking application's Result Editor by an AI assistant, reported by the first author as GPT-6 Astra Ultra. A human then examined preceding and following frames with readable painted tail bands and corrected the IDs. This was AI-assisted annotation followed by human ID review, not independent double annotation. Frames were all retained, but a mouse with no saved mask in a frame is not scored there (0.81\% of side-view and 2.47\% of top-view 2-min mouse-frames). Identities were read by a person from the painted tail bands where they were readable (one to three bands in the side view, one to five in the top view; Figure 1b). When the target's tail marks were unreadable, IDs were inferred from preceding/following readable frames or by eliminating the other reliably identified animals (Methods). Editing started from the masks and labels of separate NORTH runs on the whole recordings. These runs were made after the benchmark outputs, and the author confirmed exactly which runs they were (Methods, Ground-truth annotation). Where the bands were unreadable, a proposal label that was left uncorrected therefore cannot be distinguished from an annotated one. Model-assisted annotation is common when building video segmentation datasets [9]. To limit bias toward the model, however, SAM 2, the predecessor of SAM3, had separate annotators verify its masks [9], and its validation and test sets were annotated without SAM 2 in the loop. Our ground truth has neither safeguard.

The proposal-to-ground-truth shape check is in Supplementary Table S3. The paired comparisons and their non-overlapping-window sensitivity are in Supplementary Tables S4 and S5. Supplementary Tables S6 and S7 report fully matched frames and the known-count controls, respectively.

These are the limits of the ground truth. AI-assisted editing and human ID review were not blinded to condition, and there was no independent second-human annotation. Outlines and labels started from NORTH proposals. When an identity is inferred from temporal context or by elimination, nobody reads the hidden target's tail marks directly, and an error in another animal's ID can carry over. The reported human review does not establish that every contour was checked by hand, or that IDs are biologically correct in unreadable frames. In three 2-min side-view windows (s02, s04, s06), agreement for mice 1 and 2 changes at approximately the same moment in all three conditions (within one frame; see ``Identity continuity did not detectably change''). The first author subsequently counted tail bands in coded target crops around s02 f338, s04 f626 and s06 f350. An initial ±90-frame reading was insufficient, so the range was expanded to ±300 frames under the prespecified rule. Of 478 available crops, 131 had readable band counts and 347 were unreadable (38 marked unreadable and 309 left blank, treated as unreadable at the first author's instruction). Eight further entries had no crop. Ground-truth and output identity labels were hidden in the reading interface, but this was the first author's own check, not independent annotation. The prespecified rule assigned each transition to one of four cases. (a) The band counts supported a swap in ground-truth labels. (b) The band counts agreed with the ground-truth labels before and after the change, and the outputs changed. (c) The pre-transition label was wrong. (d) Any other situation, including fewer than three readable frames for either animal on either side of the change. In s02 the band counts matched the ground-truth labels before and after the change, so the outputs changed there (case (b)). In s04 and s06 too few frames were readable on one side of the change to decide (case (d)); for these two windows we could not establish whether the ground truth or the outputs changed. Re-scoring all three windows at the change kept the main results (Supplementary Table S8). No readable target changed band count, but missing observations cannot establish continuity. The check covers only the ground truth of these three two-minute windows; it does not assess other windows or durations spanning the same source moments, including two-minute s05. The crop check required direct readable marks within each sampled target crop. The original annotation also used the full scene, other animals and temporal context. Too few readable crops therefore do not by themselves show that ground-truth labels are wrong, and assignment from context does not independently confirm those labels either. The primary scores remain unchanged. The sensitivity result in which the labels are exchanged in the three windows is not designated a corrected score. If proposal labels or omitted masks survived editing, they would favor NORTH's identity-precision and unmatched-output results and understate its missed mice. Identity-dependent results (identity precision, wrong- and correct-ID mouse-frames, IDF1, AssA, switches) therefore measure agreement with this unadjudicated annotation, not verified biological identity. Re-scoring the three windows only up to the change, or with the labels of mice 1 and 2 exchanged after it (Methods), remains a sensitivity analysis; the first-author reading does not justify exchanging the ground-truth labels in all three windows. Measures without identity labels depend little or not at all on the identity reading: the exchange leaves false objects and fully matched frames unchanged and moves DetA by at most 0.24 points per window.

Mask outlines show no large differential shift toward NORTH where all three conditions match. We checked the 34,853 side-view 2-min mouse-frames that all three conditions matched at IoU ≥ 0.5 (81\% of annotated mouse-frames). On these, median IoU with the ground truth was 0.939 for SAM3 and 0.938 for NORTH. The median of paired differences (NORTH − SAM3) was +0.003, NORTH was higher in 57\% of pairs, and IoU was ≥ 0.98 in 6.4\% and 8.6\%, respectively (Supplementary Table S3). This conditional check does not cover omitted, poorly matched or mislabeled mice and does not show that the annotation is unbiased.

A predicted mask matches a ground-truth mouse when their IoU is at least 0.5 (Figure 2c). An unmatched output matches no mouse at that threshold; a missed mouse has no matched output. A false object (FOIT, for false-object identification and tracking) is an output whose IoU is below 0.1 with every ground-truth mouse. False objects are counted only on frames in which every mouse has a ground-truth mask (complete-roster frames; 14,052 of 14,400 side-view 2-min frames), so a false object cannot be a mouse that lacks a ground-truth mask in that frame. DetA scores detection without identities; identity precision (IDP) and identity recall (IDR) score identities after one whole-window assignment of output tracks to mice, and IDF1 is their harmonic mean; AssA scores how consistently each mouse keeps one track; HOTA combines DetA and AssA [10–12].

Labels are compared after one fixed renaming of output IDs per run (Figure 2b; Methods). This fixed renaming defines the per-frame identity classes. For output masks, the class is a mask on the right mouse with its ID. For mouse-frames, the classes are correct ID, wrong ID and no matched output, given as percentages of mouse-frames that have a ground-truth mask. IDP, IDR and IDF1 do not use the fixed renaming. They use their own whole-window assignment, so they need not equal the label shares. For NORTH, 59.3\% of mouse-frames carried the correct fixed name, whereas identity recall was 71.0\% (IDF1 73.1). A gap like this can arise, for example, when two names stay exchanged for most of a window. The whole-window assignment can then follow the exchanged pairing, while the fixed names count those frames as wrong. The text reports window means. Figure 2d shows which measures each error type moves.

Comparisons are paired over the eight windows of one view and length. We give the mean difference with a nominal 95\% confidence interval, the windows in which NORTH is better (k/8) and two Holm-adjusted tests, paired t and Wilcoxon (Methods). All p values are exploratory.

\clearpage
\phantomsection\pdfbookmark[1]{Figure 2}{figure-2}
\iflatexml\includegraphics[width=\linewidth]{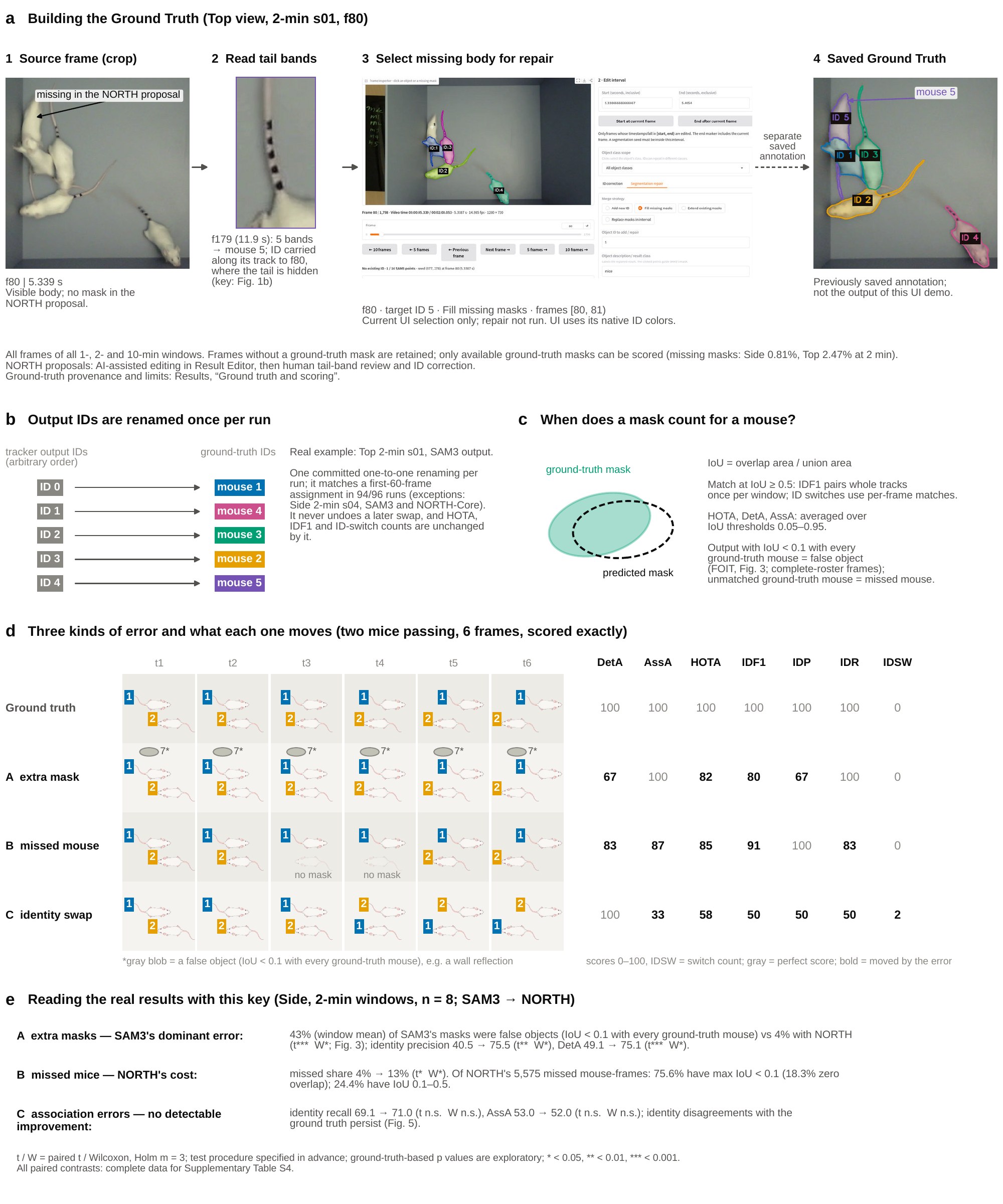}\par\else\noindent\makebox[\textwidth][c]{\includegraphics[width=180mm]{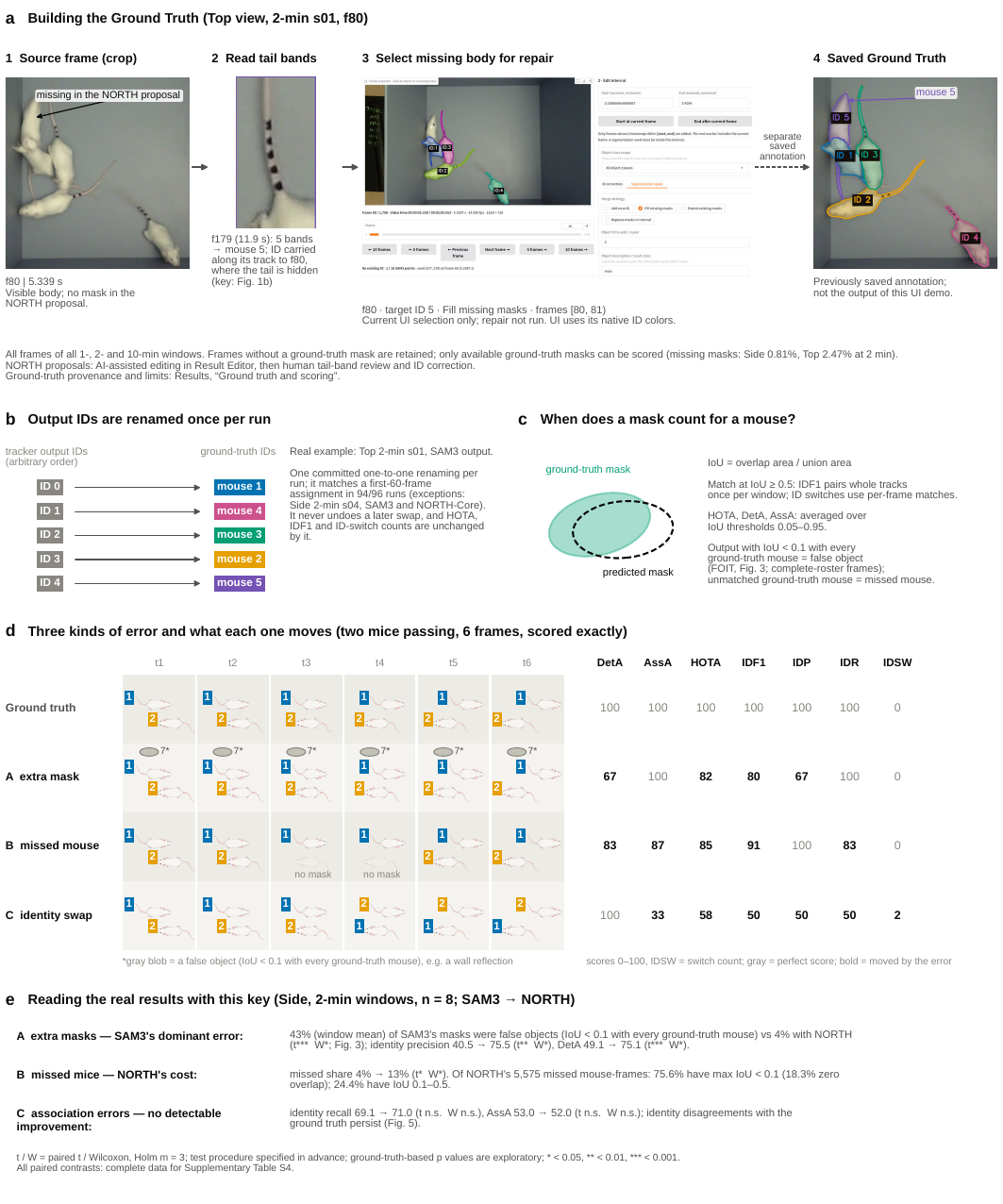}}\par\fi
\par\vspace{2mm}\noindent\begin{minipage}{\linewidth}\fontsize{8.7}{11}\selectfont
\textbf{Figure 2 | Ground-truth construction and scoring.} (a) Source frame, tail-band reading, contour editing and saved ground truth. The historical workflow used AI-assisted initial editing of NORTH proposals followed by human tail-band review and ID correction. In Top 2-min s01 f80, the NORTH proposal omits mouse 5. Its five tail bands are shown at f179 and the identity is carried back to f80. The current editor illustrates the workflow; it is not a historical screen capture. Ground-truth provenance and limits: Results, “Ground truth and scoring”. (b) Each run receives a single committed one-to-one renaming of output IDs (example shown: Top 2-min s01, SAM3). In 94/96 runs, this renaming is the same as an assignment made from the first 60 frames. The two exceptions are Side 2-min s04 for SAM3 and for NORTH-Core. The renaming never undoes a later swap, and it does not change HOTA, IDF1 or ID-switch counts. (c) Matching thresholds: IoU ≥ 0.5 for the identity and CLEAR measures, an average over IoU thresholds 0.05–0.95 for HOTA, DetA and AssA, and IoU < 0.1 with every ground-truth mouse for a false object (FOIT; complete-roster frames only). (d) Exactly scored six-frame, two-mouse examples distinguish extra masks, misses and exchanges. (e) Side 2-min results, read with this key (n = 8 windows; SAM3 → NORTH). The panel gives denominators and both paired test families. It also splits NORTH's missed mouse-frames by their best IoU with any output. A mouse without a ground-truth mask in a frame is not scored there; a ground-truth mouse with no matched output is a missed mouse. Test procedure specified in advance; ground-truth-based p values are exploratory. All paired contrasts: complete data for Supplementary Table S4 in Supplementary Data 1. Mouse icons in (d): OpenAI image generation (Codex), reviewed by the authors.

\end{minipage}\par\vspace{3mm}
\hypertarget{sam3s-false-objects-and-their-removal}{}
\pdfbookmark[1]{SAM3's false objects and their removal}{sam3s-false-objects-and-their-removal}
\subsection*{\raggedright SAM3's false objects and their removal}
In the side view, many SAM3 outputs were unmatched. On the frame in Figure 1c SAM3 returned seven masks for three mice, four of them on wall reflections or fragments; Figure 3a shows two more side-view frames. Supplementary Video 1 shows both the reflection masks and a rearing mouse missed by NORTH in s01. Supplementary Video 3 follows reflection tracks and the mouse near the glass in Side 1-min s07 (Figure 3a). Across the eight windows a false object was present in 91.1\% of frames and made up 43.3\% of output masks, and the longest false-object episode per window averaged 29.0 s (Supplementary Table S4 in Supplementary Data 1; Figure 3c,d show frequency and mask composition). Most false-object pixels (73.8\%) lay in the wall bands of the image, consistent with glass reflections (Figure 3b); these regions are spatial proxies, not identified objects.

NORTH removed nearly all of them (Table 1; Figure 3c–e). False objects fell from 43.3\% to 3.8\% of output masks (−39.6 points [−47.3, −31.8]; 8/8 windows; t*** W*), and frames containing one fell from 91.1\% to 10.0\%. Frames with a false object that has zero overlap with every ground-truth mouse fell from 67.2\% to 1.4\%; in most NORTH frames that still contain a false object, it overlaps a mouse slightly. The longest false-object episode per window fell from 29.0 s to 1.6 s (Supplementary Table S4, Supplementary Data 1). Figure 3e shows the pooled episode-length distribution and the longest episode across all eight windows, rounded to whole seconds (44 s with SAM3, 3 s with NORTH). Unmatched outputs, which include every mask that fails the 0.5 match, fell from 45.3\% to 7.1\% (−38.2 points [−46.1, −30.3]), and DetA rose from 49.1 to 75.1 (+25.9 [18.3, 33.6]; dz 2.83). Each of these measures was better with NORTH in all eight windows (t*** W*).

The false-object measures use no identity labels and are counted only on complete-roster frames. Unmatched outputs and DetA also use no identity labels but are counted on all frames, so they remain exposed to omitted masks; the remaining ground-truth limits, including proposal masks that may have survived editing, are given under ``Ground truth and scoring''. On the six windows that share no footage, unmatched outputs, false-object share, frames with a false object and DetA were better with NORTH in 6/6 windows (paired t significant after Holm correction; Wilcoxon cannot reach significance with six windows; Supplementary Table S5 in Supplementary Data 1).

NORTH-Core alone removed nearly as many false objects (4.2\% of output masks; 8/8 vs SAM3; t*** W*; NORTH vs NORTH-Core n.s.), so this removal was already reached by the NORTH-Core configuration.

\Needspace{101mm}
\textbf{Table 1 | Side view, 2-min windows (primary; n = 8 windows from one recording).} Means of eight window values. CI: nominal paired-t 95\% interval of NORTH − SAM3. ``NORTH better'': windows in which NORTH is better than SAM3 (0/8 = worse in all eight). t / W: paired t and Wilcoxon, each Holm-adjusted over the three contrasts. † Complete-roster frames only (14,052 of 14,400 frames). ‡ Defined post hoc: every ground-truth mouse matched one-to-one by an output at the stated IoU and no other output; matching at an IoU threshold does not show that masks need no correction. Distinct output IDs per window were 9.5 for SAM3 and 3.0 for both NORTH variants (8/8; t*** W*). The value 3.0 is enforced by NORTH's N fixed identity slots. The known-N baseline B1 (see ``Fully matched frames, and what two count caps do'') also gives 3.0 because it keeps N whole-window tracks; a per-frame cap on the number of masks would not limit distinct IDs over a window. Output masks on the right mouse with its ID, the longest false-object episode per window, all other contrasts of the three conditions, the top view and the 1-min windows: complete data for Supplementary Table S4 in Supplementary Data 1; fully matched frames (with and without correct IDs, both thresholds, all views and lengths): Supplementary Table S6 in Supplementary Data 1.

\begingroup\fontsize{9}{11.5}\selectfont\setlength{\tabcolsep}{3pt}
\begin{longtable}{>{\raggedright\arraybackslash}p{50mm}>{\raggedright\arraybackslash}p{13mm}>{\raggedright\arraybackslash}p{18mm}>{\raggedright\arraybackslash}p{15mm}>{\raggedright\arraybackslash}p{33mm}>{\raggedright\arraybackslash}p{15mm}>{\raggedright\arraybackslash}p{18mm}}\toprule
\textbf{Measure} & \textbf{SAM3} & \textbf{NORTH-Core} & \textbf{NORTH} & \textbf{NORTH − SAM3 [95\% CI]} & \textbf{NORTH better} & \textbf{t / W} \\ \midrule
\endfirsthead
\textbf{Measure} & \textbf{SAM3} & \textbf{NORTH-Core} & \textbf{NORTH} & \textbf{NORTH − SAM3 [95\% CI]} & \textbf{NORTH better} & \textbf{t / W} \\ \midrule
\endhead
\emph{Measures without identity labels} &  &  &  &  &  &  \\ \addlinespace[3pt]
Unmatched outputs (\% of output masks) & 45.3 & 7.0 & 7.1 & −38.2 [−46.1, −30.3] & 8/8 & t*** W* \\ \addlinespace[3pt]
False objects (\% of output masks)† & 43.3 & 4.2 & 3.8 & −39.6 [−47.3, −31.8] & 8/8 & t*** W* \\ \addlinespace[3pt]
Frames with ≥ 1 false object (\%)† & 91.1 & 10.5 & 10.0 & −81.1 [−90.9, −71.3] & 8/8 & t*** W* \\ \addlinespace[3pt]
Frames with a zero-overlap false object (\%)† & 67.2 & 2.1 & 1.4 & −65.8 [−77.3, −54.3] & 8/8 & t*** W* \\ \addlinespace[3pt]
Fully matched frames, IoU ≥ 0.5 (\%)†‡ & 7.7 & 55.5 & 66.1 & +58.4 [44.3, 72.5] & 8/8 & t*** W* \\ \addlinespace[3pt]
Fully matched frames, IoU ≥ 0.75 (\%; sensitivity)†‡ & 6.8 & 48.1 & 56.3 & +49.5 [36.2, 62.8] & 8/8 & t*** W* \\ \addlinespace[3pt]
DetA & 49.1 & 71.8 & 75.1 & +25.9 [18.3, 33.6] & 8/8 & t*** W* \\ \addlinespace[3pt]
Missed mice (\% of mouse-frames) & 4.0 & 17.3 & 13.0 & +9.0 [2.1, 15.9] & 0/8 & t* W* \\ \addlinespace[3pt]
\emph{Measures with identity labels} &  &  &  &  &  &  \\ \addlinespace[3pt]
Identity precision, IDP & 40.5 & 77.7 & 75.5 & +35.0 [21.6, 48.3] & 8/8 & t** W* \\ \addlinespace[3pt]
Mouse-frames with a wrong ID (\%) & 44.9 & 22.1 & 27.7 & −17.2 [−31.8, −2.7] & 8/8 & t n.s. W* \\ \addlinespace[3pt]
Mouse-frames with the correct ID (\%) & 51.1 & 60.7 & 59.3 & +8.2 [−7.1, 23.6] & 4/8 & n.s. \\ \addlinespace[3pt]
IDF1 & 50.8 & 73.3 & 73.1 & +22.4 [7.8, 36.9] & 7/8 & t* W n.s. \\ \addlinespace[3pt]
Identity recall, IDR & 69.1 & 69.5 & 71.0 & +1.9 [−14.9, 18.8] & 4/8 & n.s. \\ \addlinespace[3pt]
AssA & 53.0 & 52.9 & 52.0 & −1.0 [−16.7, 14.6] & 4/8 & n.s. \\ \addlinespace[3pt]
HOTA & 50.7 & 60.9 & 61.5 & +10.8 [−0.9, 22.4] & 7/8 & n.s. \\ \addlinespace[3pt]
ID switches per window & 18.5 & 48.5 & 18.6 & +0.1 [−17.6, 17.9] & 6/8 & n.s. \\ \addlinespace[3pt]
\bottomrule\end{longtable}\endgroup
\clearpage
\phantomsection\pdfbookmark[1]{Figure 3}{figure-3}
\iflatexml\includegraphics[width=\linewidth]{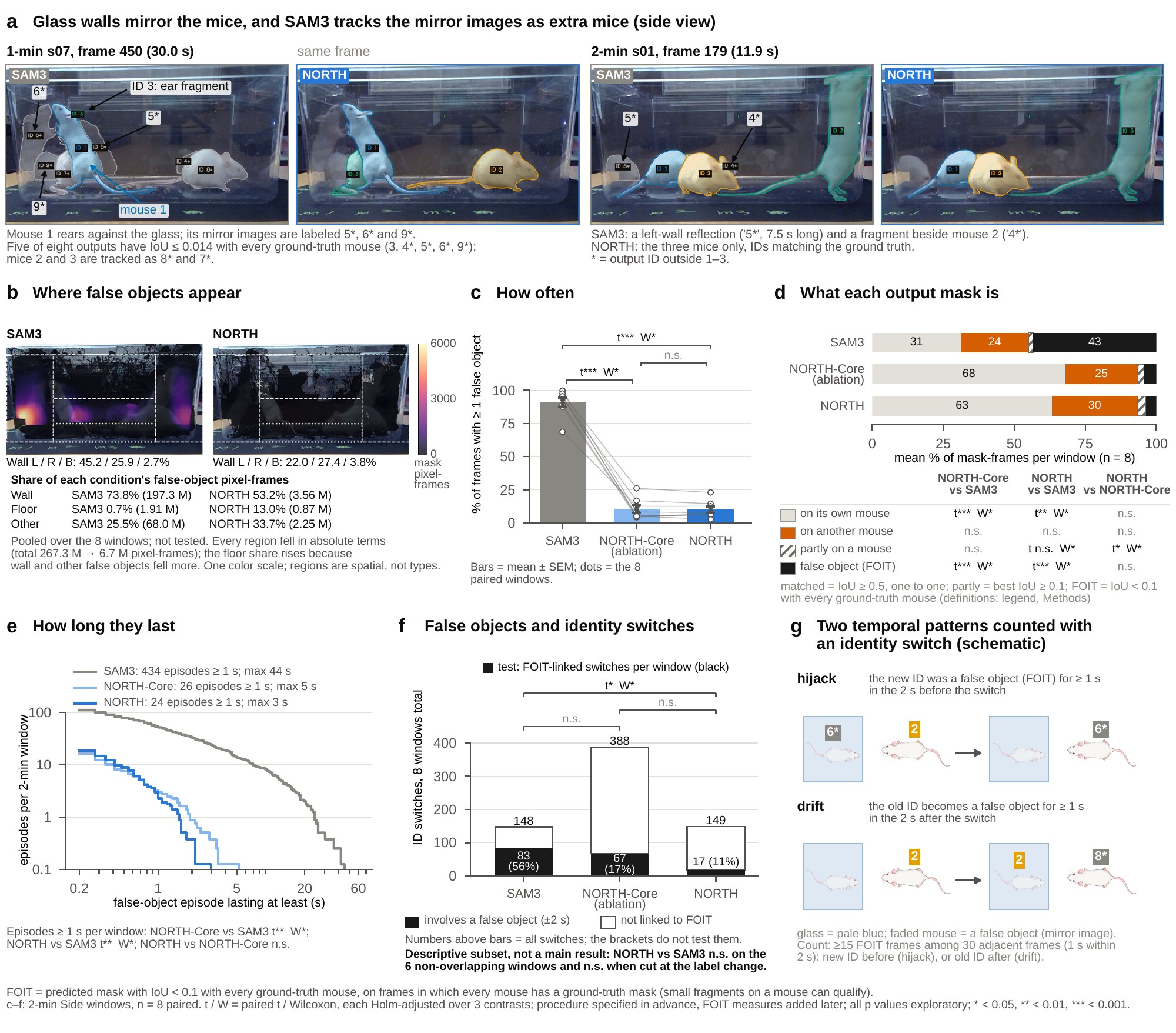}\par\else\noindent\makebox[\textwidth][c]{\includegraphics[width=180mm]{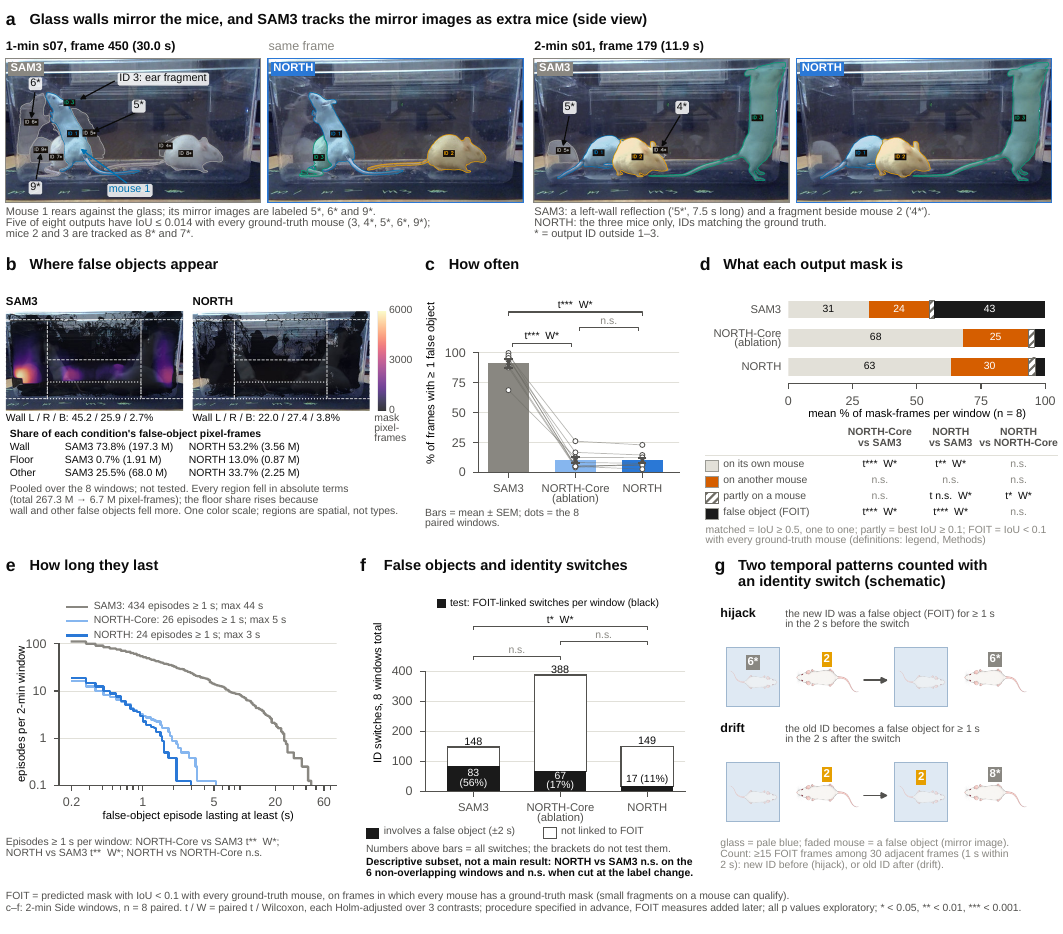}}\par\fi
\par\vspace{2mm}\noindent\begin{minipage}{\linewidth}\fontsize{8.7}{11}\selectfont
\textbf{Figure 3 | Side-view false objects: location, frequency, duration and coinciding switches (descriptive).} A false object (FOIT) is an output mask with IoU < 0.1 with every ground-truth mouse on a complete-roster frame. Small fragments on a mouse can meet this criterion, so frames with a zero-overlap false object are reported separately (Table 1). (a) Same-frame examples with view, window and frame identifiers; output IDs outside 1–3 are gray and asterisked. The tiny teal ID 3 mask at 1-min s07 f450 traces a real mouse's ear edge: it meets the operational FOIT criterion but is not a separate non-mouse object. (b) Accumulated FOIT-mask locations overlaid on a source frame, with the same linear color scale for SAM3 and NORTH. Dashed outlines mark the left, right and back wall bands, and a dotted rectangle marks the central floor strip. Other covers all remaining pixels. Each percentage is that region's share of all FOIT pixel-frames in that condition. The regions are spatial proxies, not independently annotated object types. Pooled over the eight windows; not tested. (c) Frames containing FOIT. (d) Composition of outputs on complete-roster frames (mean percentage of mask-frames per window, n = 8). Matched outputs (one-to-one CLEAR match at IoU ≥ 0.5) are split into those with the correct fixed ID and those with a wrong fixed ID. Unmatched outputs form two groups: those with best IoU ≥ 0.1 lie partly on a mouse (hatched), and the remaining unmatched outputs are FOIT. (e) FOIT episode duration and episodes ≥1 s. When episodes are formed, gaps of at most two frames are joined. The key gives the longest episode over all windows; per-window values are in the complete data for Supplementary Table S4 in Supplementary Data 1. (f) Switches involving FOIT under the one-second-within-two-second rule; SAM3 83/148, NORTH-Core 67/388, NORTH 17/149. Brackets test this subset per window, not total switches; total switches were 148 vs 149 (n.s.). In two further analyses, the subset difference is n.s.\ under both tests: with only the six non-overlapping windows, and with s02, s04 and s06 cut at their shared label change (Methods). These subset results support no claim of improved identity continuity. (g) Two temporal patterns counted with an identity switch (schematic): the new ID occupies FOIT masks in at least 15 of the 30 frames before the switch (hijack), or the old ID does so in at least 15 of the 30 frames after it (drift). These are operational counts, not evidence of an ID being born on a reflection or of a causal mechanism. Panels c–f: eight 2-min Side windows; paired t and Wilcoxon, each Holm-corrected. The false-object measures were added after the test procedure was specified; ground-truth-based p values are exploratory. Mouse icons in (g): OpenAI image generation (Codex), reviewed by the authors.

\end{minipage}\par\vspace{3mm}
\hypertarget{fully-matched-frames-and-what-two-count-caps-do}{}
\pdfbookmark[1]{Fully matched frames, and what two count caps do}{fully-matched-frames-and-what-two-count-caps-do}
\subsection*{\raggedright Fully matched frames, and what two count caps do}
How often is every mouse matched by exactly one output, with nothing else in the frame? We counted a frame as fully matched when two conditions held: every ground-truth mouse is matched one-to-one by an output at IoU ≥ 0.5, and no other output is present. We defined this measure post hoc. It uses complete-roster frames only and needs no identity labels. Fully matched frames rose from 7.7\% with SAM3 to 66.1\% with NORTH (+58.4 points [44.3, 72.5]; 8/8; t*** W*; Figure 1c), and from 5.5\% to 42.8\% when every output must also carry its mouse's identity (8/8; t* W*). Both rises appear in 6/6 non-overlapping windows (paired t significant; Wilcoxon n.s.). When every match had to reach IoU ≥ 0.75, fully matched frames rose from 6.8\% to 56.3\% (+49.5 [36.2, 62.8]; 8/8; t*** W*), and from 5.0\% to 37.2\% with correct identities (8/8; t* W*). Of the frames fully matched at 0.5, pooled over the windows, 85.3\% with NORTH and 89.0\% with SAM3 also passed at 0.75. This is a coverage measure scored against the ground truth: matching at an IoU threshold does not show that an outline needs no editing, and a user cannot tell which frames qualify without checking them.

NORTH receives N and SAM3 does not, so we applied two simple count caps to SAM3's own output. The first cap (B1) keeps, in each window, the N tracks present in the most frames and deletes the rest. B1 runs offline and uses no ground-truth information (Methods; Supplementary Figure S4). By construction, B1 matched NORTH's output-ID count. It raised identity precision (40.5\% to 62.6\%; 8/8; t* W*; separate exploratory family), but it did not raise DetA (47.8; better in 3/8; n.s.), and it missed 38.4\% of mouse-frames (worse in 8/8; t** W*). This particular rule removed surplus identities but often kept a long-lived false object. In 5 of 8 windows, one of the three tracks B1 kept was a false object in 96.9–99.8\% of that track's frames. Only 23.8\% of B1's frames were fully matched (better than SAM3 in 3/8; n.s.). In direct comparison with B1, NORTH had more fully matched frames (66.1\% vs 23.8\%; +42.3 points [3.0, 81.5]; 6/8), but this difference was n.s. (Holm p = 0.077 for t and 0.109 for W). Most other primary direct contrasts in the 2-min windows were also not significant. Under the paired t test only (Wilcoxon n.s.), NORTH missed fewer mice (13.0\% vs 38.4\%; 6/8), had fewer frames with a zero-overlap false object (1.4\% vs 29.2\%; 5/8), a shorter longest false-object episode (1.6 s vs 18.1 s; 6/8), fewer false-object episodes of at least 1 s (3.0 vs 13.5 per window; 6/8) and more mouse-frames with the correct ID (59.3\% vs 40.6\%; 6/8). Under the Wilcoxon test only (paired t n.s.), NORTH had more fully matched frames with correct IDs at IoU ≥ 0.75 (37.2\% vs 13.0\%; 7/8), and B1 had fewer ID switches (3.9 vs 18.6 per window). B1 also had higher AssA (61.9 vs 52.0) and fewer wrong-ID mouse-frames (20.9\% vs 27.7\%), but both differences were n.s. Complete data for all direct contrasts are in Supplementary Tables S6 and S7 (Supplementary Data 1). In the supporting 1-min windows, which lie largely inside the 2-min footage, NORTH was better than B1 on DetA, unmatched outputs, missed mice and false-object share (all t*** W*; Supplementary Table S7, Supplementary Data 1).

A stronger count-only baseline kept the N largest SAM3 masks in each frame (B2; Supplementary Table S7 in Supplementary Data 1). In the 2-min Side windows, B2 increased DetA from 49.1 to 72.5 and HOTA from 50.7 to 60.7 (both t*** W*, 8/8), compared with 75.1 and 61.5 for NORTH; the NORTH–B2 contrasts were not significant. B2 also raised IDF1 from 50.8 to 64.3 (t*** W*, 8/8), versus 73.1 for NORTH (NORTH–B2 n.s.). B2 reduced false objects from 43.3\% to 10.4\% of output masks, and NORTH reduced them further to 3.8\% (NORTH–B2 −6.7 points, 95\% CI −10.5 to −2.8; t** W*, 7/8). Frames containing false objects were also fewer with NORTH (10.0\% versus 31.0\%; t** W*, 8/8). B2 increased missed mice from 4.0\% to 11.6\%, compared with 13.0\% for NORTH (NORTH–B2 n.s.). In 1-min Side windows NORTH retained a DetA advantage over B2 (+7.3 points, t* W*, 7/8); the Top headline and false-object contrasts did not reach significance. These exploratory comparisons show that the result depends on the count-cap rule: B1 does not reproduce the detection gain, while B2 reproduces much of it.

\hypertarget{the-cost-more-missed-mice-fewer-wrong-labels}{}
\pdfbookmark[1]{The cost: more missed mice, fewer wrong labels}{the-cost-more-missed-mice-fewer-wrong-labels}
\subsection*{\raggedright The cost: more missed mice, fewer wrong labels}
The cost of NORTH is more missed mice: 13.0\% of ground-truth mouse-frames had no matched output, against 4.0\% with SAM3 (+9.0 points [2.1, 15.9]; dz 1.10; worse in 8/8; t* W*; Figure 4h). Most are not slightly misplaced masks: 75.6\% of NORTH's 5,575 missed mouse-frames had no output with an IoU of 0.1 or more (Figure 2e). On the non-overlapping windows NORTH still missed more in 6/6, although paired t no longer reached significance (Holm p = 0.051). In Side s05, SAM3 matched mouse 2 throughout f317–517 under output ID 8*, while NORTH missed that mouse in all 201 frames (Supplementary Video 5).

Wrong labels fell as the gaps rose. Identity precision rose from 40.5\% to 75.5\% (+35.0 [21.6, 48.3]; 8/8; t** W*). Mouse-frames carrying a wrong identity fell from 44.9\% to 27.7\% (8/8; t n.s. W*; paired t Holm p = 0.052; Figure 5b, which pools mouse-frames across windows). On the six non-overlapping windows the wrong-ID share was still lower with NORTH in 6/6, but neither test was significant after Holm correction (p = 0.128; Wilcoxon cannot reach significance with six windows). Output masks on the right mouse with that mouse's identity rose from 31.2\% to 63.3\% (8/8; t** W*; Figure 3d). As a share of output masks, masks on another mouse did not fall (23.8\% → 30.0\%; higher with NORTH in 4/8; n.s.; Figure 3d). Part of the reason is that removing false objects shrinks the number of output masks, which is the denominator of this share. The fall in wrong labels appears when they are counted per mouse-frame. Mouse-frames carrying the correct identity changed from 51.1\% to 59.3\% (4/8; n.s.). This pattern is consistent with NORTH turning part of SAM3's silent errors (masks that carry another mouse's identity) into visible gaps. The window shares alone do not show which mouse-frames changed state.

Compared with NORTH-Core, NORTH missed fewer mice and had higher DetA. NORTH-Core removed nearly as many false objects as NORTH (4.2\% vs 3.8\% of output masks; n.s.) but missed more mice (17.3\%). Relative to NORTH-Core, NORTH lowered missed mice to 13.0\% (8/8; t* W*). On the non-overlapping windows, missed mice were also lower in 6/6, but not significantly (paired t Holm p = 0.051). NORTH raised DetA by 3.3 points (8/8; t* W*) and raised fully matched frames from 55.5\% to 66.1\% (8/8; t* W*). At IoU ≥ 0.75, fully matched frames rose from 48.1\% to 56.3\% (7/8; t* W*). NORTH also had fewer switches (149 vs 388 in total; fewer in 7/8; t n.s. W*), without a detectable further change in IDF1 (73.1 vs 73.3; n.s.). NORTH-Core had fewer wrong-ID mouse-frames (22.1\% vs 27.7\%; NORTH higher in 5/8) and higher identity precision (77.7 vs 75.5), both n.s. The two configurations differ both in added stages and in modified NORTH-Core stages, and recovery calls were not recorded in the benchmark runs, so the comparison does not attribute these differences to any stage.

\hypertarget{identity-continuity-did-not-detectably-change}{}
\pdfbookmark[1]{Identity continuity did not detectably change}{identity-continuity-did-not-detectably-change}
\subsection*{\raggedright Identity continuity did not detectably change}
Identities did not become detectably more continuous. AssA (53.0 with SAM3, 52.0 with NORTH), identity recall (69.1, 71.0) and ID switches (148, 149 in total) showed no detectable change (NORTH better in 4/8, 4/8 and 6/8 windows; all n.s.; Figure 4c,f,g), and the confidence intervals for AssA and identity recall span about ±16 points. IDF1 rose from 50.8 to 73.1 (+22.4 [7.8, 36.9]; 7/8; t* W n.s.); this test-dependent rise reflects higher precision with no detectable change in recall. Figure 3f also gives a descriptive count of switches that coincided in time with a false object (rule in Figure 3g and Methods): 83 with SAM3 and 17 with NORTH in total (7/8; t* W*). This difference was not significant on the non-overlapping windows (5/6) or when the label-change windows were cut at the change. A coincidence in time also does not show that false objects caused the switches. We therefore draw no conclusion from it.

Figure 5 follows each mouse through every window. In s02 (\textasciitilde{}23 s), s04 (\textasciitilde{}42 s) and s06 (\textasciitilde{}23 s), agreement for mice 1 and 2 changes at the same moment (within one frame) in all three conditions. It also changes at the same moment of the source video in the other windows that include that moment. A tail-band check by the first author supports an output change in s02; s04 and s06 remain unclassified (``Ground truth and scoring''). That check does not resolve the other overlapping windows. We re-scored these windows in two ways: only up to the change, or with the ground-truth labels of mice 1 and 2 exchanged after it. In both re-scorings, every significant SAM3-to-NORTH difference kept its direction and stayed significant in at least one test, with two exceptions: switches coinciding with false objects, and a small rise in output masks only partly on a mouse (1.6\% → 2.9\%; higher with NORTH in 7/8; t n.s. W*; Figure 3d). Both lost significance when the windows were cut (Supplementary Table S8, Supplementary Data 1). Identity scores of all three conditions rose in both variants (NORTH IDF1 83.1 when cut, 78.0 when exchanged, from 73.1).

\clearpage
\phantomsection\pdfbookmark[1]{Figure 4}{figure-4}
\iflatexml\includegraphics[width=\linewidth]{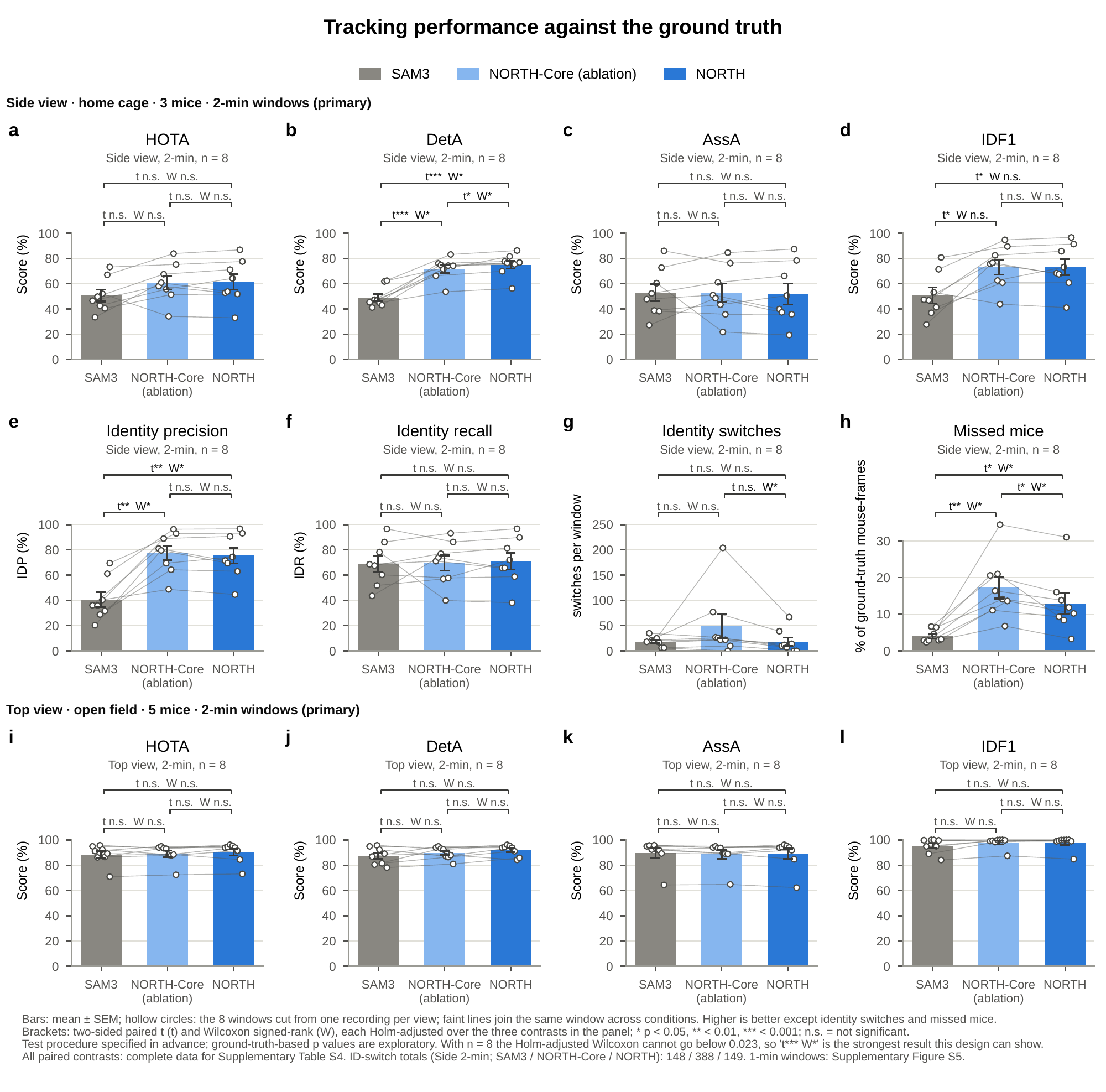}\par\else\noindent\makebox[\textwidth][c]{\includegraphics[width=180mm]{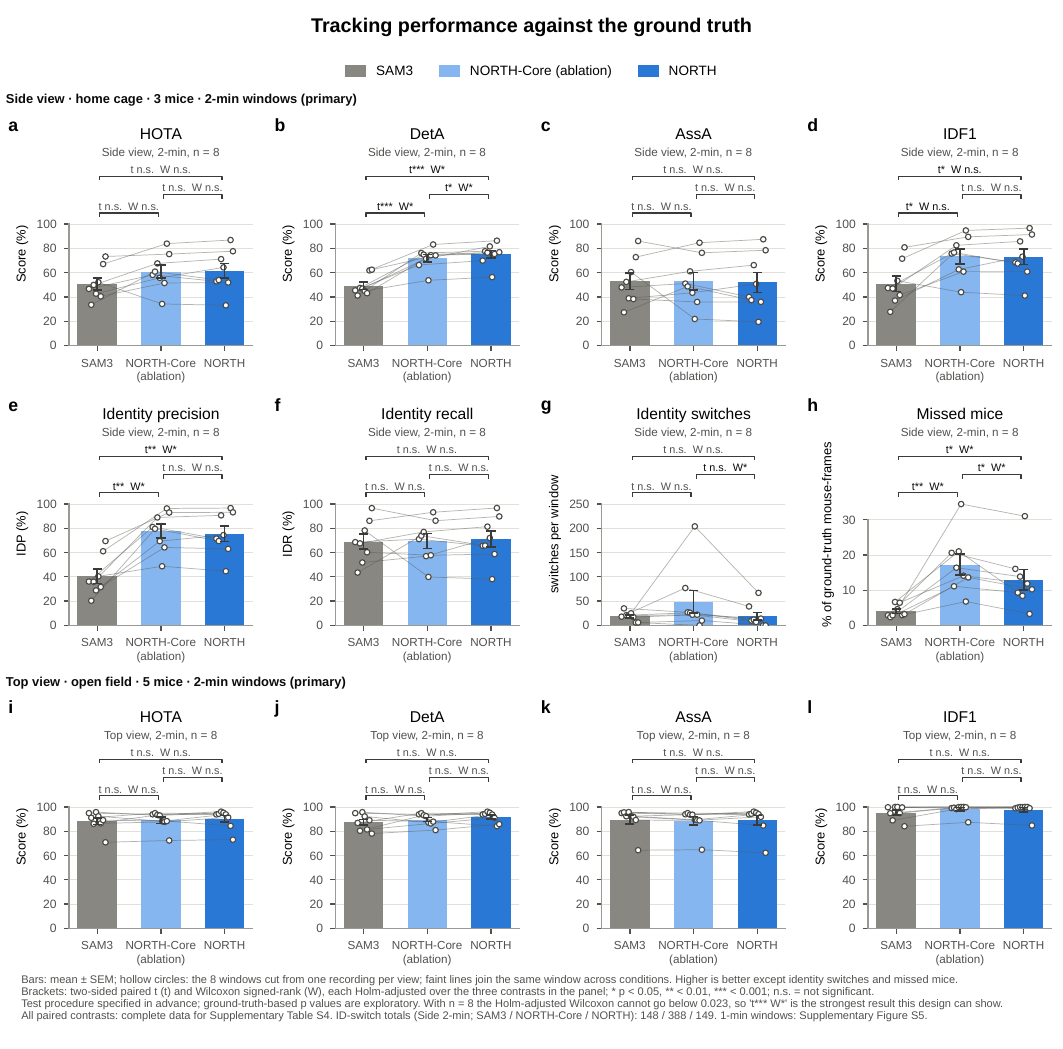}}\par\fi
\par\vspace{2mm}\noindent\begin{minipage}{\linewidth}\fontsize{8.7}{11}\selectfont
\textbf{Figure 4 | Tracking performance against the ground truth.} Primary two-minute windows: Side HOTA, DetA, AssA, IDF1, IDP, IDR, identity switches and missed-mouse fractions (a–h); Top HOTA, DetA, AssA and IDF1 (i–l). Bars show mean ± SEM, open points are eight windows, and faint lines join the same window across conditions. Each of the three contrasts shows paired-t and Wilcoxon results, each Holm-adjusted over three contrasts. Side switch totals are 148 / 388 / 149 for SAM3 / NORTH-Core / NORTH. Test procedure specified in advance; ground-truth-based p values are exploratory. All paired contrasts: complete data for Supplementary Table S4 in Supplementary Data 1. The complete one-minute supporting results are in Supplementary Figure S5; durations are not pooled and are not independent replications.

\end{minipage}\par\vspace{3mm}
\clearpage
\phantomsection\pdfbookmark[1]{Figure 5}{figure-5}
\iflatexml\includegraphics[width=\linewidth]{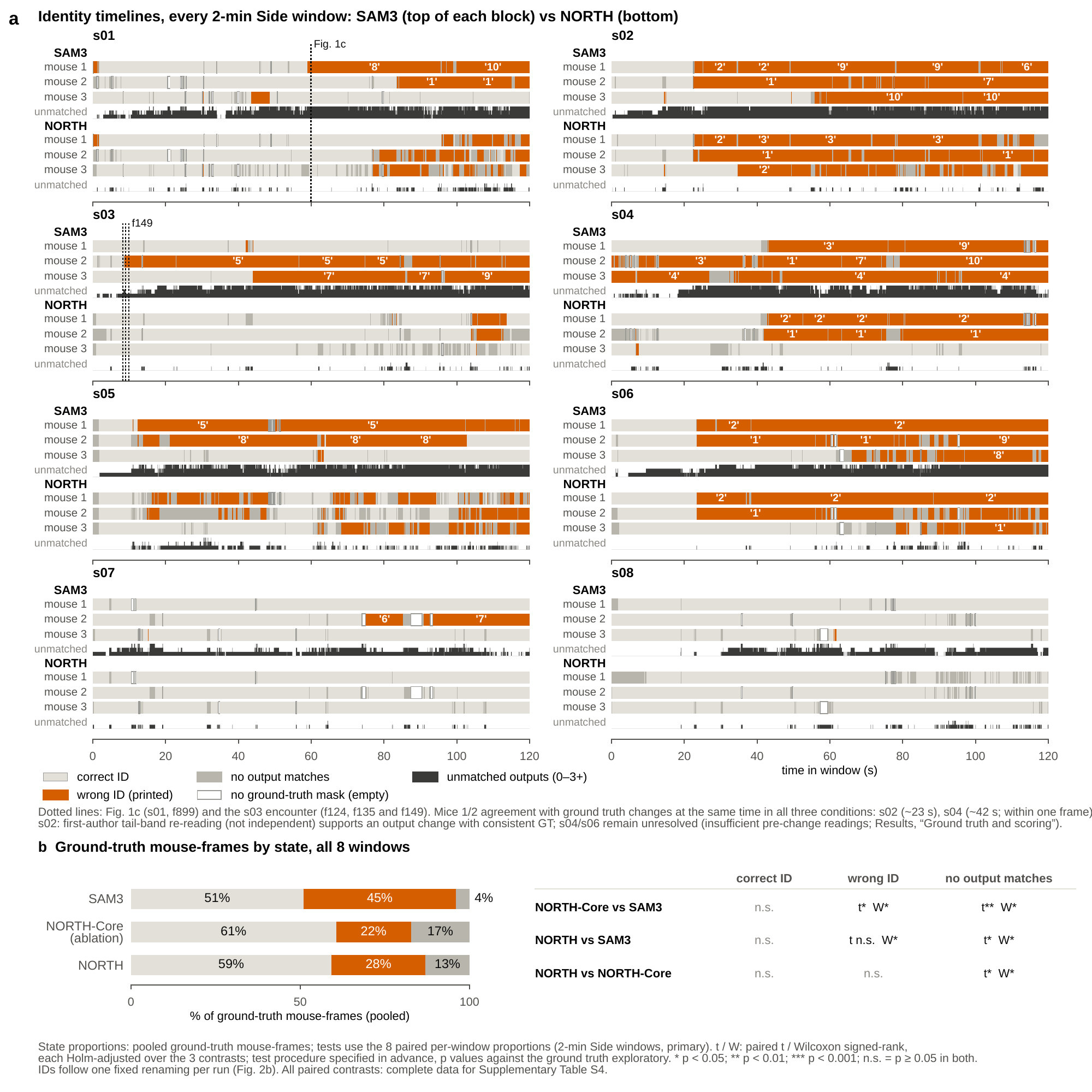}\par\else\noindent\makebox[\textwidth][c]{\includegraphics[width=180mm]{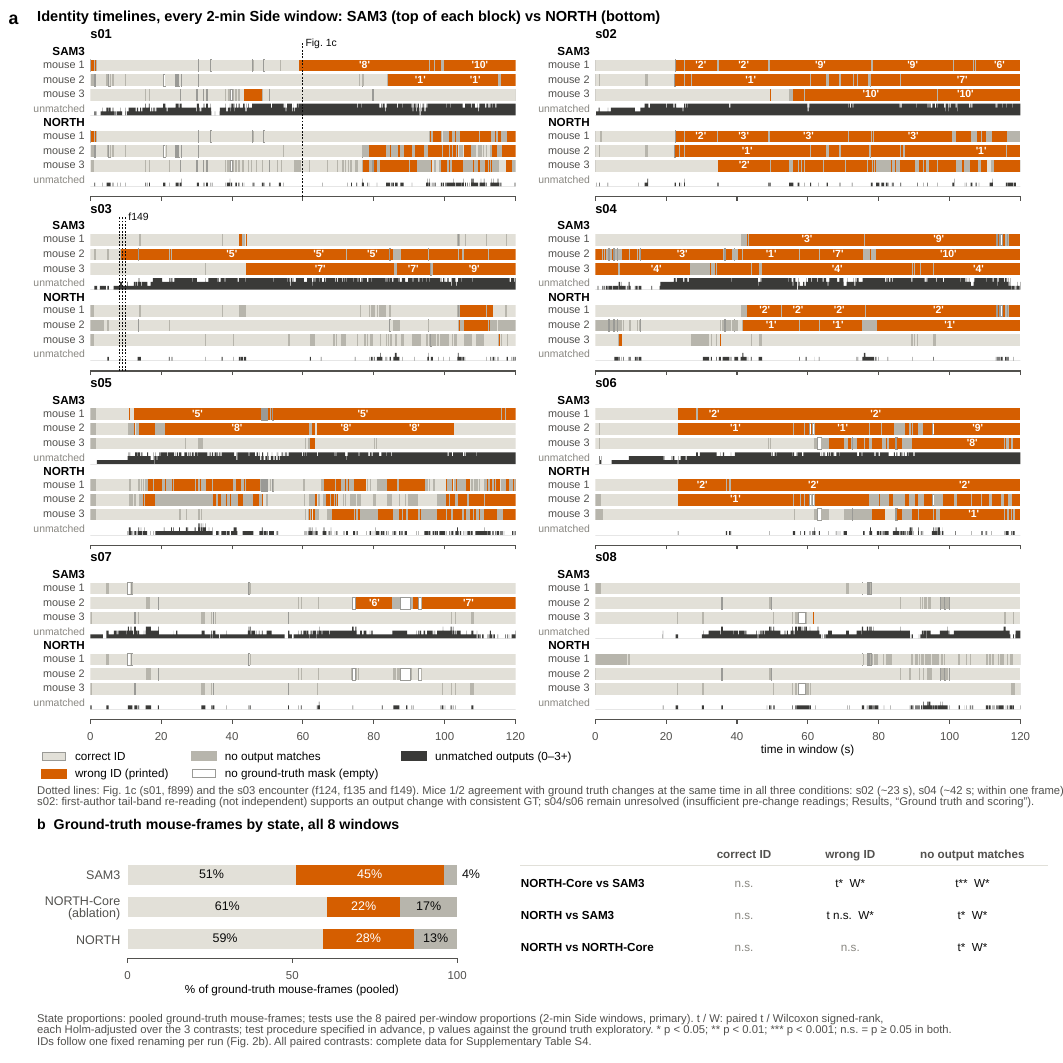}}\par\fi
\par\vspace{2mm}\noindent\begin{minipage}{\linewidth}\fontsize{8.7}{11}\selectfont
\textbf{Figure 5 | Mouse-specific Side identity timelines.} (a) Each ground-truth mouse has a separate row in all eight two-minute windows, shown for SAM3 (top of each block) and NORTH (bottom). Correct numeric IDs are pale; wrong IDs are vermilion, with the assigned label printed; frames in which no output matches are gray; frames without a ground-truth mask are drawn as empty outlined segments. Unmatched-output counts appear below each block; dotted lines locate the s01 f899 frame in Figure 1c and the s03 encounter frames f124, f135 and f149 (SAM3 changes mouse 2 to ID 5* at f131). In s02 (\textasciitilde{}23 s), s04 (\textasciitilde{}42 s) and s06 (\textasciitilde{}23 s), all three conditions change their agreement with the ground-truth labels of mice 1 and 2 at the same moment (in s04, within one frame). A check by the first author supports a change in the outputs in s02; s04 and s06 remain unclassified (Results, “Ground truth and scoring”). (b) Ground-truth mouse-frames by state, pooled over the eight windows for SAM3, NORTH-Core and NORTH; its paired tests compare eight within-window state fractions. State fractions are descriptive and depend on the fixed naming (Figure 2b). Missing output is a cost, and retaining an output label is not evidence of correct identity. Test procedure specified in advance; ground-truth-based p values are exploratory. All paired contrasts: complete data for Supplementary Table S4 in Supplementary Data 1.

\end{minipage}\par\vspace{3mm}
\hypertarget{top-view-and-one-minute-windows}{}
\pdfbookmark[1]{Top view and one-minute windows}{top-view-and-one-minute-windows}
\subsection*{\raggedright Top view and one-minute windows}
In the top view SAM3's identity scores were near ceiling (2-min IDF1 95.3; NORTH 97.8), and no contrast reached significance for any measure at either window length (Figure 4i–l; Supplementary Table S4 in Supplementary Data 1). Means moved in NORTH's direction on false objects (frames with one 27.9\% → 0.4\%; 6/8; n.s.) and fully matched frames (71.2\% → 97.1\%; 4/8; n.s.), but with eight windows a non-significant difference shows neither an effect nor its absence. Detectable changes were confined to the view in which SAM3 produced many false objects.

The 1-min side-view windows do not overlap one another but lie 81\% inside the 2-min windows, so they support rather than replicate the 2-min result; the two lengths are never pooled. They show the same pattern: unmatched outputs 41.8\% → 4.7\%, DetA 51.9 → 79.5 and fully matched frames 5.4\% → 72.7\% (all 8/8; t*** W*; fully matched frames: Supplementary Table S6), missed mice 4.6\% → 9.6\% (worse in 7/8; t* W*) and IDF1 58.8 → 77.0 (7/8; t* W n.s.), with no detectable change in AssA, identity recall or switches (Supplementary Figures S5 and S6).

\hypertarget{long-videos-completed-runs-are-not-accurate-runs}{}
\pdfbookmark[1]{Long videos: completed runs are not accurate runs}{long-videos-completed-runs-are-not-accurate-runs}
\subsection*{\raggedright Long videos: completed runs are not accurate runs}
NORTH processes long videos in overlapping chunks and stitches them into one output (Figure 1d). Sixteen 10-min NORTH runs (eight per view) and one continuous 16-min 36-s side-view run completed; 14 of the 16 and the long run carry a budget-limited completion label. In the historical code, this label can be emitted when a backfill step reaches its soft limit or when the shared recovery deadline passes. The later processing and export steps still run. The label does not establish total-budget exhaustion or a numerical cap. Completion is not accuracy: on the 10-min side-view windows NORTH reached IDF1 46.6 and AssA 22.0 and missed 20.7\% of mouse-frames (top view: IDF1 93.2; Supplementary Figures S7 and S8). SAM3 run once on a whole 10-min clip without chunking ran out of GPU memory (author record; A100 80 GB; Supplementary Figure S9), which we attribute to processing without chunks rather than to tracking ability. No NORTH-Core 10-min execution or output is present in the retained experiment records, so no long-video cross-condition comparison is made. The s03 event marked on Figure 5 is the short-window identity example in Supplementary Figure S9.

NORTH's recorded segmentation time, which matches the time in its output filenames, had a median of 727 s per 2-min side-view window (range 627–901 s) and 589 s per 2-min top-view window (532–675 s); the 10-min ranges were 56–72 min and 45–48 min, respectively. Timing reports separate segmentation from later output/overlay export and exclude queueing and browser download. They record execution lanes, not GPU models; the A100 80 GB setting for the 10-min tests is author-reported. Reports were recovered for 95 of 96 short-window runs: 31 SAM3, 32 NORTH-Core and 32 NORTH. The SAM3 Side 2-min s05 report was not found in the retained corpus. Sixteen of 32 short-window NORTH runs and, separately, 14 of 16 10-min NORTH runs were labeled \texttt{completed\_\allowbreak{}with\_\allowbreak{}recovery\_\allowbreak{}budget\_\allowbreak{}limit} (Supplementary Table S9). The budget interpretation above is code-based because the exact benchmark revision and budget values are unrecorded. For the Figure 1d control groups, the source diagrams distinguish current behavior from earlier examples in the Supplementary system methods. The figures there cover the editor (Supplementary Figure S10), execution and filtering (Supplementary Figures S11–S12), post-recovery records and chunk stitching (Supplementary Figures S13–S14), historical mechanism examples (Supplementary Figure S15), and current count gates and identity records (Supplementary Figure S16). Timing boundaries differ between historical condition exporters, so these records are not a controlled cross-condition latency comparison. Peak GPU memory and SAM3 call counts were not recorded.

\hypertarget{discussion}{}
\pdfbookmark[0]{Discussion}{discussion}
\section*{\raggedright Discussion}
\hypertarget{what-the-harness-does-and-does-not-establish}{}
\pdfbookmark[1]{What the harness does and does not establish}{what-the-harness-does-and-does-not-establish}
\subsection*{\raggedright What the harness does and does not establish}
On one side-view recording, we wrapped frozen SAM3 with rules that cap the number of tracks at N, reject implausible masks and link each mouse's identity across time. This removed nearly all persistent false objects and raised the share of fully matched frames from 7.7\% to 66.1\%. The cost was more missed mice (4.0\% to 13.0\% of mouse-frames). The false-object result rests on measures that use no identity labels, appears in every window and holds on the windows that share no footage. B1 is a simple count cap that keeps the N SAM3 tracks present in the most frames. B1 removed the surplus identities and some false objects. However, it kept a long-lived false-object track in five of eight windows, did not raise DetA over SAM3 and missed 38.4\% of mouse-frames. NORTH's means were better than B1's on DetA, false-object share and fully matched frames (66.1\% vs 23.8\%). However, in the 2-min windows these direct contrasts were not significant. A few other contrasts, including fewer missed mice, reached significance under the paired t test only. Clearer NORTH–B1 differences appear only in the supporting 1-min windows, for DetA, unmatched outputs, missed mice and false-object share (all t*** W*). These 1-min windows lie largely inside the 2-min footage. The per-frame area cap B2, however, recovered much of the Side detection gain: NORTH's 2-min DetA, HOTA and IDF1 differences from B2 were not significant. NORTH retained fewer Side false-object outputs and fewer frames containing false objects than B2. These specific differences do not establish that the complete harness is necessary for the overall detection gain or isolate any individual stage's contribution.

The study does not establish better identity continuity. Association accuracy, identity recall and switch counts showed no detectable change. The IDF1 gain depends on which test is used, and it reflects precision. Nor does the study establish which rule matters. NORTH-Core already accounted for the false-object removal. NORTH differs from NORTH-Core in both added and modified stages. Individual recovery calls were also not recorded in the benchmark runs. Each of these rules has precedents (Relation to prior work; Table 2). NORTH takes N as a number rather than as an annotated first frame per video. This study adds a measured account of what one combination of these ideas around a frozen SAM3 removes, and what it costs, on these recordings.

\hypertarget{relation-to-prior-work}{}
\pdfbookmark[1]{Relation to prior work}{relation-to-prior-work}
\subsection*{\raggedright Relation to prior work}
NORTH combines a frozen video segmenter with an external control policy implemented by its harness. SAM3 provides text-conditioned detection, masks, and tracking [7]; the later SAM3.1 release improves multi-object processing through multiplexing [13], but is not the checkpoint evaluated here. SAM3-DMS changes per-object memory selection [14], whereas object-retrieval re-prompting runs the SAM3 detector over later frames and feeds retrieved anchors back to the tracker, within a system fine-tuned on MOSEv2 [15]. These are relevant alternatives, not evidence of our system's superiority. SA-FARI supplies animal segmentation and identity data [16], so SAM3's pretraining may include animals like ours; ``training-free'' here means only that we did no task-specific training or fine-tuning, and it does not imply evaluation on an unseen domain.

Occlusion remains a central benchmark challenge in MOSEv2 and MOSE [17,18]. Challenge reports and other approaches, including progressive concept construction and SAMSON, address difficult video segmentation [19–21]. SSUPER combines SAM3.1, multi-agent existence verification, and a learned mask-geometry refiner for referring expressions [22]; its learned component precludes calling the complete system training-free. These tasks differ from preserving a fixed roster of near-identical mice, and benchmark difficulty alone does not establish identifiability.

Grounded SAM combines open-vocabulary grounding and segmentation [23], while DEVA decouples image segmentation from temporal propagation [24]. Motion-aware memory (SAMURAI), memory-tree selection (SAM2Long), SAM2MOT, and Seg2Track-SAM2 provide different routes to tracking with SAM2 [25–28], and DAM4SAM adds a distractor-aware memory to SAM2 for tracking near visually similar distractors [29]. OVTrack and MASA address open-vocabulary or general instance association [30,31]. Zero-Shot Multi-Animal Tracking in the Wild combines Grounding DINO with SAM2. Its 2026 revision evaluates SAM3 on ChimpAct, Bird Flock Tracking and GMOT-40-Animal, while reporting out-of-memory failures on AnimalTrack [8]. These are dataset-dependent limitations, not a blanket rejection of SAM3. We do not compare these methods with NORTH; our three conditions compare SAM3 alone with two harness configurations around it.

Long-video processing is also addressed by SAM3-ASH [32]. It keeps SAM3's learned parameters frozen, batches semantic prompts over shared image features, and divides videos into overlapping temporal chunks. Track IDs are associated across chunk boundaries using mean binary-mask IoU over shared frames. The authors report a DanceTrack sequence for which full-sequence SAM3 exhausted a 40-GB H100 partition, whereas chunked inference completed the sequence. This is related work on memory-bounded SAM3 processing; NORTH combines chunking with a known object roster, view-dependent false-object filtering and conditional recovery. We have not evaluated SAM3-ASH on our recordings.

Conditional intervention also has precedents. Det-SAM2, SASVi, and prompt self-correction for SAM2 use re-detection or corrective prompts [33–35]. Annolid starts from Grounding DINO and SAM and tracks with a pretrained Cutie model; when an instance goes missing it can re-prompt SAM with that instance's last box, and otherwise it pauses for user correction [36]. Vision Harnessing Agent and MUSE expose verification and tool orchestration around pretrained models [37,38]; Meta-Harness and SWE-agent study the surrounding control and interaction layer in language-model systems [39,40]. Work on the self-correction mirage cautions that iteration alone does not supply trustworthy verification [41]. Our deterministic count and mask checks detect output anomalies; they do not certify the physical identity of an animal hidden by complete occlusion.

Animal-specific systems supply complementary supervision and identification strategies. idtracker.ai and TRex learn visual identity representations [1,2], and idtracker.ai takes the number of animals as a user setting [1]; multi-animal DeepLabCut and SLEAP learn pose and association from annotated data [3,4]. The Upper Bound Tracker is a close precedent for laboratory mice [42]. It tracks four C57BL/6J mice filmed from above the home cage, using a trained YOLOX-M detector and an OC-SORT-based tracker, and dismisses detections beyond the permitted number of animals. It was evaluated against box annotations in which annotators told the mice apart by tail marks. vmTracking adds human-guided virtual identity markers [5], STCS combines segmentation, tracking, and behavioral clustering [43], and DAMM trains a mouse detector for complex scenes [44]. Live Mouse Tracker combines depth sensing, machine learning, and RFID-supported identification [6]. Annotation evaluations and surveys motivate reducing, rather than declaring the elimination of, human effort [45,46]. A recent livestock study distills SAM3 and uses DINOv3 embeddings [47]; it is a trained pipeline, not a direct validation of our external, frozen-model policy.

A closely related vole workflow initializes masks with user-prompted SAM and runs Cutie in forward and reverse directions. Disagreements identify regions for manual review; the authors report reviewing fewer than 0.3\% of frames to obtain identity-consistent outputs [48]. That approach addresses visually similar interacting animals through targeted human correction. NORTH instead takes a text prompt and the number of mice N and can re-prompt SAM3 during automated tracking. No manual mask correction was made in the evaluated runs. Human editing of our ground truth is separate from prediction generation. We did not compare the two workflows.

MouseSIS provides mouse instance-segmentation evidence [49], MABe22 evaluates learned behavior representations [50], DanceTrack stresses association under similar appearance and varied motion [51], and underwater fish tracking poses another domain-specific association problem [52]; these motivate evaluations beyond our two recordings. Reproducible evaluation practice [53] motivates releasing the harness, evaluation and statistics code; numerical reproduction alone does not verify biological identity.

Table 2 lists design attributes as reported by each source; tasks, datasets and ground-truth types differ, so it is not a performance ranking. Training-free use of pretrained segmenters [8,14,25,26,36,48], box- or detector-driven re-prompting [8,15,27,33,36], a known animal-count bound [1,42], a fixed initial roster that admits no new objects [36], and overlapping-chunk inference [32] each have precedents. NORTH combines them around frozen SAM3 for a specified roster of same-strain mice.

\Needspace{101mm}
\textbf{Table 2 | Design attributes of related work, as reported by each source.} This is not a performance ranking: tasks, datasets and ground-truth types differ between rows. N, number of animals; —, none reported.

\begingroup\fontsize{9}{11.5}\selectfont\setlength{\tabcolsep}{3pt}
\begin{longtable}{>{\raggedright\arraybackslash}p{26mm}>{\raggedright\arraybackslash}p{24mm}>{\raggedright\arraybackslash}p{20mm}>{\raggedright\arraybackslash}p{26mm}>{\raggedright\arraybackslash}p{24mm}>{\raggedright\arraybackslash}p{20mm}>{\raggedright\arraybackslash}p{22mm}}\toprule
\textbf{Work} & \textbf{Base model / trained parts} & \textbf{Count input} & \textbf{Re-prompt or re-detect during tracking} & \textbf{False-object handling} & \textbf{Targets} & \textbf{Evaluation} \\ \midrule
\endfirsthead
\textbf{Work} & \textbf{Base model / trained parts} & \textbf{Count input} & \textbf{Re-prompt or re-detect during tracking} & \textbf{False-object handling} & \textbf{Targets} & \textbf{Evaluation} \\ \midrule
\endhead
SAMURAI [25], SAM2Long [26], DAM4SAM [29], SAM3-DMS [14] & Frozen SAM2/SAM3; training-free & No & No; memory selection & Distractor memory (DAM4SAM) & Generic objects & Public VOT/VOS benchmarks \\ \addlinespace[3pt]
SAM3-ASH [32] & Frozen SAM3; training-free prompt batching & Text vocabulary; no fixed instance count & Fresh inference per chunk; later class re-query (not missing-object recovery) & SAM3 presence scoring; no reflection-specific filter reported & Generic objects / people & VIS mAP; mask/box MOT metrics \\ \addlinespace[3pt]
Object-retrieval re-prompting [15] & SAM3 + DINOv3; fine-tuned on MOSEv2 & No & Detector over later frames; anchors re-prompt tracker & Same-category distractors & Generic & MOSEv2 J\&F \\ \addlinespace[3pt]
SAM2MOT [27]; Zero-Shot Multi-Animal Tracking [8] & Pretrained detector + SAM2; no training & No & Detector boxes prompt new or degraded tracks & Thresholds, mask NMS & People; wild animals & HOTA, AssA, IDF1 \\ \addlinespace[3pt]
Annolid [36] & Grounding DINO + SAM + pretrained Cutie; no training & Roster fixed by the instances labeled in the first frame (no numeric count) & SAM re-prompted with the last box of a missing instance (optional); otherwise pause for user correction & New-object detection disabled to prevent spurious false-positive objects & Mice, ants, fish, flies & Mostly qualitative \\ \addlinespace[3pt]
Bidirectional Cutie [48] & User-prompted SAM + pretrained Cutie & One prompt per animal & No; forward/reverse disagreement flagged for review & — & Voles & Swaps vs. SLEAP tracks \\ \addlinespace[3pt]
Upper Bound Tracker [42] & Trained YOLOX-M + OC-SORT-based tracker & Strict upper bound & No & Excess detections dismissed & 4 C57BL/6J mice & HOTA, MOTA, IDF1, IDSW (boxes) \\ \addlinespace[3pt]
idtracker.ai, TRex, maDLC, SLEAP [1–4] & Identity or pose networks trained per video or on labels & Specified (idtracker.ai, maDLC) & No & Blob-count check (idtracker.ai) & Unmarked or distinguishable animals & Own datasets \\ \addlinespace[3pt]
NORTH (this work) & Frozen SAM3; no training & Text + N; count lock & Conditional SAM3 re-prompting with text and box; merge/gap re-entry in NORTH only (activation in benchmark runs not recorded) & Geometric veto (from NORTH-Core); glass-reflection filter (NORTH only) & 3/5 same-strain, tail-marked mice; marks not decoded & Dense masks from NORTH proposals; AI editing then nonblinded human ID review; one recording per view \\ \addlinespace[3pt]
\bottomrule\end{longtable}\endgroup

\hypertarget{practical-use}{}
\pdfbookmark[1]{Practical use}{practical-use}
\subsection*{\raggedright Practical use}
With SAM3, fewer than one side-view frame in ten was fully matched: every mouse matched one-to-one at IoU ≥ 0.5, with no extra output. With NORTH, about two in three frames were fully matched. When identities also had to agree, the shares were 5.5\% and 42.8\%. Wrong-identity mouse-frames fell, while visible gaps rose. These shares were determined retrospectively against the ground truth. NORTH does not certify which frames are fully matched. A match at IoU ≥ 0.5 does not show that an outline is ready to use without editing. A user also cannot select fully matched frames without annotation. Without annotation, a user can see whether a frame has exactly N outputs. Pooled over the eight windows (post hoc), 82\% of NORTH's complete-roster frames with exactly N outputs were fully matched. Only 53\% also had correct identities. Removing surplus masks may simplify subsequent review, but a user must still check both identities and gaps. We did not measure correction or review time. We also did not validate any rule for selecting acceptable frames without ground truth. Nor did we test whether restricting analysis to such frames biases behavioral measures. This matters because difficult frames, such as close contacts, are the most likely to be excluded. The output does not support unreviewed per-animal trajectories: NORTH's identities disagreed with the ground truth in 27.7\% of mouse-frames, and we did not detect improved identity continuity. In the top-view open field, where SAM3's identity scores were already near ceiling (IDF1 95.3), we detected no difference. Although ground truth was not used during development, thresholds were tuned by visually inspecting outputs on these recordings. A separate annotated check is needed to assess performance before use on a new set-up.

\hypertarget{limitations}{}
\pdfbookmark[1]{Limitations}{limitations}
\subsection*{\raggedright Limitations}
Each limit is stated once. (i) There are two recordings, one per view, and the 2-min side-view windows partly overlap; results describe these recordings, not other animals, cages, sessions or laboratories, and the confidence intervals are nominal. (ii) NORTH's filter and recovery criteria were tuned by qualitative visual comparison of outputs on these two recordings, without ground truth or ground-truth-based metrics. Sampling and formal scoring followed development, but reuse of the same source recordings means these are not held-out estimates. No seed or reproducible randomization procedure was retained for the GPT-assisted start-time selection, so the windows are not a verified probability sample. (iii) The ground truth's limits, and the direction of any bias they would cause, are given under ``Ground truth and scoring''; identity-dependent results measure agreement with that annotation, not verified identity. (iv) The dense-mask ground truth replaced a point-annotation plan specified before the evaluation; the test procedure was specified in advance, but all ground-truth-based p values are exploratory. (v) There is no comparison with external trackers and no per-stage ablation. The NORTH-Core versus NORTH comparison covers only two configurations. B1 and B2 test two specific count-based filters, not an exhaustive set of count-aware alternatives. B2 recovers much of the Side detection gain, and the 2-min NORTH–B2 headline contrasts establish neither a difference nor equivalence. (vi) Exact benchmark settings were not recorded. These include the code revision, checkpoint hash, detection/score thresholds, chunk schedule, recovery budgets and short-run GPU model. The saved semantic prompt and input video properties were recovered (Supplementary Table S9). The stored outputs and scores can be re-checked but the tracking runs cannot be reproduced exactly. (vii) On these recordings NORTH missed more mice than SAM3.

\hypertarget{methods}{}
\pdfbookmark[0]{Methods}{methods}
\section*{\raggedright Methods}
\hypertarget{recordings-windows-and-analysis-unit}{}
\pdfbookmark[1]{Recordings, windows and analysis unit}{recordings-windows-and-analysis-unit}
\subsection*{\raggedright Recordings, windows and analysis unit}
The recordings were acquired at Hwasung Medi-Science University, South Korea, with Sunwhi Kim responsible for acquisition. They are separate recordings: a 1,594.8-s top-view open-field recording of five male mice at 1280×720 and 15000/1001 fps (approximately 14.985 fps), and a 1,035.3-s side-view home-cage recording of three mice at 1280×720 and 15 fps. Eight one-minute and eight two-minute windows per view were processed under all three conditions; the 96 outputs are all retained. NORTH outputs for eight ten-minute windows per view form a separate NORTH-only cohort of 16 outputs, which are described without cross-condition tests. No NORTH-Core ten-minute execution or output is present in the retained experiment records. The one documented SAM3 attempt on a whole ten-minute clip was made without chunking and ran out of GPU memory (single attempt; author record).

Side view: three male ICR mice aged 8 weeks; top view: five male ICR mice aged 8 weeks. Transverse bands were painted near the tail base.

According to the author's retrospective account, ground truth did not exist during development of the evaluated NORTH configurations and was never used to develop them or tune their criteria. Filter and recovery criteria were adjusted using qualitative visual comparisons of SAM3 and NORTH outputs on the same two source recordings used here. Once development was complete, and after those visual comparisons, the author asked a GPT assistant to propose eight distinct random start times per view and duration, with each complete clip fitting inside its source recording. The sampled clips, including the separate ten-minute cohort, were then processed; formal ground-truth-based metrics were calculated afterward using the subsequently constructed annotation. Thus the comparisons preceding window selection were visual assessments, not ground-truth-based benchmark scores. No seed was recorded, and the sampling procedure cannot be reproduced or verified as a uniform random draw. Distinct starts do not imply non-overlapping windows. Because development and evaluation used the same source recordings, the results are not held-out estimates. An earlier development condition, 1st\_primary\_commit (9ccf045), was assessed before dense-mask ground truth existed using AI-assisted visual review and a tracking-quality score that did not use ground truth. The author reported problematic segments in that assessment. This early condition is outside the present comparison: NORTH-Core corresponds to the historical second condition and NORTH to the final condition. The three retained conditions are selected historical configurations, not an exhaustive comparison of development revisions; all 96 short-window outputs within these conditions are retained. Supplementary Table S2 lists the start and end times of every window per view and length.

The two-minute Side windows overlap: s01/s02 by approximately 19 s, s02/s03 by 56 s, s04/s05 by 55 s and s05/s06 by 41 s. Their nominal 960 s comprise 789 s of unique source footage. Among the Top two-minute windows, one pair (s06/s07) overlaps by 0.053 s, less than one frame. Approximately 390 of 480 s of Side one-minute footage (81\%) and 247 of 480 s of Top one-minute footage (51\%) overlap the two-minute windows. Ten-minute windows overlap extensively within each source. Supplementary Table S2 gives the exact start and end times, from which these overlaps follow. Top time conversions use 15000/1001 fps rather than 15 fps.

Two-minute windows are the primary analysis; the one-minute supporting analysis, whose test procedure was specified in advance, is reported completely. We neither pool durations into n = 16 nor choose duration by metric significance. Every n = 8 comparison describes variation across paired windows of one recording. Within-source overlap means its p values are not evidence for replication across animals or sessions. In Top s08 the experimenter handles the mice during about the last 30.5 s of the window (the handling interval); from f1342 fewer than five mice have ground-truth masks. All its frames remain in the primary analysis.

\hypertarget{ground-truth-annotation}{}
\pdfbookmark[1]{Ground-truth annotation}{ground-truth-annotation}
\subsection*{\raggedright Ground-truth annotation}
The ground truth consists of dense contour masks for the mice in every frame of the evaluated windows, constructed through AI-assisted editing followed by human review in the Result Editor (Supplementary Figure S10). According to the first author's retrospective account, GPT-6 Astra Ultra first edited NORTH proposal masks and labels using the tail marks. A human subsequently moved backward and forward through the video to frames with readable tail marks and corrected IDs. The tool designation is author-reported; the editing execution log has not been independently reconstructed. The painted transverse band count near the tail base defines identity (Side: 1–3; Top: 1–5). The author also supplied the rules below retrospectively. This account is not independent double annotation or an empirical validation of every mask and identity.

Masks covered visible animal pixels; occluded body or tail regions were not drawn. Where mice touched, the annotator used click-prompted SAM3 masks in the Result Editor or manually drawn polygons when finer boundary control was needed. ID review used preceding and following frames with readable tail marks, without a fixed maximum temporal span. When the target's marks remained unreadable, the remaining roster ID was assigned by eliminating the other IDs judged reliable. These rules are reported retrospectively from the author's account.

Editing started from proposal masks and labels of separate whole-recording NORTH runs: for the side view, one continuous 996-s run over source time 32–1028 s, completed on 1 October 2026; for the top view, four quarter-recording runs completed on 3 October 2026. The first author confirmed both as the initial proposal runs on 7 November 2026. These runs were made after the evaluated benchmark outputs, with an application revision that was not recorded. The side-view proposal run covers all side-view benchmark windows in one pass, whereas every benchmark output restarts at its window start. Annotation time was not recorded. The limits of this ground truth are stated once, under ``Ground truth and scoring'' in the Results.

The top-view share of mouse-frames without a saved mask (Results) includes the experimenter-handling interval at the end of s08. The dense-mask ground truth replaces the independent point-annotation plan of 1 October 2026, which was not completed. Mask-shape check: on mouse-frames matched at IoU ≥ 0.5 by all three conditions, we compared each condition's IoU with the ground truth (side view 2-min: 34,853 mouse-frames, 81.3\% of annotated mouse-frames; median 0.939 SAM3, 0.939 NORTH-Core, 0.938 NORTH; IoU ≥ 0.98 in 6.4\%, 8.6\% and 8.6\%). Supplementary Table S3 gives all lengths and views with the share of annotated mouse-frames covered (side 2-min 81.3\%, top 2-min 98.5\%, side 1-min 84.1\%, top 1-min 98.8\%). The check is conditional on matching: it cannot detect omitted masks, poorly matched masks or label errors.

\hypertarget{fixed-output-id-naming}{}
\pdfbookmark[1]{Fixed output-ID naming}{fixed-output-id-naming}
\subsection*{\raggedright Fixed output-ID naming}
Output IDs are numbered by the tracker in processing order. For each run, one fixed one-to-one renaming of output IDs to mouse numbers is applied to the whole run and is never changed later; it cannot change geometry, delete tracks, merge identities or relabel only a later interval. Stored per-run mapping records cite selected clean-video tail-read frames and source-ID contour comparisons, with ground-truth masks as corroborating information. Selection varied by run and was not restricted to the first 60 frames. Side 2-min s01, for example, cites f0, 27, 30, 60, 90, 120, 180 and 210. Side 2-min s04 records explicitly supplied mappings without the frames used to choose those overrides. The records document an assisted workflow, not independent human adjudication. These stored renamings were established separately from the first-60-frame IoU assignment used as a sensitivity check. As an objective check, the one-to-one assignment that maximizes summed IoU with the ground truth over the first 60 frames gives the same renaming in 94 of 96 runs; the exceptions are side 2-min s04, SAM3 and NORTH-Core (details: \hyperlink{fixed-renaming-exceptions-in-side-2-min-s04}{Fixed-renaming exceptions in side 2-min s04}). HOTA, DetA, AssA, IDF1, IDP, IDR and switch counts are invariant to this fixed one-to-one renaming. The fixed-name shares are not: mouse-frames with the correct or a wrong ID, output masks on the right mouse with its ID, and fully matched frames with correct IDs. These shares and Figure 5 are therefore conditional on the stored renamings. Under the first-60-frame renaming, mouse-frames with a wrong ID fell from 43.5\% with SAM3 to 27.7\% with NORTH (8/8; t* W*), compared with 44.9\% to 27.7\% (8/8; t n.s. W*) under the stored renaming. Under the first-60-frame mapping, outputs on the right mouse with its ID rose from 32.0\% to 63.3\% (8/8; t** W*), and fully matched frames with correct IDs rose from 5.8\% to 42.8\% (8/8; t* W*; Supplementary Table S8). IDs outside the expected roster remain present and are marked with an asterisk in outcome figures.

\hypertarget{training-free-vision-harness-and-frozen-sam3}{}
\pdfbookmark[1]{Training-free vision harness and frozen SAM3}{training-free-vision-harness-and-frozen-sam3}
\subsection*{\raggedright Training-free vision harness and frozen SAM3}
NORTH comprises the bundled Meta SAM3 v0.1.0 \texttt{Sam3VideoPredictor} and a surrounding training-free vision harness. The predictor supplies segmentation and tracking; the harness controls prompts, inference sessions, recovery and output processing. Model weights remain frozen, without task-specific training or fine-tuning. Neither NORTH-Core nor NORTH contains a tail-band counter, mark-pattern classifier, mark-to-ID lookup or mark-driven association/recovery rule. No ground-truth label or evaluation permutation is fed into inference. Model features may still respond to visible mark pixels. New prompts and video-memory updates are inference operations, not weight training. Optional Result Editor correction tools are outside the automated prediction pipeline.

In the current implementation (SM1–SM5; not reconstructed for the benchmark revisions), the recovery stages explicitly connect output inspection back to model execution. F2 plans backward or forward re-prompting from track endpoints with missing earlier or later records, using the semantic text and an endpoint box. NORTH's F2b selects suspected merge or gap intervals and seeds propagation from neighboring records. A usable later seed can be tried backward when no earlier seed is available or forward propagation adds no accepted masks. Candidate masks face geometry and duplication checks, with additional reflection checks in NORTH. Accepted masks update the external records; stopping conditions and recovery budgets limit further calls. These are additional inference operations on source frames, distinct from the subsequent record-only split/connect, consolidation, label repair and contour bridging. Frozen weights, mutable per-session SAM3 state and external whole-video records remain separate (Supplementary system methods, SM1–SM5; Supplementary Figures S11–S14; current application, not the benchmark revisions; see Supplementary Table S9).

Figure 1d groups operations by evaluated configuration; Supplementary Figure S1 and Supplementary Table S1 show the actual execution order. Prompt parsing establishes N (``3 mice'' becomes text ``mice'' plus N = 3); the optional six-frame count heuristic is not used for the benchmark's specified-count setting. Chunks start separate tracker sessions, with application IDs joined across overlap by one-to-one mask-IoU matching. Masks pass frame-level filters, become contour/centroid/box records, and are deduplicated and renumbered before the full-video sequential matcher and persistence/recovery stages. A placeholder maintains an ID for at most 3 s without supplying a mask.

SAM3 denotes the bundled Meta SAM3 video predictor with frozen weights. All 112 saved outputs store the semantic prompt ``mice''; all 32 shared short-window inputs are 1280 × 720, at 15 fps for Side and 15000/1001 fps for Top. The exact UI request, executed revision, checkpoint file and hash, detection/score and object-count settings, inference-session schedule and execution environment were not recorded. Candidate baseline code e427e15 starts one full-video session without NORTH's count parser, but lacks the exporter used by the saved results, so it cannot identify the exact benchmark build. The absence of an explicit N input is a code-based condition definition, not recovered request metadata. NORTH combines frozen SAM3 with NORTH's harness (archive label \texttt{final\_\allowbreak{}commit}, approximately revision a676375); NORTH-Core (\texttt{2nd\_\allowbreak{}primary\_\allowbreak{}commit}, approximately 2e34c3e) is reported as an ablation. The archived definitions assign both N, the camera view and a glass-wall flag. Because SAM3 does not receive N, the fall in distinct output IDs, and part of the fall in unmatched outputs, follow directly from the N identity slots of NORTH-Core and NORTH (see the known-N baseline below). NORTH-Core contains count lock, a geometric floating-mask veto, chunk stitching, sequential association, identity persistence for at most 3 s, conditional re-prompting of SAM3 (F2), offline split/connect and consolidation into N slots (F3). NORTH adds a brightness/contrast glass-reflection filter, footpoint-depth cues, a scarcity guard, restrictions on reflection-ID inheritance, merge/gap re-entry (F2b), tentative swap repair (F4) and short mask bridging (F5), and modifies several NORTH-Core stages (Supplementary Table S1). The revision correspondence is inferred from code history, because benchmark outputs do not record a whole-run revision. F2 and F2b are implemented in these configurations; their activation in the benchmark runs was not recorded, so no gain is attributed to re-prompting.

The benchmark is a fixed historical-output cohort: its stored outputs and scores can be re-checked, but the runs cannot be re-executed with certainty. The implementation described in the Supplementary system methods is a separately pinned revision, not a reconstruction of the benchmark revisions. Supplementary Table S9 gives a condition-specific manifest distinguishing file-confirmed facts, code-based inferences and unrecorded settings, together with timing-report coverage and outcomes.

Exact hash-matched copies of the instrumented run's \texttt{reprompt.\allowbreak{}py}, \texttt{merge\_\allowbreak{}recover.\allowbreak{}py}, \texttt{identity.\allowbreak{}py} and \texttt{auto\_\allowbreak{}count.\allowbreak{}py} are retained with their source revisions and a SHA-256 manifest. A source comparison documents caller differences, including Closed Space gating and single-chunk transcode handling; these are not assumed to describe the 96 historical benchmark executions.

\hypertarget{stage-captures-and-cpu-replay}{}
\pdfbookmark[1]{Stage captures and CPU replay}{stage-captures-and-cpu-replay}
\subsection*{\raggedright Stage captures and CPU replay}
Stage illustrations (Supplementary Figure S15) use four separate instrumented Side two-minute runs and a separate 30-s F5 diagnostic, outside the 96-run benchmark. Hash-matched historical CPU replay, without new SAM3 inference, reproduces all 18,424 final ordered records; this establishes computational reproducibility rather than biological correctness. Capture-specific settings, exception handling and frame-level outcomes are reported in \hyperlink{stage-evidence-provenance-and-cpu-replay}{the supplementary stage-evidence section} and Supplementary Tables S9 and S10, and are not substituted for unknown benchmark settings.

\hypertarget{mask-metrics-and-clear-diagnostics}{}
\pdfbookmark[1]{Mask metrics and CLEAR diagnostics}{mask-metrics-and-clear-diagnostics}
\subsection*{\raggedright Mask metrics and CLEAR diagnostics}
Ground-truth and prediction contours are rasterized in the common video coordinates with \texttt{np.\allowbreak{}rint} rounding and one \texttt{cv2.\allowbreak{}fillPoly} call for all components of an object, preserving the Result Editor's even/odd hole convention. Components with one or two points remain if they yield foreground pixels. Only nonempty raster masks constitute detections. TrackEval revision \texttt{12c8791b\allowbreak{}303e0a0b\allowbreak{}50f753af\allowbreak{}204249e6\allowbreak{}22d0281a} supplies HOTA, DetA, AssA, Identity and CLEAR metrics [10–12]. HOTA, DetA and AssA average IoU thresholds 0.05, 0.10, …, 0.95. Identity uses IoU 0.5, with IDP = IDTP/(IDTP+IDFP), IDR = IDTP/(IDTP+IDFN), and IDF1 their harmonic mean. Values are multiplied by 100. Window macro means have equal weight; mean HOTA need not equal the square root of the product of mean DetA and mean AssA. Supplementary Tables S11 and S12 summarize the scores and paired statistics; Supplementary Data 1 includes all per-run values and contrasts.

CLEAR uses continuity-prioritized matching at IoU ≥0.5. A switch occurs when a ground-truth mouse matches a prediction ID different from its last matched ID, including across an observed gap. A two-mouse exchange can generate two switches, and a switch is not an independently adjudicated biological event. Unmatched-output percentage is 100×FP/(TP+FP), while missed-mouse percentage is 100×FN/(TP+FN). An unmatched mask need not be a false object. Empty masks do not contribute detections; all extra prediction IDs remain included. Distinct output-ID count is the number of prediction IDs with at least one valid mask in the window. Supplementary Table S13 summarizes CLEAR diagnostics; per-run fractions, switches and paired contrasts are in Supplementary Data 1.

A separate sensitivity retains frames with a valid mask for every expected ground-truth ID. CLEAR state restarts at each contiguous retained block, and counts are summed across blocks. Changes can reflect both frame selection and state reset. The sensitivity does not repair an incorrect ground-truth ID. Full-sequence independent numerical checks cover 112 primary and 112 complete-roster evaluations. Selected-frame raster checks test the contour adapter only at their declared checkpoints, not every ground-truth pixel.

\hypertarget{false-objects-fully-matched-frames-and-missed-mouse-decomposition}{}
\pdfbookmark[1]{False objects, fully matched frames and missed-mouse decomposition}{false-objects-fully-matched-frames-and-missed-mouse-decomposition}
\subsection*{\raggedright False objects, fully matched frames and missed-mouse decomposition}
\textbf{False object (FOIT).} On frames in which every expected mouse has a ground-truth mask (complete-roster frames; 14,052 of 14,400 side-view 2-min frames), an output mask is a false object if its IoU is below 0.1 with every ground-truth mask. The threshold is operational: a small mask lying on a mouse, or a fragment, can also fall below 0.1, so a false object is not by itself a physically identified non-mouse object. We therefore also report frames containing a false object with zero overlap with every ground-truth mask. Output masks on complete-roster frames are divided into four classes: matched (IoU ≥ 0.5, one to one) with the identity of the mouse after the fixed renaming; matched with another mouse's identity; unmatched with best IoU ≥ 0.1 (mostly partial masks, rarely a duplicate); and false objects.

\textbf{Mouse-frame states.} Each mouse-frame with a ground-truth mask is in one of three states: matched by an output that carries its identity after the fixed renaming (correct ID), matched by an output that carries another identity (wrong ID), or not matched (missed). A mouse with no ground-truth mask in a frame is a separate state and is excluded from this denominator.

\textbf{Fully matched frames.} A fully matched frame is a complete-roster frame in which every ground-truth mouse is matched one-to-one by an output at IoU ≥ 0.5 (per-frame maximum-IoU assignment) and no other output is present. It is a retrospective quality proxy computed against the ground truth. It does not show that masks need no correction for a given measurement, and correction effort was not measured. A fully matched frame ``with correct IDs'' also has every output carrying its mouse's identity after the fixed renaming. As a sensitivity analysis, both versions were recomputed with every assigned pair required to reach IoU ≥ 0.75. All are percentages of complete-roster frames per window, and all were defined post hoc. At IoU ≥ 0.5 the per-frame flags agree with the official CLEAR matches in all 126,501 complete-roster frames scored. CLEAR matching uses only IoU ≥ 0.5, so this cross-validation covers only the 0.5 threshold; the 0.75 flags were checked by applying 0.75 to the cached IoU of the official matched pairs (same 126,501 frames). In every complete-roster frame with exactly N outputs, the maximum-IoU assignment reaches the threshold whenever any one-to-one matching does, at both thresholds (validation record available from the corresponding author on request).

Consecutive FOIT frames of one predicted ID are joined into an episode when separated by at most two intervening frames. Duration includes the bridged span and uses the recorded fps; episodes of at least one second are counted separately. For Side switch involvement, the new prediction ID must be FOIT for at least 15 of the 30 frames before a switch, or the old ID for at least 15 of the 30 frames after it. These correspond to one second within the adjacent two-second intervals at 15 fps. Top uses 15 of 29 adjacent frames at 15000/1001 fps, requiring at least one second of occupancy within the two-second timestamp bound. A switch meeting either criterion is counted once. This temporal rule does not establish a causal effect of reflection removal on a particular switch and does not classify all other switches as mouse-to-mouse exchanges.

For each missed mouse-frame, we also compute the maximum IoU of its ground-truth mask over all present outputs, distinguishing zero overlap, >0 to <0.1, 0.1 to <0.5 and ≥0.5. The last category can occur through one-to-one matching competition. This decomposition distinguishes absent coverage from insufficient overlap without equating every miss to a missing output row. Supplementary Data 1 provides the per-window and per-run scores and paired tables. The per-frame diagnostic inputs and assignments remain available from the corresponding author on reasonable request, subject to institutional approval. The diagnostic calculations are implemented in \texttt{scripts/\allowbreak{}gt\_\allowbreak{}v5\_\allowbreak{}reference\_\allowbreak{}diagnostics.\allowbreak{}py} (in Supplementary Data 1). Supplementary Table S14 reports the diagnostic summaries, and Supplementary Data 1 gives all paired contrasts for Supplementary Table S4; an independent all-frame reconstruction verifies 96 runs and 312 paired contrasts without establishing biological correctness. The spatial heatmap separately accumulates pixels from the original contours on complete-roster frames, counting overlapping predicted masks separately. We retain the historical wall rectangles exactly: left [0,300) × [60,630), right [970,1280) × [60,630), and back [300,970) × [60,350) pixels in the 1280 × 720 image. AI-assisted inspection (OpenAI Codex; not human verification) of three source frames without mask overlays (Side 2-min s01 f899 and s03 f124, 1-min s07 f450) defined a central floor rectangle [300,970) × [510,630) before calculating its occupancy; all remaining pixels form the other/unassigned background region. These exploratory regions were not preregistered. Wall bands can include projected floor corners, and the remaining region can contain wall pixels outside the bands. The denominator is all accumulated FOIT mask pixel-frames of a condition, pooled over its eight windows. Boolean-mask sums are checked independently against integral-image rectangle sums and exact integer conservation. Region definitions and outputs are available from the corresponding author on request and are regenerated by \texttt{scripts/\allowbreak{}foit\_\allowbreak{}spatial\_\allowbreak{}regions\_\allowbreak{}v5.\allowbreak{}py} (in Supplementary Data 1).

\hypertarget{known-n-baseline-and-sensitivity-analyses}{}
\pdfbookmark[1]{Known-N baseline and sensitivity analyses}{known-n-baseline-and-sensitivity-analyses}
\subsection*{\raggedright Known-N baseline and sensitivity analyses}
\textbf{Known-N baseline (B1).} In each SAM3 window, B1 keeps the N output IDs present in the most frames and deletes all other outputs (ties would be broken by earlier first appearance; none occurred). B1 uses SAM3's own output only, ranks tracks over the whole window (offline, as NORTH's whole-video record stages also are) and is scored with the same code as the three conditions, which reproduces all 96 official runs (maximum difference 5.7 × 10⁻¹⁴). Its contrasts (B1 − SAM3, NORTH − B1) form a separate exploratory family, Holm-adjusted over two contrasts (smallest attainable Wilcoxon p = 0.0156).

\textbf{Per-frame area cap (B2).} B2 independently keeps at most the N largest SAM3 masks by pixel area in each frame (N = 3 for Side and 5 for Top). It uses no ground-truth information for selection; saved outputs contain no confidence scores. Ties would use the lower sorted-label column, but none occurred at the N boundary. The original full-resolution similarity caches supply mask areas and match their recorded source hashes. B2 is evaluated over all frames with the same pinned TrackEval code and scoring rules; an independent implementation of HOTA, DetA, AssA and IDF1 agreed within 1.5 × 10⁻¹⁴ points. B2 limits masks per frame, not distinct IDs across a window. For each metric, view and length, B2 − SAM3 and NORTH − B2 form a separate Holm m = 2 family, distinct from B1's two-contrast family and the main three-contrast family; they are not a jointly adjusted four-contrast family. Supplementary Table S7 reports both baselines.

\textbf{Sensitivity analyses (post hoc).} (i) Non-overlapping windows: the largest set of 2-min side-view windows that share no source time is unique (s01, s03, s04, s06, s07, s08; n = 6), and we repeated the tests on it. With n = 6 the Holm-adjusted Wilcoxon p cannot fall below 0.094, so only the paired t test can reach significance. The 1-min side-view windows do not overlap one another. (ii) Shared label changes: for each condition and for mice 1 and 2, a frame counts as a persistent cross-match when the mouse is matched to the other mouse's output there and, over that frame and the next 29, is matched to that output in at least half of them and never to its own. A shared change is the earliest frame at which all three conditions start such a stretch within 15 frames. In the 2-min windows it occurs only in s02 (f338), s04 (f626) and s06 (f350). We re-scored these windows on the frames before the change only (cut at the change) and with the ground-truth labels of mice 1 and 2 exchanged from the change onward (labels exchanged), keeping the other five windows at their official values. All per-window values were first reproduced from committed data (maximum difference 5.0 × 10⁻¹⁴).

\hypertarget{statistics}{}
\pdfbookmark[1]{Statistics}{statistics}
\subsection*{\raggedright Statistics}
Each view and window length has eight paired windows under three conditions. The test procedure was specified in advance: three two-sided contrasts (NORTH-Core − SAM3, NORTH − SAM3, NORTH − NORTH-Core), each tested with a paired t test and a Wilcoxon signed-rank test (\texttt{zero\_\allowbreak{}method='wilcox'}, \texttt{method='auto'}). Each test family is Holm-adjusted over the three contrasts, separately for each measure, view and window length, and both results are always shown (for example ``t*** W*'', ``t* W n.s.'' or ``n.s.''; * < 0.05, ** < 0.01, *** < 0.001). With n = 8 and three contrasts, the smallest attainable Holm-adjusted Wilcoxon p is 0.0234, so W* is the strongest possible Wilcoxon mark. We report the mean paired difference with its 95\% paired-t confidence interval, Cohen's dz and the number of windows favoring each condition (k/8). These confidence intervals are nominal: they treat window differences as independent, whereas the windows come from one recording per view and some 2-min side-view windows share footage. Because the dense-mask ground truth replaced the point-annotation plan, all ground-truth-based p values are exploratory. Measures and analyses added after the test procedure was specified are exploratory extensions: the ground-truth-based diagnostics (identity precision and recall, false objects, output and mouse-frame classes) and, defined post hoc, fully matched frames (at IoU ≥ 0.5, and at 0.75 as a sensitivity analysis), the known-N baseline and the sensitivity analyses. No correction is made across measures. The 1-min windows are a supporting analysis and are never pooled with the 2-min windows; the 10-min NORTH outputs are described without tests.

Bars with window points (Figure 4, Figure 3c and Supplementary Figures S5 and S6) show mean ± SEM, with the eight window values as open points and lines joining matched windows. Figure 3d shows means of per-window percentages, Figure 3f shows totals over the eight windows and Figure 5b shows mouse-frame percentages pooled over windows; every test uses the per-window values.

\hypertarget{declarations}{}
\pdfbookmark[0]{Declarations}{declarations}
\section*{\raggedright Declarations}
\textbf{Authors and affiliations.} Sunyul Kim is first author, Department of Artificial Intelligence, Graduate School of Engineering, Yonsei University, South Korea (stark@yonsei.ac.kr). Sunwhi Kim is second and corresponding author, Department of Bio-Healthcare, Hwasung Medi-Science University, South Korea (skim@hsmu.ac.kr).

\textbf{Author contributions.} Sunyul Kim conceived, designed, implemented, tested and iteratively refined NORTH's detailed post-processing logic. He also conceived and designed the system architecture and implemented video chunking and cross-chunk stitching, multi-GPU parallel video processing, the ID Fixer and the Result Editor (GT Editor). He designed and implemented the computational study, performed the tracking experiments, prepared the ground truth (AI-assisted editing of NORTH proposals and tail-band ID review), curated and analyzed the benchmark results, prepared the original visualizations and drafted technical content. Sunwhi Kim acquired the videos, provided conceptual guidance and defined the scope of the study, designed and performed the exploratory analyses (known-N baseline, sensitivity analyses, fully matched frames and the mask-shape check), revised the figures and wrote the manuscript. Both authors confirmed this division of roles. Both authors read and approved the final manuscript.

\textbf{Animal ethics.} The videos were recorded at Hwasung Medi-Science University. All animal procedures were approved by the Institutional Animal Care and Use Committee (IACUC) of Hwasung Medi-Science University (approval No. HSMU-IACUC-2026-003) and were conducted in accordance with the Korean Animal Protection Act and the Laboratory Animal Act. This study analyzed the existing videos only and involved no additional procedures on animals. Short excerpts of these recordings are shown in Supplementary Videos 1–5.

\textbf{Funding.} This work was supported by the HSMU Research Grant (2025).

\textbf{Competing interests.} The authors declare no competing interests.

\textbf{Data and code availability.} Code will be released under the MIT License upon publication; an interactive demo is available at \url{https://huggingface.co/spaces/bellmake/SAM3-NORTH-video-segmentation-tracking}, and the project page is at \url{https://bellmake.github.io/NORTH/}. Complete supplementary tables, per-window and per-run scores and the scripts that recompute them are provided as Supplementary Data 1. Supplementary Videos 1–5 and Supplementary Data 1 are provided as ancillary files on the arXiv abstract page. The source videos, ground-truth annotations and per-frame outputs are not publicly deposited; they are available from the corresponding author on reasonable request, subject to institutional approval. Supplementary Videos 1–5 show short excerpts (12.1–15.4 s) of the analyzed recordings with the saved SAM3, NORTH and ground-truth masks drawn on the source frames. The source imagery was otherwise unretouched apart from resizing and MP4 encoding. Full source videos, ground-truth annotations and per-frame outputs are held as stated above. The tracking runs cannot be reproduced exactly because the benchmark code revision, chunk size and recovery budget were not fully recorded.

\textbf{AI-assisted preparation.} Throughout the preparation of this work (August–November 2026), the authors used OpenAI Codex and Anthropic Claude to draft and edit text (including manuscript sections and figure legends) and figure scripts; write, run and check analysis, statistics and figure code, including the exploratory analyses (known-N baseline, sensitivity analyses, fully matched frames and the mask-shape check); recompute stored metrics and compare code with source records; assemble figures; render the supplementary video overlays from saved masks (scripted; no generative imagery); build the project page; and inspect images, including the OpenAI Codex inspection of three source frames that defined the floor region in Figure 3b. The schematic illustrations in Figures 1a, 1b, 2d and 3g were generated with OpenAI image generation (Codex) and reviewed by the authors. AI image inspection is not human annotation. For ground-truth construction, the first author reported initial GPT-6 Astra Ultra edits of NORTH masks and labels in the Result Editor using tail marks, followed by human review of preceding/following readable tail-mark frames and ID correction (Methods). This GT-editing assistance is separate from the recorded Codex diagnostic image review. The authors checked the analyses, figures and text and take responsibility for them.

\textbf{Keywords.} NORTH; multi-object tracking; video instance segmentation; SAM3; training-free; laboratory mice; glass reflections; ground-truth annotation; HOTA; IDF1.

\hypertarget{references}{}
\pdfbookmark[0]{References}{references}
\section*{\raggedright References}
\begin{enumerate}[leftmargin=8mm,itemsep=3pt,parsep=0pt,label=\arabic*.]\raggedright
\item Romero-Ferrero, Francisco; Bergomi, Mattia G.; Hinz, Robert C.; et al. idtracker.ai: tracking all individuals in small or large collectives of unmarked animals. Nature Methods 16(2): 179-182 (2019). doi:\href{https://doi.org/10.1038/s41592-018-0295-5}{10.1038/s41592-018-0295-5}.

\item Walter, Tristan; Couzin, Iain D. TRex, a fast multi-animal tracking system with markerless identification, and 2D estimation of posture and visual fields. eLife 10: e64000 (2021). doi:\href{https://doi.org/10.7554/elife.64000}{10.7554/elife.64000}.

\item Lauer, Jessy; Zhou, Mu; Ye, Shaokai; et al. Multi-animal pose estimation, identification and tracking with DeepLabCut. Nature Methods 19(4): 496-504 (2022). doi:\href{https://doi.org/10.1038/s41592-022-01443-0}{10.1038/s41592-022-01443-0}.

\item Pereira, Talmo D.; Tabris, Nathaniel; Matsliah, Arie; et al. SLEAP: A deep learning system for multi-animal pose tracking. Nature Methods 19(4): 486-495 (2022). doi:\href{https://doi.org/10.1038/s41592-022-01426-1}{10.1038/s41592-022-01426-1}.

\item Azechi, Hirotsugu; Takahashi, Susumu. vmTracking enables highly accurate multi-animal pose tracking in crowded environments. PLOS Biology 23(2): e3003002 (2025). doi:\href{https://doi.org/10.1371/journal.pbio.3003002}{10.1371/journal.pbio.3003002}.

\item de Chaumont, Fabrice; Ey, Elodie; Torquet, Nicolas; et al. Real-time analysis of the behaviour of groups of mice via a depth-sensing camera and machine learning. Nature Biomedical Engineering 3(11): 930-942 (2019). doi:\href{https://doi.org/10.1038/s41551-019-0396-1}{10.1038/s41551-019-0396-1}.

\item Carion, Nicolas; Gustafson, Laura; Hu, Yuan-Ting; et al. SAM 3: Segment Anything with Concepts. arXiv:2511.16719 (2025). doi:\href{https://doi.org/10.48550/arXiv.2511.16719}{10.48550/arXiv.2511.16719}.

\item Meier, Jan F.; Lüddecke, Timo. Zero-Shot Multi-Animal Tracking in the Wild. arXiv:2511.02591v2 (2026). \href{https://arxiv.org/abs/2511.02591v2}{Version 2}.

\item Ravi, Nikhila; Gabeur, Valentin; Hu, Yuan-Ting; et al. SAM 2: Segment Anything in Images and Videos. International Conference on Learning Representations (ICLR), 2025. \href{https://openreview.net/pdf/7c41968163abe4e3700e3e3a15174a9d679fcd52.pdf}{Conference paper}.

\item Luiten, Jonathon; Ošep, Aljoša; Dendorfer, Patrick; et al. HOTA: A Higher Order Metric for Evaluating Multi-object Tracking. International Journal of Computer Vision 129: 548–578 (2021). doi:\href{https://doi.org/10.1007/s11263-020-01375-2}{10.1007/s11263-020-01375-2}.

\item Ristani, Ergys; Solera, Francesco; Zou, Roger S.; et al. Performance Measures and a Data Set for Multi-Target, Multi-Camera Tracking. Computer Vision – ECCV 2016 Workshops, Lecture Notes in Computer Science 9914: 17–35 (2016). doi:\href{https://doi.org/10.1007/978-3-319-48881-3_2}{10.1007/978-3-319-48881-3\_2}; \href{https://arxiv.org/abs/1609.01775}{arXiv:1609.01775}.

\item Luiten, Jonathon; Hoffhues, Arne. TrackEval: evaluation metrics for multi-object tracking. GitHub repository (2020). \href{https://github.com/JonathonLuiten/TrackEval/tree/12c8791b303e0a0b50f753af204249e622d0281a}{Pinned implementation}, revision 12c8791b303e0a0b50f753af204249e622d0281a.

\item Meta AI. SAM 3.1: Faster and More Accessible Real-Time Video Detection and Tracking With Multiplexing and Global Reasoning (27 March 2026). \href{https://ai.meta.com/blog/segment-anything-model-3/}{Official announcement}; \href{https://github.com/facebookresearch/sam3/blob/main/RELEASE_SAM3p1.md}{release record}.

\item Shen, Ruiqi; Liu, Chang; Ding, Henghui. SAM3-DMS: Decoupled Memory Selection for Multi-target Video Segmentation of SAM3. arXiv:2601.09699 (2026). doi:\href{https://doi.org/10.48550/arXiv.2601.09699}{10.48550/arXiv.2601.09699}.

\item Gao, Mingqi; Li, Sijie; Han, Jungong. Re-Prompting SAM 3 via Object Retrieval: 3rd of the 5th PVUW MOSE Track. arXiv:2603.23788 (2026). doi:\href{https://doi.org/10.48550/arXiv.2603.23788}{10.48550/arXiv.2603.23788}.

\item Wasmuht, Dante Francisco; Brookes, Otto; Schall, Maximillian; et al. The SA-FARI Dataset: Segment Anything in Footage of Animals for Recognition and Identification. Proceedings of the IEEE/CVF Conference on Computer Vision and Pattern Recognition (CVPR) (2026). arXiv:2511.15622 (2025). doi:\href{https://doi.org/10.48550/arXiv.2511.15622}{10.48550/arXiv.2511.15622}.

\item Ding, Henghui; Ying, Kaining; Liu, Chang; et al. MOSEv2: A More Challenging Dataset for Video Object Segmentation in Complex Scenes. arXiv:2508.05630 (2025). doi:\href{https://doi.org/10.48550/arXiv.2508.05630}{10.48550/arXiv.2508.05630}.

\item Ding, Henghui; Liu, Chang; He, Shuting; et al. MOSE: A New Dataset for Video Object Segmentation in Complex Scenes. arXiv:2302.01872 (2023). doi:\href{https://doi.org/10.48550/arXiv.2302.01872}{10.48550/arXiv.2302.01872}.

\item Liu, Chang; Ding, Henghui; Ying, Kaining; et al. LSVOS 2025 Challenge Report: Recent Advances in Complex Video Object Segmentation. arXiv:2510.11063 (2025). doi:\href{https://doi.org/10.48550/arXiv.2510.11063}{10.48550/arXiv.2510.11063}.

\item Zhang, Zhixiong; Ding, Shuangrui; Dong, Xiaoyi; et al. Advancing Complex Video Object Segmentation via Progressive Concept Construction. arXiv:2507.15852 (2025). doi:\href{https://doi.org/10.48550/arXiv.2507.15852}{10.48550/arXiv.2507.15852}.

\item Xie, Yujie; Zhang, Hongyang; Liu, Zhihui; et al. SAMSON: 3rd Place Solution of LSVOS 2025 VOS Challenge. arXiv:2509.17500 (2025). doi:\href{https://doi.org/10.48550/arXiv.2509.17500}{10.48550/arXiv.2509.17500}.

\item Lee, Jungyoon; Lim, Gyuil; Kim, Doeon; et al. Multi-Agent Target-Existence Verification and Learned Mask Geometry Refinement: Winning Report of the MeViS-Text Track at the 8th LSVOS Challenge 2026. arXiv:2608.11458 (2026). doi:\href{https://doi.org/10.48550/arXiv.2608.11458}{10.48550/arXiv.2608.11458}.

\item Ren, Tianhe; Liu, Shilong; Zeng, Ailing; et al. Grounded SAM: Assembling Open-World Models for Diverse Visual Tasks. arXiv:2401.14159 (2024). doi:\href{https://doi.org/10.48550/arXiv.2401.14159}{10.48550/arXiv.2401.14159}.

\item Cheng, Ho Kei; Oh, Seoung Wug; Price, Brian; et al. Tracking Anything with Decoupled Video Segmentation. arXiv:2309.03903 (2023). doi:\href{https://doi.org/10.48550/arXiv.2309.03903}{10.48550/arXiv.2309.03903}.

\item Yang, Cheng-Yen; Huang, Hsiang-Wei; Chai, Wenhao; et al. SAMURAI: Adapting Segment Anything Model for Zero-Shot Visual Tracking with Motion-Aware Memory. arXiv:2411.11922 (2024). doi:\href{https://doi.org/10.48550/arXiv.2411.11922}{10.48550/arXiv.2411.11922}.

\item Ding, Shuangrui; Qian, Rui; Dong, Xiaoyi; et al. SAM2Long: Enhancing SAM 2 for Long Video Segmentation with a Training-Free Memory Tree. Proceedings of the IEEE/CVF International Conference on Computer Vision (ICCV) (2025). arXiv:2410.16268 (2024). doi:\href{https://doi.org/10.48550/arXiv.2410.16268}{10.48550/arXiv.2410.16268}.

\item Jiang, Junjie; Wang, Zelin; Zhao, Manqi; et al. SAM2MOT: A Novel Paradigm of Multi-Object Tracking by Segmentation. arXiv:2504.04519 (2025). doi:\href{https://doi.org/10.48550/arXiv.2504.04519}{10.48550/arXiv.2504.04519}.

\item Mendonça, Diogo; Barros, Tiago; Premebida, Cristiano; et al. Seg2Track-SAM2: SAM2-based Multi-object Tracking and Segmentation. arXiv:2509.11772 (2025). doi:\href{https://doi.org/10.48550/arXiv.2509.11772}{10.48550/arXiv.2509.11772}.

\item Videnovic, Jovana; Lukežič, Alan; Kristan, Matej. A Distractor-Aware Memory for Visual Object Tracking with SAM2. Proceedings of the IEEE/CVF Conference on Computer Vision and Pattern Recognition (CVPR) (2025). arXiv:2411.17576 (2024). doi:\href{https://doi.org/10.48550/arXiv.2411.17576}{10.48550/arXiv.2411.17576}.

\item Li, Siyuan; Fischer, Tobias; Ke, Lei; et al. OVTrack: Open-Vocabulary Multiple Object Tracking. arXiv:2304.08408 (2023). doi:\href{https://doi.org/10.48550/arXiv.2304.08408}{10.48550/arXiv.2304.08408}.

\item Li, Siyuan; Ke, Lei; Danelljan, Martin; et al. Matching Anything by Segmenting Anything. Proceedings of the IEEE/CVF Conference on Computer Vision and Pattern Recognition (CVPR) (2024). arXiv:2406.04221 (2024). doi:\href{https://doi.org/10.48550/arXiv.2406.04221}{10.48550/arXiv.2406.04221}.

\item Rocky, Arash; Wu, Q. M. Jonathan. Towards Automatic Video Annotation with ASH: Zero-Shot Open-Vocabulary Multi-Object Tracking and Segmentation. arXiv:2610.01022 (2026). doi:\href{https://doi.org/10.48550/arXiv.2610.01022}{10.48550/arXiv.2610.01022}.

\item Wang, Zhiting; Zhou, Qiangong; Liu, Zongyang. Det-SAM2: Technical Report on the Self-Prompting Segmentation Framework Based on Segment Anything Model 2. arXiv:2411.18977 (2024). doi:\href{https://doi.org/10.48550/arXiv.2411.18977}{10.48550/arXiv.2411.18977}.

\item Sivakumar, Ssharvien Kumar; Frisch, Yannik; Ranem, Amin; et al. SASVi -- Segment Any Surgical Video. arXiv:2502.09653 (2025). doi:\href{https://doi.org/10.48550/arXiv.2502.09653}{10.48550/arXiv.2502.09653}.

\item Lee, Jin; Bae, Ji-Hun; Vu, Dang Thanh; et al. Prompt Self-Correction for SAM2 Zero-Shot Video Object Segmentation. Electronics 14(18): 3602 (2025). doi:\href{https://doi.org/10.3390/electronics14183602}{10.3390/electronics14183602}.

\item Yang, Chen; Cleland, Thomas A. Annolid: Annotate, Segment, and Track Anything You Need. arXiv:2403.18690 (2024). doi:\href{https://doi.org/10.48550/arXiv.2403.18690}{10.48550/arXiv.2403.18690}.

\item Wang, Zilin; Yu, Stella X. Vision Harnessing Agent for Open Ad-hoc Segmentation. arXiv:2605.19410 (2026). doi:\href{https://doi.org/10.48550/arXiv.2605.19410}{10.48550/arXiv.2605.19410}.

\item Lu, Jianglin; Wang, Hailing; Ma, Xu; et al. MUSE: A Unified Agentic Harness for MLLMs. arXiv:2606.03005 (2026). doi:\href{https://doi.org/10.48550/arXiv.2606.03005}{10.48550/arXiv.2606.03005}.

\item Lee, Yoonho; Nair, Roshen; Zhang, Qizheng; et al. Meta-Harness: End-to-End Optimization of Model Harnesses. arXiv:2603.28052 (2026). doi:\href{https://doi.org/10.48550/arXiv.2603.28052}{10.48550/arXiv.2603.28052}.

\item Yang, John; Jimenez, Carlos E.; Wettig, Alexander; et al. SWE-agent: Agent-Computer Interfaces Enable Automated Software Engineering. arXiv:2405.15793 (2024). doi:\href{https://doi.org/10.48550/arXiv.2405.15793}{10.48550/arXiv.2405.15793}.

\item Tripathy, Animesh; Krishnan, Aswanth. Iterative Visual Thinking and the Self-Correction Mirage in VLM Grounding. arXiv:2606.13156 (2026). doi:\href{https://doi.org/10.48550/arXiv.2606.13156}{10.48550/arXiv.2606.13156}.

\item Dolokov, Alexander; Andresen, Niek; Hohlbaum, Katharina; et al. Upper Bound Tracker: A Multi-Animal Tracking Solution for Closed Laboratory Settings. Proceedings of the 18th International Joint Conference on Computer Vision, Imaging and Computer Graphics Theory and Applications (VISAPP 2023): 945–952 (2023). doi:\href{https://doi.org/10.5220/0011609500003417}{10.5220/0011609500003417}.

\item Tang, Cheng; Zhou, Yang; Zhao, Shuaizhu; et al. Segmentation tracking and clustering system enables accurate multi-animal tracking of social behaviors. Patterns 5(11): 101057 (2024). doi:\href{https://doi.org/10.1016/j.patter.2024.101057}{10.1016/j.patter.2024.101057}.

\item Kaul, Gaurav; McDevitt, Jonathan; Johnson, Justin; et al. DAMM for the detection and tracking of multiple animals within complex social and environmental settings. Scientific Reports 14(1): 21366 (2024). doi:\href{https://doi.org/10.1038/s41598-024-72367-2}{10.1038/s41598-024-72367-2}.

\item Mededovic, Emil; Laurentius, Valdy; Wu, Yuli; et al. No Free Lunch in Annotation either: An objective evaluation of foundation models for streamlining annotation in animal tracking. arXiv:2502.03907 (2025). doi:\href{https://doi.org/10.48550/arXiv.2502.03907}{10.48550/arXiv.2502.03907}.

\item Fazzari, Edoardo; Romano, Donato; Falchi, Fabrizio; et al. Animal Behavior Analysis Methods Using Deep Learning: A Survey. arXiv:2405.14002 (2024). doi:\href{https://doi.org/10.48550/arXiv.2405.14002}{10.48550/arXiv.2405.14002}.

\item Yang, Haiyu; Hostens, Miel. Lightweight Distillation of SAM 3 and DINOv3 for Edge-Deployable Individual-Level Livestock Monitoring and Longitudinal Visual Analytics. arXiv:2604.27128 (2026). doi:\href{https://doi.org/10.48550/arXiv.2604.27128}{10.48550/arXiv.2604.27128}.

\item Wang, Shuyu; Quine, Kara; Jordan, Audrey; et al. Identity-stable multi-animal tracking using bidirectional segmentation with object-level memory. bioRxiv (2025), preprint. doi:\href{https://doi.org/10.1101/2025.09.22.677949}{10.1101/2025.09.22.677949}.

\item Hamann, Friedhelm; Li, Hanxiong; Mieske, Paul; et al. MouseSIS: A Frames-and-Events Dataset for Space-Time Instance Segmentation of Mice. arXiv:2409.03358 (2024). doi:\href{https://doi.org/10.48550/arXiv.2409.03358}{10.48550/arXiv.2409.03358}.

\item Sun, Jennifer J.; Marks, Markus; Ulmer, Andrew; et al. MABe22: A Multi-Species Multi-Task Benchmark for Learned Representations of Behavior. arXiv:2207.10553 (2022). doi:\href{https://doi.org/10.48550/arXiv.2207.10553}{10.48550/arXiv.2207.10553}.

\item Sun, Peize; Cao, Jinkun; Jiang, Yi; et al. DanceTrack: Multi-Object Tracking in Uniform Appearance and Diverse Motion. arXiv:2111.14690 (2021). doi:\href{https://doi.org/10.48550/arXiv.2111.14690}{10.48550/arXiv.2111.14690}.

\item Li, Weiran; Liu, Yeqiang; Guo, Qiannan; et al. When Trackers Date Fish: A Benchmark and Framework for Underwater Multiple Fish Tracking. arXiv:2507.06400 (2025). doi:\href{https://doi.org/10.48550/arXiv.2507.06400}{10.48550/arXiv.2507.06400}.

\item Biderman, Stella; Schoelkopf, Hailey; Sutawika, Lintang; et al. Lessons from the Trenches on Reproducible Evaluation of Language Models. arXiv:2405.14782 (2024). doi:\href{https://doi.org/10.48550/arXiv.2405.14782}{10.48550/arXiv.2405.14782}.

\end{enumerate}

\clearpage\fancyhead[R]{\sffamily\small Supplementary information}
\hypertarget{supplementary-information}{}
\pdfbookmark[0]{Supplementary information}{supplementary-information}
\section*{\raggedright Supplementary information}
The material is organized from the training-free harness design to its supporting evidence. \hyperlink{supplementary-system-methods}{System methods (SM1–SM8)} explain model orchestration, record processing, resource management and editing. \hyperlink{supplementary-evidence-and-scoring-details}{Evidence and scoring details} then document the provenance of stage demonstrations and fixed-ID naming exceptions. The \hyperlink{supplementary-figures-and-legends}{figure collection} presents Supplementary Figures S1–S19, the \hyperlink{supplementary-videos}{supplementary videos} show the saved masks through time, and the \hyperlink{supplementary-tables}{table collection} gathers Supplementary Tables S1–S16 in numerical order. The benchmark's evaluation metrics and statistical procedures are defined in the main Methods.

\hypertarget{supplementary-system-methods}{}
\pdfbookmark[1]{Supplementary system methods}{supplementary-system-methods}
\section*{\raggedright Supplementary system methods}
SM1–SM8, Supplementary Tables S15 and S16, and the current-source schematics in Supplementary Figures S10–S14 and S16–S19 cover application architecture, multi-GPU execution, postprocessing, recovery, Result Editor, exports, chunk/session identity and implementation provenance; they describe the current application. The source schematics in Supplementary Figures S12 and S13 include explicitly historical examples (Methods; Supplementary Table S9).

This supplement describes the application implementation at source revision \texttt{d0e55705\allowbreak{}e73ada3e\allowbreak{}d3ece6a9\allowbreak{}29634644\allowbreak{}5c293549}. It extends the mechanism overview in Supplementary Figures S1 and S15 with the execution contracts, recovery decisions, resource management and interactive tools in Supplementary Figures S10–S14 and S16–S19. The historical SAM3, NORTH-Core and NORTH comparisons in the main manuscript retain their original outputs and definitions. The current application is not a selectable reconstruction of those three historical revisions, and the implementation defaults below must not be substituted for unrecorded benchmark settings. Supplementary Tables S9 and S10 retain the experiment-specific provenance and its limits.

Current postprocessing settings and execution/editor resource contracts are collected in \hyperlink{supplementary-table-s15-current-postprocessing-gates-and-selected-constants}{Supplementary Table S15} and \hyperlink{supplementary-table-s16-current-execution-and-editor-resource-contracts}{Supplementary Table S16} in the table collection below.

The description follows the application inference path and its reachable processing, scheduling, editor and export modules. The frozen SAM3 components are distinguished from application-level processing. Source file names and hashes are provided in Supplementary Data 1 (Supplementary Table S10). Source inspection establishes implemented behavior; the accompanying CPU and mocked-interface checks establish bounded software contracts. Neither establishes a new segmentation benchmark or biological identity validation. Historical images in the figure collection retain their original stage records and provenance.

\hypertarget{sm1-training-free-vision-harness-layers-and-state-lifetimes}{}
\pdfbookmark[2]{SM1. Training-free vision harness: layers and state lifetimes}{sm1-training-free-vision-harness-layers-and-state-lifetimes}
\subsection*{\raggedright SM1. Training-free vision harness: layers and state lifetimes}
NORTH (Near-identical Object mask Recovery and Tracking Harness) is the complete system combining a pretrained, frozen SAM3 video predictor with a training-free vision harness. Its harness controls input preparation, prompts, view-dependent filtering, cross-chunk association, record-based identity processing and output tools. The bundled model combines visual and text representations, a geometry-prompt encoder, a fusion transformer, a segmentation head and memory-based tracking. Detector–tracker association and reconditioning are internal SAM3 operations. They are distinct from the geometric association and recovery rules implemented by NORTH. The application loads pretrained weights in evaluation mode and introduces no training loop or learned re-identification model.

Here, training-free means no task-specific training, fine-tuning or online model-weight updates. Prompts, per-session memory and application records can change during inference while the pretrained parameters remain fixed. NORTH still uses explicit count/view settings and processing thresholds. In the reported automated comparison, ground-truth annotations are used for scoring, not predictor training or inference.

The service uses the single-device \texttt{Sam3VideoPredictor}, with a single-process rank configuration. It does not call the upstream multi-GPU predictor wrapper to distribute one video across devices. A predictor holds reusable model weights, while each video session holds its own decoded input and tracking state. The main segmentation run reuses one predictor across chunks and semantic prompts, starts fresh session state for each chunk/prompt pair, and closes the session after that pair completes. Main-predictor references are released before the separate recovery predictors are initialized. Normal-path session closure is explicit; the automatic-run outer exception handler performs resource cleanup without guaranteeing an explicit close for every interrupted session.

Three kinds of state should therefore be distinguished: model weights, per-session propagation state, and whole-video application records. F2/F2b use new predictor lifecycles to revisit selected source intervals. CPU stages operate on records without running SAM3 again. Result Editor repairs form a separate, user-directed inference path. The Editor and batch scheduling layers do not themselves define experimental conditions.

Supplementary Figure S19 maps these responsibilities to their implementation layers. Upstream SAM3 supplies the pretrained model and its internal detection, segmentation and tracking operations. NORTH's harness supplies inference orchestration and record-processing rules, using generic geometric operations such as overlap matching and assignment. This map attributes implementation responsibilities, not the invention of those underlying algorithms. Optional tools and ground-truth-based scoring have distinct roles; ground-truth masks and scores do not update the frozen model. The historical NORTH-Core/NORTH condition boundary remains documented in Supplementary Figure S1 and Supplementary Table S9 rather than being inferred from this current-code map.

\hypertarget{sm2-input-contract-counting-and-chunk-boundaries}{}
\pdfbookmark[2]{SM2. Input contract, counting and chunk boundaries}{sm2-input-contract-counting-and-chunk-boundaries}
\subsection*{\raggedright SM2. Input contract, counting and chunk boundaries}
A fixed-count contract requires \textbf{Closed Space}, exactly one semantic prompt and a resolved positive integer count \texttt{N}. The default maximum accepted hard count is 64, configurable through \texttt{SAM3\_\allowbreak{}MAX\_\allowbreak{}HARD\_\allowbreak{}OBJECT\_\allowbreak{}COUNT}. An explicitly requested automatic count must resolve before fixed-count processing begins. An unresolved Closed Space request returns an error; it does not silently become count-free. In open mode, a number in the prompt does not impose the hard-count tail of the pipeline.

The fixed-count route is: chunk inference and applicable Side filtering; overlap stitching; prompt-aware record deduplication; sequential label initialization; frame-ordered matching; persistence; F2; F2b; offline splitting/connection; F3; F4; and F5. Optional user corrections follow. Open/count-free processing bypasses the fixed-count tail and retains model numerical labels apart from cross-chunk namespace reconciliation. Side processing with Glass Wall enabled can still filter masks in open mode. Thus, neither open mode nor a disabled hard count means that every wrapper operation is absent.

The production caller defaults to 500-frame chunks locally and 2,500 frames when \texttt{SPACE\_\allowbreak{}ID} identifies a Spaces runtime. Top View caps the initial choice at 500; \texttt{SAM3\_\allowbreak{}CHUNK\_\allowbreak{}SIZE} can subsequently override it. The default overlap is 90 frames. A video fitting in one chunk is passed through without transcoding. Longer videos are decoded sequentially and written into \texttt{mp4v} chunks, so multi-chunk processing does not promise pixel identity to the original compressed input.

Side View enables a boundary-placement heuristic by default. Around each nominal next start, it examines candidate frames every five frames, up to \texttt{min(150, chunk\_\allowbreak{}size/\allowbreak{}8)} earlier and \texttt{min(45, overlap/\allowbreak{}2)} later. A 21-frame median background, grayscale difference threshold 25, 5 × 5 opening and connected-component area threshold \texttt{max(400, 0.\allowbreak{}0004 × width × height)} estimate foreground clumping. The largest component divided by total retained foreground is minimized, and the start moves only when the score improves by at least 0.12. Top disables this heuristic by default. This is a geometric boundary heuristic, not a demonstrated gain in the manuscript benchmark. A shifted start changes actual overlap, whereas the configured tail retention still uses the nominal overlap setting.

At each chunk boundary, same-source-frame masks provide overlap evidence (Supplementary Figure S14). Pairs with mask IoU at least 0.5 contribute to a summed score, followed by greedy, one-to-one assignment in descending score order. Application labels and raw model lineage have separate mappings. Unmatched local numbers that collide with earlier numbers receive fresh global IDs. After assembly, later rows replace earlier rows with the same \texttt{(prompt, frame\_\allowbreak{}index, object\_\allowbreak{}id)} key. This removes duplicate overlap records; it does not prove biological identity or resolve two different IDs assigned to the same animal. The 500-frame, 90-frame-overlap timeline in Supplementary Figure S14 illustrates unshifted starts; it is not a reconstructed benchmark trace. Chunk and prompt boundaries reset session state while predictor weights remain fixed.

\hypertarget{sm3-view-dependent-filtering-and-frame-ordered-association}{}
\pdfbookmark[2]{SM3. View-dependent filtering and frame-ordered association}{sm3-view-dependent-filtering-and-frame-ordered-association}
\subsection*{\raggedright SM3. View-dependent filtering and frame-ordered association}
\hypertarget{sm31-side-mask-filtering}{}
\pdfbookmark[3]{SM3.1. Side mask filtering}{sm31-side-mask-filtering}
\subsubsection*{\raggedright SM3.1. Side mask filtering}
The Side wrapper runs for Side View when Glass Wall is enabled or a hard count is available. It measures grayscale mean and standard deviation over each emitted mask and applies the ordered rules summarized in Supplementary Table S15. Top bypasses this wrapper. Some Side rules use absolute pixel and grayscale thresholds; they are not resolution-invariant definitions of a mouse or a reflection.

Before removal, the wrapper can recover a missing established ID from a nearby new mask or exchange an apparent ID takeover. Established IDs are registered as visible masks are encountered until the expected roster is filled. A declared three-frame threshold is not used by the current registration code. Protection is rule-specific: established or recovered labels can be spared by selected size and pairwise rules, while nonmaximum suppression, glass-related tests and the final count cap can still remove them.

A relative reflection candidate is dim and low-texture relative to the current retained maxima, vertically elongated, and close to a side edge. A separate scarcity guard protects measured, sufficiently bright masks when no more than \texttt{N} positive-area masks remain and the reflection predicate fails. This guard applies to relative-size, edge and floating tests. It does not bypass the whole filtering sequence. The photometric glass score has leaky temporal memory keyed by the original emitted label; decrementing rather than resetting its score means it should not be described as a requirement for two consecutive suspicious source frames.

\hypertarget{sm32-matching-and-persistence}{}
\pdfbookmark[3]{SM3.2. Matching and persistence}{sm32-matching-and-persistence}
\subsubsection*{\raggedright SM3.2. Matching and persistence}
The identity matcher processes complete-video records in frame order, separately per prompt, using recent position history and bounded velocity prediction. Here, frame-ordered association is not live video streaming. Side uses a 0.15-s recent window and Top 0.3 s; older history can extend to five seconds. Nearby incoming label matches receive priority. Geometric gates reject implausible displacements, and the second matching phase defers ambiguous assignments in clustered detections. Side additionally rejects the more displaced assignment when it reverses expected horizontal order. Deferral is not a guarantee that the original incoming ID survives: the caller subsequently recycles unused labels.

Top includes a separate small-debris guard before history updates. It uses historical maximum body areas and aspect ratios, rather than the Side brightness/reflection rules. Persistence then seeks the first observed frame containing at least \texttt{N} unique IDs. That starting set can include more than \texttt{N} rows and does not require \texttt{N} valid contours. A new ID may reconnect to a recently missing expected label under distance and time limits. If an expected ID remains missing for up to three seconds, persistence may emit a record with copied position/bounding box, empty contours and \texttt{\_\allowbreak{}ghost=True}. Such a record is an identity placeholder, not a recovered mask. The routine visits frames already represented by records and does not invent source frames absent from the entire record stream.

\hypertarget{sm4-conditional-sam3-re-entry-f2-and-f2b}{}
\pdfbookmark[2]{SM4. Conditional SAM3 re-entry: F2 and F2b}{sm4-conditional-sam3-re-entry-f2-and-f2b}
\subsection*{\raggedright SM4. Conditional SAM3 re-entry: F2 and F2b}
\hypertarget{sm41-endpoint-backfill-and-extension-f2}{}
\pdfbookmark[3]{SM4.1. Endpoint backfill and extension (F2)}{sm41-endpoint-backfill-and-extension-f2}
\subsubsection*{\raggedright SM4.1. Endpoint backfill and extension (F2)}
F2 plans jobs from each label's first and last observed records. A start more than five frames after the earliest record creates a backward job; an end more than ten frames before the latest record creates a forward job. Backward jobs are scheduled first. The seed consists of the text prompt and a normalized positive bounding box. The recovered model label is selected near the seed center, with nearest-center fallback if that internal label disappears during propagation.

Emission is conditional. A displacement above 130 pixels stops a job. Six consecutive missing masks stop it. Near another track, the candidate is withheld while propagation continues, allowing a later separation. The job stops after 46 close-mask observations without an intervening separated mask; no-mask outputs do not reset this close counter. Frames already containing the target ID are skipped, including existing contour-free rows. Side/Glass recovery also applies absolute photometric rejection. Accepted rows carry external contours, area and \texttt{\_\allowbreak{}backfilled=True}, with no inherited raw lineage. F2 adds records without performing biological identity recognition.

One decoded chunk is cached at a time, and the first containing chunk is selected for a job. An endpoint job does not automatically propagate across every chunk in a longer video. The shared recovery deadline is checked cooperatively between operations; it cannot interrupt an already running model operation. Completed additions can survive ordinary per-job stops, while a fatal stage failure before return can prevent the caller from receiving collected additions.

\hypertarget{sm42-merge-and-gap-recovery-f2b}{}
\pdfbookmark[3]{SM4.2. Merge and gap recovery (F2b)}{sm42-merge-and-gap-recovery-f2b}
\subsubsection*{\raggedright SM4.2. Merge and gap recovery (F2b)}
F2b first estimates each sufficiently observed label's typical body area: at least 30 masks of area at least 5,000 pixels are required. It looks for an enlarged partner (\texttt{≥1.\allowbreak{}55 ×} typical area) coinciding with a diminished or missing target (\texttt{<0.\allowbreak{}25 ×} its typical area) across at least four observed record frames. A clean recent target box must be spatially compatible with the enlarged partner. Plain gaps are also considered. Merge and gap candidates compete by duration, with at most 12 retained windows.

The current planner can suppress a plain gap when distinct, substantial other bodies already fill the count contract. Its tests account for overlapping boxes and oversized masks. Side/Glass disables this count-full pruning because reflection-like rows can falsely occupy the roster. These geometric body-count checks do not establish an independently observed animal count.

When a clean pre-window seed exists, the window is attempted forward. Zero additions, including cases with no usable pre-window seed, permit a backward attempt from a clean post-window seed. Still-missing Top plain gaps of at least 30 frames may receive text-only probes: at most four reseed rounds with at most four candidate frames per round. A probe requires at least \texttt{N−1} substantial other rows and exactly one sufficiently large, unclaimed model detection. Side does not use this text-only branch.

Recovery and carving are separate decisions. A recovered mask must be sufficiently large, spatially continuous and not duplicate another substantial mask. If it overlaps an oversized partner, the partner may be carved only when the remaining support exceeds a minimum fraction of its typical area. A recovered target can therefore be accepted without any accepted carve. Existing target rows may be modified in place; new ones append. The accepted-operation count is not necessarily a count of unique final detections, because later stages can remove them.

F2 and F2b share an absolute recovery deadline. The single-worker default is 900 s, with 37.5\% initially allocated to F2; parallel defaults vary with configured dispatcher width (Supplementary Table S16), not RAM-admitted occupancy. F2b also limits counted prompt/probe attempts to 40 and caches only one decoded chunk at a time. These are cooperative resource limits, not accuracy criteria or a guarantee of complete recovery. Exception handling and session cleanup do not make in-place record processing transactional.

\hypertarget{sm5-cpu-record-processing-after-recovery}{}
\pdfbookmark[2]{SM5. CPU record processing after recovery}{sm5-cpu-record-processing-after-recovery}
\subsection*{\raggedright SM5. CPU record processing after recovery}
\hypertarget{sm51-offline-split-and-connection}{}
\pdfbookmark[3]{SM5.1. Offline split and connection}{sm51-offline-split-and-connection}
\subsubsection*{\raggedright SM5.1. Offline split and connection}
The offline step groups records by prompt, detects sustained centroid jumps and splits affected label tails. A split requires at least eight records, prediction from up to three preceding records, a residual exceeding \texttt{max(1.\allowbreak{}5 × body scale, 300 px)}, and persistence of the displacement over the following observations. Candidate nonoverlapping tracklets can reconnect when their endpoint gap is at most 1.5 s and the extrapolated distance is bounded. Connection stops when the target number of labels is reached. These operations change record labels; they generate neither missing rows nor missing masks. The implementation accepts a view argument but does not use it to change these decisions.

\hypertarget{sm52-fixed-roster-consolidation-and-raw-lineage-f3}{}
\pdfbookmark[3]{SM5.2. Fixed-roster consolidation and raw lineage (F3)}{sm52-fixed-roster-consolidation-and-raw-lineage-f3}
\subsubsection*{\raggedright SM5.2. Fixed-roster consolidation and raw lineage (F3)}
F3 finds the earliest seed frame with exactly \texttt{N} non-ghost, position-bearing rows, sufficient pairwise separation and no excessively large area. Contour validity is not itself a seed requirement. If no seed exists, that prompt passes through unchanged. Seed labels initialize \texttt{N} state slots, followed by separate forward and backward assignment passes. Hungarian assignment combines motion, area ratio and image footpoint difference. The default footpoint weight is active in both views; the function has no Top-specific bypass.

When raw model lineage is available, a segment scheduler provides persistent ownership hints. It uses temporal segments with sufficient observations and endpoint geometry, and can override ordinary motion/area costs with lineage-specific constraints. This lineage is neither a painted-tail label nor an independent identity measurement. Orphan observations can trigger state reacquisition after repeated spatial evidence and cooldown checks. Reacquisition moves tracking state; it does not itself draw a mask or guarantee an emitted row on that frame.

F3 relabels assigned records and drops unassigned records. Consequently, \texttt{N} state slots do not imply \texttt{N} valid output masks, and a real body recovered by F2b can be removed afterward. The preserved s06 example in Supplementary Figure S12 illustrates this distinction. The audited raw-segment endpoint helper also negates the outgoing velocity after processing descending samples; a monotonic positive-x synthetic sequence yields a negative outgoing x velocity. This implementation limitation affects the interpretation of motion-based scheduling and is not a measured animal-level error rate.

\hypertarget{sm53-pairwise-label-repair-f4}{}
\pdfbookmark[3]{SM5.3. Pairwise label repair (F4)}{sm53-pairwise-label-repair-f4}
\subsubsection*{\raggedright SM5.3. Pairwise label repair (F4)}
F4 rasterizes contours at one-quarter resolution per axis and examines continuity between earlier anchors and current masks. Symmetric evidence favors cross-label overlap over same-label overlap. An asymmetric branch can detect a substantial mask takeover when one label collapses. Unconfirmed proposals are rolled back or suppressed; returning label support closes a bounded excursion, while sufficiently sustained evidence can commit a longer exchange. A separate rebirth check considers post-gap positions and extrapolated trajectories.

Accepted operations are ordered, half-open pairwise label transpositions, possibly extending to the last recorded frame. They apply to all affected rows, including contour-free records. The function returns updated records and operation events; geometry is preserved. A cropped-mask cache limits retained raster pixels to 32 MiB and re-rasterizes evicted source contours when needed; source contours and the record timeline still span the full video. This is bounded mask caching, not a whole-process memory cap.

F4 has no tail-mark input and therefore does not independently verify biological identity. The s02 f1606 example supports one animal's initial-label restoration by Codex assistant image inspection of its visible tail bands and adjacent overlay-free source frames; this is not human verification. It does not establish the reciprocal partner's trajectory or an independent-human agreement rate. The separate s06 exchange examples remain computational label-change examples without biological adjudication.

\hypertarget{sm54-short-contour-bridging-f5}{}
\pdfbookmark[3]{SM5.4. Short contour bridging (F5)}{sm54-short-contour-bridging-f5}
\subsubsection*{\raggedright SM5.4. Short contour bridging (F5)}
F5 considers adjacent valid same-ID endpoint masks. If their quarter-scale IoU is at least 0.5 and at most five intervening entries occur in the per-prompt union of observed record frames, it copies the pre-gap geometry into those entries. The gap limit counts \textbf{record-frame slots}, not numeric source-frame distance. For example, if all records exist only at source frames 0, 50 and 100, frame 50 is one intervening slot. The routine does not create frames absent from the global record stream.

This is contour copying, not interpolation or renewed segmentation. Existing placeholders may retain their \texttt{\_\allowbreak{}ghost} metadata after receiving geometry, so mask validity must be assessed from contours rather than that flag alone. Raw model lineage is removed from bridged rows, while other endpoint metadata may remain. The historical f322 diagnostic in Supplementary Figure S13 shows a contour copied from f321 with endpoint IoU 0.612; it is a separate 30-s diagnostic, not one of the benchmark outputs.

\hypertarget{sm6-multi-video-scheduling-and-resource-isolation}{}
\pdfbookmark[2]{SM6. Multi-video scheduling and resource isolation}{sm6-multi-video-scheduling-and-resource-isolation}
\subsection*{\raggedright SM6. Multi-video scheduling and resource isolation}
Batch processing distributes independent complete-video jobs over available GPUs (Supplementary Figure S17). It is neither distributed training nor multi-GPU partitioning of one video's model state. The dispatcher uses the parallel route for multiple videos when more than one effective GPU is available outside ZeroGPU; otherwise processing is sequential. Capacity is at most eight, further constrained by job count, CPU feasibility and available host/cgroup RAM.

In the parallel route, each video has a separate spawned, non-daemon GPU worker. The parent's logical GPU index resolves to the inherited \texttt{CUDA\_\allowbreak{}VISIBLE\_\allowbreak{}DEVICES} token, including UUID/MIG tokens. That token is set before child bootstrap; inside the child the sole device is named \texttt{cuda:0}. The parent restores its environment after spawning. This local device name is therefore compatible with different workers using different physical devices.

The scheduler admits strict waves. Initial jobs are launched before collecting progress events, and a subsequent wave waits until every job in the current wave completes or fails and all GPU, CPU-overlay and reserved-lane states drain. An idle lane is not immediately refilled from the next wave. After a video's GPU process exits and is joined, a separate CUDA-hidden CPU process renders overlays. Other lanes in the same wave can continue at different stages. The dispatcher retains the lane reservation through overlay completion.

Workers use token-keyed advisory filesystem leases. The GPU phase acquires a lease, and CPU overlay later reacquires it; this is not an uninterrupted operating-system lock across the transition. The lock coordinates cooperating processes that use the same token representation and lease directory. Different aliases for the same physical device and external non-cooperating processes are outside this guarantee.

Worker CPU sets partition the currently allowed affinity set after a supervisor reserve. Each worker applies and verifies its assigned affinity. The parent itself is not pinned to the reserved CPUs. Torch, OpenCV, overlay drawing and FFmpeg have distinct thread ceilings. Admission uses a configurable 80-GiB-per-job RAM token and a host/cgroup reserve (Supplementary Table S16). These are conservative planning quantities, not measured memory use or hard per-process memory limits. CPU-overlay drawing also bounds outstanding frames according to frame size, affinity and available memory.

Inputs are staged into validated batch/job directories with separate temporary, output and log paths. Optional private runtime copies contain application code/assets while checkpoints remain resolved through the source project/cache. Progress, completion and errors reach the parent through an event queue. Available results accumulate in completion order. Segmentation failure does not trigger automatic retry or exact-frame checkpoint resume; overlay failure preserves available CSV, raw video and timing artifacts for download. “Recover Last Result” locates saved outputs and may rerender an overlay; it does not recover a suspended predictor session. No throughput or parallel speedup is inferred from this architecture.

\hypertarget{sm7-result-editor-correction-revision-history-and-backup}{}
\pdfbookmark[2]{SM7. Result Editor: correction, revision history and backup}{sm7-result-editor-correction-revision-history-and-backup}
\subsection*{\raggedright SM7. Result Editor: correction, revision history and backup}
The Editor opens a clean source video and matching contour records from CSV, JSON or a one-video ZIP (Supplementary Figure S10). It checks record geometry, duplicate identities, dimensions and frame/time consistency; paired CSV/JSON representations must agree. A frame-mapping CSV or burned-in overlay cannot substitute for contour data. Supported JSON metadata and extra typed fields can be retained through export.

All edit intervals are half-open \texttt{[start, end)}, with frame membership determined from \texttt{frame\_\allowbreak{}index/\allowbreak{}fps}. CPU operations swap, reassign or remove IDs within a semantic-prompt scope. A polygon split transfers existing source-mask pixels on one frame to a target mask, retains existing target support and requires a nonempty source remainder. These operations do not infer unseen boundaries.

Model-assisted repair accepts 1–16 positive points on a seed frame. Long intervals use sessions of at most 500 frames and a one-frame overlap, handing an actual boundary mask to the next session. Missing boundary support aborts the edit rather than silently continuing an unrelated track. Add requires a new target ID; Fill preserves frames already containing its mask; Extend unions support; Replace removes the selected target's interval rows before merging accepted replacements, including interval frames with no replacement. Single-frame auto-fill adds only pixels unoccupied by existing objects. All incoming rows are validated before a new project revision is accepted.

The Editor serializes predictor use with a process lock and a GPU lease, closes inference sessions, and parks reusable model weights on CPU between repairs. Failure can evict that cache. Accepted revisions use copy-on-write row/frame structures, retain up to 20 prior revisions for undo, clear redo on new commits and record edit events. Rejected edits retain the previously accepted session. Background CSV backup normally runs within a 60-s scheduling interval, writing a temporary file, synchronizing it and atomically replacing the saved file. Explicit save flushes the requested accepted revision without rerunning SAM3.

Optional tail-mark correction is a distinct application feature: it samples clean source pixels, requires repeated confident anchors, rejects collisions and applies supported per-frame ID permutations without changing mask geometry. It is not the manuscript's fixed whole-run evaluation remap, independent human annotation, or a documented benchmark input. The existing manual Add Object path is likewise user-directed. Neither interactive mechanism is counted as automated NORTH performance. The real f80 capture in Supplementary Figure S10 shows selection before repair; no repair or ground-truth replacement was executed for that screenshot.

\hypertarget{sm8-record-semantics-outputs-and-reproducibility}{}
\pdfbookmark[2]{SM8. Record semantics, outputs and reproducibility}{sm8-record-semantics-outputs-and-reproducibility}
\subsection*{\raggedright SM8. Record semantics, outputs and reproducibility}
Model object numbers, globally stitched raw lineage, mutable stage labels, consolidated output slots and the fixed tail-mark naming used for evaluation are different namespaces. Their numerical equality is not evidence that they name the same animal. CSV records preserve prompt, frame/time, current label, chunk, center, bounding box and contours (Supplementary Figure S18). \texttt{\_\allowbreak{}sam3\_\allowbreak{}raw\_\allowbreak{}id} is an optional diagnostic column. Internal area, photometry, velocities, \texttt{\_\allowbreak{}ghost}, \texttt{\_\allowbreak{}backfilled} and stage events are not normal automatic CSV fields. A final CSV alone cannot determine which stage caused a missing mask.

Native main-stage boxes use inclusive extrema and widths/heights with \texttt{+1}, whereas recovery widths/heights use coordinate differences. Contours and extrema should therefore be used when comparing stage geometry. External contour extraction does not preserve interior holes. A valid contour, a contour-free placeholder and a wholly absent row must remain distinct in downstream analysis. Neither a placeholder nor a missing row proves biological absence.

CPU overlay/trail renderers consume source pixels and saved records; they do not create model masks. The Editor's default export is CSV. Optional full export writes result JSON, separate edit history, a CPU-rendered MP4 and a ZIP from one accepted revision, then publishes download paths. JSON preserves supported metadata and can include rendering palette information; edit history can retain palette information as well. A clean video remains necessary for subsequent mask editing.

The retained stage photographs illustrate mechanisms, not isolated causal effects in the 96 benchmark runs. F2/F2b pictures come from separate instrumented runs; F3/F4 examples use documented CPU replays; F5 is a separate short diagnostic. Current F3/offline/raw-segment source matches the preserved replay source, whereas current F2/F2b/F4/F5 and the application caller differ. Changed hashes do not imply that every decision differs, but prevent describing all old examples as executions of the current full system. There are no recorded isolated captures for every filtering/matching/persistence branch, accepted F2b carve or Top text-only probe, and no such observations are manufactured here. Source-backed schematics show those implemented branches without claiming observed benefit.

\clearpage
\hypertarget{supplementary-evidence-and-scoring-details}{}
\pdfbookmark[1]{Supplementary evidence and scoring details}{supplementary-evidence-and-scoring-details}
\section*{\raggedright Supplementary evidence and scoring details}
This section documents how the stage illustrations were obtained and which fixed-ID naming exceptions affect the interpretation of scored outputs. It complements the system description; the instrumented demonstrations do not replace the benchmark evaluation.

The evidence scopes are distinct. Supplementary Figure S2 shows the analysis-window layout. Supplementary Figures S3–S9 report ground-truth-based results, measured benchmark output examples and galleries. Supplementary Figures S1 and S15 include historical instrumented-run, CPU-replay or diagnostic examples. Supplementary Figures S12 and S13 are current-source schematics whose examples are historical. Supplementary Figures S10, S11, S14 and S16–S19 explain the audited current implementation, with an actual current-Editor capture in Supplementary Figure S10. The historical prompt-UI excerpt in Supplementary Figure S1c has no established UI revision and is not the current interface.

\hypertarget{stage-evidence-provenance-and-cpu-replay}{}
\pdfbookmark[2]{Stage-evidence provenance and CPU replay}{stage-evidence-provenance-and-cpu-replay}
\subsection*{\raggedright Stage-evidence provenance and CPU replay}
\hypertarget{capture-settings-and-computational-checks}{}
\pdfbookmark[3]{Capture settings and computational checks}{capture-settings-and-computational-checks}
\subsubsection*{\raggedright Capture settings and computational checks}
The stage illustrations in Supplementary Figure S15 use four instrumented Side 2-min runs (s02, s04, s06, s08), excluded from the 96-run benchmark. Each has 1,800 frames at 15 fps and 1280×720. Those captures document one actual [0,1800) chunk, configured size 2,500 and overlap 90 frames, with actual overlap zero. They document a shared 180-s F2/F2b budget and a nominal F2 allowance of 67.5 s (37.5\%). These are capture-specific settings, not substitutes for unknown benchmark settings. Supplementary Table S10 summarizes the gates, plans, deadlines and outcomes; Supplementary Data 1 retains source-file identities, hashes and detailed constants.

The selected F2 call adds 13 records in a 155-frame late-onset plan. F2b adds 30 in a 160-frame gap plan; stage ID7 already covers 120 frames, and duplicate checks reject 120 candidates against ID7 and 10 against ID2. Final masks may subsequently differ. Stage IDs and their colors are not tail-mark IDs. An asterisk in a method capture means a contour-free record, whereas an asterisk in outcome figures denotes an output ID outside the expected roster. The F4 capture has no independent tail-mark validation; the F5 capture is from a separate 30-s diagnostic run.

CPU replay uses hash-matched historical files and recovered caller ordering without new SAM3 inference. Three of four executions (s02, s04, s06) encounter the caller's guarded empty-centroid TypeError; s08 has no exception. Offline repair records zero changed rows and zero events in all four. The original benchmark logs do not establish whether the same behavior occurred there. All 18,424 final ordered records agree with the captured outputs. This verifies computational reproduction, not the correctness of biological identities or of a dropped mask. Replay Python 3.12.12 differs from captured-worker Python 3.11.15; the replay uses NumPy 1.26.0, SciPy 1.16.3 and OpenCV 4.11.0.

\hypertarget{recorded-outcomes-and-interpretation}{}
\pdfbookmark[3]{Recorded outcomes and interpretation}{recorded-outcomes-and-interpretation}
\subsubsection*{\raggedright Recorded outcomes and interpretation}
Supplementary Figure S15 presents mechanism evidence from four separate instrumented 2-min Side runs, outside the 96-run comparison, plus a separate 30-s F5 diagnostic. F2 and F2b captures show accepted additions and rejected candidates, not biological validation. CPU replay reproduces all 18,424 final ordered records across the four runs, while retaining later removal or reassignment of added masks. A recorded forward F2 attempt in s02, stage ID4, starts from seed f1658 and accepts no masks: f1659–1664 are rejected as \texttt{no\_\allowbreak{}mask}, and propagation stops at f1664 with \texttt{miss\_\allowbreak{}limit}. All records in f1658–1664 are identical before and after F2. This job was not budget-limited, although the run's overall F2 stage was. It is an unsuccessful historical instrumented attempt, not a new inference or a benchmark result. In particular, F3 removes a real mouse's stage-ID7 mask at f1519 and removes the left mouse at f1598–1677 after the F2b example. At f1678, final ID3 lies on a wall reflection. Supplementary Figure S15g's s06 F4 example is a four-frame computational relabeling without independent tail-mark validation. Supplementary Figure S13b includes a narrower s02 f1606 example: the three-band animal's stage label changes from stage 1 to stage 2, matching its early f6 stage label. Codex assistant image inspection of unmarked f6/f1606 images, supported by f1645/f1650 tail views and intervening overlay-free source frames, supports this one-animal interpretation; it is not human verification. The same-frame record differs only in its ID; its contour and all other fields are unchanged. Only one stage mask is present in this frame, so the other mice remain unsegmented. This is a separate instrumented CPU replay, not a benchmark effect estimate, confirmation of both animals' identities, or an independent human read. These limits are retained with the stage images.

\hypertarget{fixed-renaming-exceptions-in-side-2-min-s04}{}
\pdfbookmark[2]{Fixed-renaming exceptions in side 2-min s04}{fixed-renaming-exceptions-in-side-2-min-s04}
\subsection*{\raggedright Fixed-renaming exceptions in side 2-min s04}
The one-to-one assignment that maximizes summed IoU with the ground truth over the first 60 frames reproduces the stored renaming in 94 of the 96 one- and two-minute runs (Methods, ``Fixed output-ID naming''). The two exceptions are side 2-min s04, SAM3 and NORTH-Core. With the stored SAM3 renaming, ground-truth mouse 3 predominantly matches output 2 within f0–111 (105/112 frames), and mouse 2 predominantly matches output 3 within f0–622 (506/623 frames), with brief other-ID matches and unmatched intervals. NORTH-Core also usually places output 2 on mouse 3 initially; output 3 is usually absent before a handover near f113, with brief earlier exceptions. The handover moves output 2 to mouse 2 and output 3 to mouse 3. These are disclosed exceptions, not retroactive corrections: the stored renaming is kept for every run. HOTA, DetA, AssA, IDF1, IDP, IDR and switch counts do not depend on it; the fixed-name shares do.

\clearpage
\hypertarget{supplementary-figures-and-legends}{}
\pdfbookmark[1]{Supplementary figures and legends}{supplementary-figures-and-legends}
\section*{\raggedright Supplementary figures and legends}
\phantomsection\pdfbookmark[2]{Supplementary Figure S1}{figure-6}
\iflatexml\includegraphics[width=\linewidth]{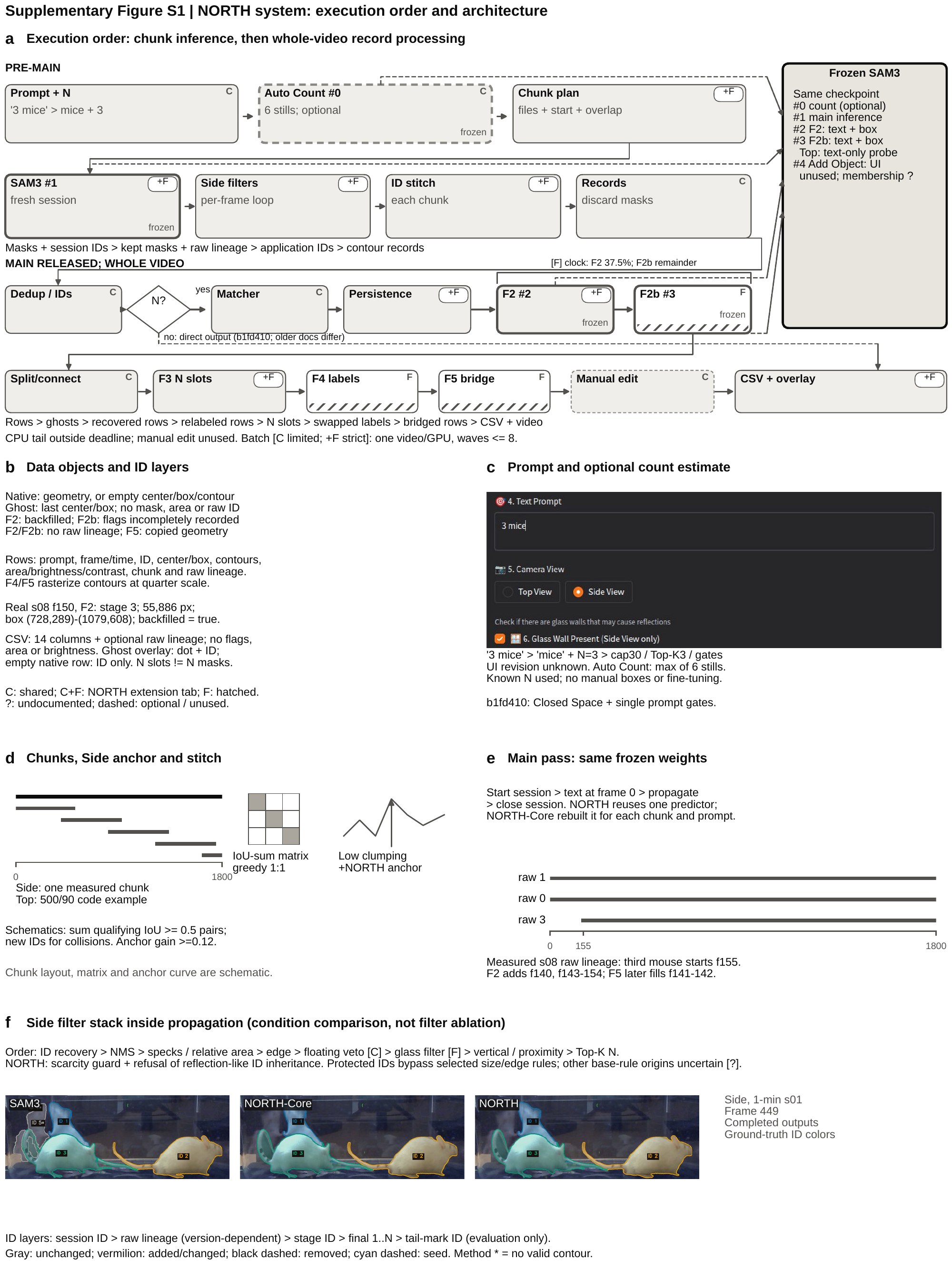}\par\else\noindent\makebox[\textwidth][c]{\includegraphics[width=174mm]{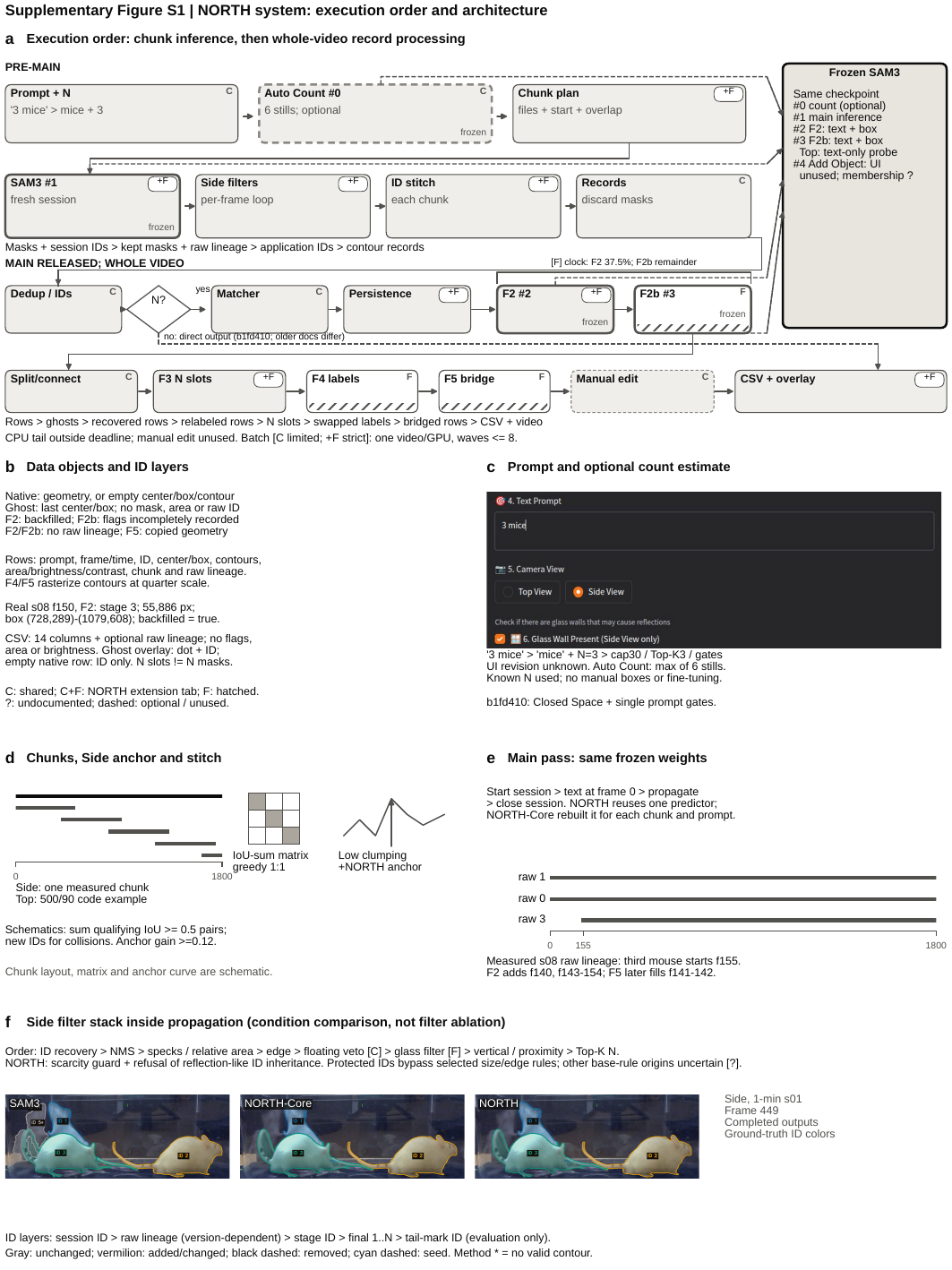}}\par\fi
\par\vspace{2mm}\noindent\begin{minipage}{\linewidth}\fontsize{8.7}{10.3}\selectfont
\textbf{Supplementary Figure S1 | NORTH system: execution order and architecture.} (a) Complete execution order, online versus full-video stages, NORTH-Core/NORTH membership, data flow and the F2/F2b frozen-SAM3 re-entry loops; '?' marks an undocumented stage origin. The system combines frozen SAM3 with a harness that controls prompts, sessions and output records while the pretrained weights remain fixed. (b) Data objects and a real s08 record. (c) Prompt UI excerpt with legible text; its UI revision is unknown. (d) Code-derived chunk diagram; no measured multi-chunk capture is claimed. (e) Measured s08 raw-lineage timelines, which describe internal labels rather than biological mouse identity. (f) Complete-condition Side 1-min s01 f449 comparison in tail-ID colors, not an isolated reflection-filter ablation; the origins of some base filter rules are uncertain. Stage-label and change-status legends distinguish SAM3 session IDs, raw lineage, stage IDs, final output IDs and tail-mark IDs. This figure is drawn from a newer diagnostic caller; the code revisions and settings of the 96 benchmark runs are not fully recorded (Methods; Supplementary Table S9). Reflection filtering and chunk stitching are illustrated schematically; the displayed condition comparison does not isolate their effects. The recorded stage captures that formed the second sheet of this figure are Supplementary Figure S15. A method asterisk denotes a contour-free record, unlike an outcome asterisk for an ID outside the roster. C denotes shared Core stages; C+F adds a white +F extension tab; hatched F denotes a NORTH-only stage. A question mark denotes undocumented provenance and dashed outlines optional or unused branches. The b1fd410 source audit confirms the later Closed Space/single-prompt gate and direct-output branch; it does not recover benchmark per-run activation.

\end{minipage}\par\vspace{3mm}
\clearpage
\clearpage
\phantomsection\pdfbookmark[2]{Supplementary Figure S2}{figure-7}
\iflatexml\includegraphics[width=\linewidth]{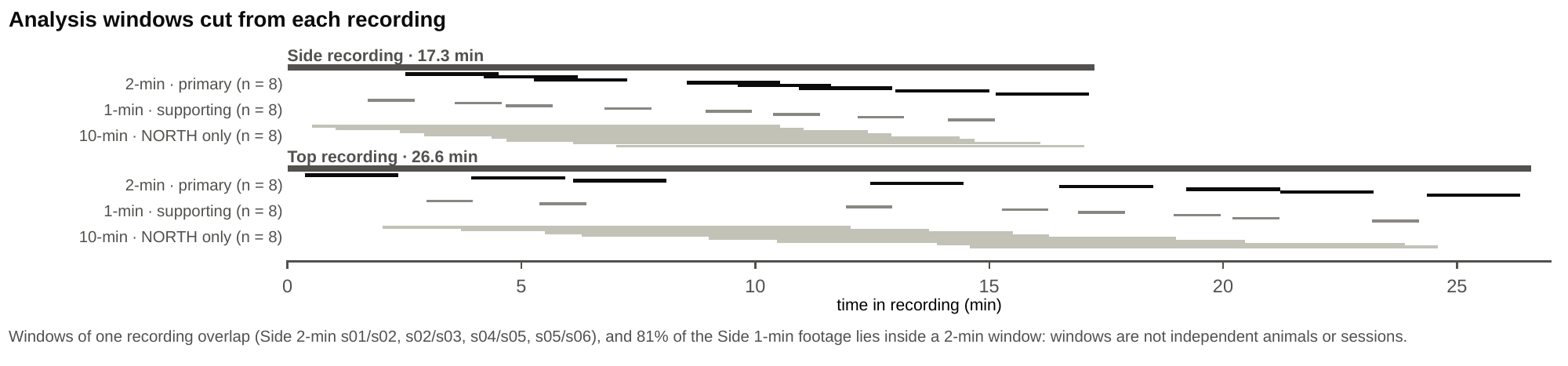}\par\else\noindent\makebox[\textwidth][c]{\includegraphics[width=174mm]{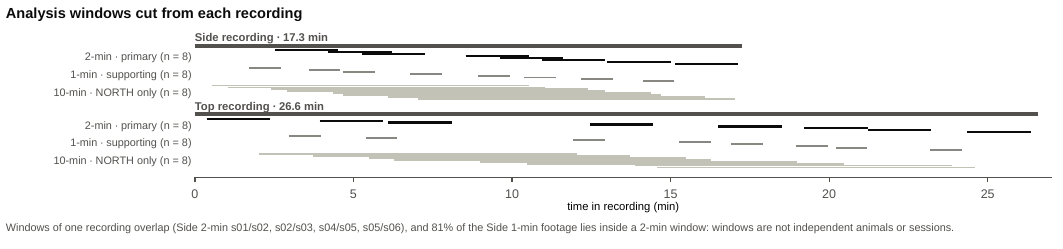}}\par\fi
\par\vspace{2mm}\noindent\begin{minipage}{\linewidth}\fontsize{8.7}{10.3}\selectfont
\textbf{Supplementary Figure S2 | Analysis windows cut from each recording.} Actual window starts show temporal overlap; windows are not independent animals or sessions. For each recording (Side 17.3 min, Top 26.6 min), the eight 2-min windows (primary), eight 1-min windows (supporting) and eight 10-min windows (NORTH only) are drawn at their positions in the recording. Frame numbers f count from the window start. Window start times and their selection: Supplementary Table S2 and Methods.

\end{minipage}\par\vspace{3mm}
\clearpage
\clearpage
\phantomsection\pdfbookmark[2]{Supplementary Figure S3a}{figure-8}
\iflatexml\includegraphics[width=\linewidth]{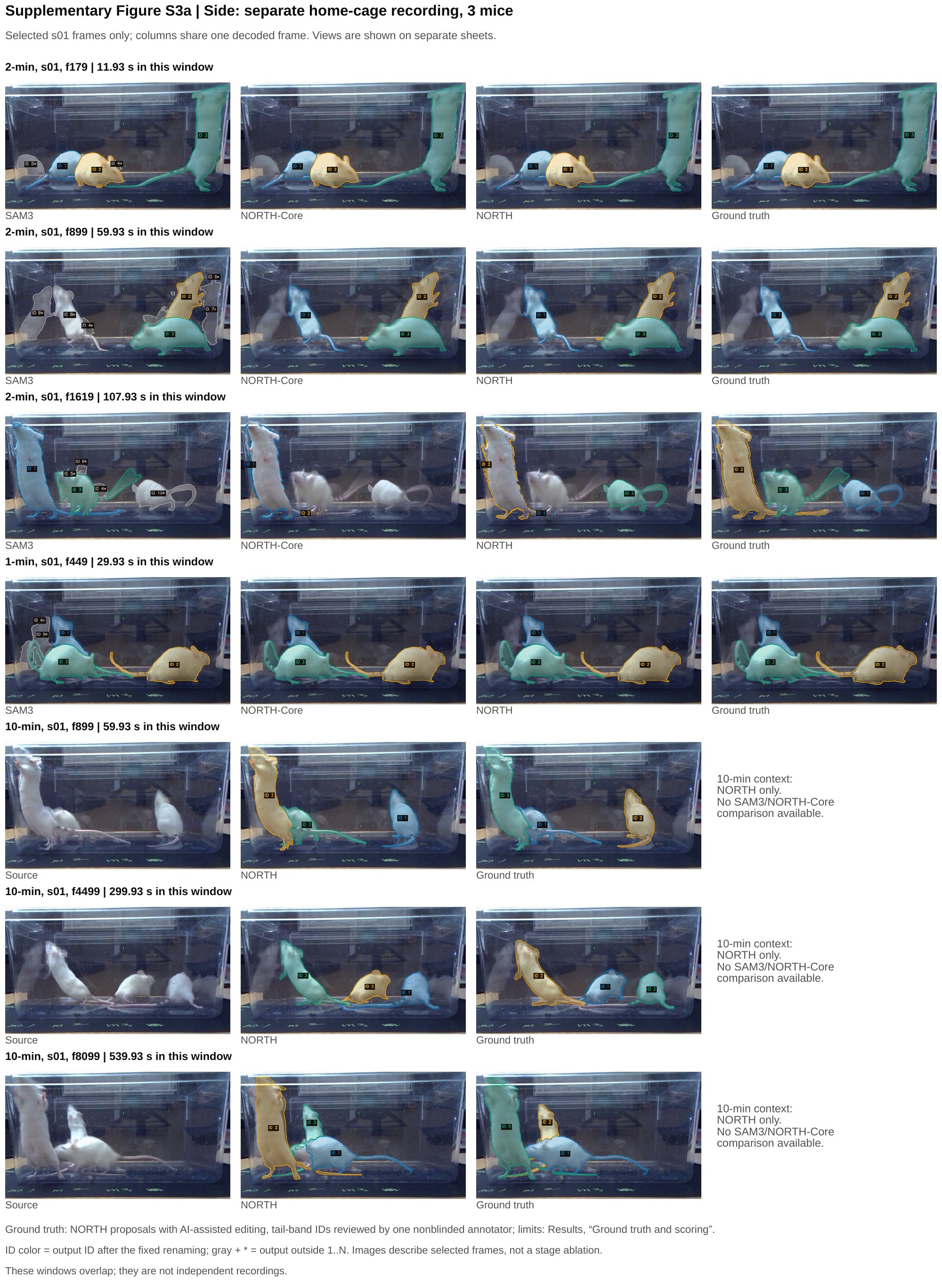}\par\else\noindent\makebox[\textwidth][c]{\includegraphics[width=174mm]{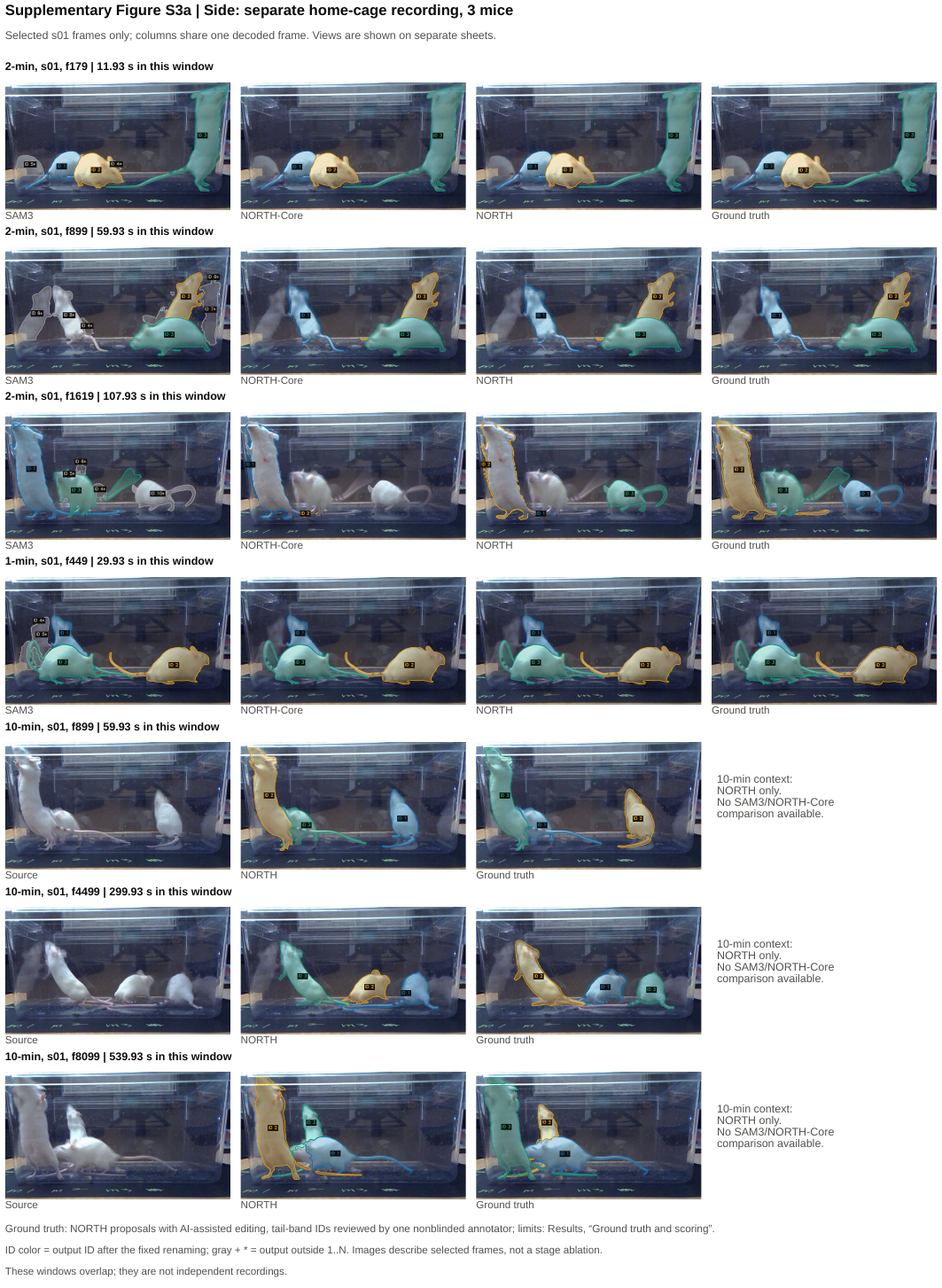}}\par\fi
\clearpage
\clearpage
\phantomsection\pdfbookmark[2]{Supplementary Figure S3b}{figure-9}
\iflatexml\includegraphics[width=\linewidth]{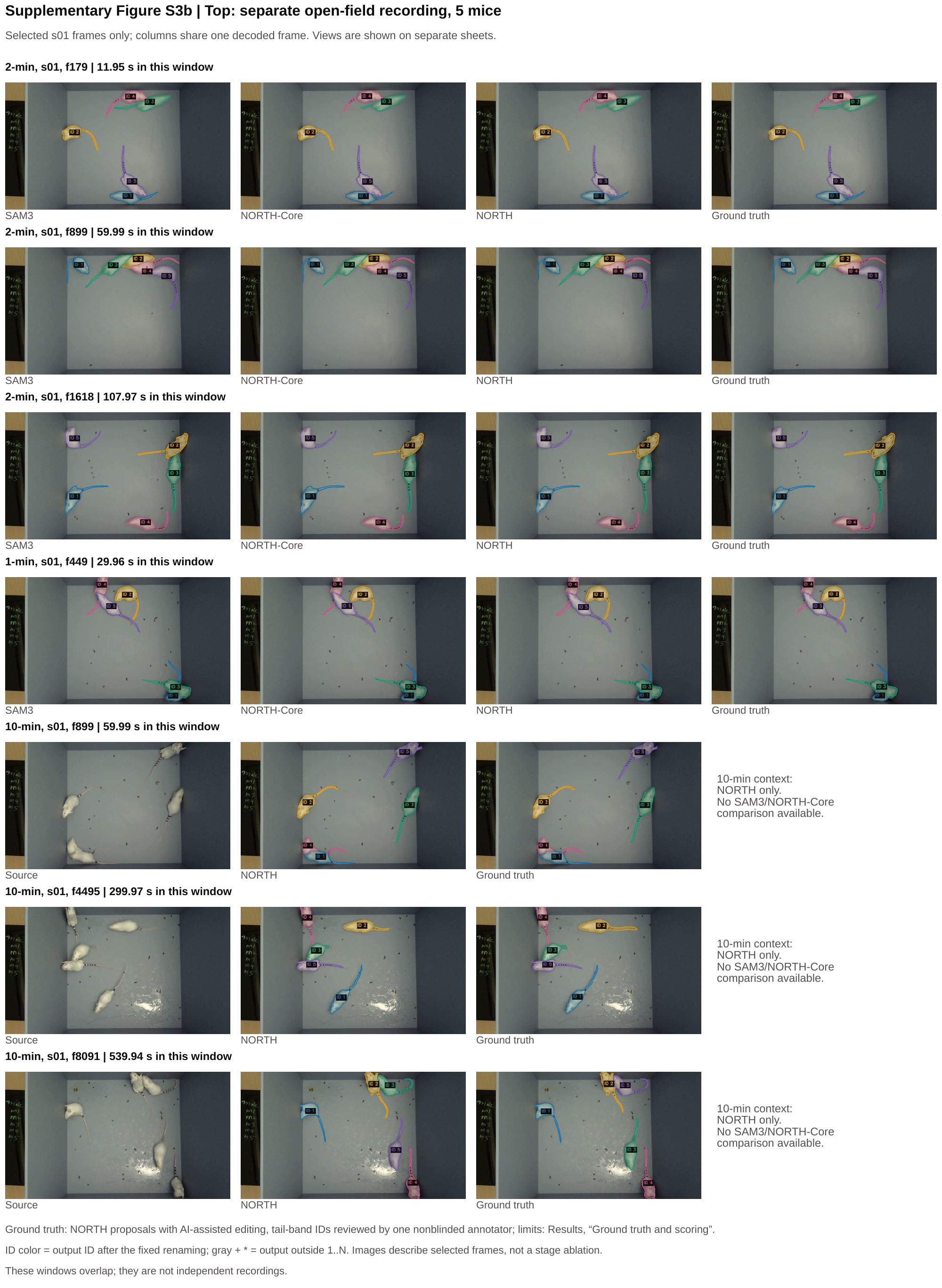}\par\else\noindent\makebox[\textwidth][c]{\includegraphics[width=174mm]{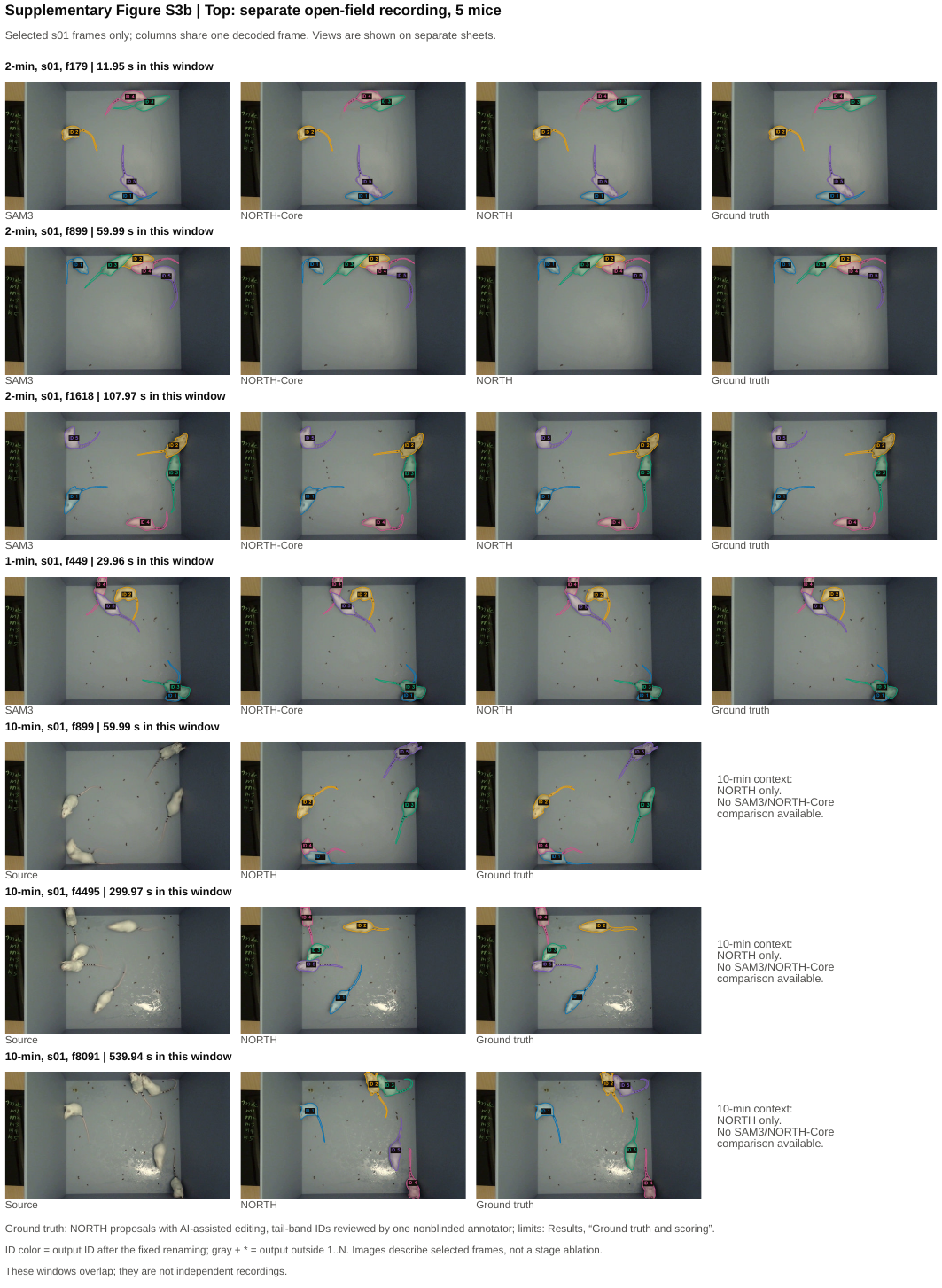}}\par\fi
\clearpage
\clearpage
\phantomsection\pdfbookmark[2]{Supplementary Figure S3c}{figure-10}
\iflatexml\includegraphics[width=\linewidth]{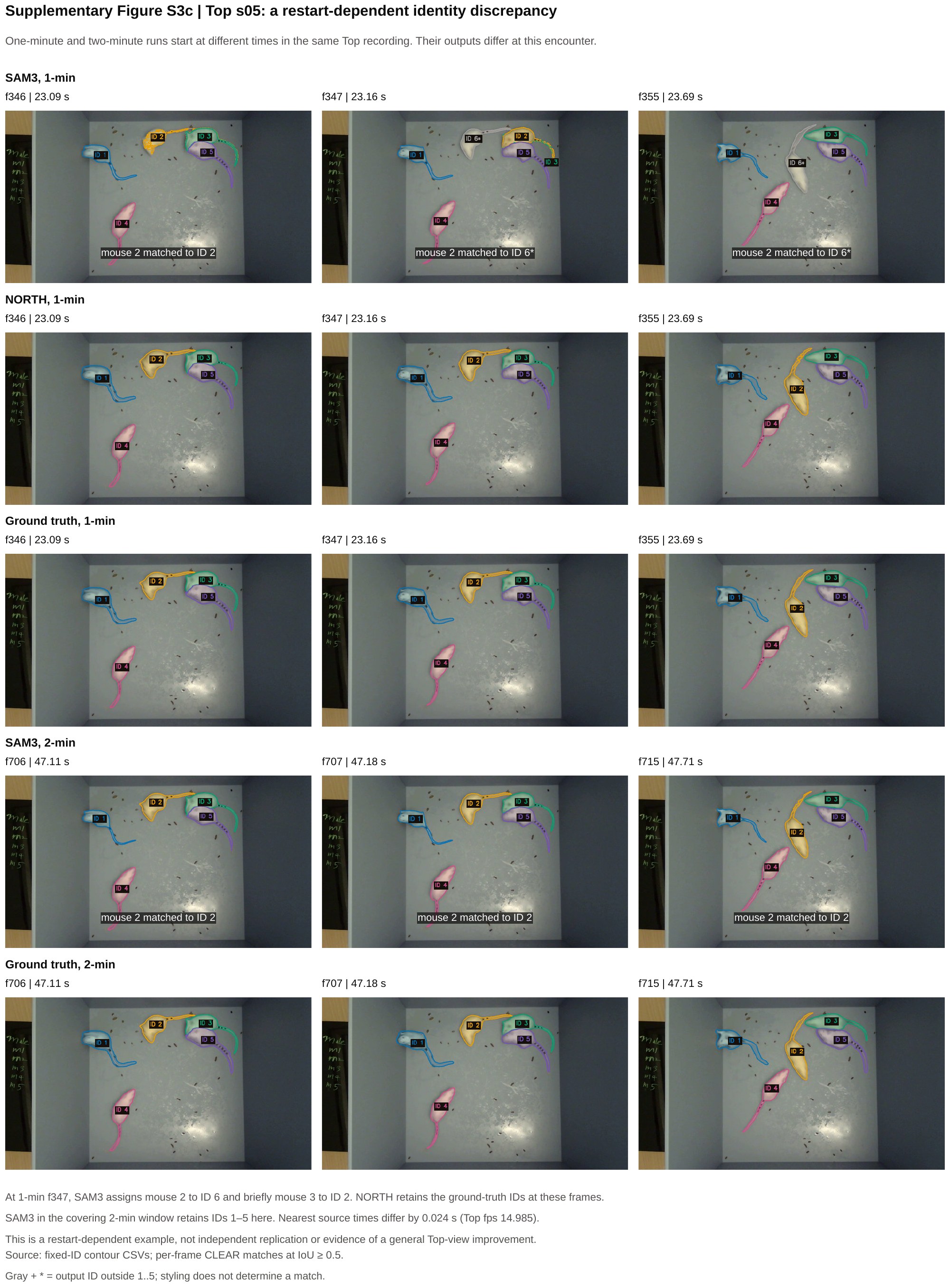}\par\else\noindent\makebox[\textwidth][c]{\includegraphics[width=154mm]{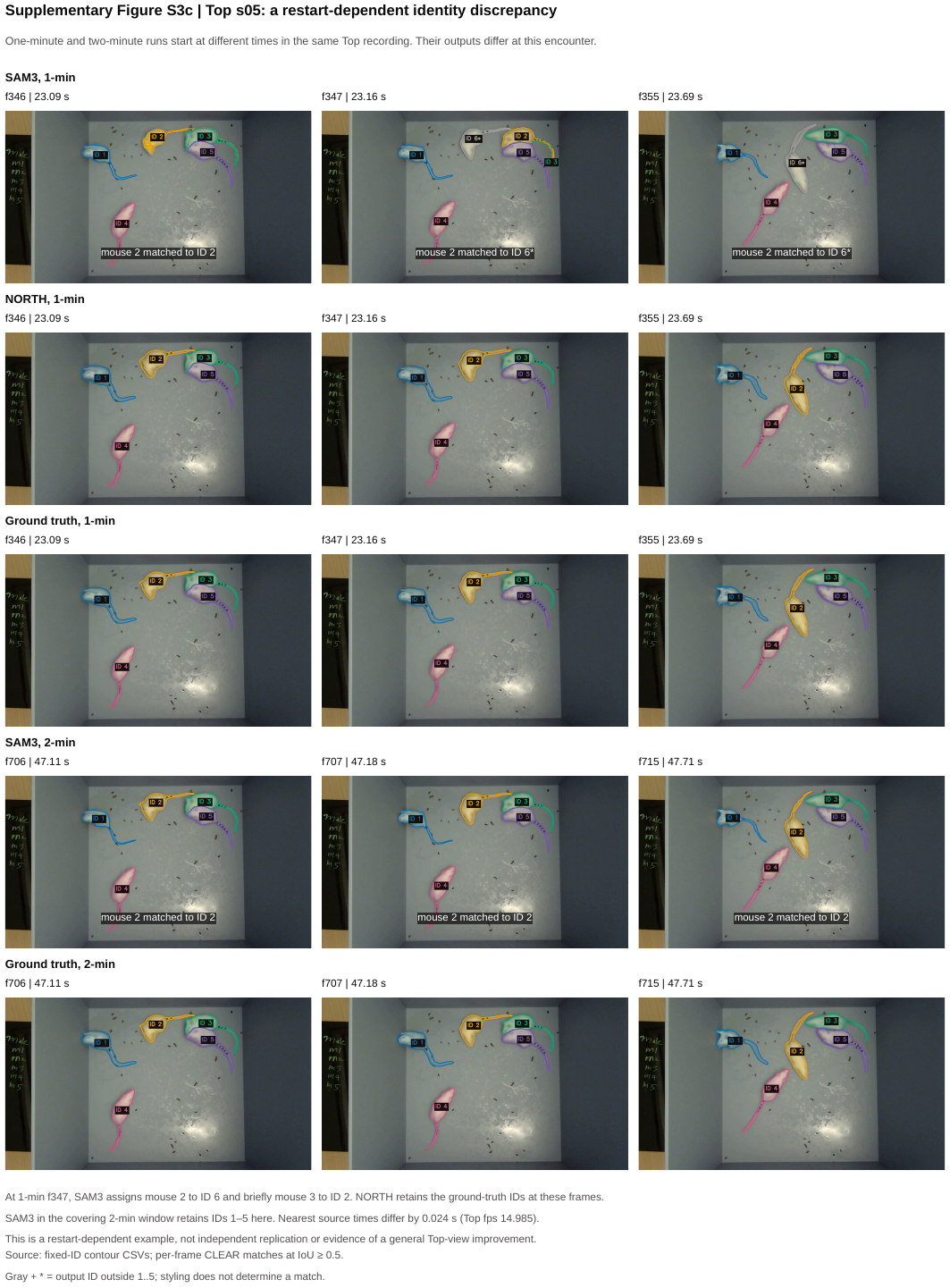}}\par\fi
\par\vspace{2mm}\noindent\begin{minipage}{\linewidth}\fontsize{8.7}{10.3}\selectfont
\textbf{Supplementary Figure S3 | View-separated ground-truth galleries and restart example.} (a) Side and (b) Top s01 galleries contain two-minute frames at approximately 10/50/90\% of the window, one-minute mid-window frames and ten-minute checkpoints. Ground truth and available predictions share the decoded source frame in each gallery row; ten-minute rows additionally show the overlay-free source frame. SAM3 and NORTH-Core ten-minute outputs are unavailable (Supplementary Figure S7). Side and Top sheets are separate recordings, not synchronized views. (c) Top s05 compares one-minute f346/347/355 with the covering two-minute f706/707/715. Nearest source times differ by 0.024 s at the measured Top fps. SAM3 changes mouse 2's assignment from ID2 to ID6 in the one-minute run, while NORTH retains the ground-truth labels in these frames; the covering two-minute SAM3 run retains the ground-truth assignments here. This is a restart-dependent example, not an independent replicate or general Top-view improvement. The stored fixed renaming preserves later errors. Selected images do not establish continuous identity accuracy. Gray asterisked labels denote output IDs outside the expected roster (1–3 Side, 1–5 Top), irrespective of whether their masks match a ground-truth mouse.

\end{minipage}\par\vspace{3mm}
\clearpage
\clearpage
\phantomsection\pdfbookmark[2]{Supplementary Figure S4}{figure-11}
\iflatexml\includegraphics[width=\linewidth]{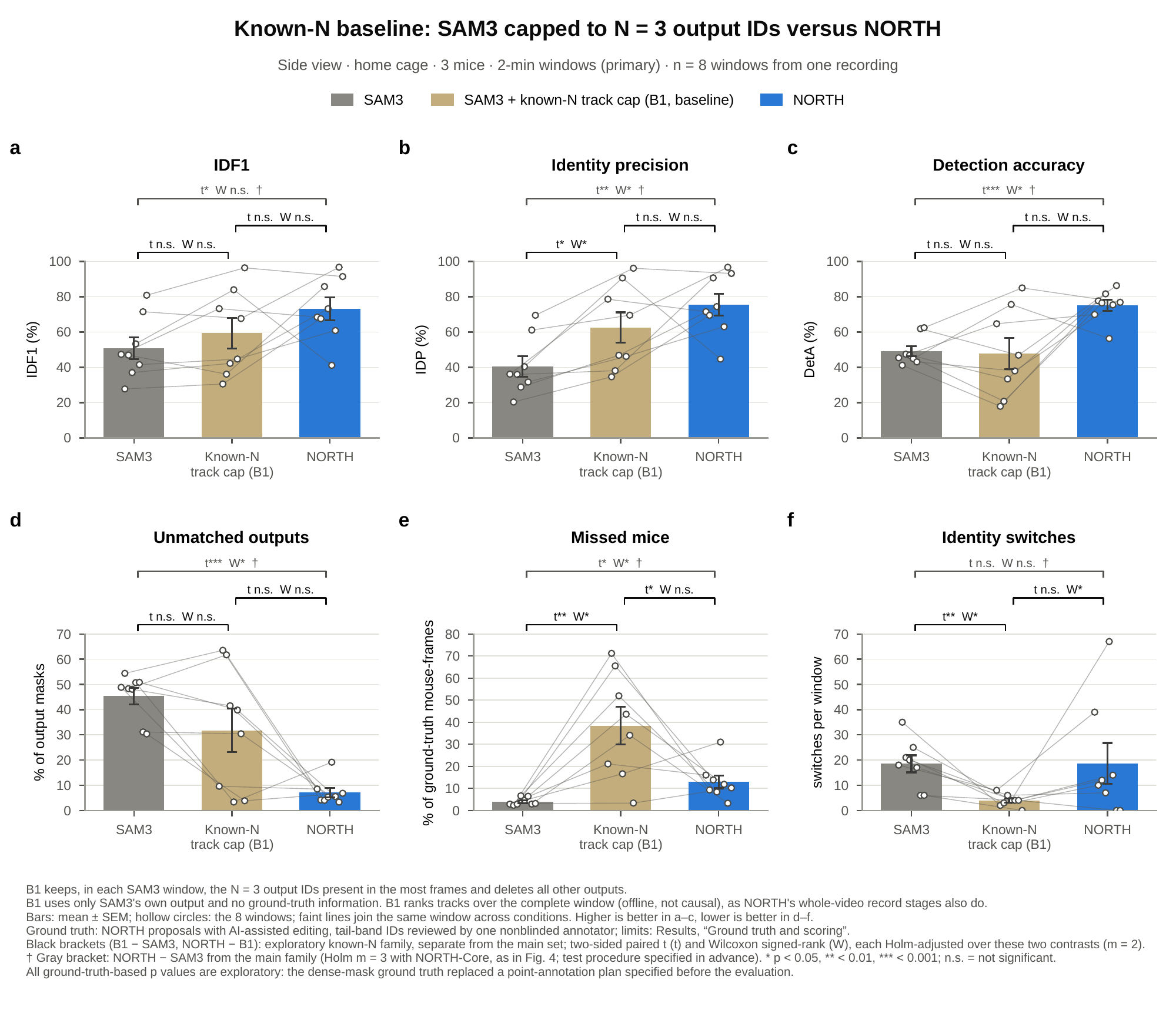}\par\else\noindent\makebox[\textwidth][c]{\includegraphics[width=174mm]{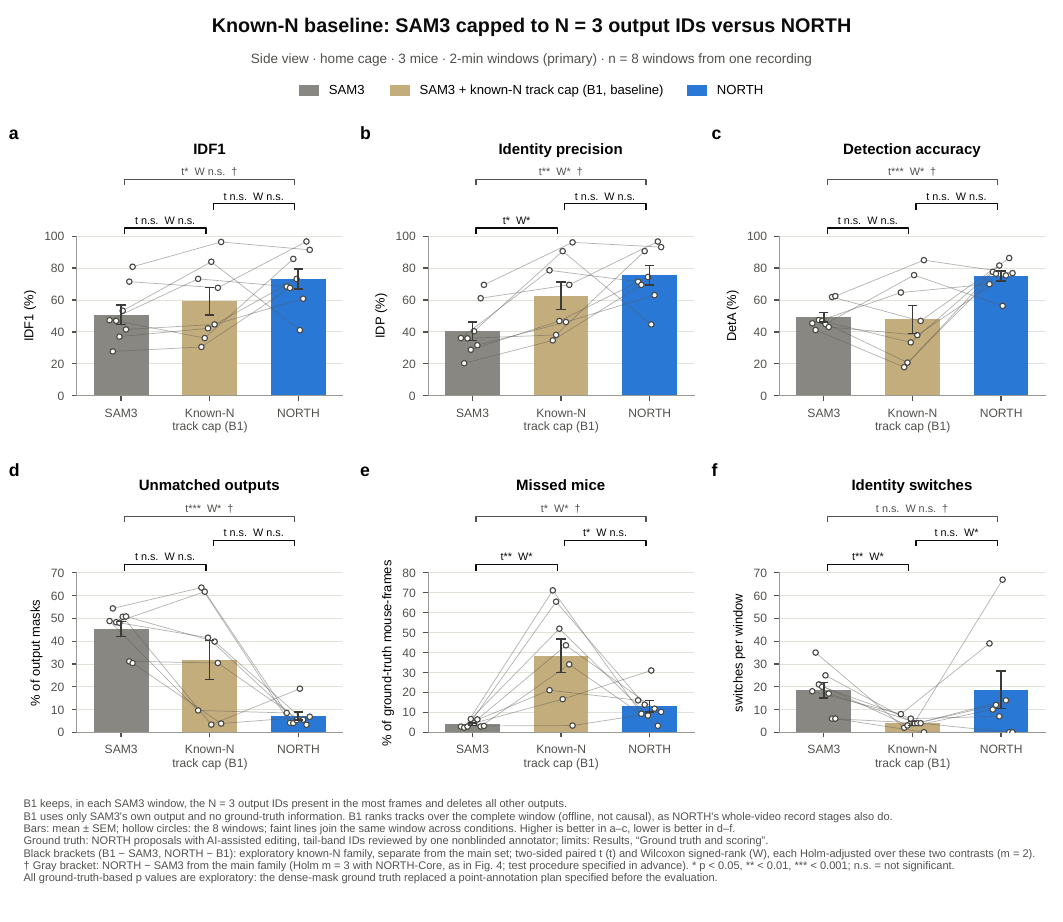}}\par\fi
\par\vspace{2mm}\noindent\begin{minipage}{\linewidth}\fontsize{8.7}{10.3}\selectfont
\textbf{Supplementary Figure S4 | Known-N baseline (B1), side view, two-minute windows.} B1 keeps, in each SAM3 window, the N = 3 output IDs present in the most frames and deletes all other outputs. It uses only SAM3's own output and no ground-truth information, and it ranks tracks over the complete window (offline), as NORTH's whole-video record stages also do (Methods). (a) IDF1, (b) identity precision, (c) DetA, (d) unmatched outputs, (e) missed mice and (f) identity switches for SAM3, B1 and NORTH in the eight primary two-minute side-view windows from one recording. Bars show mean ± SEM, open circles the eight windows, and faint lines join the same window across conditions; higher is better in a–c and lower in d–f. Black brackets: the exploratory known-N family (B1 − SAM3 and NORTH − B1), paired t and Wilcoxon, each Holm-adjusted over these two contrasts; with n = 8 the adjusted Wilcoxon p cannot fall below 0.0156. Gray brackets (†): NORTH − SAM3 from the main family (Holm m = 3 with NORTH-Core; test procedure specified in advance), as in Figure 4. Ground-truth-based p values are exploratory. This graphic shows B1. The per-frame area-cap baseline B2 and all direct contrasts for both baselines, including the top view and the one-minute windows, are reported in Supplementary Data 1 for Supplementary Table S7; the printed table summarizes the primary 2-min comparisons.

\end{minipage}\par\vspace{3mm}
\clearpage
\clearpage
\phantomsection\pdfbookmark[2]{Supplementary Figure S5}{figure-12}
\iflatexml\includegraphics[width=\linewidth]{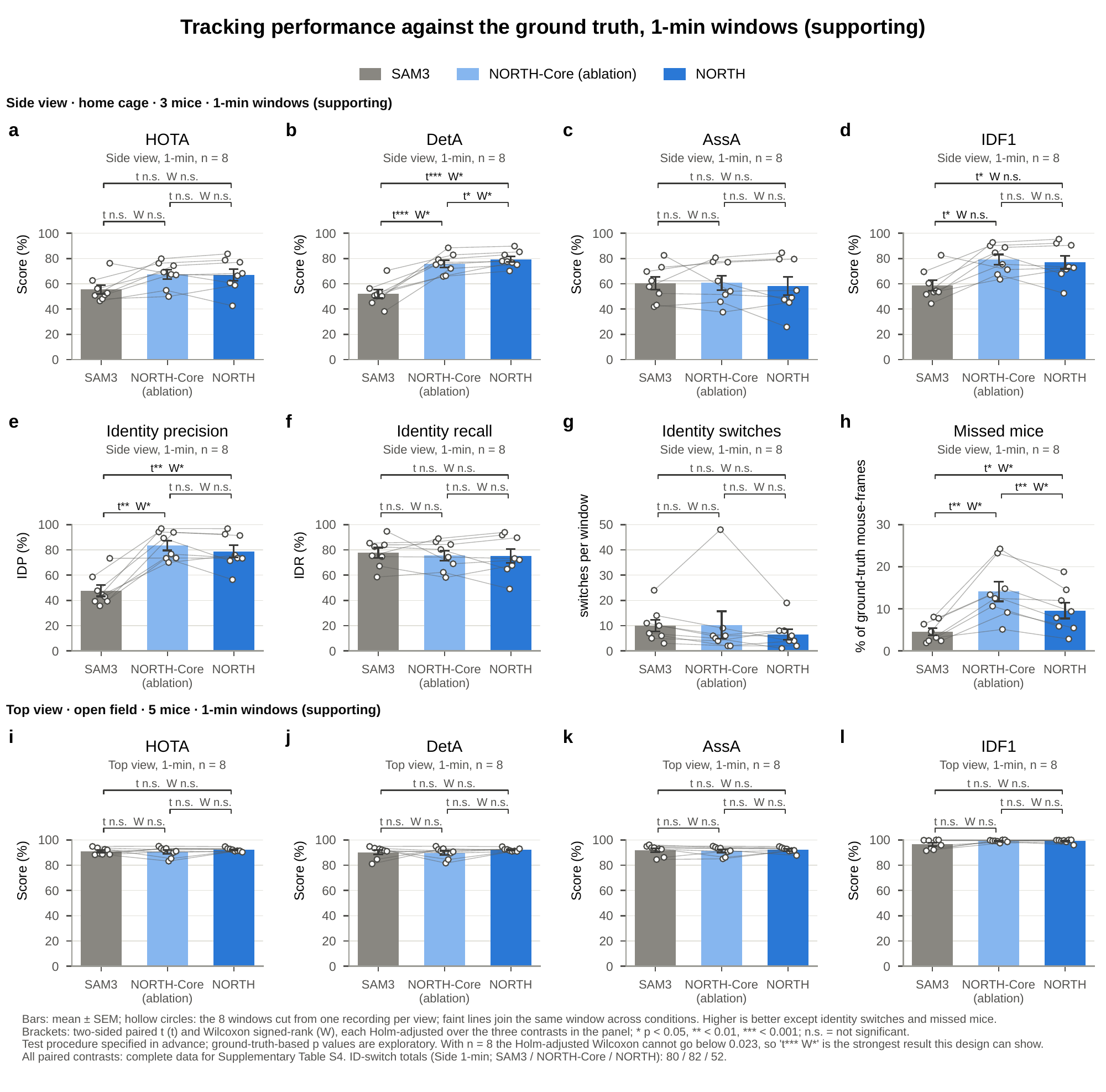}\par\else\noindent\makebox[\textwidth][c]{\includegraphics[width=174mm]{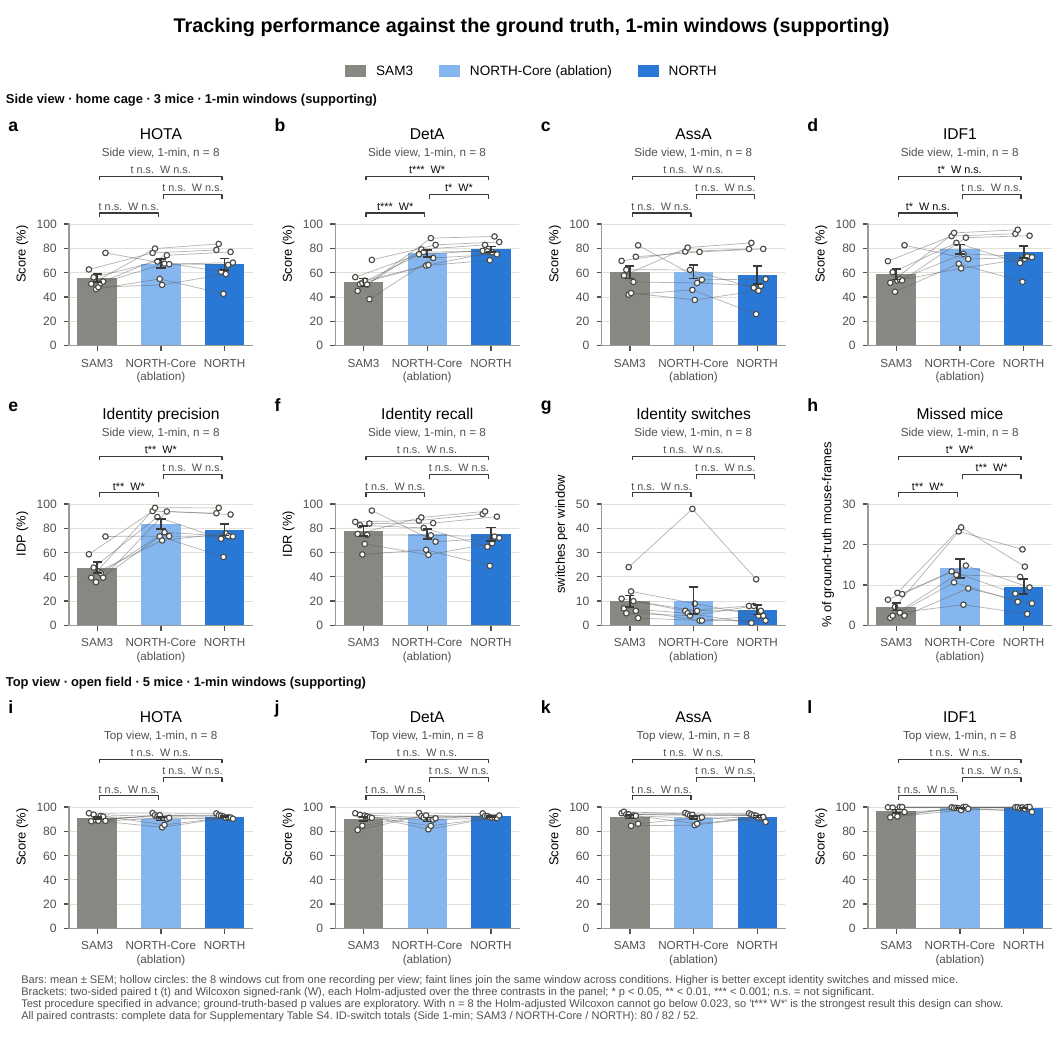}}\par\fi
\par\vspace{2mm}\noindent\begin{minipage}{\linewidth}\fontsize{8.7}{10.3}\selectfont
\textbf{Supplementary Figure S5 | Complete one-minute results (supporting).} Tracking performance against the ground truth in the one-minute windows: side-view HOTA, DetA, AssA, IDF1, identity precision (IDP), identity recall (IDR), identity switches and missed mice (a–h), and top-view HOTA, DetA, AssA and IDF1 (i–l), for SAM3, NORTH-Core (ablation) and NORTH. This supporting analysis complements the primary two-minute results in Figure 4 and uses the same conventions: bars show mean ± SEM, open points are the eight windows cut from one recording per view, and faint lines join the same window across conditions. Each of the three contrasts shows paired-t and Wilcoxon results, each Holm-adjusted over the three contrasts. Side switch totals are 80 / 82 / 52 for SAM3 / NORTH-Core / NORTH. The one-minute side-view windows do not overlap one another, but approximately 81\% of side-view and 51\% of top-view one-minute footage lies inside the two-minute windows, so these windows support rather than replicate the two-minute results; the two lengths are never pooled. Ground-truth limits: Results, “Ground truth and scoring”. Test procedure specified in advance; ground-truth-based p values are exploratory. All paired contrasts: complete data for Supplementary Table S4 in Supplementary Data 1.

\end{minipage}\par\vspace{3mm}
\clearpage
\clearpage
\phantomsection\pdfbookmark[2]{Supplementary Figure S6}{figure-13}
\iflatexml\includegraphics[width=\linewidth]{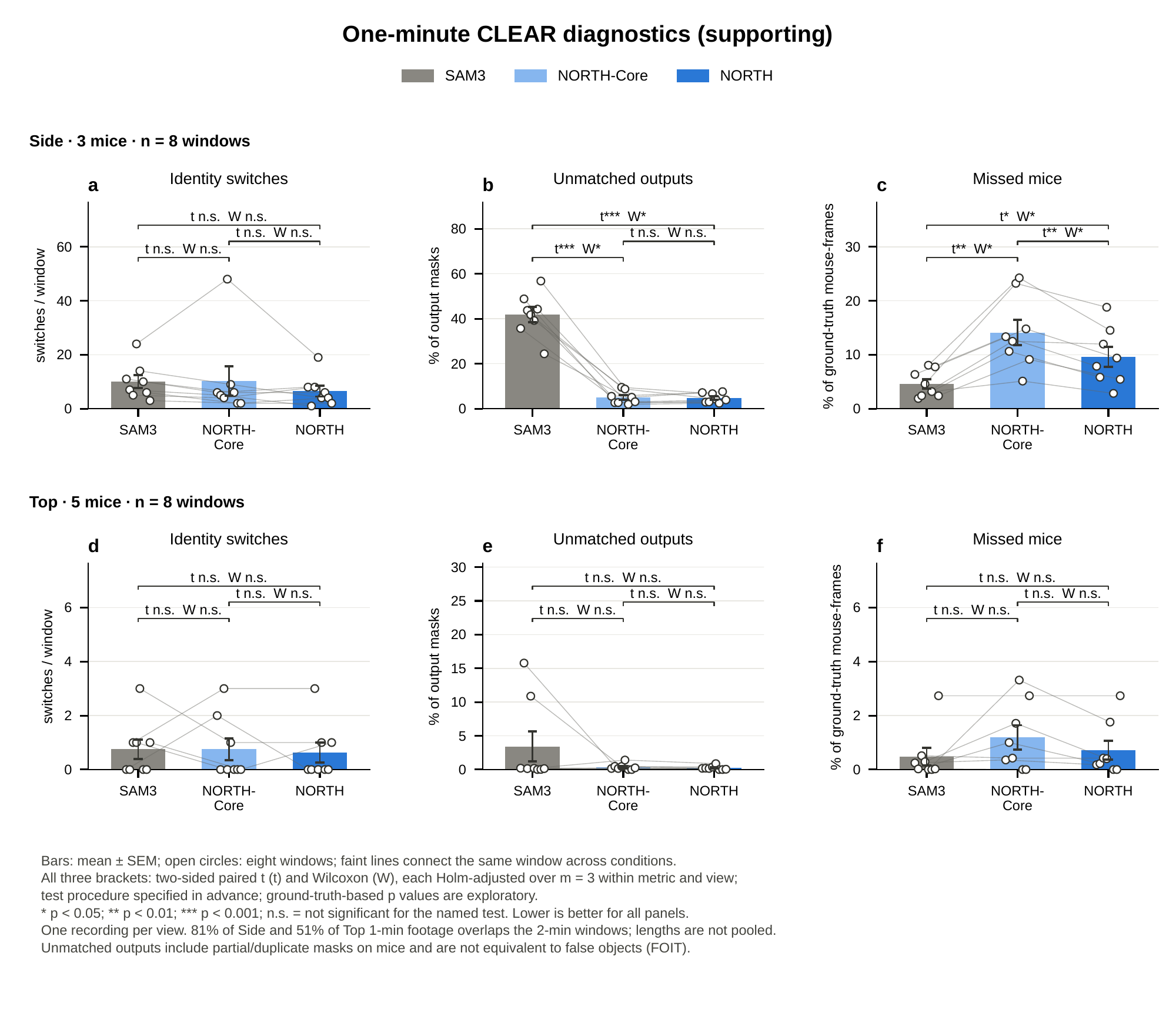}\par\else\noindent\makebox[\textwidth][c]{\includegraphics[width=174mm]{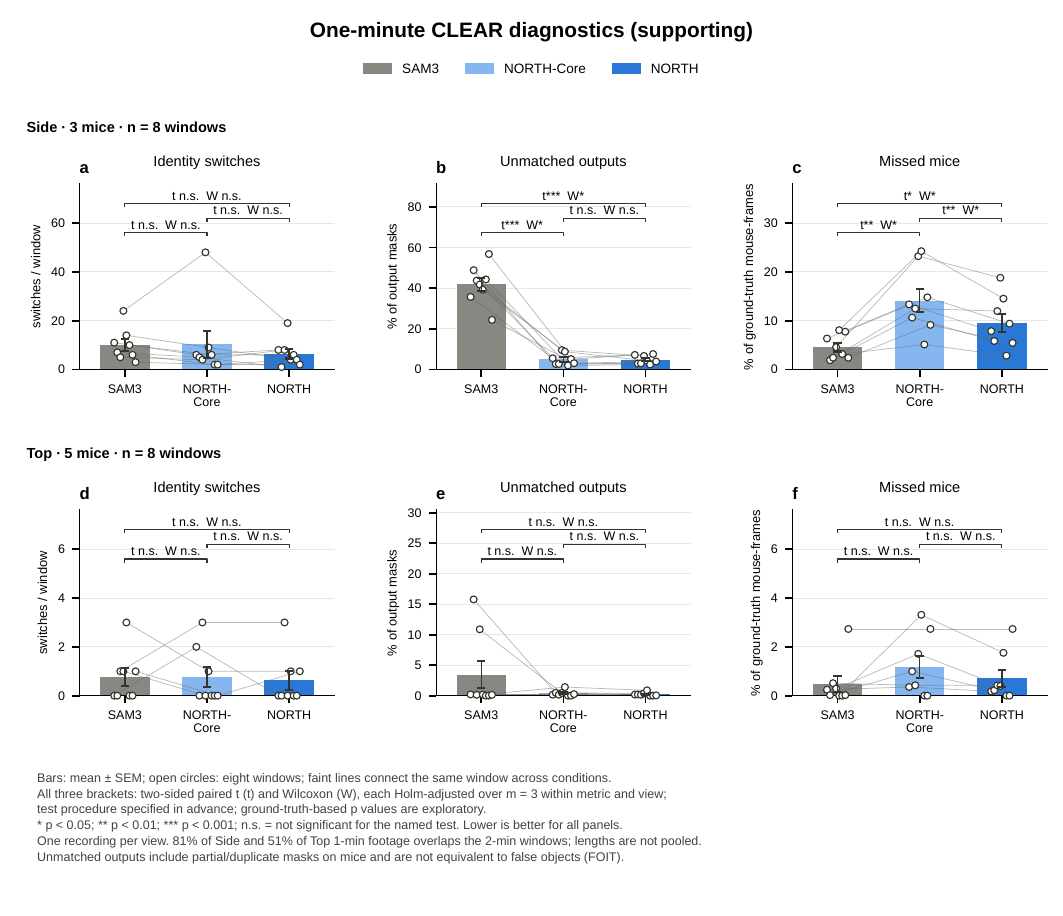}}\par\fi
\par\vspace{2mm}\noindent\begin{minipage}{\linewidth}\fontsize{8.7}{10.3}\selectfont
\textbf{Supplementary Figure S6 | One-minute CLEAR diagnostics (supporting).} Identity switches, unmatched outputs and missed mice (\% of ground-truth masks) for the side view (a–c) and the top view (d–f), for SAM3, NORTH-Core and NORTH. Bars show mean ± SEM, open points eight windows and lines their pairing. All three contrasts display paired t and Wilcoxon, each Holm-adjusted over the three contrasts (m = 3); all declared frames remain included. Test procedure specified in advance; ground-truth-based p values are exploratory.

\end{minipage}\par\vspace{3mm}
\clearpage
\clearpage
\phantomsection\pdfbookmark[2]{Supplementary Figure S7}{figure-14}
\iflatexml\includegraphics[width=\linewidth]{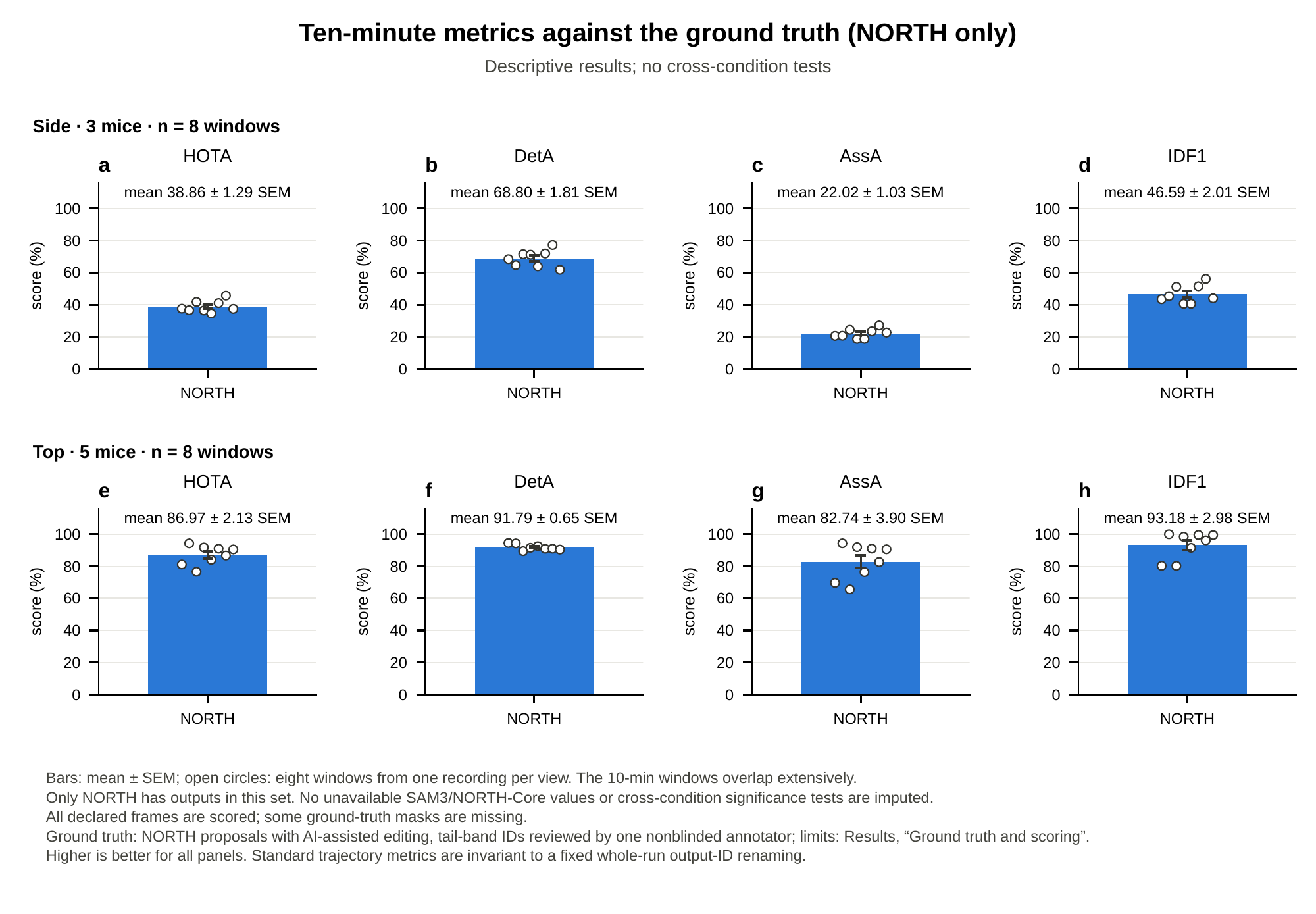}\par\else\noindent\makebox[\textwidth][c]{\includegraphics[width=174mm]{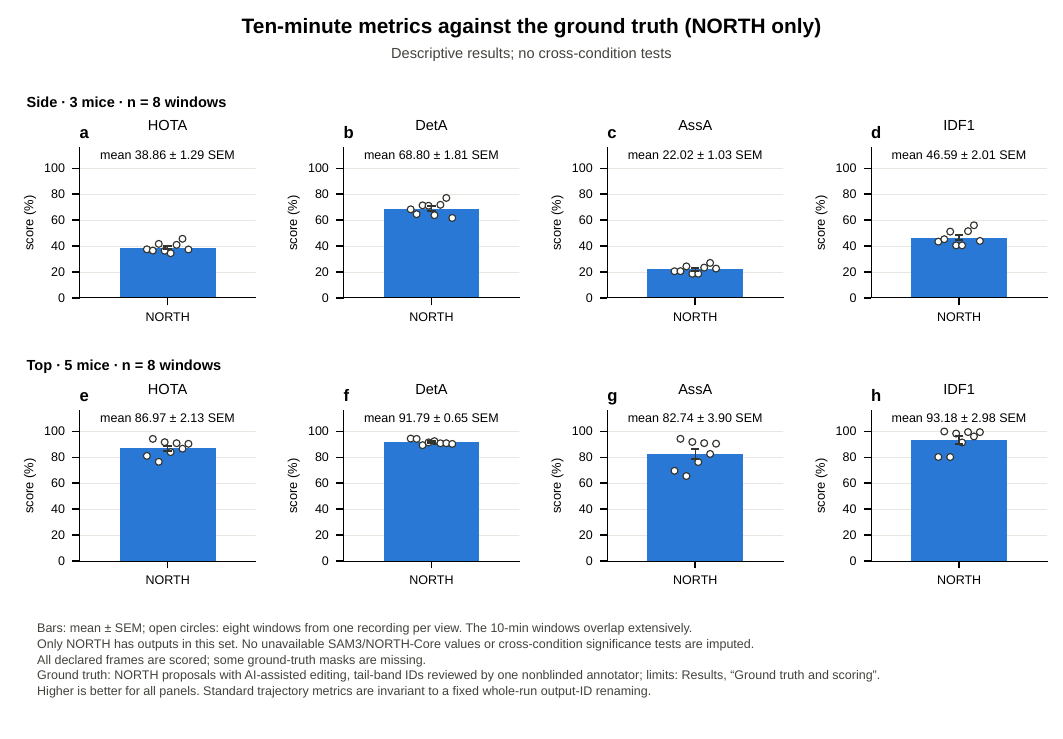}}\par\fi
\par\vspace{2mm}\noindent\begin{minipage}{\linewidth}\fontsize{8.7}{10.3}\selectfont
\textbf{Supplementary Figure S7 | Ten-minute metrics against the ground truth (NORTH only).} HOTA, DetA, AssA and IDF1 of NORTH for eight windows per view, side view (a–d) and top view (e–h), reported descriptively. No NORTH-Core 10-min execution or output is present in the retained records; the documented SAM3 failure was one unchunked attempt. These missing conditions are not zero scores. The ten-minute windows overlap extensively within each recording, and the ground-truth limits stated in Results, “Ground truth and scoring”, apply.

\end{minipage}\par\vspace{3mm}
\clearpage
\clearpage
\phantomsection\pdfbookmark[2]{Supplementary Figure S8}{figure-15}
\iflatexml\includegraphics[width=\linewidth]{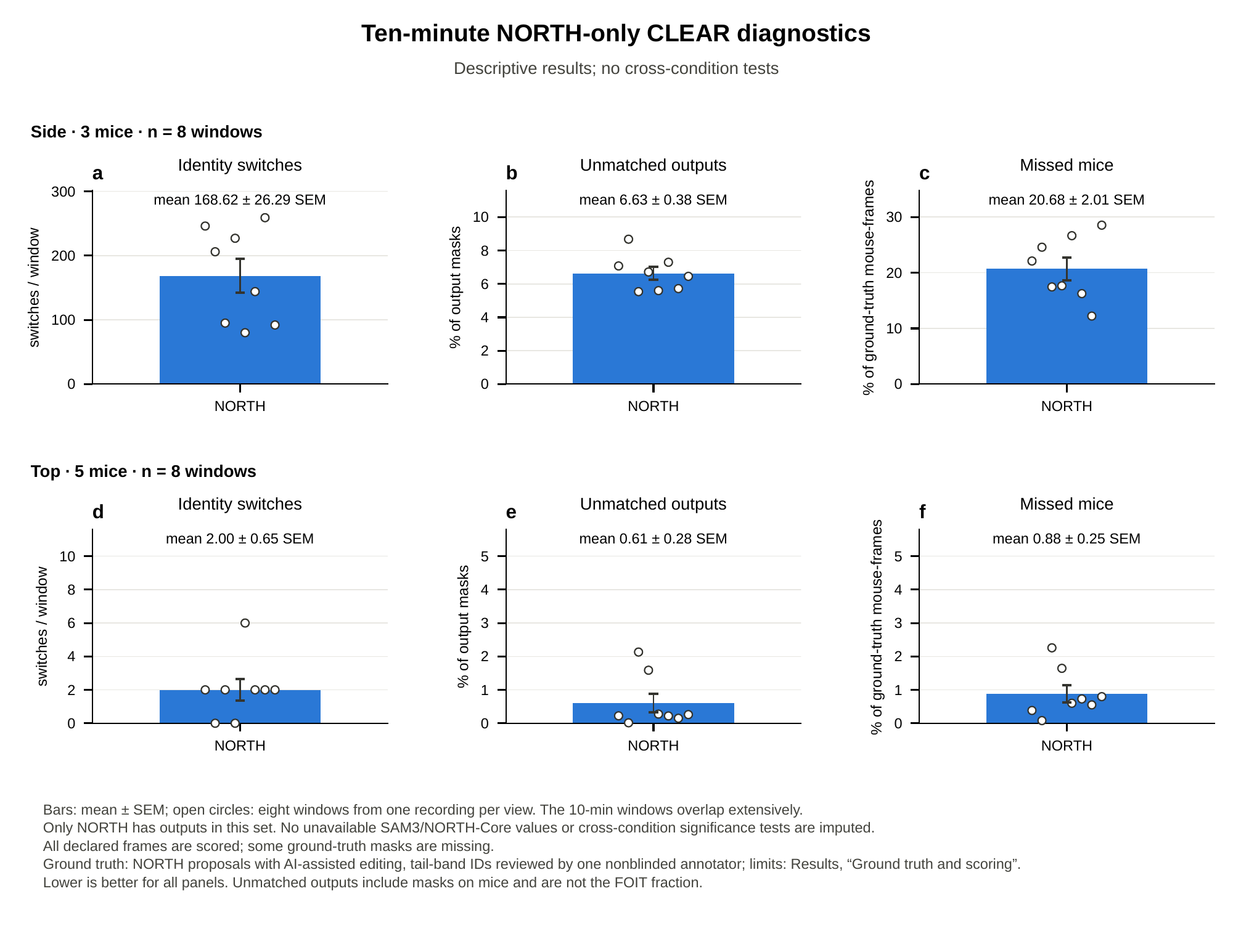}\par\else\noindent\makebox[\textwidth][c]{\includegraphics[width=174mm]{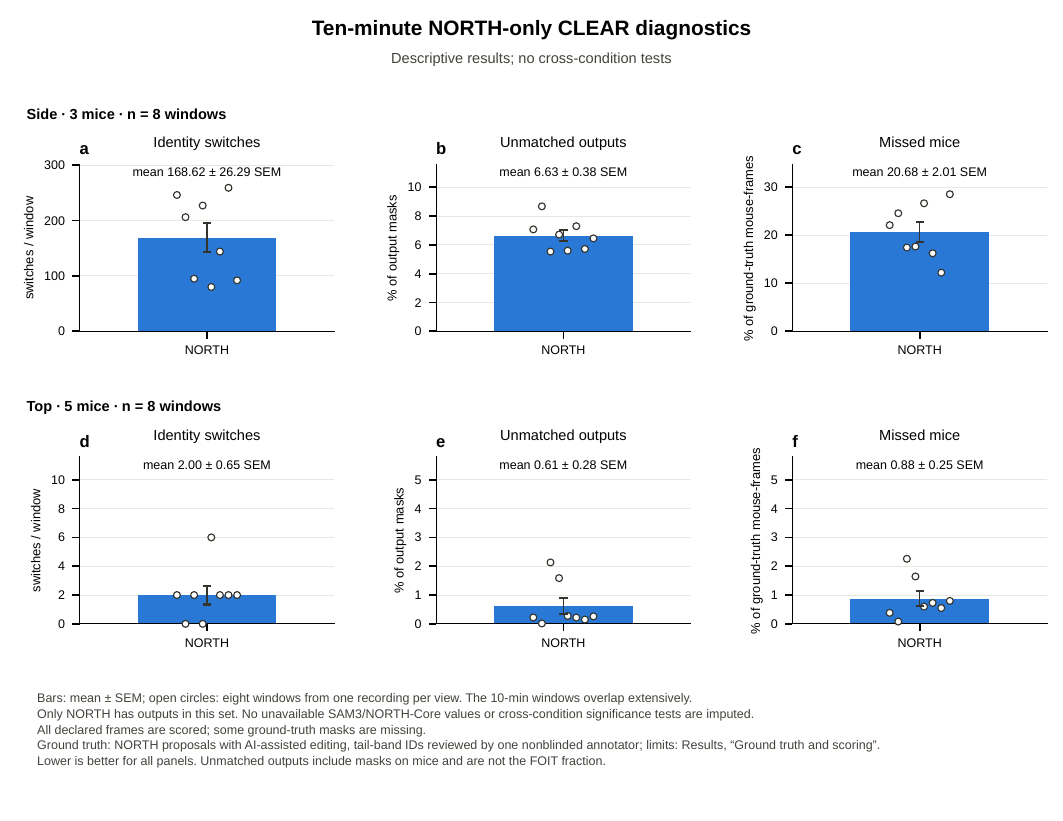}}\par\fi
\par\vspace{2mm}\noindent\begin{minipage}{\linewidth}\fontsize{8.7}{10.3}\selectfont
\textbf{Supplementary Figure S8 | Ten-minute NORTH-only CLEAR diagnostics.} Identity switches, unmatched outputs and missed mice for eight NORTH windows per view, side view (a–c) and top view (d–f), reported descriptively. No NORTH-Core 10-min execution or output is present in the retained records; the documented SAM3 failure was one unchunked attempt. These missing conditions are not assigned scores or cross-condition tests. Source overlap and the ground-truth coverage limits apply.

\end{minipage}\par\vspace{3mm}
\clearpage
\clearpage
\phantomsection\pdfbookmark[2]{Supplementary Figure S9}{figure-16}
\iflatexml\includegraphics[width=\linewidth]{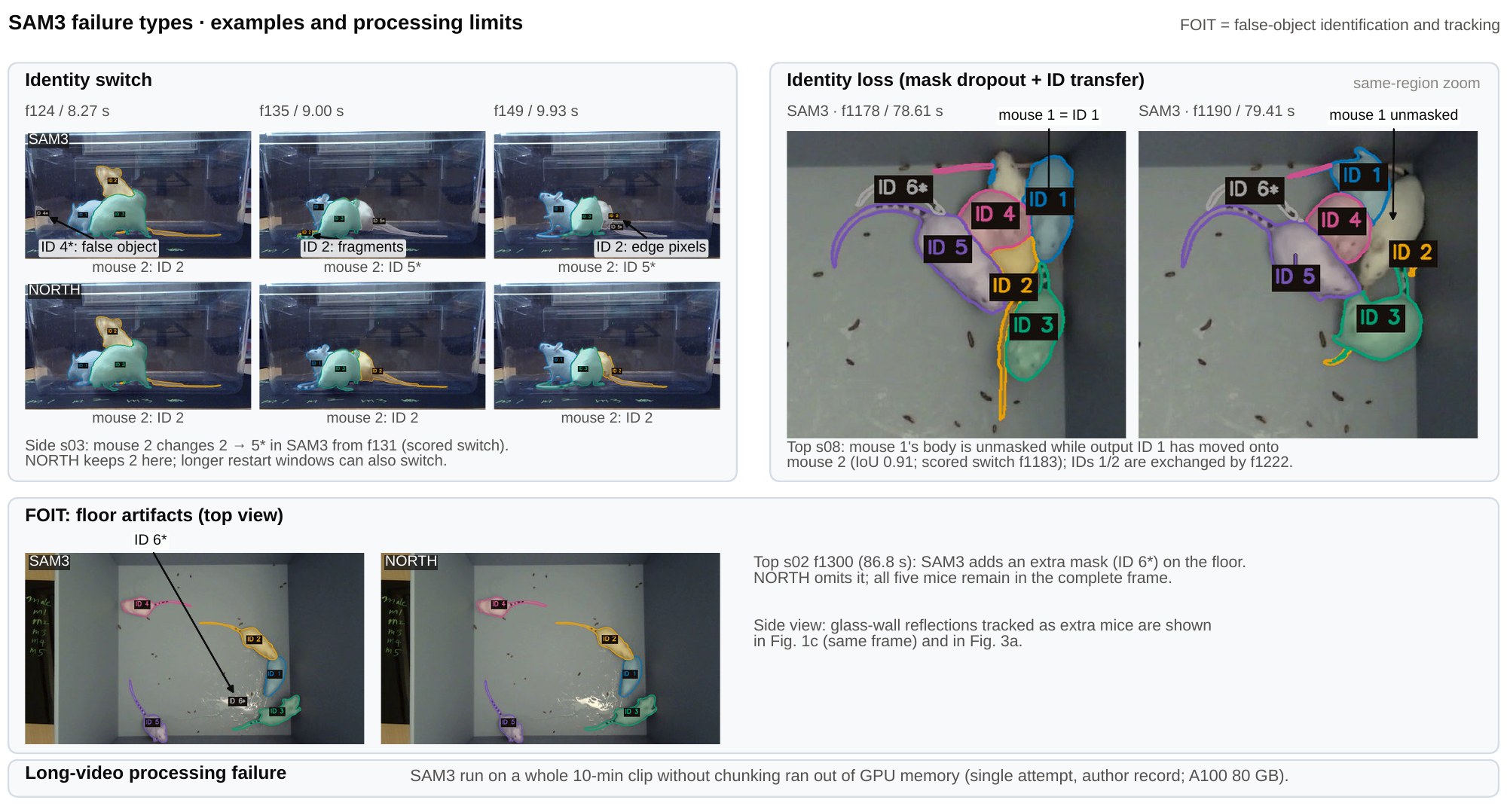}\par\else\noindent\makebox[\textwidth][c]{\includegraphics[width=174mm]{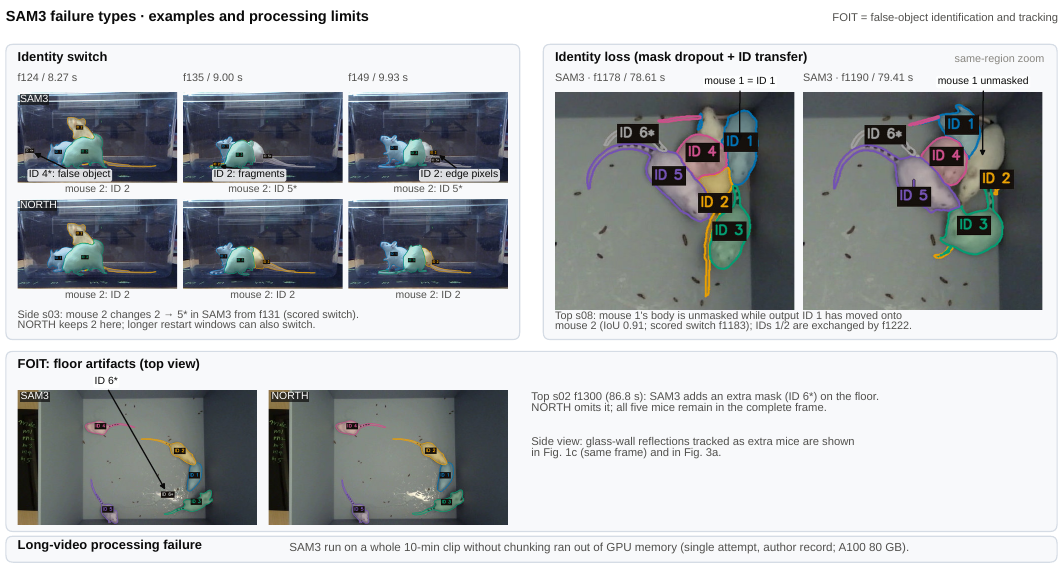}}\par\fi
\par\vspace{2mm}\noindent\begin{minipage}{\linewidth}\fontsize{8.7}{10.3}\selectfont
\textbf{Supplementary Figure S9 | SAM3 failure types: examples and processing limits.} Four bordered cards show three illustrated output failures and one reported long-video processing failure. The three illustrated failures use two-minute benchmark outputs: full source frames for the identity switch and the floor artifact, and a same-region zoom containing all five mice and their visible tails for the identity loss. Identity switch uses Side s03 f124/135/149: mouse 2 receives SAM3 output 5* from f131, while NORTH retains ID 2 in the selected frames (Supplementary Video 2). Callouts mark SAM3 outputs with IoU < 0.1 with every ground-truth mouse (ID 4* at f124; ID 2 at f135 and f149). Original-video inspection shows that ID 2 at f135 covers real tail/back fragments and at f149 covers tiny body-edge pixels. These masks meet the operational FOIT threshold but do not demonstrate non-mouse objects. This is a label change for one ground-truth mouse, not a verified reciprocal exchange. Some longer restarted windows covering the same source moment also have NORTH switches. Identity loss (mask dropout + ID transfer) uses Top s08 f1178/1190 (78.61/79.41 s): output ID 1 covers mouse 1 at f1178 (IoU 0.911); by f1190 it has moved onto mouse 2 (IoU 0.908; scored switch at f1183), and mouse 1's visible body has no SAM3 mask (maximum IoU 0.0012). IDs 1 and 2 are exchanged by f1222. The example precedes the handling interval and is not a NORTH recovery. FOIT: floor artifacts uses Top s02 f1300, where SAM3 output 6* has zero IoU with every ground-truth mask. The physical material of the floor patch is unconfirmed. The corresponding NORTH frames retain the ground-truth roster. The final card reports that a SAM3 run on a whole 10-min clip without chunking ran out of GPU memory (single attempt on a Hugging Face Space A100 80 GB; author record with screen captures, not a formal run log). NORTH processes long videos in chunks (Figure 1d); this is a processing observation, not an accuracy comparison. The detection-cost summary is in Figure 1c: NORTH reduces extra outputs but increases missed mice relative to SAM3. Selected frames illustrate local behavior, not error-free trajectories. Illustrations of individual mechanisms remain in the supplementary mechanism figures and are separate from the benchmark examples shown here. Supplementary Video 4 shows the floor artifact at f1300 in context.

\end{minipage}\par\vspace{3mm}
\clearpage
\clearpage
\phantomsection\pdfbookmark[2]{Supplementary Figure S10}{figure-17}
\iflatexml\includegraphics[width=\linewidth]{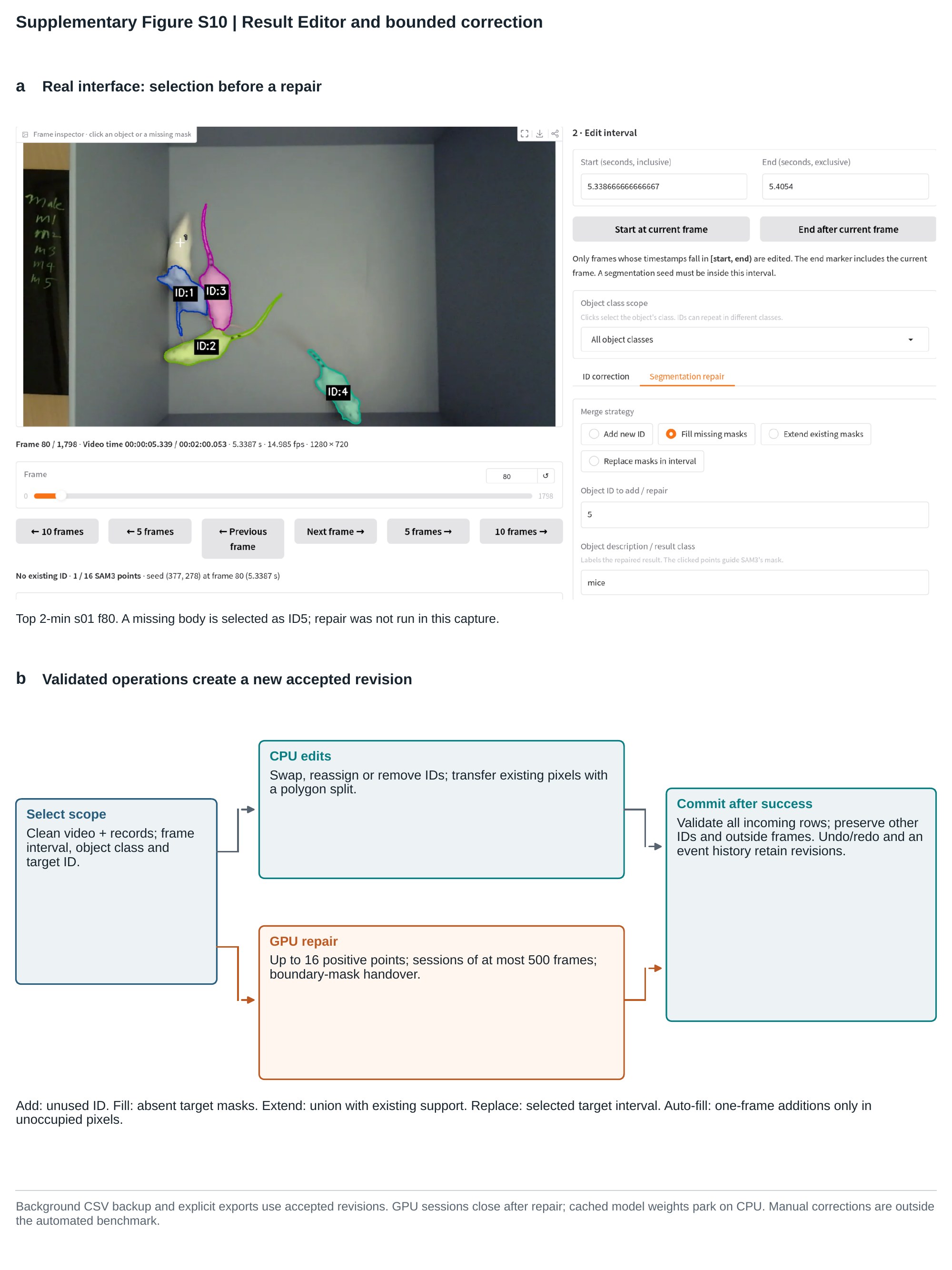}\par\else\noindent\makebox[\textwidth][c]{\includegraphics[width=174mm]{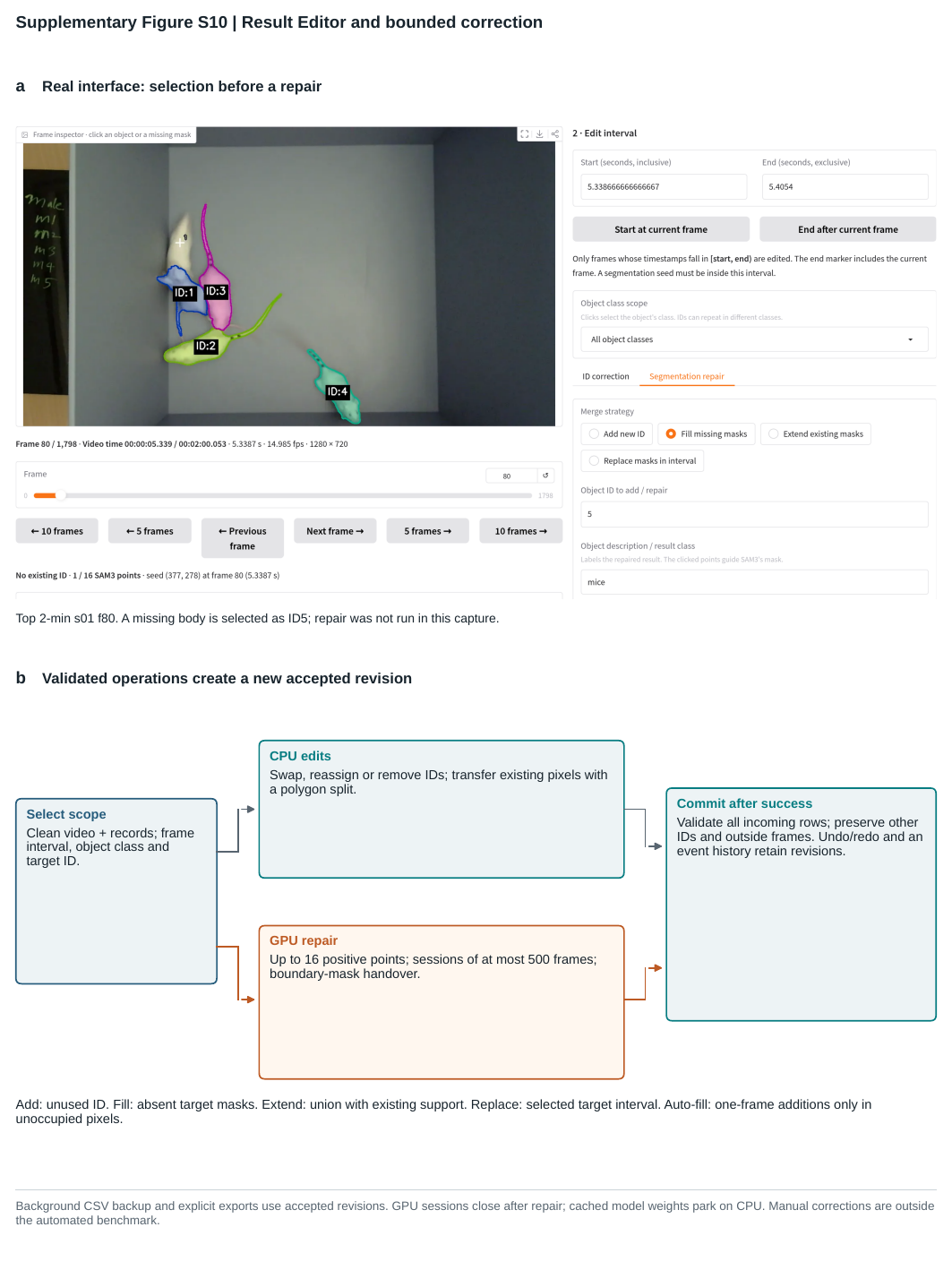}}\par\fi
\par\vspace{2mm}\noindent\begin{minipage}{\linewidth}\fontsize{8.7}{10.3}\selectfont
\textbf{Supplementary Figure S10 | Result Editor and bounded correction.} (a) Actual current interface with Top 2-min s01 f80 selected for missing-body repair as ID5. The screenshot shows preparation only: repair was not run and the saved ground truth was unchanged. (b) Prompt-scoped CPU edits and bounded GPU repairs produce a new accepted revision after validation. Fill, Extend, Replace and single-frame auto-fill have different geometry semantics, described in SM7. Undo/redo, background CSV backup and explicit exports operate on accepted revisions. Corrections update masks and records through CPU edits or frozen-model inference, without fine-tuning. This user-directed path is separate from the automatic evaluation.

\end{minipage}\par\vspace{3mm}
\clearpage
\clearpage
\phantomsection\pdfbookmark[2]{Supplementary Figure S11}{figure-18}
\iflatexml\includegraphics[width=\linewidth]{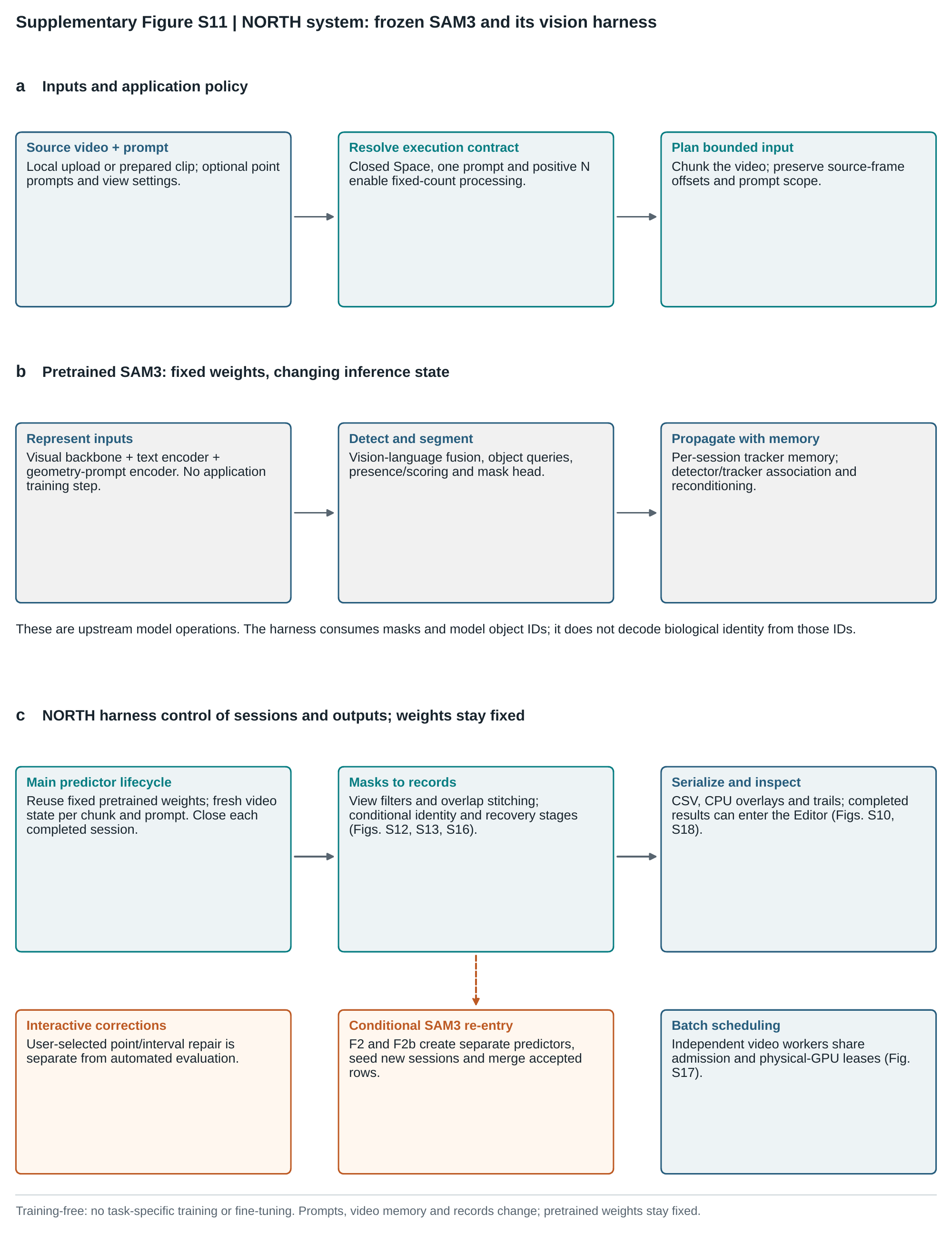}\par\else\noindent\makebox[\textwidth][c]{\includegraphics[width=174mm]{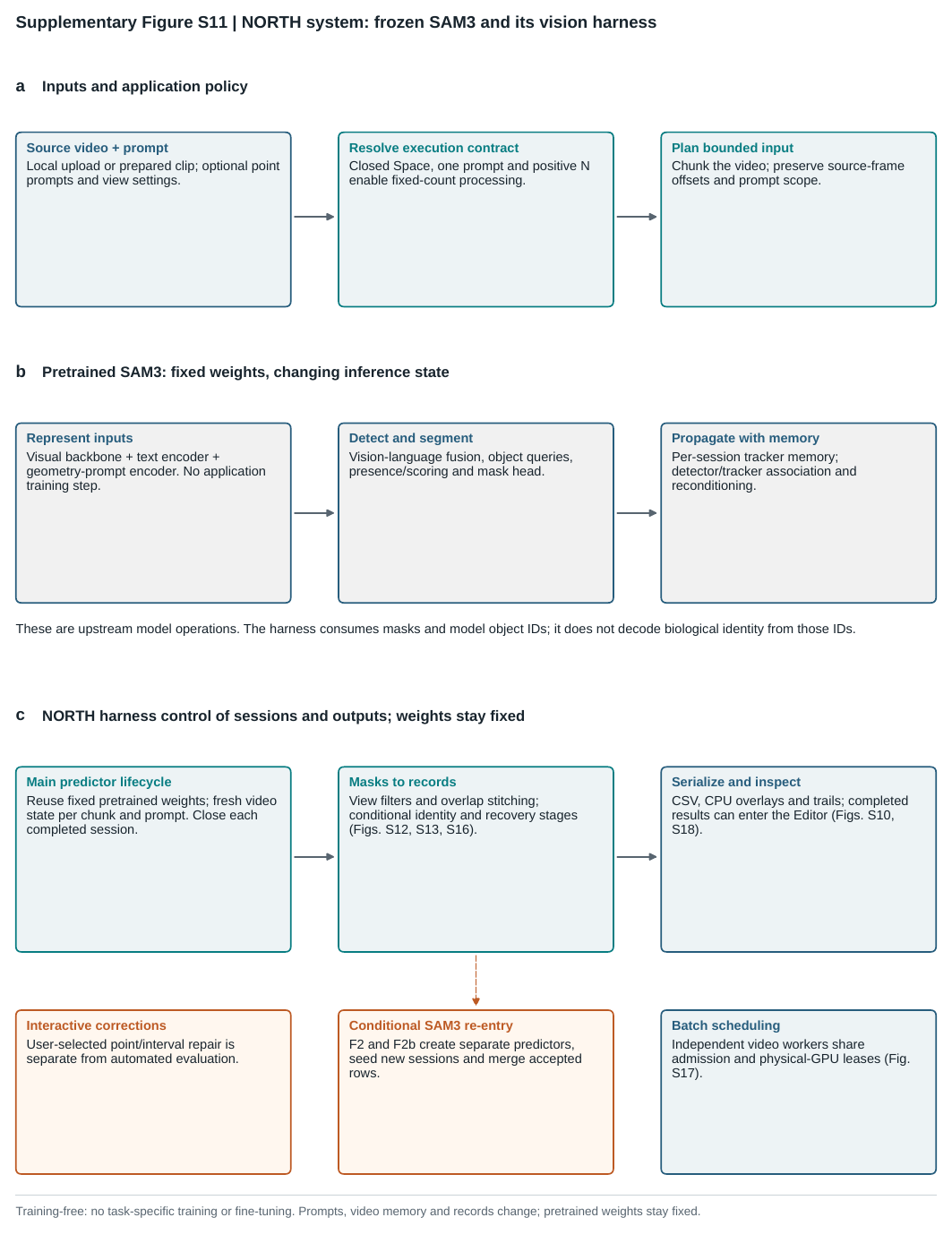}}\par\fi
\par\vspace{2mm}\noindent\begin{minipage}{\linewidth}\fontsize{8.7}{10.3}\selectfont
\textbf{Supplementary Figure S11 | NORTH system: frozen SAM3 and its vision harness.} NORTH combines frozen SAM3 with a training-free vision harness; the harness controls inference and output records while preserving the model's pretrained weights. (a) Input and execution policy resolve the semantic prompt, closed-population contract and bounded video preparation. (b) The bundled frozen SAM3 model provides visual/text/geometry representations, detection/segmentation and memory-based propagation. (c) NORTH's harness manages session lifetimes, records and conditional recovery; Editor corrections and batch scheduling are separate application paths. Arrows denote data flow, not training or measured latency. The diagram describes the current implementation, not a reconstruction of historical benchmark settings.

\end{minipage}\par\vspace{3mm}
\clearpage
\clearpage
\phantomsection\pdfbookmark[2]{Supplementary Figure S12}{figure-19}
\iflatexml\includegraphics[width=\linewidth]{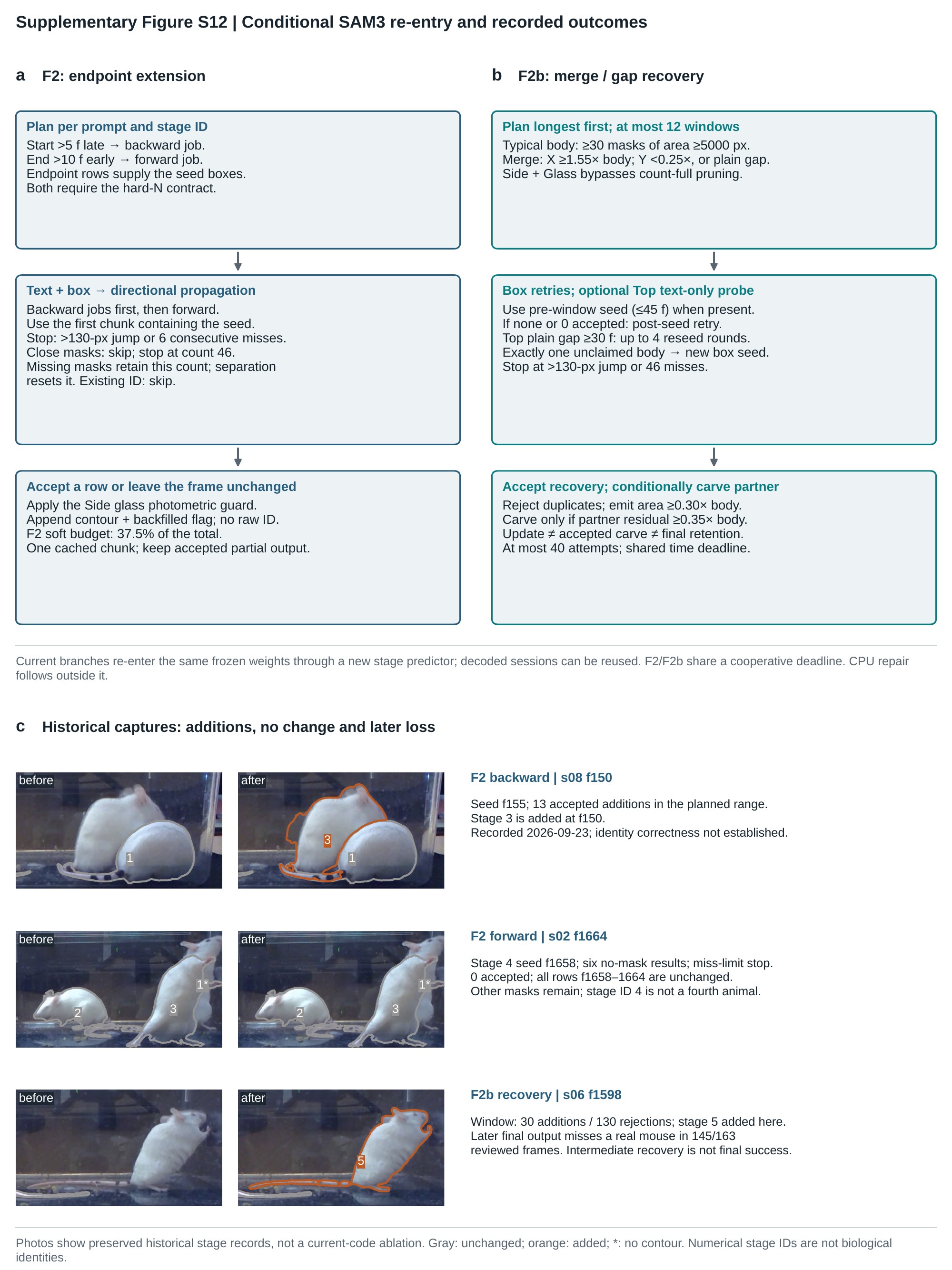}\par\else\noindent\makebox[\textwidth][c]{\includegraphics[width=164mm]{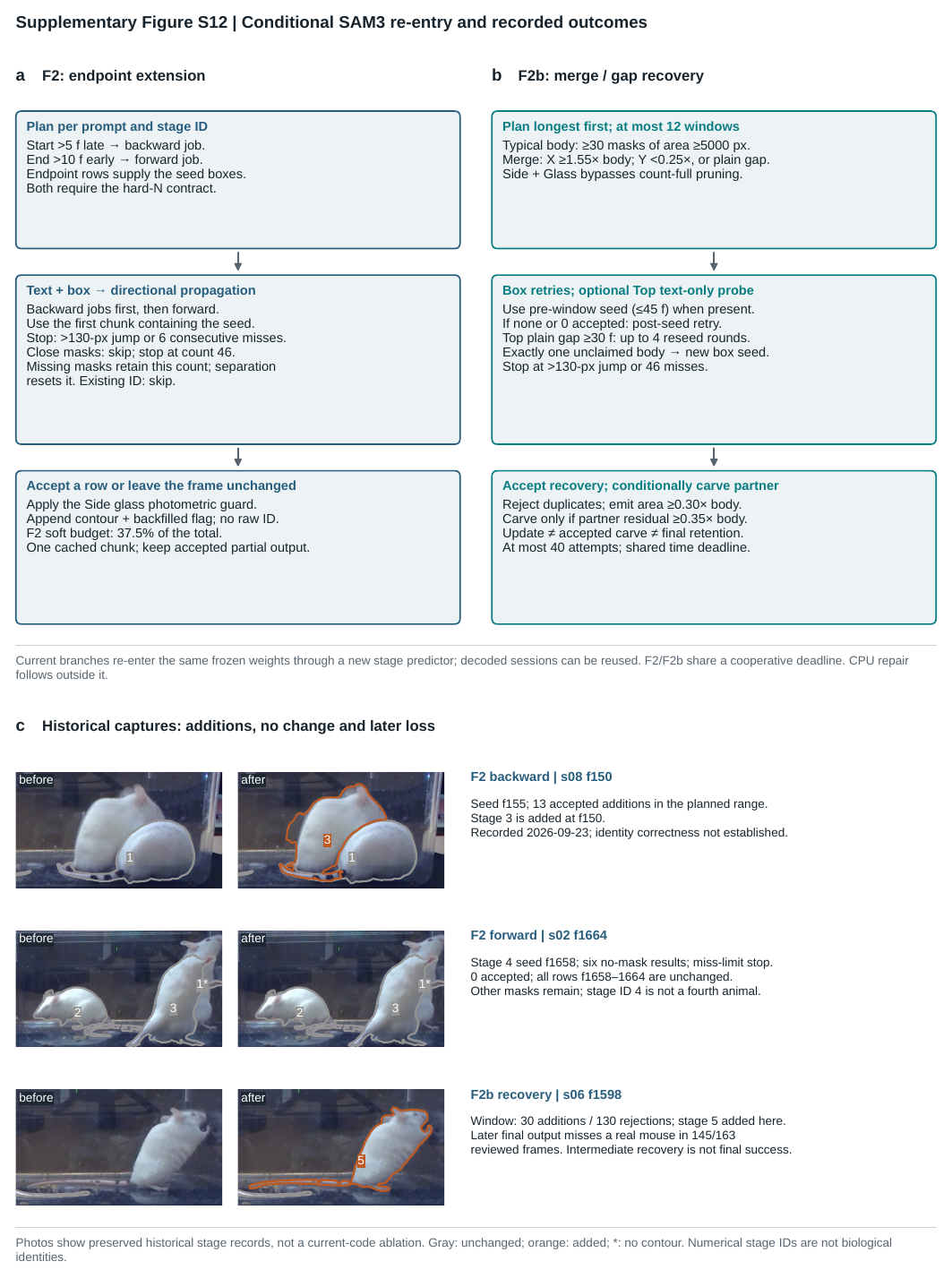}}\par\fi
\par\vspace{2mm}\noindent\begin{minipage}{\linewidth}\fontsize{8.7}{10.3}\selectfont
\textbf{Supplementary Figure S12 | Conditional SAM3 re-entry and recorded outcomes.} (a, b) F2 and F2b re-prompt SAM3 with unchanged pretrained weights. Current-source schematics (a, F2; b, F2b) are paired with separately preserved historical observations (c). F2 backward recovery in s08 adds stage label 3 support at f150 from seed f155. A forward s02 attempt at f1658–1664 accepts no rows after six \texttt{no\_\allowbreak{}mask} rejections. In s06, F2b adds support at f1598, but later F3/final output removes the recovered real body; intermediate acceptance is not final recovery. Displayed numbers are stage labels, not tail-mark identities. No accepted carve or current-code end-to-end rerun is claimed. Supplementary Data 1 (Supplementary Table S10) identifies the executed files and their hashes for the four instrumented runs.

\end{minipage}\par\vspace{3mm}
\clearpage
\clearpage
\phantomsection\pdfbookmark[2]{Supplementary Figure S13}{figure-20}
\iflatexml\includegraphics[width=\linewidth]{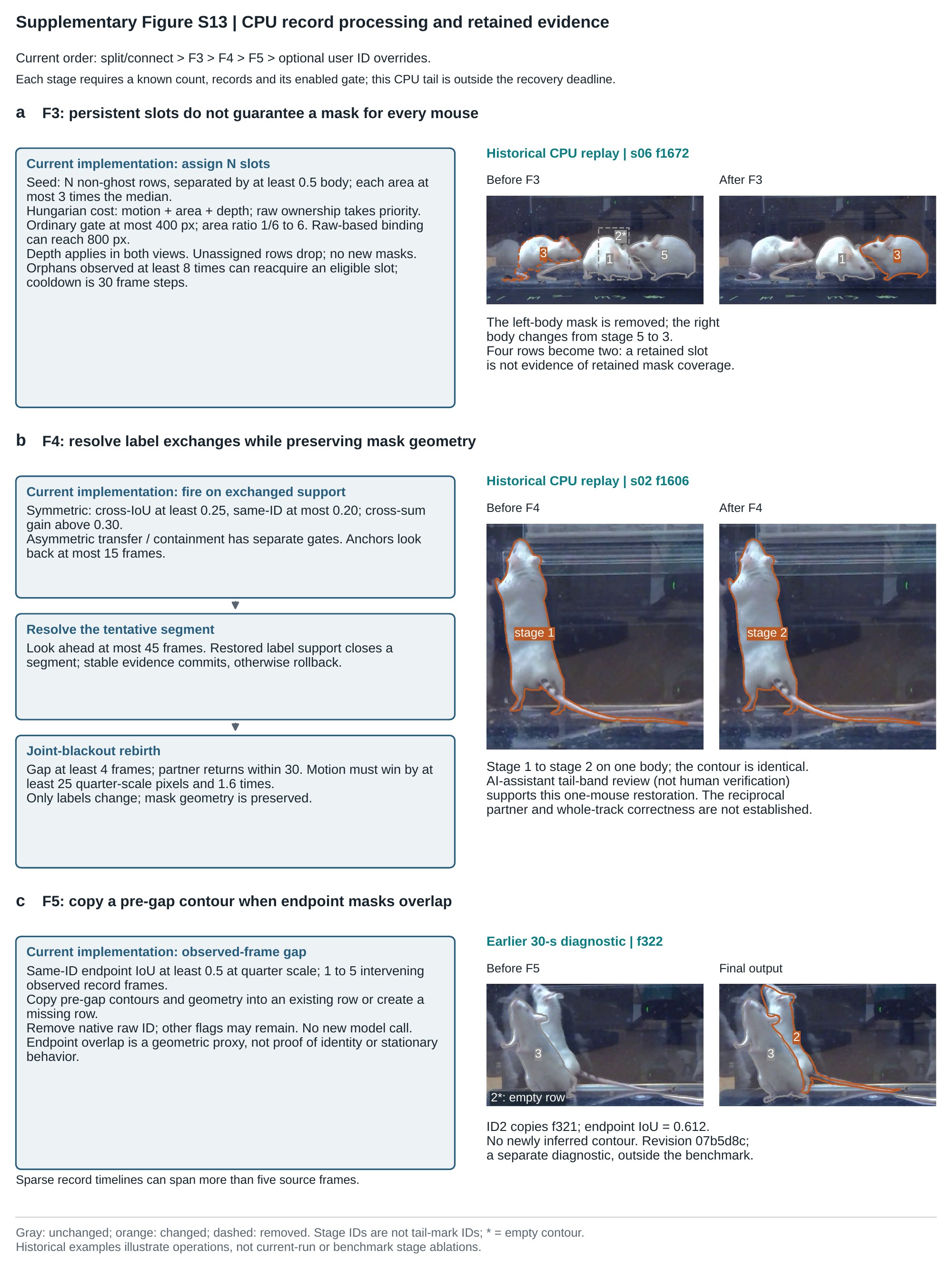}\par\else\noindent\makebox[\textwidth][c]{\includegraphics[width=164mm]{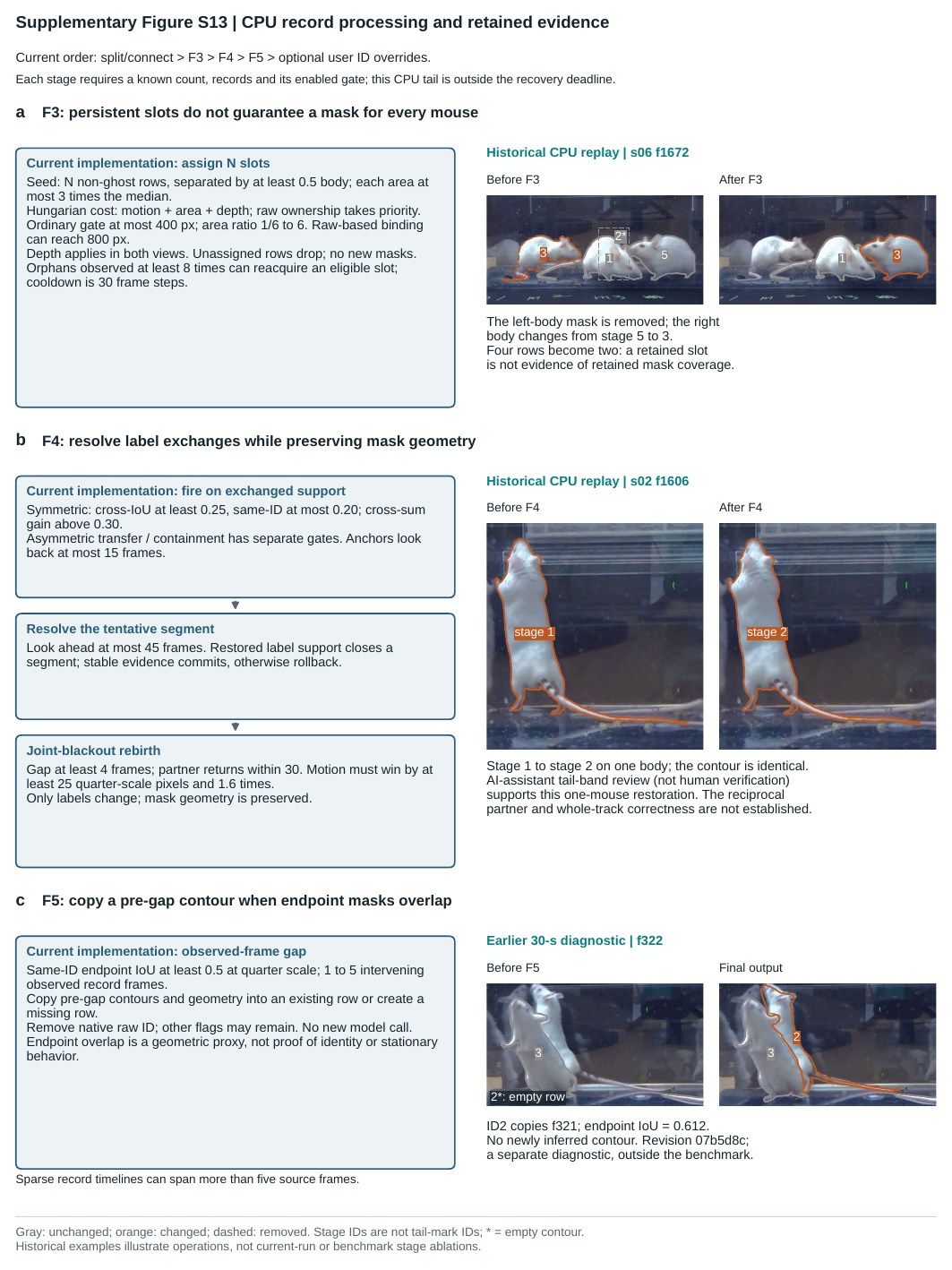}}\par\fi
\par\vspace{2mm}\noindent\begin{minipage}{\linewidth}\fontsize{8.7}{10.3}\selectfont
\textbf{Supplementary Figure S13 | CPU record processing and retained evidence.} The diagram separates offline tracklet splitting/connection and F3 fixed-roster assignment (a), F4 label transpositions (b) and F5 contour copying (c). These harness stages transform records without optimizing model parameters. F3 can drop a real mask; F4 changes labels without changing pixels; F5 supplies copied support without a new model observation. Historical examples retain their replay/diagnostic scope. The s02 F4 illustration (panel b: stage 1 to stage 2) concerns one initial-label restoration supported by Codex assistant image inspection of the tail bands, not human verification; it is not an independently adjudicated two-animal exchange. The F5 f322 example belongs to a separate 30-s diagnostic with endpoint IoU 0.612. Supplementary Data 1 (Supplementary Table S10) lists the file hashes recorded for the historical instrumented runs.

\end{minipage}\par\vspace{3mm}
\clearpage
\clearpage
\phantomsection\pdfbookmark[2]{Supplementary Figure S14}{figure-21}
\iflatexml\includegraphics[width=\linewidth]{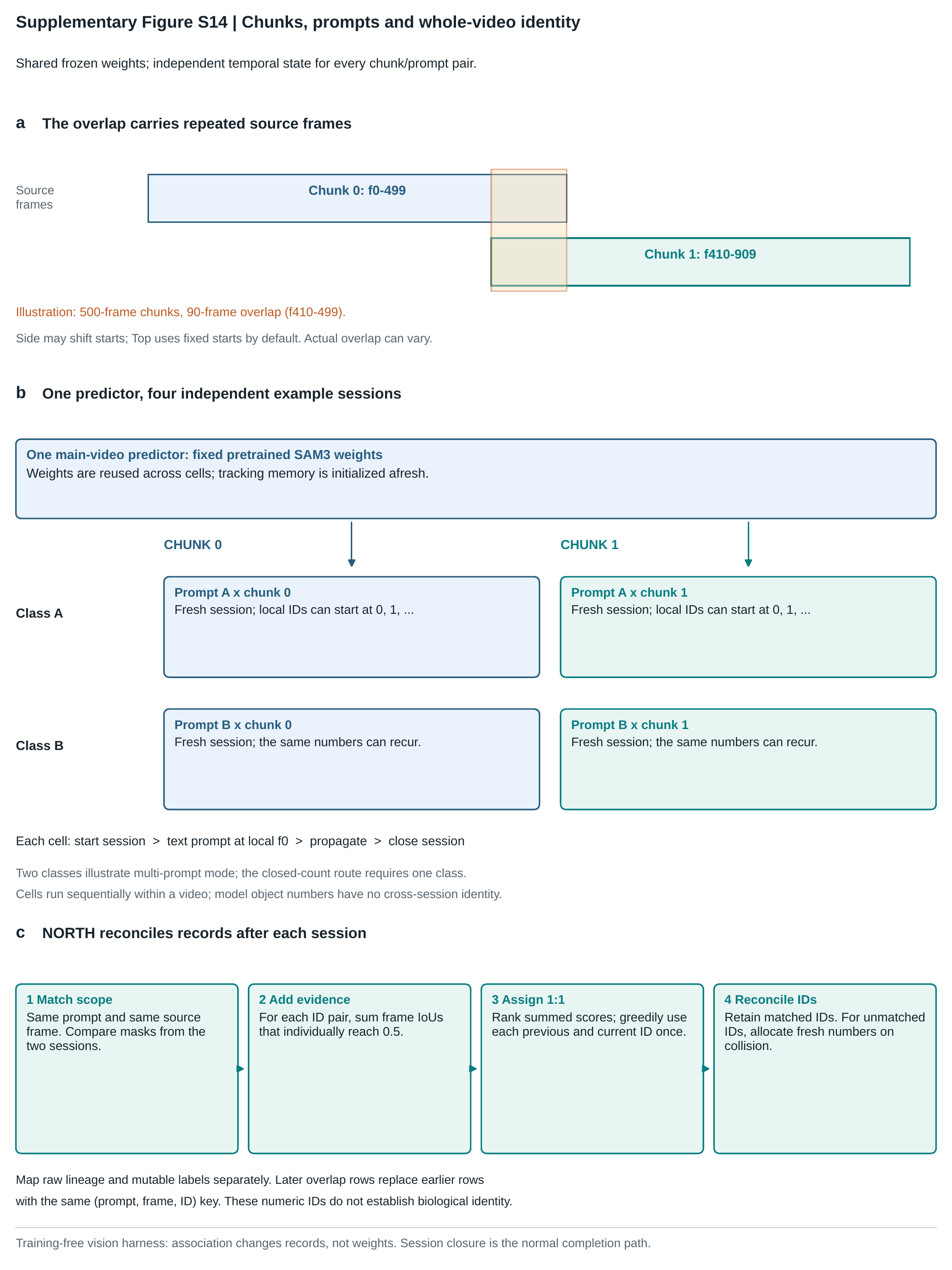}\par\else\noindent\makebox[\textwidth][c]{\includegraphics[width=174mm]{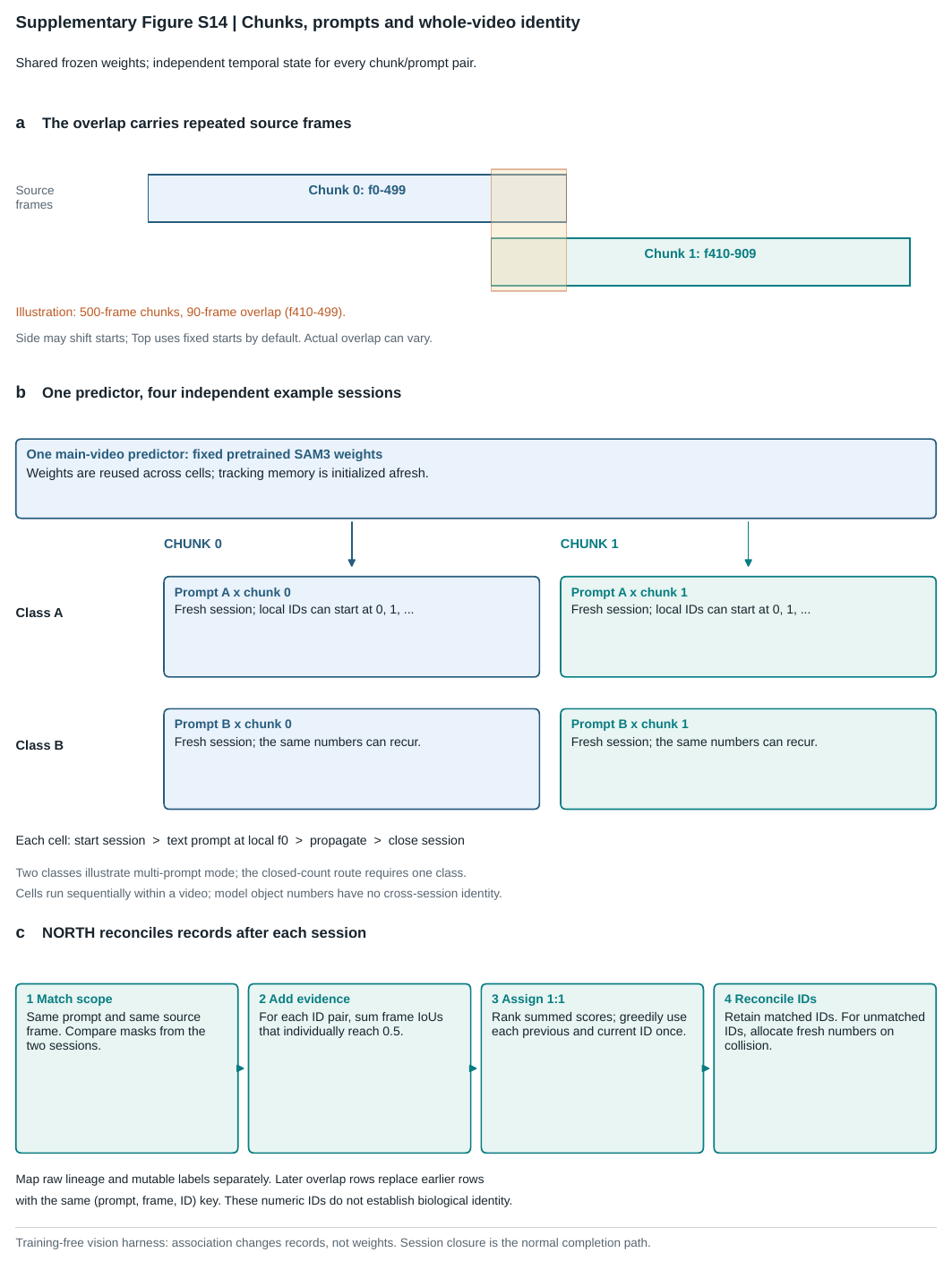}}\par\fi
\par\vspace{2mm}\noindent\begin{minipage}{\linewidth}\fontsize{8.7}{10.3}\selectfont
\textbf{Supplementary Figure S14 | Chunks, prompts and whole-video identity.} (a) A 500-frame, 90-frame-overlap illustration shows repeated source frames; Side anchor adjustment can change actual boundaries. (b) Chunk/prompt cells reuse fixed pretrained weights but initialize independent temporal state and run sequentially within a video. Two prompts illustrate multi-class mode; the closed-count route requires one. (c) Same-frame IoUs reaching 0.5 contribute to summed pair scores for greedy one-to-one association. Raw lineage and application labels are mapped separately; collisions receive fresh numbers and later duplicate-key rows replace earlier rows. Numeric continuity does not establish biological identity.

\end{minipage}\par\vspace{3mm}
\clearpage
\clearpage
\phantomsection\pdfbookmark[2]{Supplementary Figure S15}{figure-22}
\iflatexml\includegraphics[width=\linewidth]{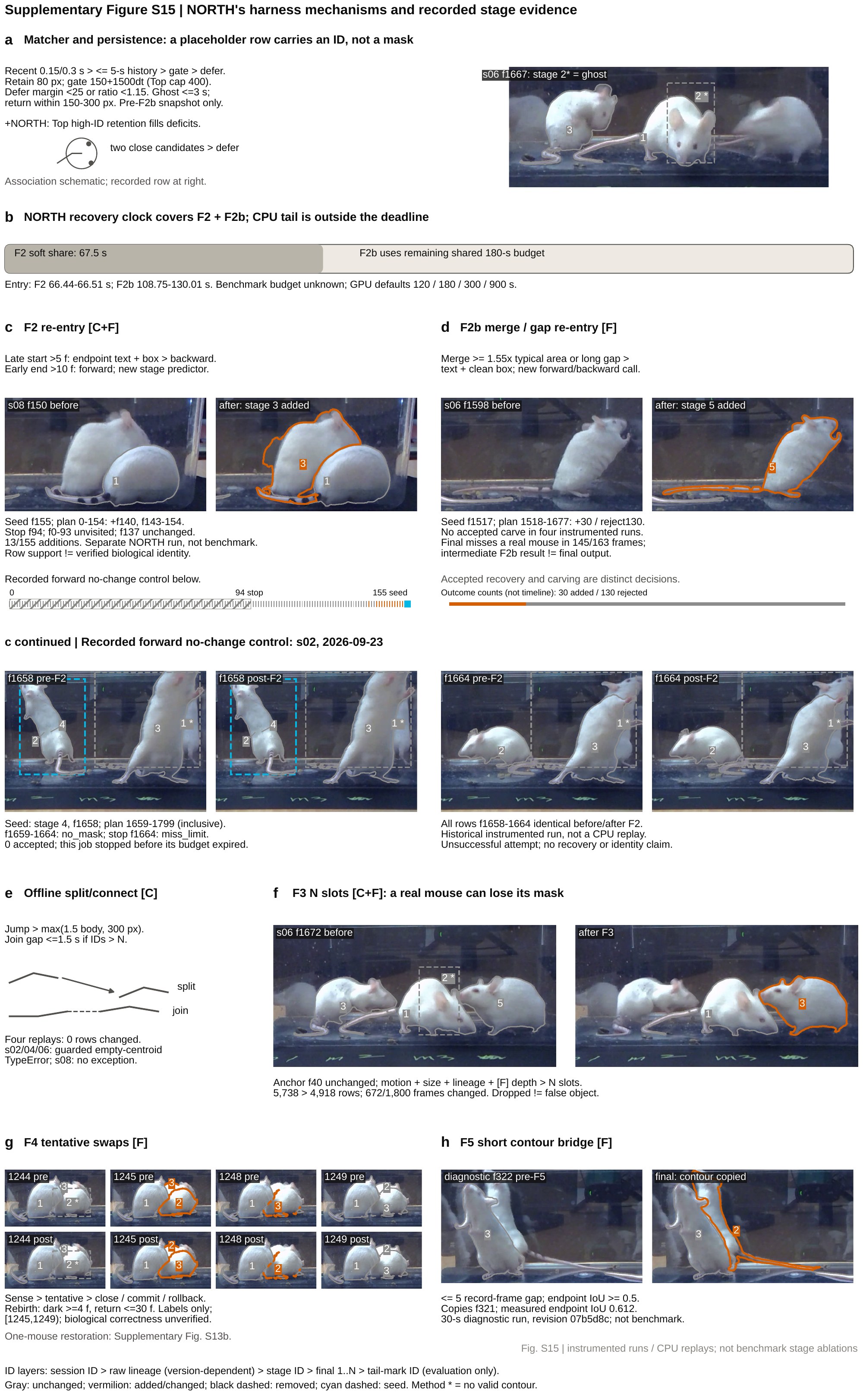}\par\else\noindent\makebox[\textwidth][c]{\includegraphics[width=156mm]{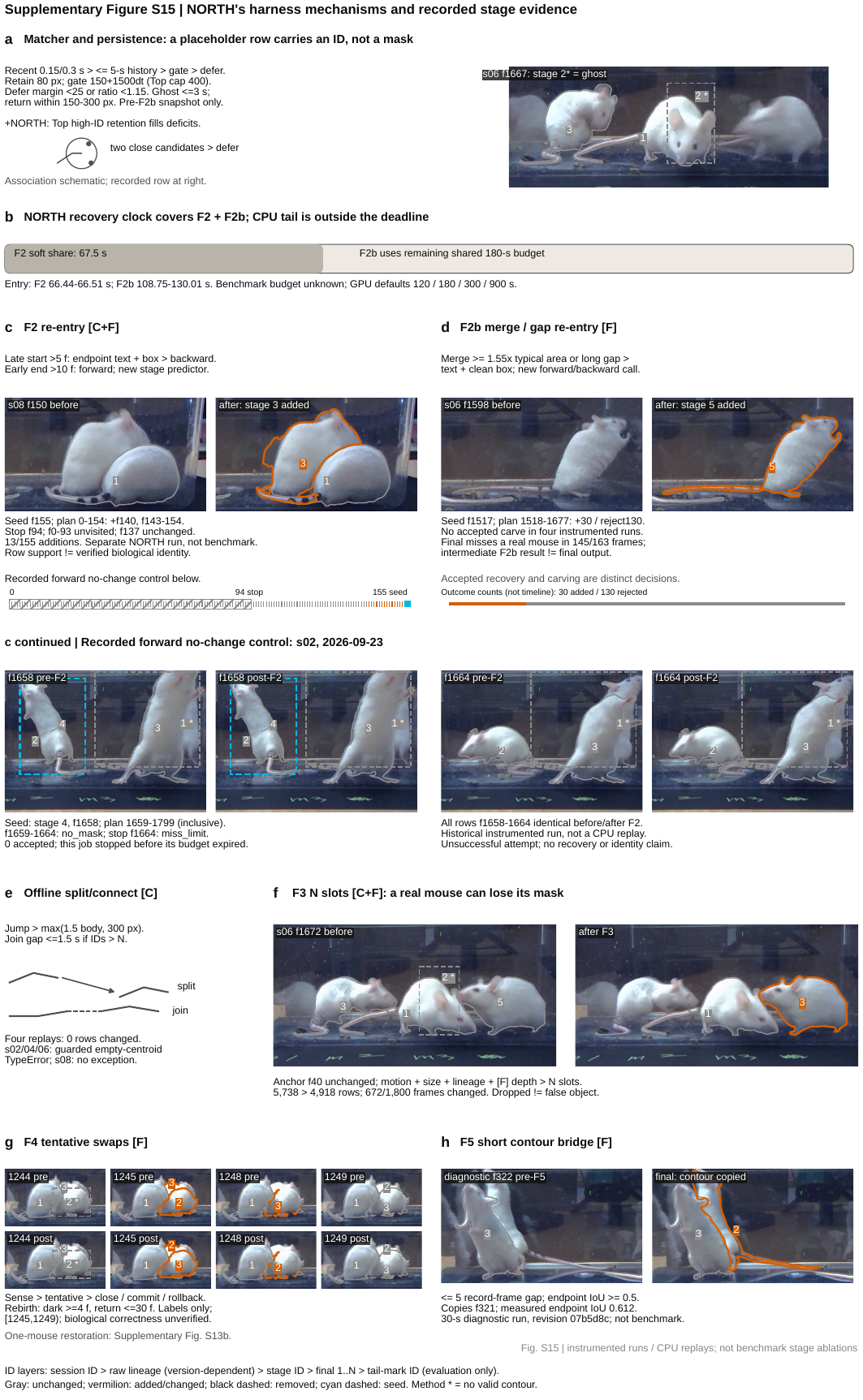}}\par\fi
\par\vspace{2mm}\noindent\begin{minipage}{\linewidth}\fontsize{8.7}{10.3}\selectfont
\textbf{Supplementary Figure S15 | NORTH's harness mechanisms and recorded stage evidence.} (a) Real pre-F2b contour-free record at f1667. (b) The measured 180-s instrumented-run recovery budget; the benchmark recovery budget was not fully recorded. (c) F2 s08 f150 before/after, plus the unsuccessful forward s02 stage-ID4 attempt: seed f1658 and stop f1664 have unchanged pre/post rows; six \texttt{no\_\allowbreak{}mask} rejections cause \texttt{miss\_\allowbreak{}limit}, with zero accepted operations and no job-level budget limit. These are captured stages of the 23 September 2026 instrumented run, not a CPU replay or new inference. (d) F2b s06 f1598 before/after, with final-output loss disclosed: 145 of 163 relevant final frames lack the recovered mouse. (e) Split/connect changes zero rows in four CPU replays; three encounter a guarded empty-centroid TypeError. (f) F3 s06 f1672 before/after, including a dropped real-mouse mask. (g) F4 s06 before/after at f1244, f1245, f1248 and f1249: a four-frame relabeling interval with unchanged flanking controls, not independently tail-mark verified. (h) F5 f322 from a separate 30-s diagnostic run (revision \texttt{07b5d8c}). Stage-label and change-status legends distinguish SAM3 session IDs, raw lineage, stage IDs, final output IDs and tail-mark IDs. F2/F2b captures are outside the benchmark; later processing may remove their additions, and final s06 f1678 has ID3 on a reflection. Sequential matching and persistence are illustrated schematically; the record snapshot does not isolate their effects. Supplementary Figure S13b supplies a separate one-animal F4 restoration example with its stated validation limits. Execution order, data objects and the NORTH-Core/NORTH membership badges are in Supplementary Figure S1. A method asterisk denotes a contour-free record, unlike an outcome asterisk for an ID outside the roster.

\end{minipage}\par\vspace{3mm}
\clearpage
\clearpage
\phantomsection\pdfbookmark[2]{Supplementary Figure S16}{figure-23}
\iflatexml\includegraphics[width=\linewidth]{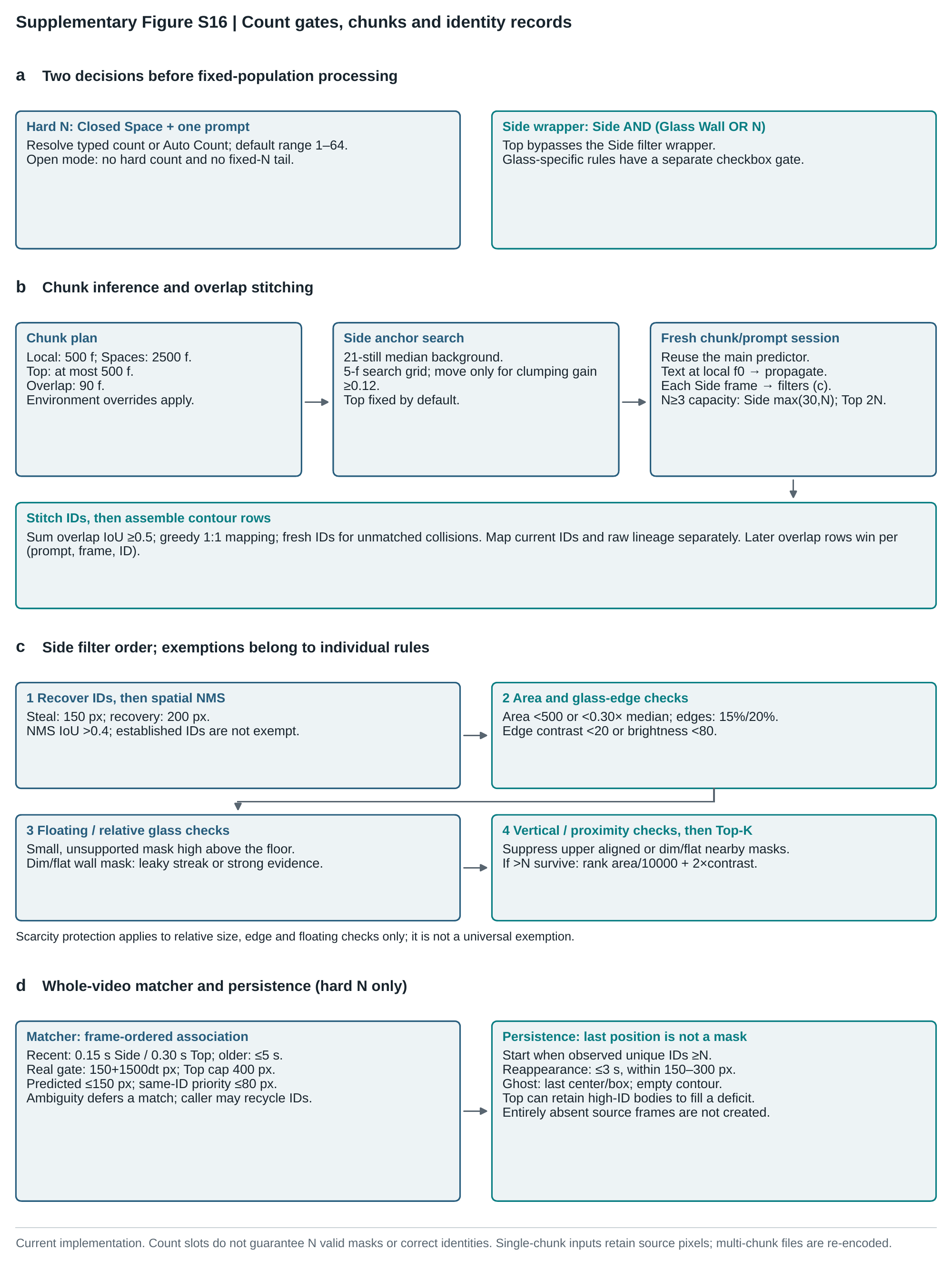}\par\else\noindent\makebox[\textwidth][c]{\includegraphics[width=174mm]{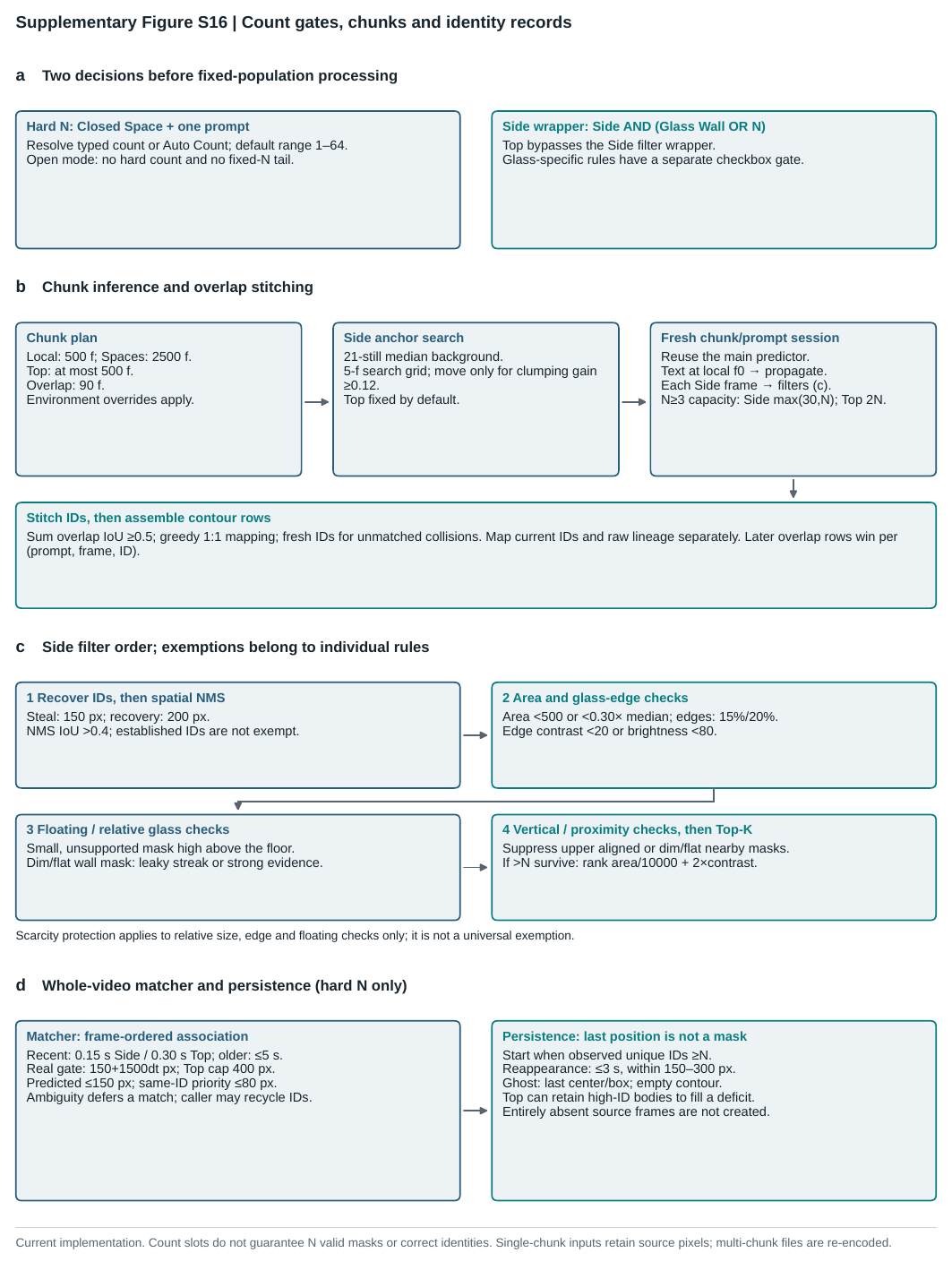}}\par\fi
\par\vspace{2mm}\noindent\begin{minipage}{\linewidth}\fontsize{8.7}{10.3}\selectfont
\textbf{Supplementary Figure S16 | Count gates, chunks and identity records.} The current-source schematic separates the fixed-count execution gate (a), chunk/session boundaries and overlap association (b), Side filtering (c), and frame-ordered matching and persistence (d) as inference-time harness rules around frozen SAM3. Supplementary Figure S14 expands the chunk/session and identity mapping portion. Raw lineage and mutable application labels are distinct. A contour-free persistence row represents missing mask support. Filter protection and matcher deferral are local decisions, not guarantees that a candidate survives later rules or retains its original label. The diagram does not assert stage-isolated improvements for branches without captured pre/post observations.

\end{minipage}\par\vspace{3mm}
\clearpage
\clearpage
\phantomsection\pdfbookmark[2]{Supplementary Figure S17}{figure-24}
\iflatexml\includegraphics[width=\linewidth]{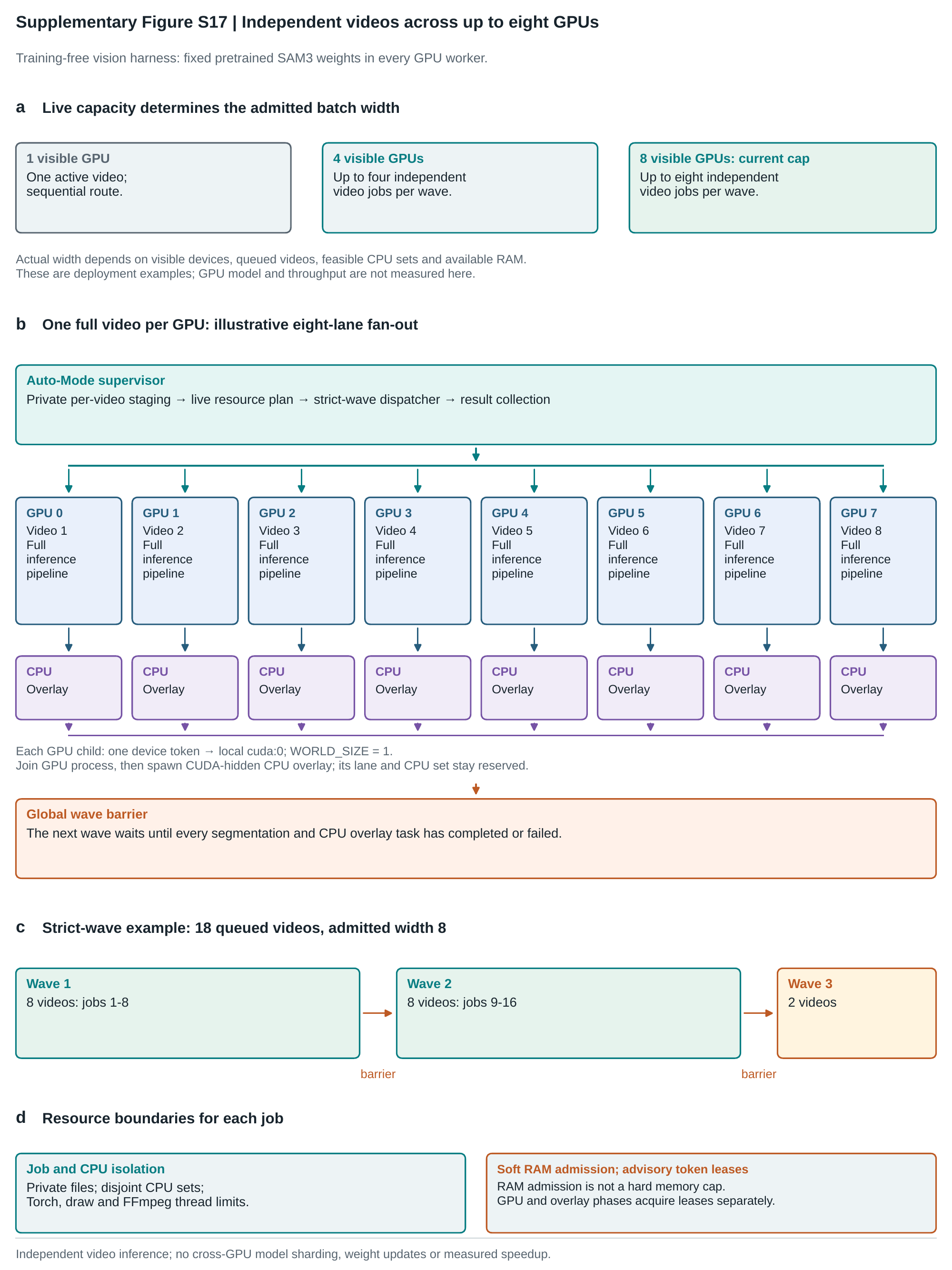}\par\else\noindent\makebox[\textwidth][c]{\includegraphics[width=174mm]{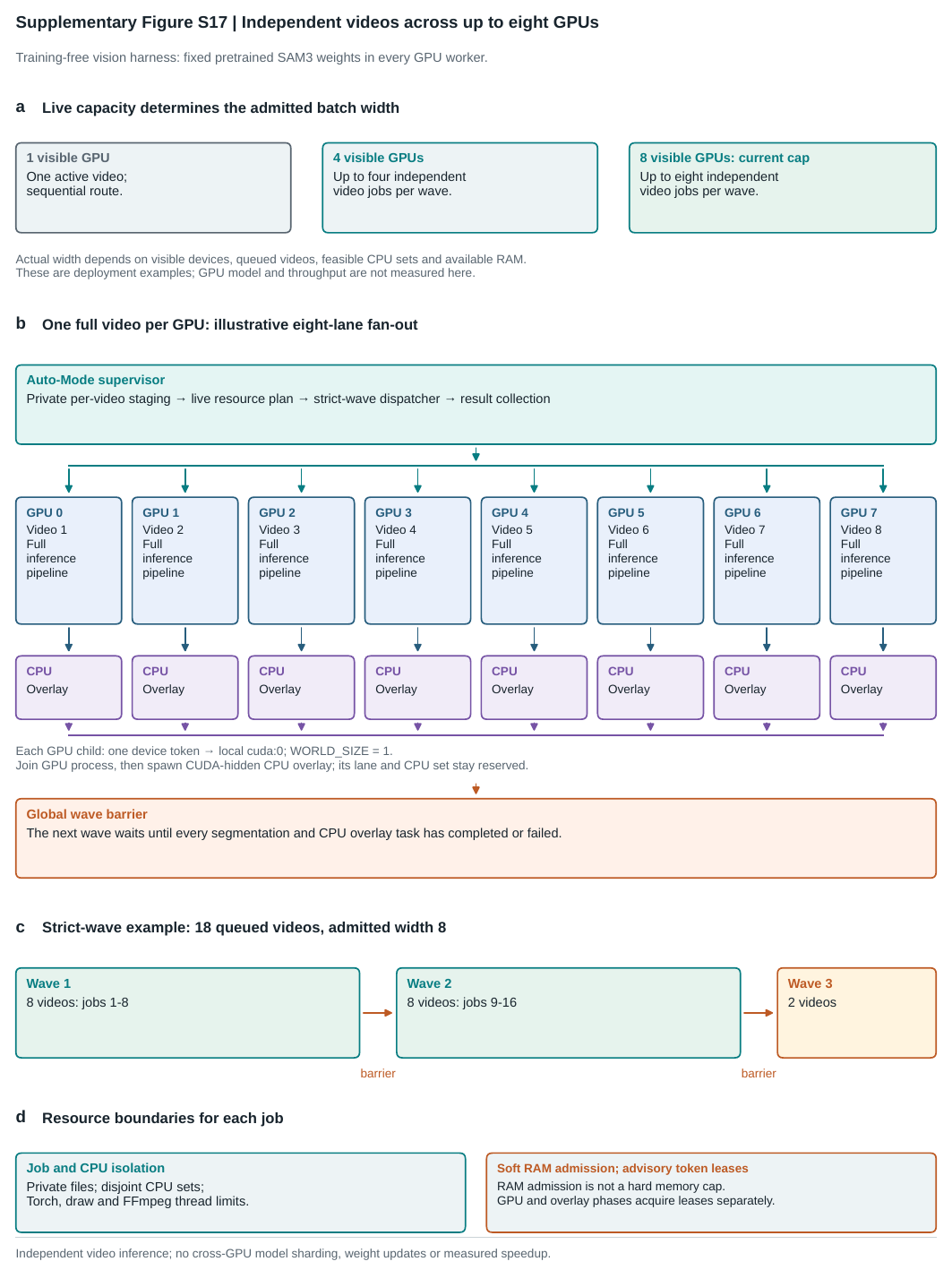}}\par\fi
\par\vspace{2mm}\noindent\begin{minipage}{\linewidth}\fontsize{8.7}{10.3}\selectfont
\textbf{Supplementary Figure S17 | Independent videos across up to eight GPUs.} (a) Live GPU capacity, CPU feasibility and soft RAM admission determine independent-video concurrency with fixed pretrained SAM3 weights. (b) Eight illustrative GPU-process lanes each run a complete video, followed by a CUDA-hidden CPU overlay; each GPU child sees local \texttt{cuda:0}. (c) Eighteen videos at admitted width eight form strict waves of 8 + 8 + 2; every active lane finishes or fails before the next wave starts. (d) Private job files, disjoint CPU sets and thread limits control resources. RAM admission is soft. GPU and overlay leases are acquired separately while each logical lane remains reserved. No timings or speedup are measured.

\end{minipage}\par\vspace{3mm}
\clearpage
\clearpage
\phantomsection\pdfbookmark[2]{Supplementary Figure S18}{figure-25}
\iflatexml\includegraphics[width=\linewidth]{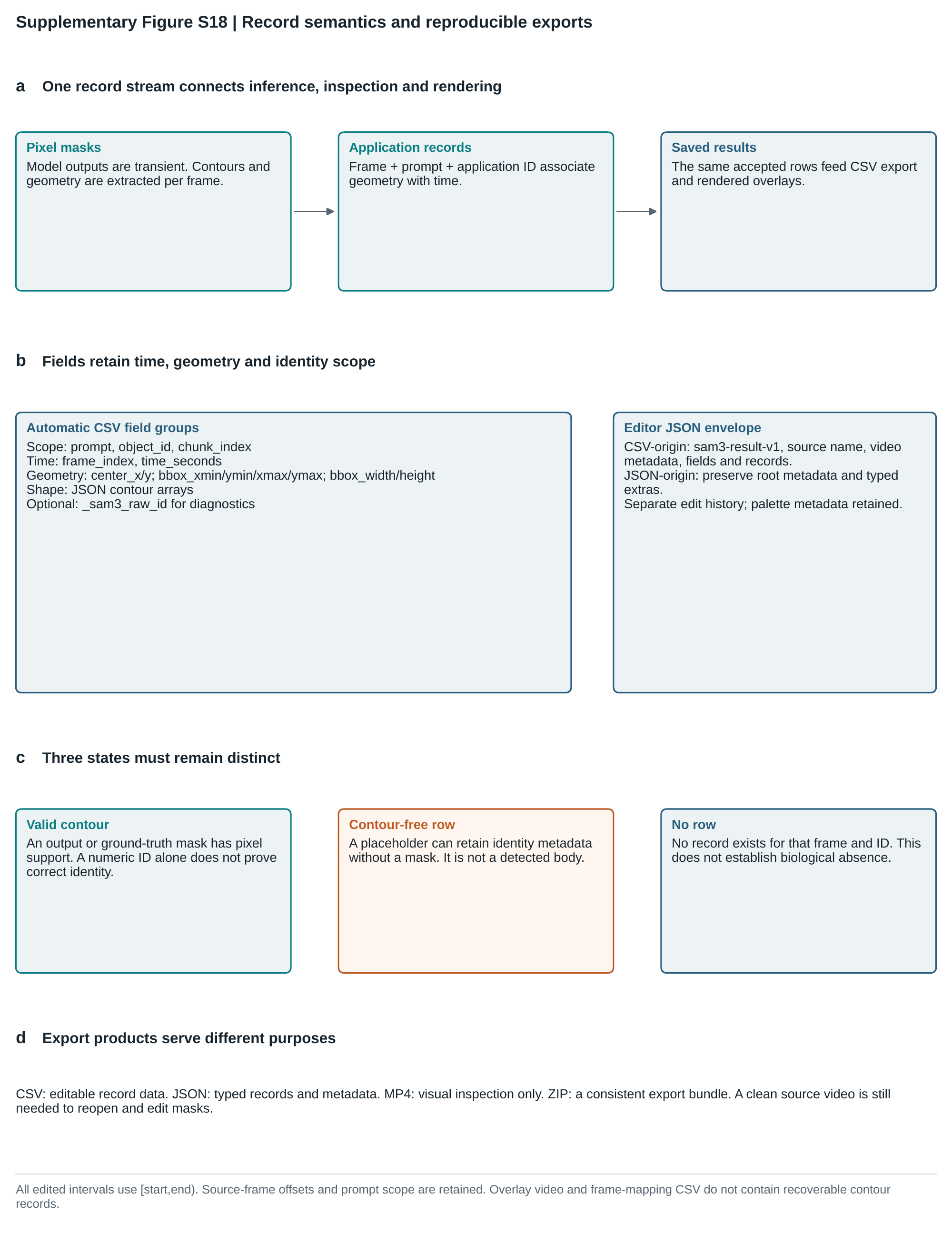}\par\else\noindent\makebox[\textwidth][c]{\includegraphics[width=174mm]{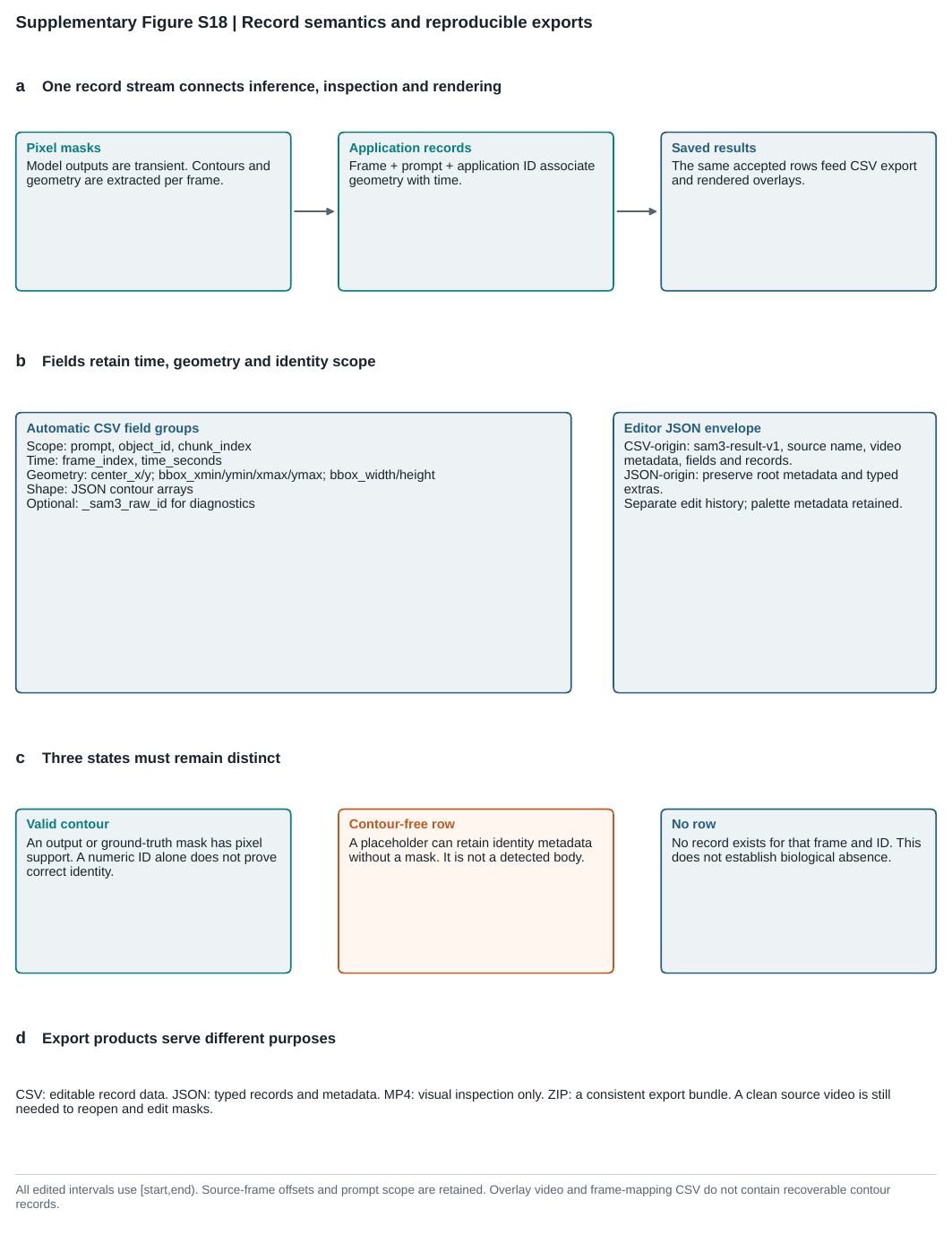}}\par\fi
\par\vspace{2mm}\noindent\begin{minipage}{\linewidth}\fontsize{8.7}{10.3}\selectfont
\textbf{Supplementary Figure S18 | Record semantics and reproducible exports.} (a) Transient model masks become frame-indexed application records consumed by exports and visualization. These are harness outputs, separate from the fixed pretrained model parameters. (b) Field groups preserve semantic scope, temporal alignment and geometry; result JSON can retain metadata and palette information, while edit history is separate. (c) Valid contours, contour-free placeholders and absent rows are distinct states. (d) CSV/JSON support editing, whereas rendered MP4 supports inspection. A clean source video remains necessary. The final record stream does not recover unlogged stage events or establish biological identity from numerical labels.

\end{minipage}\par\vspace{3mm}
\clearpage
\clearpage
\phantomsection\pdfbookmark[2]{Supplementary Figure S19}{figure-26}
\iflatexml\includegraphics[width=\linewidth]{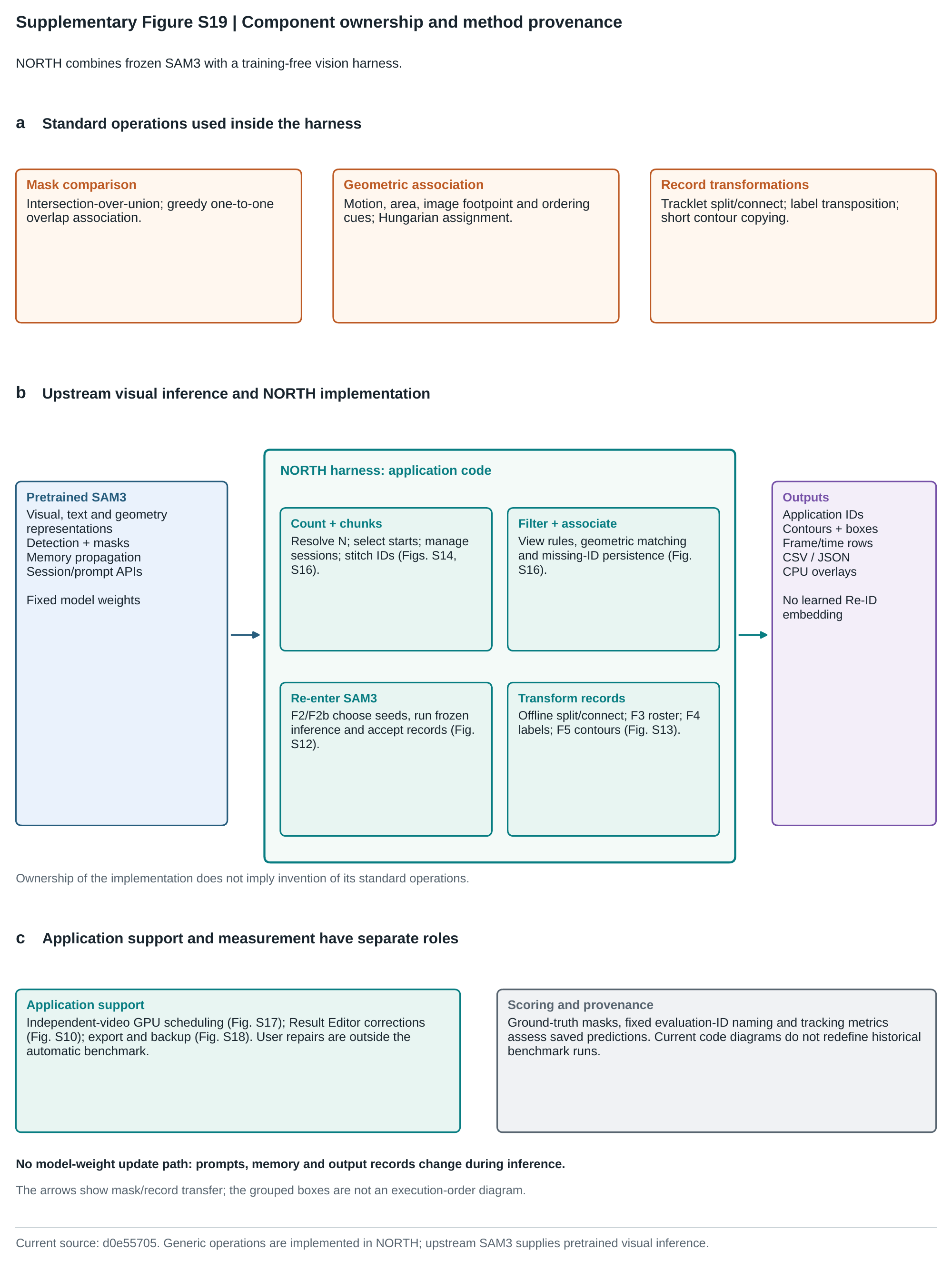}\par\else\noindent\makebox[\textwidth][c]{\includegraphics[width=174mm]{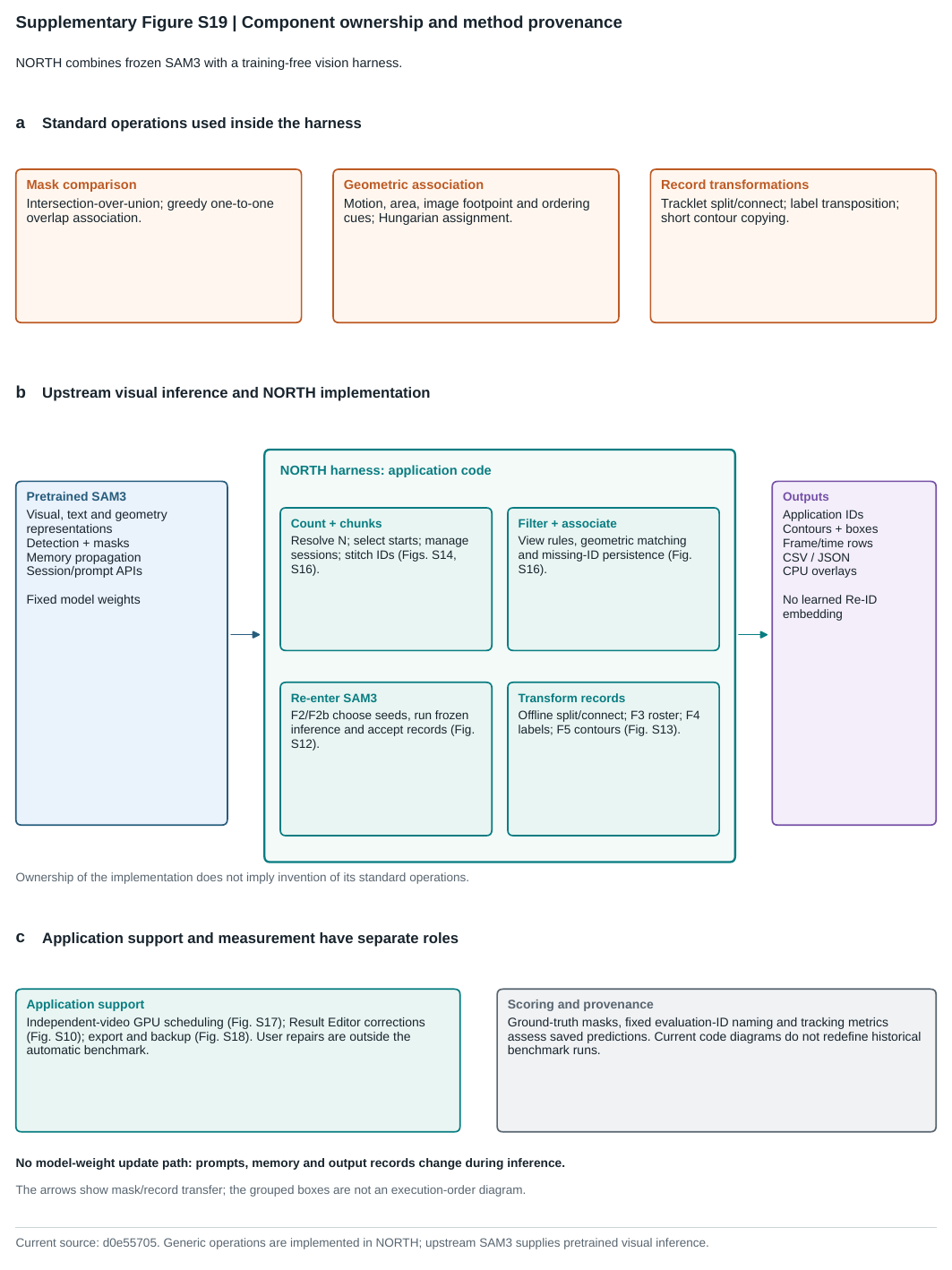}}\par\fi
\par\vspace{2mm}\noindent\begin{minipage}{\linewidth}\fontsize{8.7}{10.3}\selectfont
\textbf{Supplementary Figure S19 | Component ownership and method provenance.} NORTH comprises frozen SAM3 and its training-free vision harness. (a) Standard mask, geometric and record operations are building blocks, not individually claimed inventions. (b) Upstream SAM3 supplies pretrained visual inference; NORTH implements count/session control, filtering, association and conditional recovery around fixed model weights. The grouping denotes component ownership, not execution order. (c) Batch execution, interactive editing and exports support the application, whereas ground truth and metrics assess saved predictions. User repairs are outside automated benchmark performance. This current-source map does not redefine historical experimental conditions.

\end{minipage}\par\vspace{3mm}
\clearpage

\hypertarget{supplementary-videos}{}
\pdfbookmark[1]{Supplementary videos}{supplementary-videos}
\section*{\raggedright Supplementary videos}
All five silent videos play at the native frame rate. Each panel shows the same source frame, with saved masks for SAM3, NORTH and ground truth from left to right. Frame numbers start at zero in each sampled window. A gray asterisk marks a tracker ID outside the known roster.

\textbf{Supplementary Video 1 | Reflections and a missed rearing mouse.} Side 2-min s01, f780–1005 (52.0–67.0 s). At f899 (Figure 1c), SAM3 returns seven masks for three mice, four on reflections or fragments. NORTH returns three. Earlier, NORTH misses rearing mouse 3 at f860–891. File: Supplementary\_Video\_1.mp4 (ancillary file).

\textbf{Supplementary Video 2 | SAM3 relabels mouse 2 at contact.} Side 2-min s03, f60–240 (4.0–16.0 s). At f131 SAM3 changes mouse 2 from ID 2 to ID 5*. NORTH retains ID 2 through this encounter (Figure 5 and Supplementary Figure S9). File: Supplementary\_Video\_2.mp4 (ancillary file).

\textbf{Supplementary Video 3 | Extra tracks near the glass wall.} Side 1-min s07, f334–544 (22.3–36.3 s). SAM3 assigns extra IDs, including 5*, 6* and 9*, to reflections. At f450 its ID 3 covers an ear-edge fragment and ID 7* matches mouse 3. NORTH has three matched outputs at that frame (Figure 3a). File: Supplementary\_Video\_3.mp4 (ancillary file).

\textbf{Supplementary Video 4 | A floor artifact receives an extra ID.} Top 2-min s02, f1195–1419 (79.7–94.7 s). At f1300 SAM3 assigns ID 6* to an open-field floor artifact. NORTH omits the extra mask while matching the five mice (Supplementary Figure S9). File: Supplementary\_Video\_4.mp4 (ancillary file).

\textbf{Supplementary Video 5 | NORTH misses mouse 2 for 201 frames.} Side 2-min s05, f300–530 (20.0–35.3 s). Throughout f317–517, SAM3 matches the mouse under ID 8* and NORTH has no matched mask for it. The ground-truth panel identifies the missed animal (Figure 4h). File: Supplementary\_Video\_5.mp4 (ancillary file).

\clearpage
\hypertarget{supplementary-tables}{}
\pdfbookmark[1]{Supplementary tables}{supplementary-tables}
\section*{\raggedright Supplementary tables}
Supplementary Tables S1–S16 are collected here in numerical order. Supplementary Tables S1–S14 provide concise method, reproducibility and statistical summaries. Selection is by analysis question, endpoint and cohort, not statistical significance; adverse and null results are retained. Supplementary Tables S15 and S16 document the current application settings described in the \hyperlink{supplementary-system-methods}{system methods}.

Supplementary Data 1 contains the complete data for Supplementary Tables S1–S14, all contrasts, per-window and per-run scores, and recomputation scripts. The full tables are available in Markdown and CSV. The summaries retain the original test corrections.

\Needspace{65mm}
\hypertarget{supplementary-table-s1-north-stages-execution-gates-and-sam3-re-entry}{}
\pdfbookmark[2]{Supplementary Table S1. NORTH stages, execution gates and SAM3 re-entry}{supplementary-table-s1-north-stages-execution-gates-and-sam3-re-entry}
\subsection*{\raggedright Supplementary Table S1. NORTH stages, execution gates and SAM3 re-entry}
This compact implementation specification retains all 13 stages. It describes audited code/default behavior, not a per-stage ablation or a recovered configuration manifest for the 96 benchmark runs. N is the requested or estimated count; an application ID is not a validated biological identity. NORTH combines frozen SAM3 with a training-free vision harness: its F2 and F2b stages can request new model inference; the remaining repair stages operate on records and geometry.

\begingroup\fontsize{9}{11.5}\selectfont\setlength{\tabcolsep}{3pt}
\begin{longtable}{>{\raggedright\arraybackslash}p{29.9mm}>{\raggedright\arraybackslash}p{28.9mm}>{\raggedright\arraybackslash}p{41.85mm}>{\raggedright\arraybackslash}p{42.85mm}>{\raggedright\arraybackslash}p{23.92mm}}\toprule
\textbf{Stage} & \textbf{Condition membership} & \textbf{Action} & \textbf{Execution gate / audited setting} & \textbf{New SAM3 inference} \\ \midrule
\endfirsthead
\multicolumn{5}{l}{\textit{Supplementary Table S1 (continued)}} \\
\textbf{Stage} & \textbf{Condition membership} & \textbf{Action} & \textbf{Execution gate / audited setting} & \textbf{New SAM3 inference} \\ \midrule
\endhead
Count specification & NORTH-Core; NORTH & Set target N from prompt or optional Auto Count & Explicit count first; Auto Count only if enabled and N absent; six sampled images & Optional pre-pass \\ \addlinespace[3pt]
Chunk and session isolation & NORTH-Core; NORTH extensions & Separate temporal state for each chunk and prompt & Audited default overlap 90 frames; chunk size depends on deployment & Fresh main session \\ \addlinespace[3pt]
Reflection filtering & NORTH-Core geometry; NORTH photometry & Reject view-specific non-target masks & Side-view gate; selected checks also require glass & No \\ \addlinespace[3pt]
Adjacent-chunk ID stitching & NORTH-Core; NORTH & Map lineage one-to-one across adjacent chunks & Same prompt; shared-frame mask IoU ≥0.5 & No \\ \addlinespace[3pt]
Sequential identity matching & NORTH-Core; NORTH & Associate by ID, predicted position and geometry; defer ambiguity & Known-N and unknown-N branches; no learned appearance features & No \\ \addlinespace[3pt]
Count / identity persistence & NORTH-Core; NORTH extensions & Reconnect an ID or add a contour-free hold-last row & Known positive N; hold up to 3 s; skip source frames without records & No \\ \addlinespace[3pt]
Onset/death recovery (F2) & NORTH-Core; NORTH extensions & Propagate text-plus-box prompts backward/forward & Known N; chunks; enabled stage; recovery jobs; soft deadline & Yes: F2 predictor \\ \addlinespace[3pt]
Merge/gap recovery (F2b) & NORTH only & Re-prompt gaps/merges; optionally carve oversized masks & Known N; enabled stage; planned window; remaining deadline & Yes: F2b predictor \\ \addlinespace[3pt]
Offline split/connect & NORTH-Core; NORTH & Split jumps or reconnect nonoverlapping tracklets & Known N; enabled stage; accumulated records & No \\ \addlinespace[3pt]
Track consolidation (F3) & NORTH-Core; NORTH footpoint depth & Assign latent tracks using motion, lineage, area and geometry & Known N; enabled stage; clean N-object seed; Hungarian assignment & No \\ \addlinespace[3pt]
Swap/rebirth repair (F4) & NORTH only & Test output-label exchange; commit or roll back & Known N; enabled stage; sufficient contours; preserve geometry/count & No \\ \addlinespace[3pt]
Short mask bridge (F5) & NORTH only & Copy preceding contour/geometry; remove native raw-ID attribution & At most 5 intervening record-frame indices; endpoint IoU ≥0.5 at quarter scale & No \\ \addlinespace[3pt]
Serialization and rendering & NORTH-Core; NORTH & Write CSV and CPU overlays/trails & CPU processing and export continue after the recovery deadline & No \\*
\bottomrule\end{longtable}\endgroup
The recovery deadline is cooperative: it stops further recovery attempts while subsequent CPU processing and export continue. A known N does not guarantee N valid masks; the initial persistence set can exceed N. F5 uses record-frame indices, which need not enumerate every source frame. Manual remap/drop and Add Object are optional branches excluded from the audited comparisons.

NORTH-Core's reflection veto is geometric. Brightness/contrast glass filtering, scarcity protection, reflection-ID inheritance restrictions and footpoint depth are NORTH extensions. Separate F2/F2b and F5 diagnostic executions illustrate mechanisms but do not extend the benchmark or establish its historical settings.

Supplementary Data 1 provides the complete source table, supporting records and access information.

\Needspace{65mm}
\hypertarget{supplementary-table-s2-every-analysis-window-in-source-recording-time}{}
\pdfbookmark[2]{Supplementary Table S2. Every analysis window in source-recording time}{supplementary-table-s2-every-analysis-window-in-source-recording-time}
\subsection*{\raggedright Supplementary Table S2. Every analysis window in source-recording time}
All 48 windows are listed. Start/end are seconds in the source recording (Side: 1,035.3 s, 15 fps; Top: 1,594.8 s, 15000/1001 fps). End = start + frames / fps; displayed values are copied from the source table. Frame numbers in the manuscript count from each window's start. Only NORTH has scored 10-min outputs; the SAM3 10-min attempt failed. Windows overlap and are not independent recordings.

\begingroup\fontsize{9}{11.5}\selectfont\setlength{\tabcolsep}{3pt}
\begin{longtable}{>{\raggedright\arraybackslash}p{18.59mm}>{\raggedright\arraybackslash}p{20.66mm}>{\raggedright\arraybackslash}p{18.59mm}>{\raggedright\arraybackslash}p{27.89mm}>{\raggedright\arraybackslash}p{27.89mm}>{\raggedright\arraybackslash}p{24.79mm}>{\raggedright\arraybackslash}p{24.79mm}}\toprule
\textbf{View} & \textbf{Length} & \textbf{Window} & \textbf{Start (s)} & \textbf{End (s)} & \textbf{Frames} & \textbf{fps} \\ \midrule
\endfirsthead
\multicolumn{7}{l}{\textit{Supplementary Table S2 (continued)}} \\
\textbf{View} & \textbf{Length} & \textbf{Window} & \textbf{Start (s)} & \textbf{End (s)} & \textbf{Frames} & \textbf{fps} \\ \midrule
\endhead
Side & 2-min & s01 & 151.000 & 271.000 & 1800 & 15.000 \\ \addlinespace[3pt]
Side & 2-min & s02 & 252.000 & 372.000 & 1800 & 15.000 \\ \addlinespace[3pt]
Side & 2-min & s03 & 316.000 & 436.000 & 1800 & 15.000 \\ \addlinespace[3pt]
Side & 2-min & s04 & 512.000 & 632.000 & 1800 & 15.000 \\ \addlinespace[3pt]
Side & 2-min & s05 & 577.000 & 697.000 & 1800 & 15.000 \\ \addlinespace[3pt]
Side & 2-min & s06 & 656.000 & 776.000 & 1800 & 15.000 \\ \addlinespace[3pt]
Side & 2-min & s07 & 780.000 & 900.000 & 1800 & 15.000 \\ \addlinespace[3pt]
Side & 2-min & s08 & 908.000 & 1028.000 & 1800 & 15.000 \\ \addlinespace[3pt]
Side & 1-min & s01 & 103.000 & 163.000 & 900 & 15.000 \\ \addlinespace[3pt]
Side & 1-min & s02 & 215.000 & 275.000 & 900 & 15.000 \\ \addlinespace[3pt]
Side & 1-min & s03 & 280.000 & 340.000 & 900 & 15.000 \\ \addlinespace[3pt]
Side & 1-min & s04 & 407.000 & 467.000 & 900 & 15.000 \\ \addlinespace[3pt]
Side & 1-min & s05 & 536.000 & 596.000 & 900 & 15.000 \\ \addlinespace[3pt]
Side & 1-min & s06 & 623.000 & 683.000 & 900 & 15.000 \\ \addlinespace[3pt]
Side & 1-min & s07 & 731.000 & 791.000 & 900 & 15.000 \\ \addlinespace[3pt]
Side & 1-min & s08 & 847.000 & 907.000 & 900 & 15.000 \\ \addlinespace[3pt]
Side & 10-min & s01 & 32.000 & 632.000 & 9000 & 15.000 \\ \addlinespace[3pt]
Side & 10-min & s02 & 62.000 & 662.000 & 9000 & 15.000 \\ \addlinespace[3pt]
Side & 10-min & s03 & 144.000 & 744.000 & 9000 & 15.000 \\ \addlinespace[3pt]
Side & 10-min & s04 & 175.000 & 775.000 & 9000 & 15.000 \\ \addlinespace[3pt]
Side & 10-min & s05 & 262.000 & 862.000 & 9000 & 15.000 \\ \addlinespace[3pt]
Side & 10-min & s06 & 281.000 & 881.000 & 9000 & 15.000 \\ \addlinespace[3pt]
Side & 10-min & s07 & 366.000 & 966.000 & 9000 & 15.000 \\ \addlinespace[3pt]
Side & 10-min & s08 & 422.000 & 1022.000 & 9000 & 15.000 \\ \addlinespace[3pt]
Top & 2-min & s01 & 22.000 & 142.053 & 1799 & 14.985 \\ \addlinespace[3pt]
Top & 2-min & s02 & 236.000 & 355.987 & 1798 & 14.985 \\ \addlinespace[3pt]
Top & 2-min & s03 & 366.000 & 486.053 & 1799 & 14.985 \\ \addlinespace[3pt]
Top & 2-min & s04 & 747.000 & 867.053 & 1799 & 14.985 \\ \addlinespace[3pt]
Top & 2-min & s05 & 990.000 & 1110.053 & 1799 & 14.985 \\ \addlinespace[3pt]
Top & 2-min & s06 & 1153.000 & 1273.053 & 1799 & 14.985 \\ \addlinespace[3pt]
Top & 2-min & s07 & 1273.000 & 1392.987 & 1798 & 14.985 \\ \addlinespace[3pt]
Top & 2-min & s08 & 1461.000 & 1581.053 & 1799 & 14.985 \\ \addlinespace[3pt]
Top & 1-min & s01 & 178.000 & 238.060 & 900 & 14.985 \\ \addlinespace[3pt]
Top & 1-min & s02 & 323.000 & 383.060 & 900 & 14.985 \\ \addlinespace[3pt]
Top & 1-min & s03 & 716.000 & 775.993 & 899 & 14.985 \\ \addlinespace[3pt]
Top & 1-min & s04 & 916.000 & 975.993 & 899 & 14.985 \\ \addlinespace[3pt]
Top & 1-min & s05 & 1014.000 & 1073.993 & 899 & 14.985 \\ \addlinespace[3pt]
Top & 1-min & s06 & 1137.000 & 1196.993 & 899 & 14.985 \\ \addlinespace[3pt]
Top & 1-min & s07 & 1212.000 & 1271.993 & 899 & 14.985 \\ \addlinespace[3pt]
Top & 1-min & s08 & 1391.000 & 1451.060 & 900 & 14.985 \\ \addlinespace[3pt]
Top & 10-min & s01 & 122.000 & 722.066 & 8992 & 14.985 \\ \addlinespace[3pt]
Top & 10-min & s02 & 223.000 & 823.066 & 8992 & 14.985 \\ \addlinespace[3pt]
Top & 10-min & s03 & 330.000 & 930.066 & 8992 & 14.985 \\ \addlinespace[3pt]
Top & 10-min & s04 & 377.000 & 976.999 & 8991 & 14.985 \\ \addlinespace[3pt]
Top & 10-min & s05 & 540.000 & 1139.999 & 8991 & 14.985 \\ \addlinespace[3pt]
Top & 10-min & s06 & 628.000 & 1228.066 & 8992 & 14.985 \\ \addlinespace[3pt]
Top & 10-min & s07 & 833.000 & 1433.066 & 8992 & 14.985 \\ \addlinespace[3pt]
Top & 10-min & s08 & 875.000 & 1474.999 & 8991 & 14.985 \\*
\bottomrule\end{longtable}\endgroup
Selection provenance is a retrospective author account (7 November 2026). NORTH was developed before GT existed, using visual SAM3/NORTH comparisons on these same recordings; GT was not used for development or threshold tuning. After development, a GPT assistant proposed eight distinct random starts per duration and view that allowed complete windows to fit, followed by processing and GT-based scoring. No seed was recorded, so a reproducible or uniform random draw is not established. All 96 short-window outputs remain included. The evaluation is not held out from the recordings used during development.

Supplementary Data 1 provides the complete source table, supporting records and access information.

\Needspace{65mm}
\hypertarget{supplementary-table-s3-conditional-mask-shape-check-against-ground-truth}{}
\pdfbookmark[2]{Supplementary Table S3. Conditional mask-shape check against ground truth}{supplementary-table-s3-conditional-mask-shape-check-against-ground-truth}
\subsection*{\raggedright Supplementary Table S3. Conditional mask-shape check against ground truth}
All four length/view groups and all reported measurements are retained in two panels. Only mouse-frames matched to GT at IoU ≥ 0.5 by all three conditions are included. Triplets are ordered SAM3 / NORTH-Core / NORTH. The paired difference is the median of NORTH IoU − SAM3 IoU across matched mouse-frames; it need not equal the difference of the two marginal medians.

\Needspace{45mm}
\hypertarget{a-coverage-and-median-mask-agreement}{}
\pdfbookmark[3]{A. Coverage and median mask agreement}{a-coverage-and-median-mask-agreement}
\subsubsection*{\raggedright A. Coverage and median mask agreement}
\begingroup\fontsize{9}{11.5}\selectfont\setlength{\tabcolsep}{3pt}
\begin{longtable}{>{\raggedright\arraybackslash}p{46.76mm}>{\raggedright\arraybackslash}p{30.17mm}>{\raggedright\arraybackslash}p{30.17mm}>{\raggedright\arraybackslash}p{30.17mm}>{\raggedright\arraybackslash}p{30.17mm}}\toprule
\textbf{Length, view} & \textbf{Matched mouse-frames} & \textbf{Share of annotated mouse-frames} & \textbf{Median IoU (three conditions)} & \textbf{Median paired difference} \\ \midrule
\endfirsthead
\multicolumn{5}{l}{\textit{Supplementary Table S3 (continued)}} \\
\textbf{Length, view} & \textbf{Matched mouse-frames} & \textbf{Share of annotated mouse-frames} & \textbf{Median IoU (three conditions)} & \textbf{Median paired difference} \\ \midrule
\endhead
2-min Side & 34,853 & 81.3\% & 0.939 / 0.939 / 0.938 & +0.0031 \\ \addlinespace[3pt]
2-min Top & 69,154 & 98.5\% & 0.950 / 0.947 / 0.951 & +0.0004 \\ \addlinespace[3pt]
1-min Side & 18,004 & 84.1\% & 0.936 / 0.946 / 0.946 & +0.0038 \\ \addlinespace[3pt]
1-min Top & 35,528 & 98.8\% & 0.953 / 0.947 / 0.950 & −0.0010 \\*
\bottomrule\end{longtable}\endgroup
\Needspace{45mm}
\hypertarget{b-high-iou-agreement-and-pairwise-direction}{}
\pdfbookmark[3]{B. High-IoU agreement and pairwise direction}{b-high-iou-agreement-and-pairwise-direction}
\subsubsection*{\raggedright B. High-IoU agreement and pairwise direction}
\begingroup\fontsize{9}{11.5}\selectfont\setlength{\tabcolsep}{3pt}
\begin{longtable}{>{\raggedright\arraybackslash}p{57.75mm}>{\raggedright\arraybackslash}p{37.26mm}>{\raggedright\arraybackslash}p{37.26mm}>{\raggedright\arraybackslash}p{37.26mm}}\toprule
\textbf{Length, view} & \textbf{IoU ≥ 0.95 (\%) (three conditions)} & \textbf{IoU ≥ 0.98 (\%) (three conditions)} & \textbf{NORTH higher (\% of pairs)} \\ \midrule
\endfirsthead
\multicolumn{4}{l}{\textit{Supplementary Table S3 (continued)}} \\
\textbf{Length, view} & \textbf{IoU ≥ 0.95 (\%) (three conditions)} & \textbf{IoU ≥ 0.98 (\%) (three conditions)} & \textbf{NORTH higher (\% of pairs)} \\ \midrule
\endhead
2-min Side & 41.6 / 42.4 / 42.3 & 6.4 / 8.6 / 8.6 & 56.6 \\ \addlinespace[3pt]
2-min Top & 50.4 / 46.9 / 50.8 & 2.8 / 3.2 / 3.6 & 51.1 \\ \addlinespace[3pt]
1-min Side & 40.2 / 47.0 / 46.9 & 5.8 / 8.2 / 8.2 & 59.1 \\ \addlinespace[3pt]
1-min Top & 53.9 / 46.7 / 50.4 & 3.1 / 3.5 / 3.2 & 47.8 \\*
\bottomrule\end{longtable}\endgroup
Annotated mouse-frames are GT masks containing pixels across all frames. This check is conditional on matching: it cannot detect omitted masks, poorly matched masks or label errors, and does not establish unbiased annotation or independent GT correctness.

Supplementary Data 1 provides the complete source table, supporting records and access information.

\Needspace{65mm}
\hypertarget{supplementary-table-s4-principal-northsam3-paired-contrasts}{}
\pdfbookmark[2]{Supplementary Table S4. Principal NORTH–SAM3 paired contrasts}{supplementary-table-s4-principal-northsam3-paired-contrasts}
\subsection*{\raggedright Supplementary Table S4. Principal NORTH–SAM3 paired contrasts}
NORTH minus SAM3 is shown for HOTA, DetA, AssA, IDF1, false-object output share and missed-mouse share. FOIT outputs (\%) is the percentage of eligible output masks that are false objects, restricted to complete-GT-roster frames; missed mice (\%) uses GT mouse-frames as its denominator. Negative differences favor NORTH for false objects and missed mice; positive differences favor NORTH for the four tracking scores. H/L/= counts windows with higher/lower/equal values for NORTH, not better/worse performance. dz is the paired mean difference divided by its SD. Percentage differences are percentage points. Each test retains Holm adjustment over all three condition contrasts (m = 3) within each metric, view and duration. All ground-truth-based tests are exploratory. Eight windows from one recording per view are not independent biological replicates. The t and W columns are two-sided paired t and Wilcoxon signed-rank tests; their Holm corrections retain the complete original comparison families. Intervals are nominal paired-t 95\% CIs, not multiplicity-adjusted intervals.

This publication summary selects cohorts, endpoints and contrasts by their role in the manuscript, not by statistical significance. Numerical values and original test adjustments are unchanged. Supplementary Data 1 retains the complete table, all other contrasts, per-run records and provenance.

\Needspace{45mm}
\hypertarget{2-min-side-north--sam3}{}
\pdfbookmark[3]{2-min Side: NORTH − SAM3}{2-min-side-north--sam3}
\subsubsection*{\raggedright 2-min Side: NORTH − SAM3}
\begingroup\fontsize{9}{11.5}\selectfont\setlength{\tabcolsep}{3pt}
\begin{longtable}{>{\raggedright\arraybackslash}p{31.63mm}>{\raggedright\arraybackslash}p{43.88mm}>{\raggedright\arraybackslash}p{14.29mm}>{\raggedright\arraybackslash}p{16.33mm}>{\raggedright\arraybackslash}p{29.59mm}>{\raggedright\arraybackslash}p{29.59mm}}\toprule
\textbf{Measure} & \textbf{Difference [95\% CI]} & \textbf{dz} & \textbf{H/L/=} & \textbf{t-Holm p} & \textbf{W-Holm p} \\ \midrule
\endfirsthead
\multicolumn{6}{l}{\textit{Supplementary Table S4 (continued)}} \\
\textbf{Measure} & \textbf{Difference [95\% CI]} & \textbf{dz} & \textbf{H/L/=} & \textbf{t-Holm p} & \textbf{W-Holm p} \\ \midrule
\endhead
HOTA & +10.761 [−0.868, 22.389] & 0.774 & 7/1/0 & 0.194574 & 0.164062 \\ \addlinespace[3pt]
DetA & +25.929 [18.262, 33.596] & 2.827 & 8/0/0 & 0.000274127 & 0.0234375 \\ \addlinespace[3pt]
AssA & −1.045 [−16.680, 14.589] & −0.056 & 4/4/0 & 1 & 1 \\ \addlinespace[3pt]
IDF1 & +22.365 [7.829, 36.900] & 1.286 & 7/1/0 & 0.0244181 & 0.0703125 \\ \addlinespace[3pt]
FOIT outputs (\%) & −39.583 [−47.319, −31.847] & −4.278 & 0/8/0 & 1.80479e-05 & 0.0234375 \\ \addlinespace[3pt]
Missed mice (\%) & +9.012 [2.143, 15.881] & 1.097 & 8/0/0 & 0.0210723 & 0.0234375 \\*
\bottomrule\end{longtable}\endgroup
\Needspace{45mm}
\hypertarget{2-min-top-north--sam3}{}
\pdfbookmark[3]{2-min Top: NORTH − SAM3}{2-min-top-north--sam3}
\subsubsection*{\raggedright 2-min Top: NORTH − SAM3}
\begingroup\fontsize{9}{11.5}\selectfont\setlength{\tabcolsep}{3pt}
\begin{longtable}{>{\raggedright\arraybackslash}p{31.63mm}>{\raggedright\arraybackslash}p{43.88mm}>{\raggedright\arraybackslash}p{14.29mm}>{\raggedright\arraybackslash}p{16.33mm}>{\raggedright\arraybackslash}p{29.59mm}>{\raggedright\arraybackslash}p{29.59mm}}\toprule
\textbf{Measure} & \textbf{Difference [95\% CI]} & \textbf{dz} & \textbf{H/L/=} & \textbf{t-Holm p} & \textbf{W-Holm p} \\ \midrule
\endfirsthead
\multicolumn{6}{l}{\textit{Supplementary Table S4 (continued)}} \\
\textbf{Measure} & \textbf{Difference [95\% CI]} & \textbf{dz} & \textbf{H/L/=} & \textbf{t-Holm p} & \textbf{W-Holm p} \\ \midrule
\endhead
HOTA & +1.958 [−1.717, 5.634] & 0.445 & 5/3/0 & 0.744112 & 0.75 \\ \addlinespace[3pt]
DetA & +4.458 [−1.226, 10.142] & 0.656 & 5/3/0 & 0.318167 & 0.445312 \\ \addlinespace[3pt]
AssA & −0.509 [−2.603, 1.585] & −0.203 & 2/6/0 & 1 & 0.921875 \\ \addlinespace[3pt]
IDF1 & +2.460 [−0.995, 5.915] & 0.595 & 4/3/1 & 0.272249 & 0.59375 \\ \addlinespace[3pt]
FOIT outputs (\%) & −4.908 [−10.144, 0.329] & −0.784 & 1/6/1 & 0.162009 & 0.15625 \\ \addlinespace[3pt]
Missed mice (\%) & +0.476 [0.020, 0.933] & 0.873 & 6/0/2 & 0.128875 & 0.09375 \\*
\bottomrule\end{longtable}\endgroup
\Needspace{45mm}
\hypertarget{1-min-side-north--sam3}{}
\pdfbookmark[3]{1-min Side: NORTH − SAM3}{1-min-side-north--sam3}
\subsubsection*{\raggedright 1-min Side: NORTH − SAM3}
\begingroup\fontsize{9}{11.5}\selectfont\setlength{\tabcolsep}{3pt}
\begin{longtable}{>{\raggedright\arraybackslash}p{31.63mm}>{\raggedright\arraybackslash}p{43.88mm}>{\raggedright\arraybackslash}p{14.29mm}>{\raggedright\arraybackslash}p{16.33mm}>{\raggedright\arraybackslash}p{29.59mm}>{\raggedright\arraybackslash}p{29.59mm}}\toprule
\textbf{Measure} & \textbf{Difference [95\% CI]} & \textbf{dz} & \textbf{H/L/=} & \textbf{t-Holm p} & \textbf{W-Holm p} \\ \midrule
\endfirsthead
\multicolumn{6}{l}{\textit{Supplementary Table S4 (continued)}} \\
\textbf{Measure} & \textbf{Difference [95\% CI]} & \textbf{dz} & \textbf{H/L/=} & \textbf{t-Holm p} & \textbf{W-Holm p} \\ \midrule
\endhead
HOTA & +11.512 [0.025, 22.999] & 0.838 & 6/2/0 & 0.099242 & 0.117188 \\ \addlinespace[3pt]
DetA & +27.514 [19.541, 35.486] & 2.885 & 8/0/0 & 0.000240815 & 0.0234375 \\ \addlinespace[3pt]
AssA & −2.107 [−16.549, 12.335] & −0.122 & 4/4/0 & 1 & 1 \\ \addlinespace[3pt]
IDF1 & +18.231 [4.015, 32.446] & 1.072 & 7/1/0 & 0.0380931 & 0.078125 \\ \addlinespace[3pt]
FOIT outputs (\%) & −37.559 [−45.959, −29.160] & −3.738 & 0/8/0 & 4.43836e-05 & 0.0234375 \\ \addlinespace[3pt]
Missed mice (\%) & +5.004 [0.948, 9.060] & 1.032 & 7/1/0 & 0.0224172 & 0.0234375 \\*
\bottomrule\end{longtable}\endgroup
\Needspace{45mm}
\hypertarget{1-min-top-north--sam3}{}
\pdfbookmark[3]{1-min Top: NORTH − SAM3}{1-min-top-north--sam3}
\subsubsection*{\raggedright 1-min Top: NORTH − SAM3}
\begingroup\fontsize{9}{11.5}\selectfont\setlength{\tabcolsep}{3pt}
\begin{longtable}{>{\raggedright\arraybackslash}p{31.63mm}>{\raggedright\arraybackslash}p{43.88mm}>{\raggedright\arraybackslash}p{14.29mm}>{\raggedright\arraybackslash}p{16.33mm}>{\raggedright\arraybackslash}p{29.59mm}>{\raggedright\arraybackslash}p{29.59mm}}\toprule
\textbf{Measure} & \textbf{Difference [95\% CI]} & \textbf{dz} & \textbf{H/L/=} & \textbf{t-Holm p} & \textbf{W-Holm p} \\ \midrule
\endfirsthead
\multicolumn{6}{l}{\textit{Supplementary Table S4 (continued)}} \\
\textbf{Measure} & \textbf{Difference [95\% CI]} & \textbf{dz} & \textbf{H/L/=} & \textbf{t-Holm p} & \textbf{W-Holm p} \\ \midrule
\endhead
HOTA & +1.158 [−0.704, 3.020] & 0.520 & 4/4/0 & 0.554342 & 0.9375 \\ \addlinespace[3pt]
DetA & +1.982 [−2.014, 5.979] & 0.415 & 3/5/0 & 0.558254 & 1 \\ \addlinespace[3pt]
AssA & +0.205 [−2.176, 2.586] & 0.072 & 2/6/0 & 1 & 1 \\ \addlinespace[3pt]
IDF1 & +2.607 [−0.467, 5.682] & 0.709 & 6/1/1 & 0.169938 & 0.328125 \\ \addlinespace[3pt]
FOIT outputs (\%) & −3.208 [−8.276, 1.860] & −0.529 & 0/6/2 & 0.53437 & 0.09375 \\ \addlinespace[3pt]
Missed mice (\%) & +0.236 [−0.284, 0.756] & 0.380 & 3/3/2 & 0.318032 & 0.4375 \\*
\bottomrule\end{longtable}\endgroup
\Needspace{65mm}
\hypertarget{supplementary-table-s5-non-overlapping-side-window-sensitivity}{}
\pdfbookmark[2]{Supplementary Table S5. Non-overlapping Side-window sensitivity}{supplementary-table-s5-non-overlapping-side-window-sensitivity}
\subsection*{\raggedright Supplementary Table S5. Non-overlapping Side-window sensitivity}
The six two-minute Side windows s01, s03, s04, s06, s07 and s08 share no source footage. This post hoc sensitivity uses the same six windows for both means and paired differences. The seven fixed endpoints cover detection, association, identity precision (IDP), identity F1, both false-object denominators and missed mice. Both FOIT measures use complete-GT-roster frames: FOIT outputs (\%) counts false-object masks among eligible outputs; FOIT frames (\%) is the percentage of eligible frames containing at least one false object. Missed mice (\%) uses valid GT mouse-frames as its denominator. Holm m = 3 retains all original condition contrasts. With n = 6, the Holm-adjusted Wilcoxon p cannot fall below 0.094; only the paired t test can reach significance. The one-minute non-overlapping comparison and remaining contrasts are in Supplementary Data 1. NORTH better counts windows with an improvement, excluding ties. All tests and nominal 95\% CIs are exploratory.

This publication summary selects cohorts, endpoints and contrasts by their role in the manuscript, not by statistical significance. Numerical strings and original test adjustments are unchanged. Supplementary Data 1 retains the complete table, all other contrasts, per-run records and provenance.

\Needspace{45mm}
\hypertarget{two-minute-side-north--sam3}{}
\pdfbookmark[3]{Two-minute Side: NORTH − SAM3}{two-minute-side-north--sam3}
\subsubsection*{\raggedright Two-minute Side: NORTH − SAM3}
\begingroup\fontsize{9}{11.5}\selectfont\setlength{\tabcolsep}{3pt}
\begin{longtable}{>{\raggedright\arraybackslash}p{35.12mm}>{\raggedright\arraybackslash}p{15.49mm}>{\raggedright\arraybackslash}p{15.49mm}>{\raggedright\arraybackslash}p{40.28mm}>{\raggedright\arraybackslash}p{17.56mm}>{\raggedright\arraybackslash}p{19.62mm}>{\raggedright\arraybackslash}p{19.62mm}}\toprule
\textbf{Measure} & \textbf{SAM3} & \textbf{NORTH} & \textbf{Difference [95\% CI]} & \textbf{NORTH better} & \textbf{t-Holm p} & \textbf{W-Holm p} \\ \midrule
\endfirsthead
\multicolumn{7}{l}{\textit{Supplementary Table S5 (continued)}} \\
\textbf{Measure} & \textbf{SAM3} & \textbf{NORTH} & \textbf{Difference [95\% CI]} & \textbf{NORTH better} & \textbf{t-Holm p} & \textbf{W-Holm p} \\ \midrule
\endhead
DetA & 51.18 & 77.77 & +26.59 [+18.98, +34.20] & 6/6 & 0.000857 & 0.0938 \\ \addlinespace[3pt]
AssA & 56.04 & 59.80 & +3.76 [−7.61, +15.13] & 3/6 & 1 & 1 \\ \addlinespace[3pt]
IDF1 & 54.19 & 79.40 & +25.21 [+14.00, +36.42] & 6/6 & 0.00436 & 0.0938 \\ \addlinespace[3pt]
IDP & 43.86 & 81.58 & +37.72 [+26.24, +49.20] & 6/6 & 0.000782 & 0.0938 \\ \addlinespace[3pt]
FOIT outputs (\%) & 40.70 & 3.00 & −37.70 [−47.80, −27.61] & 6/6 & 0.000623 & 0.0938 \\ \addlinespace[3pt]
FOIT frames (\%) & 88.53 & 8.22 & −80.31 [−93.58, −67.04] & 6/6 & 5.98e-05 & 0.0938 \\ \addlinespace[3pt]
Missed mice (\%) & 4.15 & 10.60 & +6.45 [+1.18, +11.72] & 0/6 & 0.051 & 0.0938 \\*
\bottomrule\end{longtable}\endgroup
\Needspace{65mm}
\hypertarget{supplementary-table-s6-fully-matched-frames-across-views-and-durations}{}
\pdfbookmark[2]{Supplementary Table S6. Fully matched frames across views and durations}{supplementary-table-s6-fully-matched-frames-across-views-and-durations}
\subsection*{\raggedright Supplementary Table S6. Fully matched frames across views and durations}
Fully matched frames contain one-to-one matches for every ground-truth mouse at the stated IoU, with no extra output. The correct-ID definition additionally requires the stored fixed output-ID naming to agree for every mouse. Means are percentages of complete-ground-truth-roster frames per window; differences are percentage points. A match at the stated IoU does not establish that a mask needs no editing. NORTH better counts improved windows, excluding ties. Each test retains the original main-family Holm m = 3 adjustment. All ground-truth-based tests are exploratory. Eight windows from one recording per view are not independent biological replicates. The t and W columns are two-sided paired t and Wilcoxon signed-rank tests; their Holm corrections retain the complete original comparison families. Intervals are nominal paired-t 95\% CIs, not multiplicity-adjusted intervals.

This publication summary selects cohorts, endpoints and contrasts by their role in the manuscript, not by statistical significance. Numerical strings and original test adjustments are unchanged. Supplementary Data 1 retains the complete table, all other contrasts, per-run records and provenance.

\Needspace{45mm}
\hypertarget{2-min-side-north--sam3-1}{}
\pdfbookmark[3]{2-min Side: NORTH − SAM3}{2-min-side-north--sam3-1}
\subsubsection*{\raggedright 2-min Side: NORTH − SAM3}
\begingroup\fontsize{9}{11.5}\selectfont\setlength{\tabcolsep}{3pt}
\begin{longtable}{>{\raggedright\arraybackslash}p{35.12mm}>{\raggedright\arraybackslash}p{15.49mm}>{\raggedright\arraybackslash}p{15.49mm}>{\raggedright\arraybackslash}p{40.28mm}>{\raggedright\arraybackslash}p{17.56mm}>{\raggedright\arraybackslash}p{19.62mm}>{\raggedright\arraybackslash}p{19.62mm}}\toprule
\textbf{Measure} & \textbf{SAM3} & \textbf{NORTH} & \textbf{Difference [95\% CI]} & \textbf{NORTH better} & \textbf{t-Holm p} & \textbf{W-Holm p} \\ \midrule
\endfirsthead
\multicolumn{7}{l}{\textit{Supplementary Table S6 (continued)}} \\
\textbf{Measure} & \textbf{SAM3} & \textbf{NORTH} & \textbf{Difference [95\% CI]} & \textbf{NORTH better} & \textbf{t-Holm p} & \textbf{W-Holm p} \\ \midrule
\endhead
All matched, IoU ≥ 0.5 (\%) & 7.68 & 66.06 & +58.38 [+44.29, +72.47] & 8/8 & 7.35e-05 & 0.0234 \\ \addlinespace[3pt]
All matched + IDs, IoU ≥ 0.5 (\%) & 5.49 & 42.77 & +37.27 [+15.66, +58.88] & 8/8 & 0.0116 & 0.0234 \\ \addlinespace[3pt]
All matched, IoU ≥ 0.75 (\%) & 6.84 & 56.34 & +49.50 [+36.21, +62.79] & 8/8 & 0.000147 & 0.0234 \\ \addlinespace[3pt]
All matched + IDs, IoU ≥ 0.75 (\%) & 5.01 & 37.20 & +32.18 [+13.61, +50.76] & 8/8 & 0.0108 & 0.0234 \\*
\bottomrule\end{longtable}\endgroup
\Needspace{45mm}
\hypertarget{2-min-top-north--sam3-1}{}
\pdfbookmark[3]{2-min Top: NORTH − SAM3}{2-min-top-north--sam3-1}
\subsubsection*{\raggedright 2-min Top: NORTH − SAM3}
\begingroup\fontsize{9}{11.5}\selectfont\setlength{\tabcolsep}{3pt}
\begin{longtable}{>{\raggedright\arraybackslash}p{35.12mm}>{\raggedright\arraybackslash}p{15.49mm}>{\raggedright\arraybackslash}p{15.49mm}>{\raggedright\arraybackslash}p{40.28mm}>{\raggedright\arraybackslash}p{17.56mm}>{\raggedright\arraybackslash}p{19.62mm}>{\raggedright\arraybackslash}p{19.62mm}}\toprule
\textbf{Measure} & \textbf{SAM3} & \textbf{NORTH} & \textbf{Difference [95\% CI]} & \textbf{NORTH better} & \textbf{t-Holm p} & \textbf{W-Holm p} \\ \midrule
\endfirsthead
\multicolumn{7}{l}{\textit{Supplementary Table S6 (continued)}} \\
\textbf{Measure} & \textbf{SAM3} & \textbf{NORTH} & \textbf{Difference [95\% CI]} & \textbf{NORTH better} & \textbf{t-Holm p} & \textbf{W-Holm p} \\ \midrule
\endhead
All matched, IoU ≥ 0.5 (\%) & 71.24 & 97.09 & +25.85 [−4.65, +56.34] & 4/8 & 0.205 & 0.445 \\ \addlinespace[3pt]
All matched + IDs, IoU ≥ 0.5 (\%) & 71.24 & 95.67 & +24.43 [−6.65, +55.51] & 4/8 & 0.246 & 0.445 \\ \addlinespace[3pt]
All matched, IoU ≥ 0.75 (\%) & 62.90 & 87.39 & +24.49 [−6.64, +55.61] & 5/8 & 0.306 & 0.445 \\ \addlinespace[3pt]
All matched + IDs, IoU ≥ 0.75 (\%) & 62.90 & 86.22 & +23.31 [−8.27, +54.89] & 5/8 & 0.373 & 0.586 \\*
\bottomrule\end{longtable}\endgroup
\Needspace{45mm}
\hypertarget{1-min-side-north--sam3-1}{}
\pdfbookmark[3]{1-min Side: NORTH − SAM3}{1-min-side-north--sam3-1}
\subsubsection*{\raggedright 1-min Side: NORTH − SAM3}
\begingroup\fontsize{9}{11.5}\selectfont\setlength{\tabcolsep}{3pt}
\begin{longtable}{>{\raggedright\arraybackslash}p{35.12mm}>{\raggedright\arraybackslash}p{15.49mm}>{\raggedright\arraybackslash}p{15.49mm}>{\raggedright\arraybackslash}p{40.28mm}>{\raggedright\arraybackslash}p{17.56mm}>{\raggedright\arraybackslash}p{19.62mm}>{\raggedright\arraybackslash}p{19.62mm}}\toprule
\textbf{Measure} & \textbf{SAM3} & \textbf{NORTH} & \textbf{Difference [95\% CI]} & \textbf{NORTH better} & \textbf{t-Holm p} & \textbf{W-Holm p} \\ \midrule
\endfirsthead
\multicolumn{7}{l}{\textit{Supplementary Table S6 (continued)}} \\
\textbf{Measure} & \textbf{SAM3} & \textbf{NORTH} & \textbf{Difference [95\% CI]} & \textbf{NORTH better} & \textbf{t-Holm p} & \textbf{W-Holm p} \\ \midrule
\endhead
All matched, IoU ≥ 0.5 (\%) & 5.38 & 72.68 & +67.30 [+54.14, +80.46] & 8/8 & 1.81e-05 & 0.0234 \\ \addlinespace[3pt]
All matched + IDs, IoU ≥ 0.5 (\%) & 4.49 & 51.93 & +47.44 [+25.53, +69.35] & 8/8 & 0.0041 & 0.0234 \\ \addlinespace[3pt]
All matched, IoU ≥ 0.75 (\%) & 4.63 & 62.36 & +57.74 [+45.10, +70.38] & 8/8 & 3.85e-05 & 0.0234 \\ \addlinespace[3pt]
All matched + IDs, IoU ≥ 0.75 (\%) & 3.92 & 43.53 & +39.62 [+21.64, +57.59] & 8/8 & 0.00371 & 0.0234 \\*
\bottomrule\end{longtable}\endgroup
\Needspace{45mm}
\hypertarget{1-min-top-north--sam3-1}{}
\pdfbookmark[3]{1-min Top: NORTH − SAM3}{1-min-top-north--sam3-1}
\subsubsection*{\raggedright 1-min Top: NORTH − SAM3}
\begingroup\fontsize{9}{11.5}\selectfont\setlength{\tabcolsep}{3pt}
\begin{longtable}{>{\raggedright\arraybackslash}p{35.12mm}>{\raggedright\arraybackslash}p{15.49mm}>{\raggedright\arraybackslash}p{15.49mm}>{\raggedright\arraybackslash}p{40.28mm}>{\raggedright\arraybackslash}p{17.56mm}>{\raggedright\arraybackslash}p{19.62mm}>{\raggedright\arraybackslash}p{19.62mm}}\toprule
\textbf{Measure} & \textbf{SAM3} & \textbf{NORTH} & \textbf{Difference [95\% CI]} & \textbf{NORTH better} & \textbf{t-Holm p} & \textbf{W-Holm p} \\ \midrule
\endfirsthead
\multicolumn{7}{l}{\textit{Supplementary Table S6 (continued)}} \\
\textbf{Measure} & \textbf{SAM3} & \textbf{NORTH} & \textbf{Difference [95\% CI]} & \textbf{NORTH better} & \textbf{t-Holm p} & \textbf{W-Holm p} \\ \midrule
\endhead
All matched, IoU ≥ 0.5 (\%) & 78.56 & 96.96 & +18.40 [−11.99, +48.79] & 5/8 & 0.391 & 0.438 \\ \addlinespace[3pt]
All matched + IDs, IoU ≥ 0.5 (\%) & 66.30 & 96.86 & +30.56 [−6.02, +67.14] & 5/8 & 0.266 & 0.375 \\ \addlinespace[3pt]
All matched, IoU ≥ 0.75 (\%) & 71.96 & 87.38 & +15.42 [−11.31, +42.15] & 5/8 & 0.644 & 0.625 \\ \addlinespace[3pt]
All matched + IDs, IoU ≥ 0.75 (\%) & 60.07 & 87.38 & +27.31 [−4.22, +58.84] & 6/8 & 0.239 & 0.234 \\*
\bottomrule\end{longtable}\endgroup
\Needspace{65mm}
\hypertarget{supplementary-table-s7-known-n-controls-direct-two-minute-comparisons}{}
\pdfbookmark[2]{Supplementary Table S7. Known-N controls: direct two-minute comparisons}{supplementary-table-s7-known-n-controls-direct-two-minute-comparisons}
\subsection*{\raggedright Supplementary Table S7. Known-N controls: direct two-minute comparisons}
B1 retains the N SAM3 output IDs present in the most frames of a window. B2 retains at most the N largest SAM3 masks in each frame (N = 3 Side, 5 Top). Neither uses ground truth to select masks. B2 can retain more than N distinct IDs across a window. The primary two-minute comparisons below retain both false-object measures and the missed-mouse cost alongside tracking scores. Both FOIT measures use complete-GT-roster frames: FOIT outputs (\%) uses eligible output masks as its denominator; FOIT frames (\%) is the percentage of eligible frames containing at least one false object. Missed mice (\%) uses valid GT mouse-frames as its denominator. Each cap keeps its separate original two-contrast Holm family: cap − SAM3 and NORTH − cap (m = 2); filtering the display does not change these corrections. Differences are NORTH minus the cap. One-minute controls, cap-versus-SAM3 contrasts and other endpoints remain in Supplementary Data 1. All ground-truth-based tests are exploratory. Eight windows from one recording per view are not independent biological replicates. The t and W columns are two-sided paired t and Wilcoxon signed-rank tests; their Holm corrections retain the complete original comparison families. Intervals are nominal paired-t 95\% CIs, not multiplicity-adjusted intervals.

This publication summary selects cohorts, endpoints and contrasts by their role in the manuscript, not by statistical significance. Numerical strings and original test adjustments are unchanged. Supplementary Data 1 retains the complete table, all other contrasts, per-run records and provenance.

\Needspace{45mm}
\hypertarget{2-min-side-north--b1}{}
\pdfbookmark[3]{2-min Side: NORTH − B1}{2-min-side-north--b1}
\subsubsection*{\raggedright 2-min Side: NORTH − B1}
\begingroup\fontsize{9}{11.5}\selectfont\setlength{\tabcolsep}{3pt}
\begin{longtable}{>{\raggedright\arraybackslash}p{33.67mm}>{\raggedright\arraybackslash}p{16.33mm}>{\raggedright\arraybackslash}p{16.33mm}>{\raggedright\arraybackslash}p{43.88mm}>{\raggedright\arraybackslash}p{27.55mm}>{\raggedright\arraybackslash}p{27.55mm}}\toprule
\textbf{Measure} & \textbf{B1} & \textbf{NORTH} & \textbf{Difference [95\% CI]} & \textbf{t-Holm p} & \textbf{W-Holm p} \\ \midrule
\endfirsthead
\multicolumn{6}{l}{\textit{Supplementary Table S7 (continued)}} \\
\textbf{Measure} & \textbf{B1} & \textbf{NORTH} & \textbf{Difference [95\% CI]} & \textbf{t-Holm p} & \textbf{W-Holm p} \\ \midrule
\endhead
HOTA & 52.97 & 61.47 & +8.50 [−11.81, +28.80] & 0.711 & 0.766 \\ \addlinespace[3pt]
DetA & 47.77 & 75.08 & +27.30 [+1.89, +52.71] & 0.0772 & 0.156 \\ \addlinespace[3pt]
IDF1 & 59.36 & 73.14 & +13.78 [−11.23, +38.79] & 0.269 & 0.391 \\ \addlinespace[3pt]
FOIT outputs (\%) & 29.48 & 3.75 & −25.72 [−47.94, −3.51] & 0.058 & 0.156 \\ \addlinespace[3pt]
FOIT frames (\%) & 56.78 & 10.00 & −46.78 [−85.85, −7.71] & 0.0507 & 0.0781 \\ \addlinespace[3pt]
Missed mice (\%) & 38.44 & 12.99 & −25.45 [−48.80, −2.10] & 0.0366 & 0.0781 \\*
\bottomrule\end{longtable}\endgroup
\Needspace{45mm}
\hypertarget{2-min-side-north--b2}{}
\pdfbookmark[3]{2-min Side: NORTH − B2}{2-min-side-north--b2}
\subsubsection*{\raggedright 2-min Side: NORTH − B2}
\begingroup\fontsize{9}{11.5}\selectfont\setlength{\tabcolsep}{3pt}
\begin{longtable}{>{\raggedright\arraybackslash}p{33.67mm}>{\raggedright\arraybackslash}p{16.33mm}>{\raggedright\arraybackslash}p{16.33mm}>{\raggedright\arraybackslash}p{43.88mm}>{\raggedright\arraybackslash}p{27.55mm}>{\raggedright\arraybackslash}p{27.55mm}}\toprule
\textbf{Measure} & \textbf{B2} & \textbf{NORTH} & \textbf{Difference [95\% CI]} & \textbf{t-Holm p} & \textbf{W-Holm p} \\ \midrule
\endfirsthead
\multicolumn{6}{l}{\textit{Supplementary Table S7 (continued)}} \\
\textbf{Measure} & \textbf{B2} & \textbf{NORTH} & \textbf{Difference [95\% CI]} & \textbf{t-Holm p} & \textbf{W-Holm p} \\ \midrule
\endhead
HOTA & 60.71 & 61.47 & +0.76 [−12.35, +13.87] & 0.894 & 0.461 \\ \addlinespace[3pt]
DetA & 72.50 & 75.08 & +2.57 [−5.70, +10.85] & 0.486 & 0.383 \\ \addlinespace[3pt]
IDF1 & 64.31 & 73.14 & +8.83 [−7.69, +25.35] & 0.247 & 0.25 \\ \addlinespace[3pt]
FOIT outputs (\%) & 10.41 & 3.75 & −6.66 [−10.52, −2.79] & 0.00476 & 0.0156 \\ \addlinespace[3pt]
FOIT frames (\%) & 31.04 & 10.00 & −21.04 [−31.91, −10.17] & 0.00256 & 0.0156 \\ \addlinespace[3pt]
Missed mice (\%) & 11.62 & 12.99 & +1.37 [−5.62, +8.36] & 0.658 & 0.945 \\*
\bottomrule\end{longtable}\endgroup
\Needspace{45mm}
\hypertarget{2-min-top-north--b1}{}
\pdfbookmark[3]{2-min Top: NORTH − B1}{2-min-top-north--b1}
\subsubsection*{\raggedright 2-min Top: NORTH − B1}
\begingroup\fontsize{9}{11.5}\selectfont\setlength{\tabcolsep}{3pt}
\begin{longtable}{>{\raggedright\arraybackslash}p{33.67mm}>{\raggedright\arraybackslash}p{16.33mm}>{\raggedright\arraybackslash}p{16.33mm}>{\raggedright\arraybackslash}p{43.88mm}>{\raggedright\arraybackslash}p{27.55mm}>{\raggedright\arraybackslash}p{27.55mm}}\toprule
\textbf{Measure} & \textbf{B1} & \textbf{NORTH} & \textbf{Difference [95\% CI]} & \textbf{t-Holm p} & \textbf{W-Holm p} \\ \midrule
\endfirsthead
\multicolumn{6}{l}{\textit{Supplementary Table S7 (continued)}} \\
\textbf{Measure} & \textbf{B1} & \textbf{NORTH} & \textbf{Difference [95\% CI]} & \textbf{t-Holm p} & \textbf{W-Holm p} \\ \midrule
\endhead
HOTA & 88.88 & 90.32 & +1.44 [−4.07, +6.95] & 1 & 0.945 \\ \addlinespace[3pt]
DetA & 88.22 & 91.81 & +3.58 [−5.97, +13.13] & 0.809 & 0.875 \\ \addlinespace[3pt]
IDF1 & 95.83 & 97.75 & +1.93 [−4.11, +7.97] & 0.951 & 0.875 \\ \addlinespace[3pt]
FOIT outputs (\%) & 2.51 & 0.08 & −2.43 [−8.21, +3.34] & 0.352 & 0.5 \\ \addlinespace[3pt]
FOIT frames (\%) & 12.48 & 0.38 & −12.09 [−40.80, +16.61] & 0.352 & 0.5 \\ \addlinespace[3pt]
Missed mice (\%) & 2.86 & 0.84 & −2.02 [−8.07, +4.03] & 0.701 & 0.875 \\*
\bottomrule\end{longtable}\endgroup
\Needspace{45mm}
\hypertarget{2-min-top-north--b2}{}
\pdfbookmark[3]{2-min Top: NORTH − B2}{2-min-top-north--b2}
\subsubsection*{\raggedright 2-min Top: NORTH − B2}
\begingroup\fontsize{9}{11.5}\selectfont\setlength{\tabcolsep}{3pt}
\begin{longtable}{>{\raggedright\arraybackslash}p{33.67mm}>{\raggedright\arraybackslash}p{16.33mm}>{\raggedright\arraybackslash}p{16.33mm}>{\raggedright\arraybackslash}p{43.88mm}>{\raggedright\arraybackslash}p{27.55mm}>{\raggedright\arraybackslash}p{27.55mm}}\toprule
\textbf{Measure} & \textbf{B2} & \textbf{NORTH} & \textbf{Difference [95\% CI]} & \textbf{t-Holm p} & \textbf{W-Holm p} \\ \midrule
\endfirsthead
\multicolumn{6}{l}{\textit{Supplementary Table S7 (continued)}} \\
\textbf{Measure} & \textbf{B2} & \textbf{NORTH} & \textbf{Difference [95\% CI]} & \textbf{t-Holm p} & \textbf{W-Holm p} \\ \midrule
\endhead
HOTA & 90.68 & 90.32 & −0.36 [−2.09, +1.38] & 0.643 & 1 \\ \addlinespace[3pt]
DetA & 91.85 & 91.81 & −0.04 [−2.26, +2.18] & 0.966 & 1 \\ \addlinespace[3pt]
IDF1 & 97.85 & 97.75 & −0.10 [−0.96, +0.76] & 0.795 & 0.438 \\ \addlinespace[3pt]
FOIT outputs (\%) & 0.05 & 0.08 & +0.03 [−0.16, +0.21] & 0.742 & 0.562 \\ \addlinespace[3pt]
FOIT frames (\%) & 0.25 & 0.38 & +0.13 [−0.78, +1.05] & 0.744 & 0.625 \\ \addlinespace[3pt]
Missed mice (\%) & 0.37 & 0.84 & +0.46 [+0.00, +0.92] & 0.0966 & 0.0625 \\*
\bottomrule\end{longtable}\endgroup
\Needspace{65mm}
\hypertarget{supplementary-table-s8-sensitivity-to-shared-label-changes}{}
\pdfbookmark[2]{Supplementary Table S8. Sensitivity to shared label changes}{supplementary-table-s8-sensitivity-to-shared-label-changes}
\subsection*{\raggedright Supplementary Table S8. Sensitivity to shared label changes}
All five computed variants of the two-minute Side analysis are shown for detection, identity F1, false-object share, missed mice, partial masks and false-object-coincident switches. The last two are the sensitivity exceptions discussed in the Results. FOIT outputs (\%) uses output masks on complete-GT-roster frames as its denominator; missed mice (\%) uses valid GT mouse-frames. Partial masks (\%) are output masks partly on a mouse. FOIT-coincident switches count ID switches coinciding with a false object. Cut/exchanged variants treat s02 at f338, s04 at f626 and s06 at f350; the ‘s05 also’ variants additionally treat s05 at f1535. Exchanged labels are alternative scoring labels, not established ground-truth corrections. First-author review supports an output change in s02; s04 and s06 remain unclassified. All three contrasts remain in the original Holm m = 3 families. NORTH better counts improved windows, excluding ties. All ground-truth-based tests are exploratory. Eight windows from one recording per view are not independent biological replicates. The t and W columns are two-sided paired t and Wilcoxon signed-rank tests; their Holm corrections retain the complete original comparison families. Intervals are nominal paired-t 95\% CIs, not multiplicity-adjusted intervals.

This publication summary selects cohorts, endpoints and contrasts by their role in the manuscript, not by statistical significance. Numerical strings and original test adjustments are unchanged. Supplementary Data 1 retains the complete table, all other contrasts, per-run records and provenance.

\Needspace{45mm}
\hypertarget{as-scored-north--sam3}{}
\pdfbookmark[3]{as scored: NORTH − SAM3}{as-scored-north--sam3}
\subsubsection*{\raggedright as scored: NORTH − SAM3}
\begingroup\fontsize{9}{11.5}\selectfont\setlength{\tabcolsep}{3pt}
\begin{longtable}{>{\raggedright\arraybackslash}p{35.12mm}>{\raggedright\arraybackslash}p{15.49mm}>{\raggedright\arraybackslash}p{15.49mm}>{\raggedright\arraybackslash}p{40.28mm}>{\raggedright\arraybackslash}p{17.56mm}>{\raggedright\arraybackslash}p{19.62mm}>{\raggedright\arraybackslash}p{19.62mm}}\toprule
\textbf{Measure} & \textbf{SAM3} & \textbf{NORTH} & \textbf{Difference [95\% CI]} & \textbf{NORTH better} & \textbf{t-Holm p} & \textbf{W-Holm p} \\ \midrule
\endfirsthead
\multicolumn{7}{l}{\textit{Supplementary Table S8 (continued)}} \\
\textbf{Measure} & \textbf{SAM3} & \textbf{NORTH} & \textbf{Difference [95\% CI]} & \textbf{NORTH better} & \textbf{t-Holm p} & \textbf{W-Holm p} \\ \midrule
\endhead
DetA & 49.15 & 75.08 & +25.93 [+18.26, +33.60] & 8/8 & 0.000274 & 0.0234 \\ \addlinespace[3pt]
IDF1 & 50.77 & 73.14 & +22.36 [+7.83, +36.90] & 7/8 & 0.0244 & 0.0703 \\ \addlinespace[3pt]
FOIT outputs (\%) & 43.33 & 3.75 & −39.58 [−47.32, −31.85] & 8/8 & 1.8e-05 & 0.0234 \\ \addlinespace[3pt]
Missed mice (\%) & 3.98 & 12.99 & +9.01 [+2.14, +15.88] & 0/8 & 0.0211 & 0.0234 \\ \addlinespace[3pt]
Partial masks (\%) & 1.65 & 2.93 & +1.28 [−1.12, +3.68] & 1/8 & 0.497 & 0.0469 \\ \addlinespace[3pt]
FOIT-coincident switches & 10.38 & 2.12 & −8.25 [−13.70, −2.80] & 7/8 & 0.027 & 0.0469 \\*
\bottomrule\end{longtable}\endgroup
\Needspace{45mm}
\hypertarget{cut-at-the-change-north--sam3}{}
\pdfbookmark[3]{cut at the change: NORTH − SAM3}{cut-at-the-change-north--sam3}
\subsubsection*{\raggedright cut at the change: NORTH − SAM3}
\begingroup\fontsize{9}{11.5}\selectfont\setlength{\tabcolsep}{3pt}
\begin{longtable}{>{\raggedright\arraybackslash}p{35.12mm}>{\raggedright\arraybackslash}p{15.49mm}>{\raggedright\arraybackslash}p{15.49mm}>{\raggedright\arraybackslash}p{40.28mm}>{\raggedright\arraybackslash}p{17.56mm}>{\raggedright\arraybackslash}p{19.62mm}>{\raggedright\arraybackslash}p{19.62mm}}\toprule
\textbf{Measure} & \textbf{SAM3} & \textbf{NORTH} & \textbf{Difference [95\% CI]} & \textbf{NORTH better} & \textbf{t-Holm p} & \textbf{W-Holm p} \\ \midrule
\endfirsthead
\multicolumn{7}{l}{\textit{Supplementary Table S8 (continued)}} \\
\textbf{Measure} & \textbf{SAM3} & \textbf{NORTH} & \textbf{Difference [95\% CI]} & \textbf{NORTH better} & \textbf{t-Holm p} & \textbf{W-Holm p} \\ \midrule
\endhead
DetA & 53.37 & 76.79 & +23.42 [+17.24, +29.59] & 8/8 & 0.000131 & 0.0234 \\ \addlinespace[3pt]
IDF1 & 64.93 & 83.09 & +18.16 [+5.83, +30.50] & 7/8 & 0.0256 & 0.0703 \\ \addlinespace[3pt]
FOIT outputs (\%) & 38.55 & 3.35 & −35.20 [−41.62, −28.79] & 8/8 & 1.11e-05 & 0.0234 \\ \addlinespace[3pt]
Missed mice (\%) & 3.94 & 12.32 & +8.39 [+1.24, +15.54] & 0/8 & 0.0275 & 0.0234 \\ \addlinespace[3pt]
Partial masks (\%) & 1.56 & 2.86 & +1.29 [−1.14, +3.73] & 2/8 & 0.496 & 0.297 \\ \addlinespace[3pt]
FOIT-coincident switches & 6.12 & 2.12 & −4.00 [−8.73, +0.73] & 5/8 & 0.257 & 0.281 \\*
\bottomrule\end{longtable}\endgroup
\Needspace{45mm}
\hypertarget{labels-exchanged-north--sam3}{}
\pdfbookmark[3]{labels exchanged: NORTH − SAM3}{labels-exchanged-north--sam3}
\subsubsection*{\raggedright labels exchanged: NORTH − SAM3}
\begingroup\fontsize{9}{11.5}\selectfont\setlength{\tabcolsep}{3pt}
\begin{longtable}{>{\raggedright\arraybackslash}p{35.12mm}>{\raggedright\arraybackslash}p{15.49mm}>{\raggedright\arraybackslash}p{15.49mm}>{\raggedright\arraybackslash}p{40.28mm}>{\raggedright\arraybackslash}p{17.56mm}>{\raggedright\arraybackslash}p{19.62mm}>{\raggedright\arraybackslash}p{19.62mm}}\toprule
\textbf{Measure} & \textbf{SAM3} & \textbf{NORTH} & \textbf{Difference [95\% CI]} & \textbf{NORTH better} & \textbf{t-Holm p} & \textbf{W-Holm p} \\ \midrule
\endfirsthead
\multicolumn{7}{l}{\textit{Supplementary Table S8 (continued)}} \\
\textbf{Measure} & \textbf{SAM3} & \textbf{NORTH} & \textbf{Difference [95\% CI]} & \textbf{NORTH better} & \textbf{t-Holm p} & \textbf{W-Holm p} \\ \midrule
\endhead
DetA & 49.15 & 75.04 & +25.89 [+18.25, +33.53] & 8/8 & 0.000271 & 0.0234 \\ \addlinespace[3pt]
IDF1 & 53.54 & 78.00 & +24.46 [+8.51, +40.41] & 7/8 & 0.025 & 0.0703 \\ \addlinespace[3pt]
FOIT outputs (\%) & 43.33 & 3.75 & −39.58 [−47.32, −31.85] & 8/8 & 1.8e-05 & 0.0234 \\ \addlinespace[3pt]
Missed mice (\%) & 3.98 & 12.99 & +9.01 [+2.14, +15.88] & 0/8 & 0.0211 & 0.0234 \\ \addlinespace[3pt]
Partial masks (\%) & 1.65 & 2.93 & +1.28 [−1.12, +3.68] & 1/8 & 0.497 & 0.0469 \\ \addlinespace[3pt]
FOIT-coincident switches & 10.25 & 2.12 & −8.12 [−13.53, −2.72] & 7/8 & 0.0279 & 0.0469 \\*
\bottomrule\end{longtable}\endgroup
\Needspace{45mm}
\hypertarget{cut-s05-also-north--sam3}{}
\pdfbookmark[3]{cut, s05 also: NORTH − SAM3}{cut-s05-also-north--sam3}
\subsubsection*{\raggedright cut, s05 also: NORTH − SAM3}
\begingroup\fontsize{9}{11.5}\selectfont\setlength{\tabcolsep}{3pt}
\begin{longtable}{>{\raggedright\arraybackslash}p{35.12mm}>{\raggedright\arraybackslash}p{15.49mm}>{\raggedright\arraybackslash}p{15.49mm}>{\raggedright\arraybackslash}p{40.28mm}>{\raggedright\arraybackslash}p{17.56mm}>{\raggedright\arraybackslash}p{19.62mm}>{\raggedright\arraybackslash}p{19.62mm}}\toprule
\textbf{Measure} & \textbf{SAM3} & \textbf{NORTH} & \textbf{Difference [95\% CI]} & \textbf{NORTH better} & \textbf{t-Holm p} & \textbf{W-Holm p} \\ \midrule
\endfirsthead
\multicolumn{7}{l}{\textit{Supplementary Table S8 (continued)}} \\
\textbf{Measure} & \textbf{SAM3} & \textbf{NORTH} & \textbf{Difference [95\% CI]} & \textbf{NORTH better} & \textbf{t-Holm p} & \textbf{W-Holm p} \\ \midrule
\endhead
DetA & 53.48 & 76.87 & +23.39 [+17.17, +29.61] & 8/8 & 0.000138 & 0.0234 \\ \addlinespace[3pt]
IDF1 & 65.70 & 83.86 & +18.16 [+5.82, +30.50] & 7/8 & 0.0308 & 0.0703 \\ \addlinespace[3pt]
FOIT outputs (\%) & 38.43 & 3.17 & −35.26 [−41.71, −28.81] & 8/8 & 1.15e-05 & 0.0234 \\ \addlinespace[3pt]
Missed mice (\%) & 4.02 & 12.29 & +8.27 [+1.36, +15.18] & 0/8 & 0.0254 & 0.0234 \\ \addlinespace[3pt]
Partial masks (\%) & 1.58 & 3.03 & +1.45 [−1.34, +4.24] & 2/8 & 0.518 & 0.297 \\ \addlinespace[3pt]
FOIT-coincident switches & 5.88 & 1.25 & −4.62 [−9.58, +0.33] & 5/8 & 0.189 & 0.281 \\*
\bottomrule\end{longtable}\endgroup
\Needspace{45mm}
\hypertarget{exchanged-s05-also-north--sam3}{}
\pdfbookmark[3]{exchanged, s05 also: NORTH − SAM3}{exchanged-s05-also-north--sam3}
\subsubsection*{\raggedright exchanged, s05 also: NORTH − SAM3}
\begingroup\fontsize{9}{11.5}\selectfont\setlength{\tabcolsep}{3pt}
\begin{longtable}{>{\raggedright\arraybackslash}p{35.12mm}>{\raggedright\arraybackslash}p{15.49mm}>{\raggedright\arraybackslash}p{15.49mm}>{\raggedright\arraybackslash}p{40.28mm}>{\raggedright\arraybackslash}p{17.56mm}>{\raggedright\arraybackslash}p{19.62mm}>{\raggedright\arraybackslash}p{19.62mm}}\toprule
\textbf{Measure} & \textbf{SAM3} & \textbf{NORTH} & \textbf{Difference [95\% CI]} & \textbf{NORTH better} & \textbf{t-Holm p} & \textbf{W-Holm p} \\ \midrule
\endfirsthead
\multicolumn{7}{l}{\textit{Supplementary Table S8 (continued)}} \\
\textbf{Measure} & \textbf{SAM3} & \textbf{NORTH} & \textbf{Difference [95\% CI]} & \textbf{NORTH better} & \textbf{t-Holm p} & \textbf{W-Holm p} \\ \midrule
\endhead
DetA & 49.16 & 75.04 & +25.88 [+18.22, +33.54] & 8/8 & 0.000276 & 0.0234 \\ \addlinespace[3pt]
IDF1 & 53.96 & 78.11 & +24.15 [+7.62, +40.68] & 7/8 & 0.0319 & 0.0703 \\ \addlinespace[3pt]
FOIT outputs (\%) & 43.33 & 3.75 & −39.58 [−47.32, −31.85] & 8/8 & 1.8e-05 & 0.0234 \\ \addlinespace[3pt]
Missed mice (\%) & 3.98 & 12.99 & +9.01 [+2.14, +15.88] & 0/8 & 0.0211 & 0.0234 \\ \addlinespace[3pt]
Partial masks (\%) & 1.65 & 2.93 & +1.28 [−1.12, +3.68] & 1/8 & 0.497 & 0.0469 \\ \addlinespace[3pt]
FOIT-coincident switches & 10.12 & 2.00 & −8.12 [−13.53, −2.72] & 7/8 & 0.0279 & 0.0469 \\*
\bottomrule\end{longtable}\endgroup
The first-60-frame check fixes one naming for the whole run using frames 0–59. The denominators are all valid ground-truth mouse-frames (wrong IDs), all output masks on complete-roster frames (correctly named masks), and all complete-roster frames (fully matched with correct IDs, IoU ≥ 0.5).

\Needspace{45mm}
\hypertarget{first-60-frame-renaming-north--sam3}{}
\pdfbookmark[3]{First-60-frame renaming: NORTH − SAM3}{first-60-frame-renaming-north--sam3}
\subsubsection*{\raggedright First-60-frame renaming: NORTH − SAM3}
\begingroup\fontsize{9}{11.5}\selectfont\setlength{\tabcolsep}{3pt}
\begin{longtable}{>{\raggedright\arraybackslash}p{35.12mm}>{\raggedright\arraybackslash}p{15.49mm}>{\raggedright\arraybackslash}p{15.49mm}>{\raggedright\arraybackslash}p{40.28mm}>{\raggedright\arraybackslash}p{17.56mm}>{\raggedright\arraybackslash}p{19.62mm}>{\raggedright\arraybackslash}p{19.62mm}}\toprule
\textbf{Measure} & \textbf{SAM3} & \textbf{NORTH} & \textbf{Difference [95\% CI]} & \textbf{NORTH better} & \textbf{t-Holm p} & \textbf{W-Holm p} \\ \midrule
\endfirsthead
\multicolumn{7}{l}{\textit{Supplementary Table S8 (continued)}} \\
\textbf{Measure} & \textbf{SAM3} & \textbf{NORTH} & \textbf{Difference [95\% CI]} & \textbf{NORTH better} & \textbf{t-Holm p} & \textbf{W-Holm p} \\ \midrule
\endhead
Wrong-ID mouse-frames (\%) & 43.53 & 27.70 & −15.82 [−28.86, −2.79] & 8/8 & 0.048 & 0.0234 \\ \addlinespace[3pt]
Output masks on the right mouse with its ID (\%) & 31.99 & 63.32 & +31.33 [+16.99, +45.66] & 8/8 & 0.0039 & 0.0234 \\ \addlinespace[3pt]
All matched + IDs, IoU ≥ 0.5 (\%) & 5.82 & 42.77 & +36.95 [+15.10, +58.80] & 8/8 & 0.0156 & 0.0234 \\*
\bottomrule\end{longtable}\endgroup
\Needspace{100mm}
\hypertarget{supplementary-table-s9-reproducibility-scope-and-condition-manifest}{}
\pdfbookmark[2]{Supplementary Table S9. Reproducibility scope and condition manifest}{supplementary-table-s9-reproducibility-scope-and-condition-manifest}
\subsection*{\raggedright Supplementary Table S9. Reproducibility scope and condition manifest}
This summary distinguishes supplied evidence, retrospective author reports, code-inferred settings and values not recorded. It does not substitute present-day defaults or diagnostic settings for missing original-run metadata. Portable provenance identifiers, hashes, source excerpts and the complete 28-row source table are documented in Supplementary Data 1.

\Needspace{45mm}
\hypertarget{a-scope-and-provenance}{}
\pdfbookmark[3]{A. Scope and provenance}{a-scope-and-provenance}
\subsubsection*{\raggedright A. Scope and provenance}
\begingroup\fontsize{9}{11.5}\selectfont\setlength{\tabcolsep}{3pt}
\begin{longtable}{>{\raggedright\arraybackslash}p{30.76mm}>{\raggedright\arraybackslash}p{71.44mm}>{\raggedright\arraybackslash}p{69.45mm}}\toprule
\textbf{Item} & \textbf{Available evidence / reported procedure} & \textbf{Scope or unrecorded information} \\ \midrule
\endfirsthead
\multicolumn{3}{l}{\textit{Supplementary Table S9 (continued)}} \\
\textbf{Item} & \textbf{Available evidence / reported procedure} & \textbf{Scope or unrecorded information} \\ \midrule
\endhead
Comparison design & SAM3 / NORTH-Core / NORTH; 8 paired clips per length/view; 96 short-window runs and 16 NORTH-only long runs & Cumulative historical configurations; not independent stage ablations or held-out recordings \\ \addlinespace[3pt]
Artifact regeneration & Supplied metrics, figure inputs and scripts; Python 3.12 and pinned packages & Rebuilds paper artifacts without rerunning SAM3; does not recover historical run environments \\ \addlinespace[3pt]
GT construction (author report) & Side 996-s and Top four-quarter NORTH proposals; GPT-6 Astra Ultra initial Result Editor edits using tail marks, then human temporal review and ID correction & Nonblind to condition; no independent double annotation or biological validation established \\ \addlinespace[3pt]
GT editing rules (author report) & Visible-only masks; click-prompted SAM3 or polygons; forward/backward review without a fixed span; unresolved IDs assigned by elimination & Annotation time not recorded; no time estimate reconstructed \\ \addlinespace[3pt]
Development and selection (author report) & Developed before GT using visual comparisons on the two recordings; selected windows after development, then processed and GT-scored & GT never used for development/tuning; no random seed or reproducible uniform draw; windows overlap \\ \addlinespace[3pt]
Mechanism diagnostics & Four instrumented 2-min F2/F2b runs and a separate 30-s F5 run; captured events and executed-file hashes & Excluded from benchmark; file matches do not identify a complete deployed revision \\ \addlinespace[3pt]
Data and access & Small reproduction inputs, code and complete supplementary tables are organized in Supplementary Data 1 & Source videos, GT and per-frame outputs remain separately held; reasonable request to corresponding author, subject to institutional approval \\*
\bottomrule\end{longtable}\endgroup
\Needspace{45mm}
\hypertarget{b-retained-condition-records}{}
\pdfbookmark[3]{B. Retained condition records}{b-retained-condition-records}
\subsubsection*{\raggedright B. Retained condition records}
\begingroup\fontsize{9}{11.5}\selectfont\setlength{\tabcolsep}{3pt}
\begin{longtable}{>{\raggedright\arraybackslash}p{30.76mm}>{\raggedright\arraybackslash}p{71.44mm}>{\raggedright\arraybackslash}p{69.45mm}}\toprule
\textbf{Record} & \textbf{Verified evidence or stated design} & \textbf{Unrecorded information / interpretation limit} \\ \midrule
\endfirsthead
\multicolumn{3}{l}{\textit{Supplementary Table S9 (continued)}} \\
\textbf{Record} & \textbf{Verified evidence or stated design} & \textbf{Unrecorded information / interpretation limit} \\ \midrule
\endhead
Cohort / input & Verified: 32 outputs per condition; same 32 short clips, 1280 × 720; Side 15 fps, Top 15000/1001 fps & Internal model resize not recorded \\ \addlinespace[3pt]
Executed application & Historical source identifies condition ancestry and milestone associations & Actual benchmark application revision not recorded; milestone association is code-inferred \\ \addlinespace[3pt]
Prompt and count & Verified: stored semantic prompt mice. Design: no N for SAM3; N = 3 Side / 5 Top plus view for NORTH-Core/NORTH & Original UI text and per-run request records not recorded \\ \addlinespace[3pt]
Model and detector & Bundled SAM3 v0.1.0 identified in manuscript & Exact per-run checkpoint filename/hash, thresholds and object limits not recorded \\ \addlinespace[3pt]
Saved chunk labels & Verified: SAM3/NORTH-Core all 0; NORTH Side all 0; NORTH Top 1-min 0–2; Top 2-min s01–s07 0–4, s08 0–3 & Labels are output provenance; exact chunk starts, sizes, overlap and session schedules not recorded \\ \addlinespace[3pt]
Recovery activation & Design: no F2/F2b in SAM3; F2 in NORTH-Core; F2/F2b in NORTH & Actual per-run activation, completed calls and stage contributions not recorded \\ \addlinespace[3pt]
Short timing / outcomes & Verified: SAM3 31/32 timing files, all completed; NORTH-Core 32/32, all completed; NORTH 32/32, 16 completed and 16 budget-limited & SAM3 Side 2-min s05 timing missing; recovery budget seconds not recorded \\ \addlinespace[3pt]
Hardware / environment & Timing files record execution lanes; A100 80 GB for separate 10-min tests is author-reported & GPU model/count, CUDA/driver, peak memory and full short-run environments not recorded \\ \addlinespace[3pt]
10-min records & Verified: NORTH 16 scored outputs/timing files; 14 budget-limited and 2 completed; chunk labels 0–3 Side, 0–21 Top & SAM3 failed attempt retained but no scored completed output; no NORTH-Core long-run output \\*
\bottomrule\end{longtable}\endgroup
The table abbreviates completed\_with\_recovery\_budget\_limit as budget-limited. This is a completed export, not a failed run or proof that all planned recovery calls finished. Historical code applies the label to either an F2 soft limit or the shared recovery deadline; because the executed benchmark revision is unrecorded, that interpretation is code-inferred and does not recover numerical budgets.

Filename durations for all 48 NORTH outputs (32 short, 16 long) match the timing report's segmentation duration, not total wall-clock latency. Segmentation includes preparation, initialization and tracking; post-processing includes persistence and overlay export. CSV timing boundaries differ between historical condition exporters. These records are therefore not a controlled cross-condition latency experiment; peak GPU memory and SAM3 call counts remain unrecorded.

Supplementary Data 1 provides the complete source table, supporting records and access information.

\Needspace{65mm}
\hypertarget{supplementary-table-s10-instrumented-recovery-conditions-and-outcomes}{}
\pdfbookmark[2]{Supplementary Table S10. Instrumented recovery conditions and outcomes}{supplementary-table-s10-instrumented-recovery-conditions-and-outcomes}
\subsection*{\raggedright Supplementary Table S10. Instrumented recovery conditions and outcomes}
Four separate two-minute Side runs illustrate F2/F2b behavior and are excluded from the 96-run benchmark. Record additions and stage labels do not certify animal identity. Frame indices are zero based and intervals half open.

\Needspace{45mm}
\hypertarget{a-four-run-conditions}{}
\pdfbookmark[3]{A. Four-run conditions}{a-four-run-conditions}
\subsubsection*{\raggedright A. Four-run conditions}
Every input is 1280 × 720 pixels. Requested prompt 3 mice is normalized to mice, with target count 3; Auto Count, Side View, closed-space and glass-wall handling are enabled. The full-duration setting processes the existing 120-s clip. Configured chunk size/overlap are 2,500/90 frames, but each executed manifest contains one chunk, so actual inter-chunk overlap is zero.

\begingroup\fontsize{9}{11.5}\selectfont\setlength{\tabcolsep}{3pt}
\begin{longtable}{>{\raggedright\arraybackslash}p{46.76mm}>{\raggedright\arraybackslash}p{30.17mm}>{\raggedright\arraybackslash}p{30.17mm}>{\raggedright\arraybackslash}p{30.17mm}>{\raggedright\arraybackslash}p{30.17mm}}\toprule
\textbf{Input} & \textbf{Frames} & \textbf{fps} & \textbf{Executed chunk} & \textbf{F2 separation (px)} \\ \midrule
\endfirsthead
\multicolumn{5}{l}{\textit{Supplementary Table S10 (continued)}} \\
\textbf{Input} & \textbf{Frames} & \textbf{fps} & \textbf{Executed chunk} & \textbf{F2 separation (px)} \\ \midrule
\endhead
sample02 & 1,800 & 15 & [0,1800) & 142.8406 \\ \addlinespace[3pt]
sample04 & 1,800 & 15 & [0,1800) & 142.8510 \\ \addlinespace[3pt]
sample06 & 1,800 & 15 & [0,1800) & 134.5158 \\ \addlinespace[3pt]
sample08 & 1,800 & 15 & [0,1800) & 141.9783 \\*
\bottomrule\end{longtable}\endgroup
The captured shared recovery budget is 180.0 s. F2 reserves 112.5 s for later recovery (nominal F2 share 67.5 s); overhead precedes the first parameter event, and early completion leaves more allowance for F2b. These settings are not inferred for the historical benchmark.

\Needspace{45mm}
\hypertarget{b-planned-and-executed-work}{}
\pdfbookmark[3]{B. Planned and executed work}{b-planned-and-executed-work}
\subsubsection*{\raggedright B. Planned and executed work}
\begingroup\fontsize{9}{11.5}\selectfont\setlength{\tabcolsep}{3pt}
\begin{longtable}{>{\raggedright\arraybackslash}p{23.75mm}>{\raggedright\arraybackslash}p{13.43mm}>{\raggedright\arraybackslash}p{21.69mm}>{\raggedright\arraybackslash}p{21.69mm}>{\raggedright\arraybackslash}p{33.05mm}>{\raggedright\arraybackslash}p{27.89mm}>{\raggedright\arraybackslash}p{21.69mm}}\toprule
\textbf{Input} & \textbf{Stage} & \textbf{Planned} & \textbf{Selected} & \textbf{Started jobs/windows} & \textbf{Direction calls} & \textbf{Finished} \\ \midrule
\endfirsthead
\multicolumn{7}{l}{\textit{Supplementary Table S10 (continued)}} \\
\textbf{Input} & \textbf{Stage} & \textbf{Planned} & \textbf{Selected} & \textbf{Started jobs/windows} & \textbf{Direction calls} & \textbf{Finished} \\ \midrule
\endhead
sample02 & F2 & 9 & 9 & 8 & 8 & 8 \\ \addlinespace[3pt]
sample02 & F2b & 121 & 12 & 2 & 3 & 1 \\ \addlinespace[3pt]
sample04 & F2 & 8 & 8 & 2 & 2 & 2 \\ \addlinespace[3pt]
sample04 & F2b & 109 & 12 & 2 & 2 & 1 \\ \addlinespace[3pt]
sample06 & F2 & 8 & 8 & 3 & 3 & 3 \\ \addlinespace[3pt]
sample06 & F2b & 64 & 12 & 5 & 6 & 4 \\ \addlinespace[3pt]
sample08 & F2 & 1 & 1 & 1 & 1 & 1 \\ \addlinespace[3pt]
sample08 & F2b & 21 & 12 & 11 & 17 & 12 \\*
\bottomrule\end{longtable}\endgroup
Started counts distinct jobs/windows with propagation; a window can contain two direction calls. Finished counts explicit finish events, including a no-usable-seed window. The denominators differ, so these counts need not match.

\Needspace{45mm}
\hypertarget{c-accepted-changes-and-stage-outcome}{}
\pdfbookmark[3]{C. Accepted changes and stage outcome}{c-accepted-changes-and-stage-outcome}
\subsubsection*{\raggedright C. Accepted changes and stage outcome}
\begingroup\fontsize{9}{11.5}\selectfont\setlength{\tabcolsep}{3pt}
\begin{longtable}{>{\raggedright\arraybackslash}p{24.49mm}>{\raggedright\arraybackslash}p{14.29mm}>{\raggedright\arraybackslash}p{16.33mm}>{\raggedright\arraybackslash}p{18.37mm}>{\raggedright\arraybackslash}p{41.84mm}>{\raggedright\arraybackslash}p{50.0mm}}\toprule
\textbf{Input} & \textbf{Stage} & \textbf{Added} & \textbf{Updated} & \textbf{Status} & \textbf{Entry / return allowance (s)} \\ \midrule
\endfirsthead
\multicolumn{6}{l}{\textit{Supplementary Table S10 (continued)}} \\
\textbf{Input} & \textbf{Stage} & \textbf{Added} & \textbf{Updated} & \textbf{Status} & \textbf{Entry / return allowance (s)} \\ \midrule
\endhead
sample02 & F2 & 22 & 0 & \texttt{budget\_\allowbreak{}limited} & 66.437 / -1.833 \\ \addlinespace[3pt]
sample02 & F2b & 20 & 0 & \texttt{budget\_\allowbreak{}limited} & 108.754 / -2.057 \\ \addlinespace[3pt]
sample04 & F2 & 2 & 0 & \texttt{budget\_\allowbreak{}limited} & 66.511 / -1.831 \\ \addlinespace[3pt]
sample04 & F2b & 63 & 0 & \texttt{budget\_\allowbreak{}limited} & 108.792 / -1.881 \\ \addlinespace[3pt]
sample06 & F2 & 0 & 0 & \texttt{budget\_\allowbreak{}limited} & 66.505 / -1.775 \\ \addlinespace[3pt]
sample06 & F2b & 30 & 2 & \texttt{budget\_\allowbreak{}limited} & 108.922 / -2.161 \\ \addlinespace[3pt]
sample08 & F2 & 13 & 0 & \texttt{completed\_\allowbreak{}changed} & 66.482 / 19.494 \\ \addlinespace[3pt]
sample08 & F2b & 0 & 0 & \texttt{no\_\allowbreak{}usable\_\allowbreak{}seed} & 130.014 / 43.411 \\*
\bottomrule\end{longtable}\endgroup
Samples 02, 04 and 06 reach both stage deadlines. Sample08 changes records in F2, then returns from F2b without accepted changes while 43.411 s remain; its no\_usable\_seed summary coexists with 17 direction calls. No carving is recorded. Negative return allowance means inference continued across a deadline, not that extra time was allocated.

F2 uses onset/death thresholds 5/10 frames, max\_miss 5 and drift 130 px; entanglement stopping occurs after the count exceeds 45 (46 frames). Separation is min(max(0.30 × median body-box diagonal, 80), 150) px, not an IoU threshold. Full F2b constants are supplied externally; its internal 900-s ceiling is superseded by the shared 180-s worker budget.

Captured SHA-256 values match six historical executed-file contents, but do not establish a complete deployed Git revision, a common clean checkout or the benchmark configuration. Full hashes, the 20 F2b constants and source manifests remain in the complete source table in Supplementary Data 1.

Supplementary Data 1 provides the complete source table, supporting records and access information.

\Needspace{65mm}
\hypertarget{supplementary-table-s11-dense-mask-metric-summaries-and-ground-truth-coverage}{}
\pdfbookmark[2]{Supplementary Table S11. Dense-mask metric summaries and ground-truth coverage}{supplementary-table-s11-dense-mask-metric-summaries-and-ground-truth-coverage}
\subsection*{\raggedright Supplementary Table S11. Dense-mask metric summaries and ground-truth coverage}
Metric cells are equal-weight clip means ± SEM (median), n = 8, on a 0–100 scale. HOTA, DetA and AssA average mask-IoU thresholds 0.05–0.95; IDF1 uses IoU ≥ 0.5. The entire declared frame range is scored, retaining saved GT omissions, missing predictions and extra prediction IDs. Ground truth was constructed by AI-assisted editing of NORTH proposals and human review using tail marks, temporal context and remaining-ID elimination; these scores depend on that ground truth and do not independently validate biological identity. All three conditions are available for one- and two-minute windows. Ten-minute results are NORTH-only: no successful SAM3 CSV or NORTH-Core output is available. Supplementary Data 1 preserves all 112 primary-score rows and their 112 corresponding sensitivity-score rows, obtained by re-scoring the same tracker outputs.

This publication summary selects cohorts, endpoints and contrasts by their role in the manuscript, not by statistical significance. Numerical strings and original test adjustments are unchanged. Supplementary Data 1 retains the complete table, all other contrasts, per-run records and provenance.

\Needspace{45mm}
\hypertarget{two-minute-primary-summaries}{}
\pdfbookmark[3]{Two-minute primary summaries}{two-minute-primary-summaries}
\subsubsection*{\raggedright Two-minute primary summaries}
\begingroup\fontsize{9}{11.5}\selectfont\setlength{\tabcolsep}{3pt}
\begin{longtable}{>{\raggedright\arraybackslash}p{12.4mm}>{\raggedright\arraybackslash}p{24.8mm}>{\raggedright\arraybackslash}p{32.03mm}>{\raggedright\arraybackslash}p{32.03mm}>{\raggedright\arraybackslash}p{32.03mm}>{\raggedright\arraybackslash}p{32.03mm}}\toprule
\textbf{View} & \textbf{Condition} & \textbf{HOTA} & \textbf{DetA} & \textbf{AssA} & \textbf{IDF1} \\ \midrule
\endfirsthead
\multicolumn{6}{l}{\textit{Supplementary Table S11 (continued)}} \\
\textbf{View} & \textbf{Condition} & \textbf{HOTA} & \textbf{DetA} & \textbf{AssA} & \textbf{IDF1} \\ \midrule
\endhead
Side & SAM3 & 50.7085 ± 4.7501 (48.2223) & 49.1482 ± 2.9243 (46.1348) & 53.0026 ± 6.8732 (50.1164) & 50.7727 ± 6.2291 (47.1373) \\ \addlinespace[3pt]
Side & NORTH-Core & 60.9117 ± 5.3724 (59.5158) & 71.7948 ± 3.0737 (74.3207) & 52.8640 ± 7.3119 (49.8368) & 73.3183 ± 5.9145 (76.1832) \\ \addlinespace[3pt]
Side & NORTH & 61.4691 ± 6.0345 (59.1097) & 75.0773 ± 3.1611 (76.6621) & 51.9573 ± 8.2796 (45.3393) & 73.1374 ± 6.3797 (70.8126) \\ \addlinespace[3pt]
Top & SAM3 & 88.3626 ± 2.7890 (90.1431) & 87.3485 ± 2.4007 (87.9659) & 89.5850 ± 3.6845 (92.3809) & 95.2921 ± 2.1052 (97.3008) \\ \addlinespace[3pt]
Top & NORTH-Core & 89.0071 ± 2.5822 (90.7082) & 89.6059 ± 1.6980 (90.1789) & 88.5644 ± 3.5050 (91.5707) & 97.9825 ± 1.5277 (99.5921) \\ \addlinespace[3pt]
Top & NORTH & 90.3210 ± 2.7822 (93.8839) & 91.8063 ± 1.5746 (93.8019) & 89.0758 ± 4.0385 (93.9666) & 97.7520 ± 1.8599 (99.6843) \\*
\bottomrule\end{longtable}\endgroup
\Needspace{45mm}
\hypertarget{one-minute-primary-summaries}{}
\pdfbookmark[3]{One-minute primary summaries}{one-minute-primary-summaries}
\subsubsection*{\raggedright One-minute primary summaries}
\begingroup\fontsize{9}{11.5}\selectfont\setlength{\tabcolsep}{3pt}
\begin{longtable}{>{\raggedright\arraybackslash}p{12.4mm}>{\raggedright\arraybackslash}p{24.8mm}>{\raggedright\arraybackslash}p{32.03mm}>{\raggedright\arraybackslash}p{32.03mm}>{\raggedright\arraybackslash}p{32.03mm}>{\raggedright\arraybackslash}p{32.03mm}}\toprule
\textbf{View} & \textbf{Condition} & \textbf{HOTA} & \textbf{DetA} & \textbf{AssA} & \textbf{IDF1} \\ \midrule
\endfirsthead
\multicolumn{6}{l}{\textit{Supplementary Table S11 (continued)}} \\
\textbf{View} & \textbf{Condition} & \textbf{HOTA} & \textbf{DetA} & \textbf{AssA} & \textbf{IDF1} \\ \midrule
\endhead
Side & SAM3 & 55.5283 ± 3.4565 (51.9724) & 51.9393 ± 3.3003 (51.0604) & 60.3511 ± 5.0945 (60.0176) & 58.7531 ± 4.2654 (54.0416) \\ \addlinespace[3pt]
Side & NORTH-Core & 67.3568 ± 3.6566 (68.3376) & 75.8564 ± 2.7607 (76.0157) & 60.8007 ± 5.7259 (58.2126) & 79.2261 ± 3.9826 (80.0136) \\ \addlinespace[3pt]
Side & NORTH & 67.0402 ± 4.6684 (67.3470) & 79.4528 ± 2.1997 (77.8028) & 58.2438 ± 7.3576 (51.9147) & 76.9839 ± 5.1581 (73.0192) \\ \addlinespace[3pt]
Top & SAM3 & 90.9757 ± 0.9299 (90.6080) & 90.2066 ± 1.6944 (91.8425) & 91.8962 ± 1.4868 (93.4385) & 96.5081 ± 1.3293 (97.6721) \\ \addlinespace[3pt]
Top & NORTH-Core & 90.4338 ± 1.4605 (91.6387) & 89.7680 ± 1.5965 (90.9985) & 91.1703 ± 1.3113 (92.3307) & 99.1413 ± 0.3042 (99.2759) \\ \addlinespace[3pt]
Top & NORTH & 92.1340 ± 0.4970 (91.8287) & 92.1891 ± 0.4526 (92.0668) & 92.1013 ± 0.7589 (92.2899) & 99.1154 ± 0.4898 (99.6998) \\*
\bottomrule\end{longtable}\endgroup
\Needspace{45mm}
\hypertarget{ten-minute-primary-summaries}{}
\pdfbookmark[3]{Ten-minute primary summaries}{ten-minute-primary-summaries}
\subsubsection*{\raggedright Ten-minute primary summaries}
\begingroup\fontsize{9}{11.5}\selectfont\setlength{\tabcolsep}{3pt}
\begin{longtable}{>{\raggedright\arraybackslash}p{12.4mm}>{\raggedright\arraybackslash}p{24.8mm}>{\raggedright\arraybackslash}p{32.03mm}>{\raggedright\arraybackslash}p{32.03mm}>{\raggedright\arraybackslash}p{32.03mm}>{\raggedright\arraybackslash}p{32.03mm}}\toprule
\textbf{View} & \textbf{Condition} & \textbf{HOTA} & \textbf{DetA} & \textbf{AssA} & \textbf{IDF1} \\ \midrule
\endfirsthead
\multicolumn{6}{l}{\textit{Supplementary Table S11 (continued)}} \\
\textbf{View} & \textbf{Condition} & \textbf{HOTA} & \textbf{DetA} & \textbf{AssA} & \textbf{IDF1} \\ \midrule
\endhead
Side & NORTH & 38.8601 ± 1.2896 (37.4768) & 68.7992 ± 1.8116 (69.7828) & 22.0234 ± 1.0312 (21.6870) & 46.5938 ± 2.0114 (44.6733) \\ \addlinespace[3pt]
Top & NORTH & 86.9668 ± 2.1328 (88.5651) & 91.7868 ± 0.6450 (91.2049) & 82.7364 ± 3.9037 (86.5896) & 93.1848 ± 2.9821 (97.2612) \\*
\bottomrule\end{longtable}\endgroup
\Needspace{45mm}
\hypertarget{ground-truth-coverage}{}
\pdfbookmark[3]{Ground-truth coverage}{ground-truth-coverage}
\subsubsection*{\raggedright Ground-truth coverage}
\begingroup\fontsize{9}{11.5}\selectfont\setlength{\tabcolsep}{3pt}
\begin{longtable}{>{\raggedright\arraybackslash}p{39.12mm}>{\raggedright\arraybackslash}p{25.24mm}>{\raggedright\arraybackslash}p{25.24mm}>{\raggedright\arraybackslash}p{25.24mm}>{\raggedright\arraybackslash}p{25.24mm}>{\raggedright\arraybackslash}p{25.24mm}}\toprule
\textbf{Length} & \textbf{View} & \textbf{GT clips} & \textbf{Frames / clip} & \textbf{Missing GT ID-frames} & \textbf{Incomplete GT frames} \\ \midrule
\endfirsthead
\multicolumn{6}{l}{\textit{Supplementary Table S11 (continued)}} \\
\textbf{Length} & \textbf{View} & \textbf{GT clips} & \textbf{Frames / clip} & \textbf{Missing GT ID-frames} & \textbf{Incomplete GT frames} \\ \midrule
\endhead
10-min & Side & 8 & 9000–9000 & 1649 & 1649 \\ \addlinespace[3pt]
10-min & Top & 8 & 8991–8992 & 0 & 0 \\ \addlinespace[3pt]
1-min & Side & 8 & 900–900 & 192 & 192 \\ \addlinespace[3pt]
1-min & Top & 8 & 899–900 & 0 & 0 \\ \addlinespace[3pt]
2-min & Side & 8 & 1800–1800 & 348 & 348 \\ \addlinespace[3pt]
2-min & Top & 8 & 1798–1799 & 1774 & 478 \\*
\bottomrule\end{longtable}\endgroup
Missing GT ID-frames are absent valid masks for the expected roster (Side 1–3; Top 1–5), not confirmed full occlusion. Repeated source exposures in VFR-to-CFR mapping remain included. Complete-roster sensitivity cannot repair an incorrect identity label in a retained frame.

\Needspace{65mm}
\hypertarget{supplementary-table-s12-primary-and-complete-roster-tracking-statistic-sensitivity}{}
\pdfbookmark[2]{Supplementary Table S12. Primary and complete-roster tracking-statistic sensitivity}{supplementary-table-s12-primary-and-complete-roster-tracking-statistic-sensitivity}
\subsection*{\raggedright Supplementary Table S12. Primary and complete-roster tracking-statistic sensitivity}
The primary two-minute NORTH–SAM3 comparison is shown for all-frame scoring and for the complete-roster sensitivity in both views. Four fixed tracking metrics and all three tests are retained, including null and adverse differences. The sensitivity keeps only frames with a valid mask for every expected GT ID, then recomputes trajectory matching on that subset. All-frame primary results remain the headline results; no masks or identities are filled or reassigned. Differences are NORTH minus SAM3. dz is mean paired difference / SD. The sign-flip test enumerates all $2^{8}$ sign patterns. Each test retains Holm m = 3 within view × duration × metric × scope; there is no correction across all endpoints. One-minute primary contrasts are summarized in Supplementary Table S4; their complete-roster counterparts, all sensitivity means and other contrasts are in Supplementary Data 1. All ground-truth-based tests are exploratory. Eight windows from one recording per view are not independent biological replicates. The t and W columns are two-sided paired t and Wilcoxon signed-rank tests; their Holm corrections retain the complete original comparison families. Intervals are nominal paired-t 95\% CIs, not multiplicity-adjusted intervals.

This publication summary selects cohorts, endpoints and contrasts by their role in the manuscript, not by statistical significance. Numerical values and original test adjustments are unchanged. Supplementary Data 1 retains the complete table, all other contrasts, per-run records and provenance.

\Needspace{45mm}
\hypertarget{all-frame-primary-two-minute-side}{}
\pdfbookmark[3]{All-frame primary: two-minute Side}{all-frame-primary-two-minute-side}
\subsubsection*{\raggedright All-frame primary: two-minute Side}
\begingroup\fontsize{9}{11.5}\selectfont\setlength{\tabcolsep}{3pt}
\begin{longtable}{>{\raggedright\arraybackslash}p{18.37mm}>{\raggedright\arraybackslash}p{43.88mm}>{\raggedright\arraybackslash}p{14.29mm}>{\raggedright\arraybackslash}p{29.59mm}>{\raggedright\arraybackslash}p{29.59mm}>{\raggedright\arraybackslash}p{29.59mm}}\toprule
\textbf{Metric} & \textbf{Difference [95\% CI]} & \textbf{dz} & \textbf{t-Holm p} & \textbf{W-Holm p} & \textbf{Sign-flip Holm p} \\ \midrule
\endfirsthead
\multicolumn{6}{l}{\textit{Supplementary Table S12 (continued)}} \\
\textbf{Metric} & \textbf{Difference [95\% CI]} & \textbf{dz} & \textbf{t-Holm p} & \textbf{W-Holm p} & \textbf{Sign-flip Holm p} \\ \midrule
\endhead
HOTA & +10.7606 [−0.8680, +22.3892] & 0.774 & 0.194574 & 0.164062 & 0.1875 \\ \addlinespace[3pt]
DetA & +25.9291 [+18.2621, +33.5962] & 2.827 & 0.000274127 & 0.0234375 & 0.0234375 \\ \addlinespace[3pt]
AssA & −1.0453 [−16.6796, +14.5890] & −0.056 & 1 & 1 & 1 \\ \addlinespace[3pt]
IDF1 & +22.3647 [+7.8293, +36.9001] & 1.286 & 0.0244181 & 0.0703125 & 0.0703125 \\*
\bottomrule\end{longtable}\endgroup
\Needspace{45mm}
\hypertarget{all-frame-primary-two-minute-top}{}
\pdfbookmark[3]{All-frame primary: two-minute Top}{all-frame-primary-two-minute-top}
\subsubsection*{\raggedright All-frame primary: two-minute Top}
\begingroup\fontsize{9}{11.5}\selectfont\setlength{\tabcolsep}{3pt}
\begin{longtable}{>{\raggedright\arraybackslash}p{18.37mm}>{\raggedright\arraybackslash}p{43.88mm}>{\raggedright\arraybackslash}p{14.29mm}>{\raggedright\arraybackslash}p{29.59mm}>{\raggedright\arraybackslash}p{29.59mm}>{\raggedright\arraybackslash}p{29.59mm}}\toprule
\textbf{Metric} & \textbf{Difference [95\% CI]} & \textbf{dz} & \textbf{t-Holm p} & \textbf{W-Holm p} & \textbf{Sign-flip Holm p} \\ \midrule
\endfirsthead
\multicolumn{6}{l}{\textit{Supplementary Table S12 (continued)}} \\
\textbf{Metric} & \textbf{Difference [95\% CI]} & \textbf{dz} & \textbf{t-Holm p} & \textbf{W-Holm p} & \textbf{Sign-flip Holm p} \\ \midrule
\endhead
HOTA & +1.9584 [−1.7168, +5.6337] & 0.445 & 0.744112 & 0.75 & 0.75 \\ \addlinespace[3pt]
DetA & +4.4577 [−1.2260, +10.1415] & 0.656 & 0.318167 & 0.445312 & 0.304688 \\ \addlinespace[3pt]
AssA & −0.5092 [−2.6028, +1.5845] & −0.203 & 1 & 0.921875 & 1 \\ \addlinespace[3pt]
IDF1 & +2.4600 [−0.9950, +5.9149] & 0.595 & 0.272249 & 0.59375 & 0.40625 \\*
\bottomrule\end{longtable}\endgroup
\Needspace{45mm}
\hypertarget{complete-roster-sensitivity-two-minute-side}{}
\pdfbookmark[3]{Complete-roster sensitivity: two-minute Side}{complete-roster-sensitivity-two-minute-side}
\subsubsection*{\raggedright Complete-roster sensitivity: two-minute Side}
\begingroup\fontsize{9}{11.5}\selectfont\setlength{\tabcolsep}{3pt}
\begin{longtable}{>{\raggedright\arraybackslash}p{18.37mm}>{\raggedright\arraybackslash}p{43.88mm}>{\raggedright\arraybackslash}p{14.29mm}>{\raggedright\arraybackslash}p{29.59mm}>{\raggedright\arraybackslash}p{29.59mm}>{\raggedright\arraybackslash}p{29.59mm}}\toprule
\textbf{Metric} & \textbf{Difference [95\% CI]} & \textbf{dz} & \textbf{t-Holm p} & \textbf{W-Holm p} & \textbf{Sign-flip Holm p} \\ \midrule
\endfirsthead
\multicolumn{6}{l}{\textit{Supplementary Table S12 (continued)}} \\
\textbf{Metric} & \textbf{Difference [95\% CI]} & \textbf{dz} & \textbf{t-Holm p} & \textbf{W-Holm p} & \textbf{Sign-flip Holm p} \\ \midrule
\endhead
HOTA & +10.6322 [−1.0565, +22.3210] & 0.760 & 0.205571 & 0.164062 & 0.1875 \\ \addlinespace[3pt]
DetA & +25.8457 [+18.1498, +33.5416] & 2.808 & 0.000286607 & 0.0234375 & 0.0234375 \\ \addlinespace[3pt]
AssA & −1.1375 [−16.9128, +14.6378] & −0.060 & 1 & 1 & 1 \\ \addlinespace[3pt]
IDF1 & +22.3399 [+7.6979, +36.9820] & 1.276 & 0.0245843 & 0.0703125 & 0.0703125 \\*
\bottomrule\end{longtable}\endgroup
\Needspace{45mm}
\hypertarget{complete-roster-sensitivity-two-minute-top}{}
\pdfbookmark[3]{Complete-roster sensitivity: two-minute Top}{complete-roster-sensitivity-two-minute-top}
\subsubsection*{\raggedright Complete-roster sensitivity: two-minute Top}
\begingroup\fontsize{9}{11.5}\selectfont\setlength{\tabcolsep}{3pt}
\begin{longtable}{>{\raggedright\arraybackslash}p{18.37mm}>{\raggedright\arraybackslash}p{43.88mm}>{\raggedright\arraybackslash}p{14.29mm}>{\raggedright\arraybackslash}p{29.59mm}>{\raggedright\arraybackslash}p{29.59mm}>{\raggedright\arraybackslash}p{29.59mm}}\toprule
\textbf{Metric} & \textbf{Difference [95\% CI]} & \textbf{dz} & \textbf{t-Holm p} & \textbf{W-Holm p} & \textbf{Sign-flip Holm p} \\ \midrule
\endfirsthead
\multicolumn{6}{l}{\textit{Supplementary Table S12 (continued)}} \\
\textbf{Metric} & \textbf{Difference [95\% CI]} & \textbf{dz} & \textbf{t-Holm p} & \textbf{W-Holm p} & \textbf{Sign-flip Holm p} \\ \midrule
\endhead
HOTA & +1.6308 [−2.1075, +5.3692] & 0.365 & 1 & 1 & 1 \\ \addlinespace[3pt]
DetA & +4.1256 [−1.4002, +9.6514] & 0.624 & 0.362522 & 0.585938 & 0.375 \\ \addlinespace[3pt]
AssA & −0.9072 [−3.5283, +1.7140] & −0.289 & 0.880197 & 0.765625 & 0.765625 \\ \addlinespace[3pt]
IDF1 & +2.2071 [−1.4101, +5.8243] & 0.510 & 0.384572 & 1 & 0.5 \\*
\bottomrule\end{longtable}\endgroup
\Needspace{65mm}
\hypertarget{supplementary-table-s13-clear-error-summaries-and-complete-roster-sensitivity}{}
\pdfbookmark[2]{Supplementary Table S13. CLEAR error summaries and complete-roster sensitivity}{supplementary-table-s13-clear-error-summaries-and-complete-roster-sensitivity}
\subsection*{\raggedright Supplementary Table S13. CLEAR error summaries and complete-roster sensitivity}
CLEAR matching uses mask IoU ≥ 0.5 and continuity-prioritized Hungarian assignment. Unmatched output (\%) = 100 × FP / (TP + FP); this includes incomplete/duplicate masks and is not the FOIT fraction. Missed mice (\%) = 100 × FN / (TP + FN), with valid saved GT masks as the denominator; a low-IoU prediction can count as a miss. ID switches count changes of the matched prediction ID, including after observed gaps; they are not biological swap episodes. Interpret switches jointly with unmatched and missed outputs because unmatched animals may supply no identity transition. Primary cells are equal-weight clip means ± SEM (median), n = 8. Ten-minute results exist only for NORTH, not zero-valued comparison conditions. All 112 per-run rows and complete paired-test results remain in Supplementary Data 1.

This publication summary selects cohorts, endpoints and contrasts by their role in the manuscript, not by statistical significance. Numerical strings and original test adjustments are unchanged. Supplementary Data 1 retains the complete table, all other contrasts, per-run records and provenance.

\Needspace{45mm}
\hypertarget{two-minute-primary-summaries-1}{}
\pdfbookmark[3]{Two-minute primary summaries}{two-minute-primary-summaries-1}
\subsubsection*{\raggedright Two-minute primary summaries}
\begingroup\fontsize{9}{11.5}\selectfont\setlength{\tabcolsep}{3pt}
\begin{longtable}{>{\raggedright\arraybackslash}p{12.4mm}>{\raggedright\arraybackslash}p{24.8mm}>{\raggedright\arraybackslash}p{32.03mm}>{\raggedright\arraybackslash}p{32.03mm}>{\raggedright\arraybackslash}p{32.03mm}>{\raggedright\arraybackslash}p{32.03mm}}\toprule
\textbf{View} & \textbf{Condition} & \textbf{ID switches / window} & \textbf{Unmatched outputs (\%)} & \textbf{Missed mice (\%)} & \textbf{Switches / 1,000 GT masks} \\ \midrule
\endfirsthead
\multicolumn{6}{l}{\textit{Supplementary Table S13 (continued)}} \\
\textbf{View} & \textbf{Condition} & \textbf{ID switches / window} & \textbf{Unmatched outputs (\%)} & \textbf{Missed mice (\%)} & \textbf{Switches / 1,000 GT masks} \\ \midrule
\endhead
Side & SAM3 & 18.5000 ± 3.3753 (19.0000) & 45.3331 ± 3.2601 (48.5767) & 3.9802 ± 0.6041 (3.0431) & 3.4463 ± 0.6240 (3.5555) \\ \addlinespace[3pt]
Side & NORTH-Core & 48.5000 ± 23.6039 (24.0000) & 6.9977 ± 1.9946 (4.3761) & 17.2531 ± 2.9655 (15.2399) & 9.0368 ± 4.3908 (4.4658) \\ \addlinespace[3pt]
Side & NORTH & 18.6250 ± 8.1546 (11.0000) & 7.1003 ± 1.8193 (5.4299) & 12.9921 ± 2.9061 (11.0396) & 3.4723 ± 1.5193 (2.0404) \\ \addlinespace[3pt]
Top & SAM3 & 1.0000 ± 0.8660 (0.0000) & 5.7300 ± 2.2759 (4.7379) & 0.3617 ± 0.1754 (0.1671) & 0.1347 ± 0.1196 (0.0000) \\ \addlinespace[3pt]
Top & NORTH-Core & 1.5000 ± 1.2392 (0.0000) & 0.7312 ± 0.4819 (0.0780) & 1.0750 ± 0.4422 (0.7620) & 0.2004 ± 0.1709 (0.0000) \\ \addlinespace[3pt]
Top & NORTH & 0.6250 ± 0.6250 (0.0000) & 0.4395 ± 0.2779 (0.0612) & 0.8381 ± 0.3299 (0.6006) & 0.0863 ± 0.0863 (0.0000) \\*
\bottomrule\end{longtable}\endgroup
\Needspace{45mm}
\hypertarget{one-minute-primary-summaries-1}{}
\pdfbookmark[3]{One-minute primary summaries}{one-minute-primary-summaries-1}
\subsubsection*{\raggedright One-minute primary summaries}
\begingroup\fontsize{9}{11.5}\selectfont\setlength{\tabcolsep}{3pt}
\begin{longtable}{>{\raggedright\arraybackslash}p{12.4mm}>{\raggedright\arraybackslash}p{24.8mm}>{\raggedright\arraybackslash}p{32.03mm}>{\raggedright\arraybackslash}p{32.03mm}>{\raggedright\arraybackslash}p{32.03mm}>{\raggedright\arraybackslash}p{32.03mm}}\toprule
\textbf{View} & \textbf{Condition} & \textbf{ID switches / window} & \textbf{Unmatched outputs (\%)} & \textbf{Missed mice (\%)} & \textbf{Switches / 1,000 GT masks} \\ \midrule
\endfirsthead
\multicolumn{6}{l}{\textit{Supplementary Table S13 (continued)}} \\
\textbf{View} & \textbf{Condition} & \textbf{ID switches / window} & \textbf{Unmatched outputs (\%)} & \textbf{Missed mice (\%)} & \textbf{Switches / 1,000 GT masks} \\ \midrule
\endhead
Side & SAM3 & 10.0000 ± 2.3604 (8.5000) & 41.8334 ± 3.3537 (42.7425) & 4.5753 ± 0.8854 (3.8752) & 3.7312 ± 0.8776 (3.1675) \\ \addlinespace[3pt]
Side & NORTH-Core & 10.2500 ± 5.4535 (5.5000) & 4.9180 ± 1.0202 (4.0930) & 14.1191 ± 2.3419 (12.9135) & 3.8198 ± 2.0288 (2.0492) \\ \addlinespace[3pt]
Side & NORTH & 6.5000 ± 2.0000 (5.0000) & 4.7430 ± 0.7354 (4.0734) & 9.5796 ± 1.8639 (8.6232) & 2.4257 ± 0.7442 (1.8647) \\ \addlinespace[3pt]
Top & SAM3 & 0.7500 ± 0.3660 (0.5000) & 3.4160 ± 2.2123 (0.1573) & 0.4779 ± 0.3287 (0.1333) & 0.1668 ± 0.0814 (0.1111) \\ \addlinespace[3pt]
Top & NORTH-Core & 0.7500 ± 0.4119 (0.0000) & 0.3611 ± 0.1620 (0.2034) & 1.1924 ± 0.4497 (0.7113) & 0.1668 ± 0.0916 (0.0000) \\ \addlinespace[3pt]
Top & NORTH & 0.6250 ± 0.3750 (0.0000) & 0.2292 ± 0.1024 (0.1670) & 0.7142 ± 0.3510 (0.3113) & 0.1390 ± 0.0834 (0.0000) \\*
\bottomrule\end{longtable}\endgroup
\Needspace{45mm}
\hypertarget{ten-minute-primary-summaries-1}{}
\pdfbookmark[3]{Ten-minute primary summaries}{ten-minute-primary-summaries-1}
\subsubsection*{\raggedright Ten-minute primary summaries}
\begingroup\fontsize{9}{11.5}\selectfont\setlength{\tabcolsep}{3pt}
\begin{longtable}{>{\raggedright\arraybackslash}p{12.4mm}>{\raggedright\arraybackslash}p{24.8mm}>{\raggedright\arraybackslash}p{32.03mm}>{\raggedright\arraybackslash}p{32.03mm}>{\raggedright\arraybackslash}p{32.03mm}>{\raggedright\arraybackslash}p{32.03mm}}\toprule
\textbf{View} & \textbf{Condition} & \textbf{ID switches / window} & \textbf{Unmatched outputs (\%)} & \textbf{Missed mice (\%)} & \textbf{Switches / 1,000 GT masks} \\ \midrule
\endfirsthead
\multicolumn{6}{l}{\textit{Supplementary Table S13 (continued)}} \\
\textbf{View} & \textbf{Condition} & \textbf{ID switches / window} & \textbf{Unmatched outputs (\%)} & \textbf{Missed mice (\%)} & \textbf{Switches / 1,000 GT masks} \\ \midrule
\endhead
Side & NORTH & 168.6250 ± 26.2923 (175.0000) & 6.6322 ± 0.3769 (6.5825) & 20.6837 ± 2.0071 (19.8820) & 6.2939 ± 0.9817 (6.5329) \\ \addlinespace[3pt]
Top & NORTH & 2.0000 ± 0.6547 (2.0000) & 0.6071 ± 0.2795 (0.2411) & 0.8794 ± 0.2531 (0.6628) & 0.0445 ± 0.0146 (0.0445) \\*
\bottomrule\end{longtable}\endgroup
Complete-roster sensitivity retains frames with a valid mask for each expected animal, splits them into contiguous blocks and restarts CLEAR state at each block. Counts sum across blocks; changes can reflect both frame selection and state reset. It does not repair incorrect retained GT labels. The following are equal-weight means, not pooled frame statistics.

\Needspace{45mm}
\hypertarget{complete-roster-contiguous-block-sensitivity-means}{}
\pdfbookmark[3]{Complete-roster contiguous-block sensitivity means}{complete-roster-contiguous-block-sensitivity-means}
\subsubsection*{\raggedright Complete-roster contiguous-block sensitivity means}
\begingroup\fontsize{9}{11.5}\selectfont\setlength{\tabcolsep}{3pt}
\begin{longtable}{>{\raggedright\arraybackslash}p{18.23mm}>{\raggedright\arraybackslash}p{15.19mm}>{\raggedright\arraybackslash}p{24.31mm}>{\raggedright\arraybackslash}p{24.31mm}>{\raggedright\arraybackslash}p{18.23mm}>{\raggedright\arraybackslash}p{20.26mm}>{\raggedright\arraybackslash}p{20.26mm}>{\raggedright\arraybackslash}p{20.26mm}}\toprule
\textbf{Length} & \textbf{View} & \textbf{Condition} & \textbf{Retained frames} & \textbf{Blocks} & \textbf{ID switches} & \textbf{Unmatched (\%)} & \textbf{Missed (\%)} \\ \midrule
\endfirsthead
\multicolumn{8}{l}{\textit{Supplementary Table S13 (continued)}} \\
\textbf{Length} & \textbf{View} & \textbf{Condition} & \textbf{Retained frames} & \textbf{Blocks} & \textbf{ID switches} & \textbf{Unmatched (\%)} & \textbf{Missed (\%)} \\ \midrule
\endhead
10-min & Side & NORTH & 8793.88 & 58.50 & 145.8750 & 6.1749 & 20.8082 \\ \addlinespace[3pt]
10-min & Top & NORTH & 8991.62 & 1.00 & 2.0000 & 0.6071 & 0.8794 \\ \addlinespace[3pt]
1-min & Side & NORTH-Core & 876.00 & 7.00 & 8.6250 & 4.4853 & 14.3021 \\ \addlinespace[3pt]
1-min & Side & NORTH & 876.00 & 7.00 & 5.0000 & 4.0934 & 9.6840 \\ \addlinespace[3pt]
1-min & Side & SAM3 & 876.00 & 7.00 & 8.1250 & 41.4446 & 4.6272 \\ \addlinespace[3pt]
1-min & Top & NORTH-Core & 899.38 & 1.00 & 0.7500 & 0.3611 & 1.1924 \\ \addlinespace[3pt]
1-min & Top & NORTH & 899.38 & 1.00 & 0.6250 & 0.2292 & 0.7142 \\ \addlinespace[3pt]
1-min & Top & SAM3 & 899.38 & 1.00 & 0.7500 & 3.4160 & 0.4779 \\ \addlinespace[3pt]
2-min & Side & NORTH-Core & 1756.50 & 11.38 & 46.3750 & 6.6802 & 17.4184 \\ \addlinespace[3pt]
2-min & Side & NORTH & 1756.50 & 11.38 & 16.7500 & 6.6775 & 13.1124 \\ \addlinespace[3pt]
2-min & Side & SAM3 & 1756.50 & 11.38 & 16.7500 & 44.9824 & 4.0232 \\ \addlinespace[3pt]
2-min & Top & NORTH-Core & 1739.00 & 1.12 & 0.5000 & 0.4524 & 0.7711 \\ \addlinespace[3pt]
2-min & Top & NORTH & 1739.00 & 1.12 & 0.3750 & 0.3880 & 0.7258 \\ \addlinespace[3pt]
2-min & Top & SAM3 & 1739.00 & 1.12 & 0.3750 & 5.1902 & 0.3223 \\*
\bottomrule\end{longtable}\endgroup
\Needspace{65mm}
\hypertarget{supplementary-table-s14-identity-false-object-missed-mouse-and-overlap-diagnostics}{}
\pdfbookmark[2]{Supplementary Table S14. Identity, false-object, missed-mouse and overlap diagnostics}{supplementary-table-s14-identity-false-object-missed-mouse-and-overlap-diagnostics}
\subsection*{\raggedright Supplementary Table S14. Identity, false-object, missed-mouse and overlap diagnostics}
Values in the four cohort tables are equal-weight window means ± SEM (n = 8). Identity precision (IDP) and identity recall (IDR) use global trajectory assignment at mask IoU ≥ 0.5. FOIT (false-object identification and tracking) uses complete-roster GT frames and best mask IoU < 0.1. FOIT-frame frequency counts each affected frame once; FOIT output share counts every qualifying output mask. The three mouse-frame states use all mouse-frames with a valid GT mask and the committed fixed output-ID renaming: correct ID, wrong ID or no matched output. They measure descriptive label agreement, not independent biological validation. These fixed metrics retain both improvements and costs in every cohort; episode-duration, distinct-ID and switch-coincidence diagnostics remain in Supplementary Data 1.

This publication summary selects cohorts, endpoints and contrasts by their role in the manuscript, not by statistical significance. Numerical strings and original test adjustments are unchanged. Supplementary Data 1 retains the complete table, all other contrasts, per-run records and provenance.

\Needspace{45mm}
\hypertarget{2-min-side}{}
\pdfbookmark[3]{2-min Side}{2-min-side}
\subsubsection*{\raggedright 2-min Side}
\begingroup\fontsize{9}{11.5}\selectfont\setlength{\tabcolsep}{3pt}
\begin{longtable}{>{\raggedright\arraybackslash}p{57.75mm}>{\raggedright\arraybackslash}p{37.26mm}>{\raggedright\arraybackslash}p{37.26mm}>{\raggedright\arraybackslash}p{37.26mm}}\toprule
\textbf{Metric} & \textbf{SAM3} & \textbf{NORTH-Core} & \textbf{NORTH} \\ \midrule
\endfirsthead
\multicolumn{4}{l}{\textit{Supplementary Table S14 (continued)}} \\
\textbf{Metric} & \textbf{SAM3} & \textbf{NORTH-Core} & \textbf{NORTH} \\ \midrule
\endhead
IDP & 40.490 ± 5.865 & 77.667 ± 5.688 & 75.455 ± 6.198 \\ \addlinespace[3pt]
IDR & 69.098 ± 6.218 & 69.526 ± 6.106 & 71.023 ± 6.560 \\ \addlinespace[3pt]
FOIT frames (\%) & 91.078 ± 3.501 & 10.457 ± 2.723 & 9.997 ± 2.286 \\ \addlinespace[3pt]
FOIT outputs (\%) & 43.335 ± 3.389 & 4.176 ± 1.214 & 3.752 ± 0.946 \\ \addlinespace[3pt]
Correct-ID mouse-frames (\%) & 51.079 ± 10.602 & 60.662 ± 8.471 & 59.306 ± 9.998 \\ \addlinespace[3pt]
Wrong-ID mouse-frames (\%) & 44.940 ± 10.257 & 22.085 ± 7.682 & 27.702 ± 9.364 \\ \addlinespace[3pt]
Unmatched mouse-frames (\%) & 3.980 ± 0.604 & 17.253 ± 2.966 & 12.992 ± 2.906 \\*
\bottomrule\end{longtable}\endgroup
\Needspace{45mm}
\hypertarget{2-min-top}{}
\pdfbookmark[3]{2-min Top}{2-min-top}
\subsubsection*{\raggedright 2-min Top}
\begingroup\fontsize{9}{11.5}\selectfont\setlength{\tabcolsep}{3pt}
\begin{longtable}{>{\raggedright\arraybackslash}p{57.75mm}>{\raggedright\arraybackslash}p{37.26mm}>{\raggedright\arraybackslash}p{37.26mm}>{\raggedright\arraybackslash}p{37.26mm}}\toprule
\textbf{Metric} & \textbf{SAM3} & \textbf{NORTH-Core} & \textbf{NORTH} \\ \midrule
\endfirsthead
\multicolumn{4}{l}{\textit{Supplementary Table S14 (continued)}} \\
\textbf{Metric} & \textbf{SAM3} & \textbf{NORTH-Core} & \textbf{NORTH} \\ \midrule
\endhead
IDP & 92.855 ± 2.955 & 98.157 ± 1.565 & 97.951 ± 1.875 \\ \addlinespace[3pt]
IDR & 98.064 ± 1.440 & 97.810 ± 1.496 & 97.555 ± 1.850 \\ \addlinespace[3pt]
FOIT frames (\%) & 27.940 ± 12.676 & 1.196 ± 0.960 & 0.385 ± 0.351 \\ \addlinespace[3pt]
FOIT outputs (\%) & 4.985 ± 2.192 & 0.240 ± 0.192 & 0.077 ± 0.071 \\ \addlinespace[3pt]
Correct-ID mouse-frames (\%) & 98.064 ± 1.440 & 97.809 ± 1.498 & 97.546 ± 1.858 \\ \addlinespace[3pt]
Wrong-ID mouse-frames (\%) & 1.574 ± 1.291 & 1.116 ± 1.115 & 1.616 ± 1.616 \\ \addlinespace[3pt]
Unmatched mouse-frames (\%) & 0.362 ± 0.175 & 1.075 ± 0.442 & 0.838 ± 0.330 \\*
\bottomrule\end{longtable}\endgroup
\Needspace{45mm}
\hypertarget{1-min-side}{}
\pdfbookmark[3]{1-min Side}{1-min-side}
\subsubsection*{\raggedright 1-min Side}
\begingroup\fontsize{9}{11.5}\selectfont\setlength{\tabcolsep}{3pt}
\begin{longtable}{>{\raggedright\arraybackslash}p{57.75mm}>{\raggedright\arraybackslash}p{37.26mm}>{\raggedright\arraybackslash}p{37.26mm}>{\raggedright\arraybackslash}p{37.26mm}}\toprule
\textbf{Metric} & \textbf{SAM3} & \textbf{NORTH-Core} & \textbf{NORTH} \\ \midrule
\endfirsthead
\multicolumn{4}{l}{\textit{Supplementary Table S14 (continued)}} \\
\textbf{Metric} & \textbf{SAM3} & \textbf{NORTH-Core} & \textbf{NORTH} \\ \midrule
\endhead
IDP & 47.648 ± 4.417 & 83.487 ± 3.927 & 78.875 ± 4.803 \\ \addlinespace[3pt]
IDR & 77.761 ± 4.018 & 75.448 ± 4.056 & 75.263 ± 5.495 \\ \addlinespace[3pt]
FOIT frames (\%) & 93.658 ± 2.898 & 6.168 ± 1.689 & 5.168 ± 1.100 \\ \addlinespace[3pt]
FOIT outputs (\%) & 39.413 ± 3.536 & 2.389 ± 0.708 & 1.854 ± 0.405 \\ \addlinespace[3pt]
Correct-ID mouse-frames (\%) & 53.254 ± 8.699 & 63.236 ± 8.067 & 70.648 ± 7.255 \\ \addlinespace[3pt]
Wrong-ID mouse-frames (\%) & 42.171 ± 8.434 & 22.645 ± 7.842 & 19.772 ± 6.090 \\ \addlinespace[3pt]
Unmatched mouse-frames (\%) & 4.575 ± 0.885 & 14.119 ± 2.342 & 9.580 ± 1.864 \\*
\bottomrule\end{longtable}\endgroup
\Needspace{45mm}
\hypertarget{1-min-top}{}
\pdfbookmark[3]{1-min Top}{1-min-top}
\subsubsection*{\raggedright 1-min Top}
\begingroup\fontsize{9}{11.5}\selectfont\setlength{\tabcolsep}{3pt}
\begin{longtable}{>{\raggedright\arraybackslash}p{57.75mm}>{\raggedright\arraybackslash}p{37.26mm}>{\raggedright\arraybackslash}p{37.26mm}>{\raggedright\arraybackslash}p{37.26mm}}\toprule
\textbf{Metric} & \textbf{SAM3} & \textbf{NORTH-Core} & \textbf{NORTH} \\ \midrule
\endfirsthead
\multicolumn{4}{l}{\textit{Supplementary Table S14 (continued)}} \\
\textbf{Metric} & \textbf{SAM3} & \textbf{NORTH-Core} & \textbf{NORTH} \\ \midrule
\endhead
IDP & 95.164 ± 2.185 & 99.560 ± 0.181 & 99.356 ± 0.327 \\ \addlinespace[3pt]
IDR & 98.099 ± 1.053 & 98.730 ± 0.454 & 98.880 ± 0.649 \\ \addlinespace[3pt]
FOIT frames (\%) & 18.619 ± 12.558 & 0.097 ± 0.097 & 0.028 ± 0.018 \\ \addlinespace[3pt]
FOIT outputs (\%) & 3.214 ± 2.142 & 0.020 ± 0.020 & 0.006 ± 0.004 \\ \addlinespace[3pt]
Correct-ID mouse-frames (\%) & 95.257 ± 2.579 & 98.730 ± 0.454 & 98.880 ± 0.649 \\ \addlinespace[3pt]
Wrong-ID mouse-frames (\%) & 4.265 ± 2.581 & 0.078 ± 0.054 & 0.406 ± 0.324 \\ \addlinespace[3pt]
Unmatched mouse-frames (\%) & 0.478 ± 0.329 & 1.192 ± 0.450 & 0.714 ± 0.351 \\*
\bottomrule\end{longtable}\endgroup
The missed-mouse decomposition below pools missed mouse-frames across the eight two-minute Side NORTH windows. Every share uses all missed mouse-frames as its denominator; these are not means of per-window percentages.

\Needspace{45mm}
\hypertarget{missed-mouse-frames-two-minute-side-north}{}
\pdfbookmark[3]{Missed mouse-frames: two-minute Side NORTH}{missed-mouse-frames-two-minute-side-north}
\subsubsection*{\raggedright Missed mouse-frames: two-minute Side NORTH}
\begingroup\fontsize{9}{11.5}\selectfont\setlength{\tabcolsep}{3pt}
\begin{longtable}{>{\raggedright\arraybackslash}p{74.95mm}>{\raggedright\arraybackslash}p{48.35mm}>{\raggedright\arraybackslash}p{48.35mm}}\toprule
\textbf{Best output IoU} & \textbf{Count} & \textbf{Share of all missed} \\ \midrule
\endfirsthead
\multicolumn{3}{l}{\textit{Supplementary Table S14 (continued)}} \\
\textbf{Best output IoU} & \textbf{Count} & \textbf{Share of all missed} \\ \midrule
\endhead
Zero overlap & 1020 & 18.296\% \\ \addlinespace[3pt]
IoU > 0 to < 0.1 & 3192 & 57.256\% \\ \addlinespace[3pt]
IoU ≥ 0.1 to < 0.5 & 1360 & 24.395\% \\ \addlinespace[3pt]
IoU ≥ 0.5 (one-to-one assignment competition) & 3 & 0.054\% \\*
\bottomrule\end{longtable}\endgroup
Source coverage uses frame-count/fps durations and half-open time intervals. Repeated coverage is the excess of summed window duration over unique source time. The overlap is a sampling-dependence diagnostic, not additional independent footage.

\Needspace{45mm}
\hypertarget{source-time-overlap}{}
\pdfbookmark[3]{Source-time overlap}{source-time-overlap}
\subsubsection*{\raggedright Source-time overlap}
\begingroup\fontsize{9}{11.5}\selectfont\setlength{\tabcolsep}{3pt}
\begin{longtable}{>{\raggedright\arraybackslash}p{46.76mm}>{\raggedright\arraybackslash}p{30.17mm}>{\raggedright\arraybackslash}p{30.17mm}>{\raggedright\arraybackslash}p{30.17mm}>{\raggedright\arraybackslash}p{30.17mm}}\toprule
\textbf{Length} & \textbf{View} & \textbf{Sum (s)} & \textbf{Unique (s)} & \textbf{Repeated coverage (s)} \\ \midrule
\endfirsthead
\multicolumn{5}{l}{\textit{Supplementary Table S14 (continued)}} \\
\textbf{Length} & \textbf{View} & \textbf{Sum (s)} & \textbf{Unique (s)} & \textbf{Repeated coverage (s)} \\ \midrule
\endhead
1-min & Side & 480.000 & 480.000 & 0.000 \\ \addlinespace[3pt]
1-min & Top & 480.146 & 480.146 & 0.000 \\ \addlinespace[3pt]
2-min & Side & 960.000 & 789.000 & 171.000 \\ \addlinespace[3pt]
2-min & Top & 960.293 & 960.239 & 0.053 \\ \addlinespace[3pt]
10-min & Side & 4800.000 & 990.000 & 3810.000 \\ \addlinespace[3pt]
10-min & Top & 4800.329 & 1352.999 & 3447.329 \\*
\bottomrule\end{longtable}\endgroup
Side: 390.000 / 480.000 s (81.250\%) of 1-min windows lie inside 2-min windows.

Top: 247.066 / 480.146 s (51.456\%) of 1-min windows lie inside 2-min windows.

\clearpage
\hypertarget{supplementary-table-s15-current-postprocessing-gates-and-selected-constants}{}
\pdfbookmark[2]{Supplementary Table S15. Current postprocessing gates and selected constants}{supplementary-table-s15-current-postprocessing-gates-and-selected-constants}
\subsection*{\raggedright Supplementary Table S15. Current postprocessing gates and selected constants}
These are executable defaults in the audited revision. Distances are input-image pixels unless a scaled mask is specified. The settings recorded for four separate instrumented runs are in Supplementary Data 1 (Supplementary Table S10). The settings for all 96 benchmark runs could not be reconstructed.

\begingroup\fontsize{9}{11.5}\selectfont\setlength{\tabcolsep}{3pt}
\begin{longtable}{>{\raggedright\arraybackslash}p{31mm}>{\raggedright\arraybackslash}p{72mm}>{\raggedright\arraybackslash}p{70mm}}\toprule
\textbf{Operation} & \textbf{Selected condition/default} & \textbf{Action and interpretation} \\ \midrule
\endfirsthead
\textbf{Operation} & \textbf{Selected condition/default} & \textbf{Action and interpretation} \\ \midrule
\endhead
Hard count & Closed Space; one prompt; resolved \texttt{1 ≤ N ≤ 64} by default & Enables the count-conditioned tail; no guarantee of N valid masks. \\ \addlinespace[3pt]
Main capacity & For \texttt{N ≥ 3}: Side \texttt{max(30,N)}, Top \texttt{2N} & Relaxed predictor capacity is distinct from the strict roster. \\ \addlinespace[3pt]
Side NMS and size & IoU >0.4; score \texttt{10 × contrast + area/\allowbreak{}1000}; absolute area <500; relative area <0.30 upper-median & Ordered removal with rule-specific protection, not a universal scarcity exemption. \\ \addlinespace[3pt]
Relative reflection & Brightness <0.60 maximum; texture <0.50 maximum; height ≥1.2 width; side-edge distance <15\% width & Supplies reflection and scarcity predicates; not an annotated reflection class. \\ \addlinespace[3pt]
Edge/floating & Edge brightness <80 or contrast <20; floating area <0.65 upper-median with insufficient support & Glass-specific geometry/photometry; selected scarcity exemptions apply. \\ \addlinespace[3pt]
Glass temporal score & Leaky score ≥2, or strong ratios brightness <0.55 and texture <0.35 & May remove established labels; not necessarily consecutive video frames. \\ \addlinespace[3pt]
Final count cap & If more than N survive, rank \texttt{area/\allowbreak{}10000 + 2 × contrast} & Keeps at most N at this point; later stages can change records. \\ \addlinespace[3pt]
Chunk stitch & Same-frame IoU ≥0.5; descending summed pair scores & One-to-one greedy mapping, separately for current and raw labels. \\ \addlinespace[3pt]
Matcher & Real displacement \texttt{150 + 1500 × dt}; Top cap 400; predicted distance ≤150; incoming-ID priority within 80 & Uses geometry and prior assignments, not biological appearance. \\ \addlinespace[3pt]
Cluster ambiguity & Center threshold \texttt{max(60, 1.\allowbreak{}3 × median bbox diagonal)}; second cost <25 px margin or <1.15 ratio & Defers an assignment; caller recycling can still change its ID. \\ \addlinespace[3pt]
Persistence & Missing interval ≤3 s; velocity update reject >2500 px/s; stored velocity cap ±500 & Reconnects labels or emits contour-free placeholders on observed frames. \\ \addlinespace[3pt]
F2 & Start/end deficits >5/>10 frames; jump >130; six misses; 46 close-mask observations without intervening separation & Add accepted rows; skip existing-ID frames; stop is not successful recovery. \\ \addlinespace[3pt]
F2b planner & Typical body ≥30 masks each ≥5000 px; enlarged ≥1.55 typical; target <0.25 typical; ≥4 observed frames; ≤12 windows & Selects merge/gap candidates, not known biological occlusions. \\ \addlinespace[3pt]
F2b acceptance & Candidate area ≥0.30 target typical; reject duplicate IoU ≥0.80 or nonoversized-partner IoU ≥0.50 & Accepted target recovery and accepted partner carving are separate. \\ \addlinespace[3pt]
F2b carve & Partner ≥1.3 own typical; ≥50\% recovery covered; residual ≥0.35 partner typical & Changes partner geometry only if all carve gates pass. \\ \addlinespace[3pt]
F3 & Ordinary area ratio 1/6…6; motion prediction ≤0.3 s; raw affinity gate up to 800 px; orphan ≥8 observations & Persistent state slots can emit fewer than N masks and drop real support. \\ \addlinespace[3pt]
F4 symmetric & Anchor age ≤15 frames; cross-IoU ≥0.25; cross sum >same sum+0.30; same-IoU ≤0.20 & Starts a proposed label exchange; stability and continuation gates still apply. \\ \addlinespace[3pt]
F4 continuation & Up to 45 numeric frames; continuity margin ±0.10; pair-loop limit 40 & Excursions, commits and rebirth transpositions preserve geometry. \\ \addlinespace[3pt]
F5 & ≤5 intervening record-frame slots; quarter-scale endpoint IoU ≥0.5 & Copies pre-gap contours; does not synthesize new image evidence. \\ \addlinespace[3pt]
\bottomrule\end{longtable}\endgroup
\clearpage
\hypertarget{supplementary-table-s16-current-execution-and-editor-resource-contracts}{}
\pdfbookmark[2]{Supplementary Table S16. Current execution and editor resource contracts}{supplementary-table-s16-current-execution-and-editor-resource-contracts}
\subsection*{\raggedright Supplementary Table S16. Current execution and editor resource contracts}
The table lists how the current application allocates resources to batch workers, bounds inference on long videos and limits the size and revision history of Result Editor sessions.

\begingroup\fontsize{9}{11.5}\selectfont\setlength{\tabcolsep}{3pt}
\begin{longtable}{>{\raggedright\arraybackslash}p{31mm}>{\raggedright\arraybackslash}p{72mm}>{\raggedright\arraybackslash}p{70mm}}\toprule
\textbf{Mechanism} & \textbf{Default or bound} & \textbf{Scope} \\ \midrule
\endfirsthead
\textbf{Mechanism} & \textbf{Default or bound} & \textbf{Scope} \\ \midrule
\endhead
Parallel capacity & Up to 8 visible GPUs, reduced by jobs, CPU and RAM feasibility & Independent videos, one visible CUDA device per GPU worker. \\ \addlinespace[3pt]
CPU reserve & \texttt{max(2, ceil(0.\allowbreak{}08 × allowed CPUs))}, reduced when necessary & Excluded from worker sets; does not pin the parent. \\ \addlinespace[3pt]
RAM admission & 80 GiB/job; reserve \texttt{max(16 GiB, 8\% of limit, 8 GiB × requested GPUs)} when limit known & Soft planning; not measured use or a hard process cap. \\ \addlinespace[3pt]
Worker thread ceilings & Torch 4, OpenCV 1, overlay drawing 4, FFmpeg 4, reduced to assigned CPUs & Separate libraries and GPU/CPU phases have separate limits. \\ \addlinespace[3pt]
Main chunks & Local 500; Spaces 2500; Top cap 500 before override; overlap 90 & Environment-configurable; long inputs are re-encoded into chunks. \\ \addlinespace[3pt]
Recovery deadline & Sequential 900 s; parallel dispatcher width 2–3: 300 s, 4–7: 180 s, ≥8: 120 s & Environment-configurable; not physical GPU count or RAM-admitted occupancy. Shared F2/F2b soft budget, not a total-job deadline. \\ \addlinespace[3pt]
F2 allocation & Default 37.5\% of total recovery budget & F2b shares the remaining absolute deadline. \\ \addlinespace[3pt]
F2b attempts & At most 40 counted prompt/probe attempts & Counter includes reused sessions, not 40 necessarily distinct predictors. \\ \addlinespace[3pt]
F4 raster cache & 32 MiB, quarter-scale masks & Pixel cache only; source contours and timeline remain resident. \\ \addlinespace[3pt]
Editor repair & 1–16 points; ≤500 frames/session; one-frame handover & A missing boundary mask aborts the requested edit. \\ \addlinespace[3pt]
Editor history/backup & Up to 20 prior revisions; nominal 60-s backup scheduling & Accepted projects only; explicit save can flush immediately. \\ \addlinespace[3pt]
Editor input bounds & CSV/result JSON 512 MiB each; history 8 MiB; string contours 8,388,608 characters & Uncompressed file/member limits. The string-length bound does not apply to already-decoded contour arrays; no whole-session RAM guarantee. \\ \addlinespace[3pt]
\bottomrule\end{longtable}\endgroup

\end{document}